%% file: main.tex
\pdfoutput=1
\PassOptionsToPackage{normalem}{ulem}
\documentclass[]{arxiv_template}
\usepackage{natbib}
\setcitestyle{square, comma, numbers, sort&compress}

\usepackage[T1]{fontenc}
\usepackage{tikz}
\usetikzlibrary{positioning,arrows.meta,shapes.geometric,calc,fit,backgrounds,matrix,decorations.pathreplacing}
\usepackage[table]{xcolor}
\usepackage{booktabs}
\usepackage{hhline}
\usepackage{array}
\usepackage{tabularx}
\usepackage{multirow}
\usepackage{makecell}
\usepackage{amssymb}
\usepackage{caption}
\usepackage{longtable}
\usepackage{pdflscape}
\usepackage{ragged2e}
\hypersetup{hidelinks}
\usepackage{fontawesome5}
\definecolor{citelink}{HTML}{2F6FDB}

\input{tables/sg_table_style}
\input{commands}
\hypersetup{colorlinks=true, citecolor=citelink, linkcolor=., urlcolor=., filecolor=.}
\usepackage{newtxtext}
\usepackage{newtxmath}

\input{figures/tikz/scene_styles}
\input{figures/tikz/method_styles}

\fancypagestyle{firststyle}{\fancyhf{}\renewcommand{\headrule}{}}

\fancypagestyle{titlestyle}{
  \fancyhead[L]{\small\sffamily\color{epiccolor}\leftmark}
  \fancyhead[R]{}
  \fancyfoot[C]{\thepage}
  
  \renewcommand{\headrule}{\vskip -2mm\hbox to\headwidth{\color{epiccolor}\leaders\hrule height 0.5pt\hfill}}
}

\title{Rethinking Scene Graphs in the Foundation Model Era:\\ From Visual Relations to World-State Abstractions}

\makeatletter
\gdef\authorlist{%
  \begin{center}
    \sffamily\normalsize
    Shengqiong Wu$^{1,\dagger}$, Michael Ying Yang$^{2}$, Long Chen$^{3}$, Angela Dai$^{4}$, Ranjay Krishna$^{5}$, Hao Fei$^{1,*}$
  \end{center}
}
\makeatother

\makeatletter
\gdef\affiliationlist{%
  \vspace{-1.2mm}%
  \begin{center}
    \affiliationfont\sffamily
    $^{1}$University of Oxford\quad
    $^{2}$University of Bath\quad
    $^{3}$The Hong Kong University of Science and Technology\\
    $^{4}$Technical University of Munich\quad
    $^{5}$University of Washington
  \end{center}
  \vspace{3mm}
}
\makeatother

\abstract{Scene graphs were introduced to describe the objects in an image and the relations between them. Researchers have since extended them to environments observed from many viewpoints, to scenes that change over time, and to states over which embodied agents plan and act. Multimodal foundation models, in contrast, are trained to answer questions about objects, their attributes, and their relations without explicit scene graphs, so it is not evident when an explicit scene graph is worth building. This survey examines that question for scene graphs extracted at test time to reason or act, and for those used in training. We study scene graphs of images, text, videos, 3D scenes, and 4D sequences, how they represent space and time, and how they support downstream tasks. For each task, we ask whether a scene graph keeps all the information that the task needs, which we call state sufficiency, and how far published experiments show it. For construction, foundation models supply the vocabulary and the commonsense knowledge, whereas associating entities across observations and updating their states remain open. For use, controlled comparisons show that scene graphs contribute to retrieval, question answering, generation, and simulated navigation, and in the few studies that test it, a model that reads the scene graph alone scores lower than one that reads the raw input. The object states that manipulation needs come mostly from annotation or simulators, and no system yet learns to predict how a scene graph that it estimates itself changes under its own actions. For evaluation, existing metrics measure agreement with sparse annotation, and no standard protocol tests consistency across views or the correctness of updates. We conclude that explicit scene graphs remain worth maintaining for content that has to be checked independently of a foundation model, queried over time, edited, or reused across tasks.}

\titleformat*{\paragraph}{\bfseries}
\newcommand{\projecturl}{https://scene-graph.github.io/survey/}
\makeatletter
\renewcommand{\@toptitlebar}{\vspace*{-9mm}{\color{epiccolor}\hrule height 2.2pt}\vskip 3.5mm}
\renewcommand{\@bottomtitlebar}{\vskip 3.5mm{\color{epiccolor}\hrule height 0.6pt}\vskip 4mm}
\renewcommand{\printAbstractBox}[1]{%
  \begin{center}\href{\projecturl}{\color{epiccolor}\faIcon{globe}\hspace{4pt}{\bfseries Project Page:}\hspace{4pt}\underline{\ttfamily\bfseries \projecturl}}\end{center}
  \vskip 4mm
  \begin{tcolorbox}[reset,enhanced,frame hidden,boxrule=0pt,colback=epiccolor!5,arc=0pt,left=6mm,right=6mm,top=2mm,bottom=2mm,before skip=0pt]
    \setlength{\parindent}{0pt}{\centering\beginabstract\vskip 1mm}#1
  \end{tcolorbox}}
\makeatother

\begin{document}

\setlist[itemize]{leftmargin=0.6cm, topsep=1pt, itemsep=0pt}
\setlist[enumerate]{leftmargin=0.6cm, topsep=1pt, itemsep=0pt}

\maketitle

{
\renewcommand{\thefootnote}{\fnsymbol{footnote}}
  \footnotetext[2]{Contact author: Shengqiong Wu (\texttt{shengqiongwu@gmail.com}).}
  \footnotetext[1]{Corresponding author: Hao Fei.}
}

\vskip 2mm
\begin{center}\begin{minipage}{0.96\linewidth}
{\color{epiccolor}\hrule height 0.6pt}\vskip 2.5mm
\tcbox[reset,enhanced,on line,colback=epiccolor,colframe=epiccolor,arc=2pt,boxrule=0pt,left=4pt,right=4pt,top=1.5pt,bottom=1.5pt]{\color{white}\small\bfseries TL;DR}\hspace{6pt}\textit{A scene graph keeps a few variables of what a system has observed and drops the rest. Its value as a world-state abstraction depends on whether it keeps the information a task needs, which few studies measure.}
\vskip 2.5mm{\color{epiccolor}\hrule height 0.6pt}
\end{minipage}\end{center}
\vskip -2mm

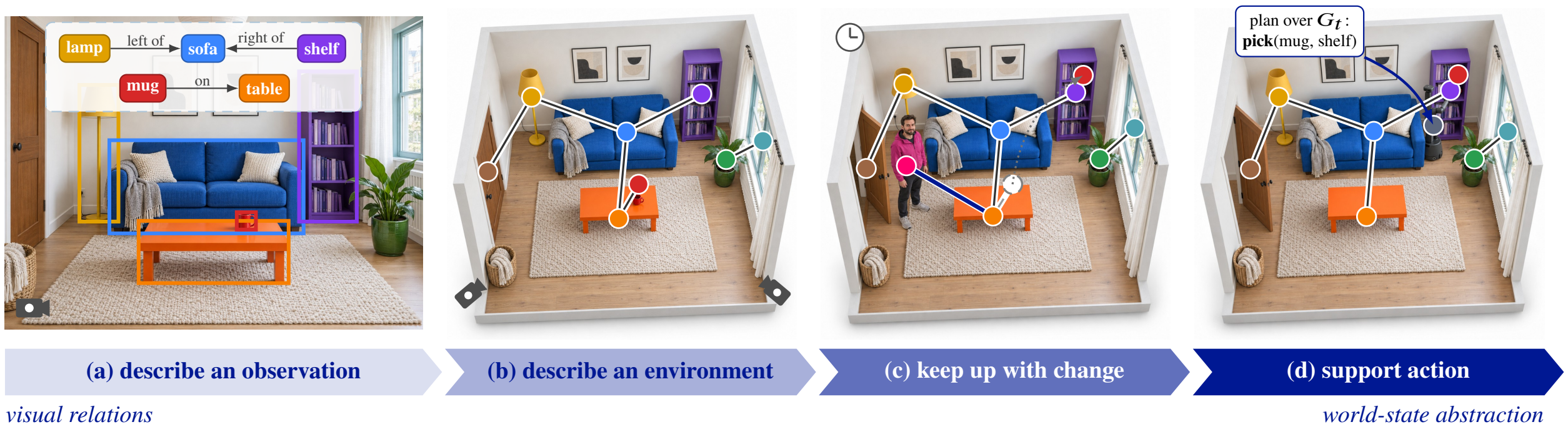
\begin{figure}[!h]
    \vspace{0.1em}
    \centering
    \resizebox{\textwidth}{!}{\input{figures/tikz/fig_teaser.tikz}}
    \vspace{-.6em}
    \caption{\textbf{Scene graphs, from visual relations to world-state abstractions.} The same living room in four graphs, each object in one color throughout. (a) A graph of one photograph; (b) a graph of the room that agrees across two cameras; (c) the graph after a person enters and the mug moves to the shelf (dotted arrow), with the stale edge dashed and the new edges thick; (d) the graph $G_t$ at time $t$ as the state over which a robot plans.}
    \label{fig:teaser}
\end{figure}

\clearpage
\setcounter{tocdepth}{2}
\tableofcontents
\clearpage

\input{src/01_introduction}
\input{src/02_foundations}

\input{src/03_description}
\input{src/04_environments}
\input{src/05_states}
\input{src/06_use}

\input{src/07_foundation_models}
\input{src/08_evaluation}
\input{src/09_conclusion}

\clearpage
\bibliographystyle{IEEEtran}
\bibliography{reference}

\end{document}

%% file: tables/sg_table_style.tex
\definecolor{Qone}{HTML}{9ECAE1}
\definecolor{Qtwo}{HTML}{6BAED6}
\definecolor{Qthree}{HTML}{4292C6}
\definecolor{Qfour}{HTML}{2171B5}
\definecolor{Qfive}{HTML}{084594}
\definecolor{HeaderBlue}{HTML}{E8F1F8}
\definecolor{GroupBlue}{HTML}{F2F7FB}
\definecolor{RuleBlue}{HTML}{AFC6D8}
\definecolor{CitationColor}{HTML}{172B4D}
\definecolor{MutedText}{HTML}{4F5B66}

\newcolumntype{Y}{>{\centering\arraybackslash\hspace{0pt}}X}
\newcolumntype{L}{>{\raggedright\arraybackslash\hspace{0pt}}X}
\newcolumntype{C}[1]{>{\centering\arraybackslash}p{#1}}
\newcolumntype{P}[1]{>{\raggedright\arraybackslash}p{#1}}

\newcommand{\empt}{\textcolor{black!30}{---}}

\newcommand{\work}[1]{\cite{#1}}

\newcommand{\ldot}[1]{\textcolor{#1}{\raisebox{0.1ex}{\ensuremath{\scriptstyle\bullet}}}}
\newcommand{\lempty}{\textcolor{black!25}{\raisebox{0.1ex}{\ensuremath{\scriptstyle\circ}}}}
\newcommand{\lvl}[1]{%
  \ifcase#1\relax
    \lempty\lempty\lempty
  \or \ldot{Qtwo}\lempty\lempty
  \or \ldot{Qthree}\ldot{Qthree}\lempty
  \or \ldot{Qfive}\ldot{Qfive}\ldot{Qfive}
  \fi
  {\scriptsize\,L#1}}

\newcommand{\colhead}[1]{\textbf{#1}}

\definecolor{Amber}{HTML}{D9822B}

\newcommand{\cmark}{\textcolor{Qfour}{\ensuremath{\checkmark}}}
\newcommand{\xmark}{\textcolor{black!35}{\ensuremath{\times}}}
\newcommand{\pmark}{\textcolor{Qtwo}{\ensuremath{\circ}}}

\definecolor{ZebraBlue}{HTML}{F3F7FB}
\newcommand{\sgzebra}{\rowcolors{2}{white}{ZebraBlue}}

\renewcommand{\cmark}{\textcolor{Qfour}{\faCheckCircle}}
\renewcommand{\pmark}{\textcolor{Qtwo}{\faAdjust}}
\renewcommand{\xmark}{\textcolor{black!28}{\faTimesCircle[regular]}}
\newcommand{\qmark}{\textcolor{Amber}{\faQuestionCircle[regular]}}

\definecolor{RefObs}{HTML}{DCEAF6}  \definecolor{RefEnv}{HTML}{2171B5}
\definecolor{TimSnap}{HTML}{DDF1EE} \definecolor{TimEpis}{HTML}{8FCFC4} \definecolor{TimPers}{HTML}{2A8C7E}
\definecolor{FunDesc}{HTML}{FBEBD9} \definecolor{FunInstr}{HTML}{F2BE85} \definecolor{FunAct}{HTML}{C96F1B}
\newcommand{\axchip}[3]{\tikz[baseline=(chip.base)]\node[fill=#1, text=#2, rounded corners=1.6pt, inner xsep=2.4pt, inner ysep=1.1pt, text height=1.45ex, text depth=0.3ex, font=\sffamily\scriptsize] (chip) {#3};}
\newcommand{\cObs}[1][Obs]{\axchip{RefObs}{Qfive}{#1}}
\newcommand{\cEnv}[1][Env]{\axchip{RefEnv}{white}{#1}}
\newcommand{\cSnap}[1][Snap]{\axchip{TimSnap}{black!75}{#1}}
\newcommand{\cEpis}[1][Epis]{\axchip{TimEpis}{black!85}{#1}}

\newcommand{\cDesc}[1][Desc]{\axchip{FunDesc}{black!75}{#1}}
\newcommand{\cInstr}[1][Instr]{\axchip{FunInstr}{black!85}{#1}}
\newcommand{\cAct}[1][Act]{\axchip{FunAct}{white}{#1}}

\newcommand{\tagchip}[1]{\tikz[baseline=(chip.base)]\node[draw=RuleBlue, fill=GroupBlue, text=CitationColor, rounded corners=1.6pt, line width=0.4pt, inner xsep=2.2pt, inner ysep=1pt, text height=1.45ex, text depth=0.3ex, font=\sffamily\scriptsize] (chip) {#1};}

\newcommand{\vclosed}[1][closed]{\textcolor{MutedText}{\faLock}\,#1}
\newcommand{\vopen}[1][open]{\textcolor{Qfour}{\faLockOpen}\,#1}

\newcommand{\mimage}{\textcolor{Qfive}{\faImage[regular]}}
\newcommand{\mvideo}{\textcolor{Qfive}{\faVideo}}
\newcommand{\mthreed}{\textcolor{Qfive}{\faCube}}
\newcommand{\mtext}{\textcolor{Qfive}{\faAlignLeft}}
\newcommand{\mrgbd}{\textcolor{Qfive}{\faCamera}}
\newcommand{\msynth}{\textcolor{Qfive}{\faMagic}}
\newcommand{\msat}{\textcolor{Qfive}{\faSatellite}}
\newcommand{\mfm}{\textcolor{Amber}{\faBrain}}
\newcommand{\mworld}{\textcolor{Qfive}{\faGlobeEurope}}

\definecolor{LvlZero}{HTML}{F6F6F6} \definecolor{LvlOne}{HTML}{EAF2F9}
\definecolor{LvlTwo}{HTML}{D2E4F2}  \definecolor{LvlThree}{HTML}{B3D3EA}
\newcommand{\lvlcell}[1]{\ifcase#1\relax\cellcolor{LvlZero}\or\cellcolor{LvlOne}\or\cellcolor{LvlTwo}\or\cellcolor{LvlThree}\fi\lvl{#1}}

\definecolor{FunPred}{HTML}{8A4B0F}

\newcolumntype{M}[1]{>{\centering\arraybackslash}m{#1}}
\newcommand{\sgmiddle}{\renewcommand{\tabularxcolumn}[1]{m{##1}}}
\newcolumntype{Z}{>{\centering\arraybackslash\hspace{0pt}}X}
\newcolumntype{R}[1]{>{\raggedleft\arraybackslash\hspace{0pt}}m{#1}}
\newcolumntype{Q}{>{\raggedleft\arraybackslash\hspace{0pt}}X}

%% file: commands.tex
\usepackage{amsmath,amsfonts,amsthm}
\usepackage{graphicx}
\usepackage{booktabs}
\usepackage{multirow}
\usepackage{array}
\usepackage{enumitem}
\usepackage{xcolor}
\usepackage{hyperref}
\usepackage{balance}
\usepackage{etoolbox}
\usepackage{capt-of}
\usepackage{tabularx}
\usepackage[most]{tcolorbox}
\usepackage[table]{xcolor}
\usepackage{hhline}
\usepackage{makecell}
\usepackage{amssymb}
\usepackage{caption}
\hypersetup{hidelinks}
\usepackage{fix-cm}

\setlist[itemize]{leftmargin=0.6cm,topsep=1pt,itemsep=0pt}
\setlist[enumerate]{leftmargin=0.6cm,topsep=1pt,itemsep=0pt}
\renewcommand{\arraystretch}{1.25}

\newcommand{\subsep}{\arrayrulecolor{black!50}\hline\arrayrulecolor{black}}

\titleformat*{\paragraph}{\bfseries}

\newcommand{\figdir}{figures}

%% file: figures/tikz/scene_styles.tex
\definecolor{oSofa}{HTML}{3A86FF}
\definecolor{oTable}{HTML}{F77F00}
\definecolor{oMug}{HTML}{D62828}
\definecolor{oLamp}{HTML}{E0A000}
\definecolor{oShelf}{HTML}{8338EC}
\definecolor{oPlant}{HTML}{2A9D4F}
\definecolor{oDoor}{HTML}{9C6644}
\definecolor{oWindow}{HTML}{4FA3B0}
\definecolor{oPerson}{HTML}{FF006E}
\definecolor{oRobot}{HTML}{5C677D}
\colorlet{oBench}{oSofa}\colorlet{oCup}{oMug}\colorlet{oBike}{oTable}\colorlet{oKiosk}{oShelf}
\colorlet{oTree}{oPlant}\colorlet{oDog}{oDoor}\colorlet{oShop}{oWindow}
\definecolor{oPlace}{HTML}{6C757D}
\definecolor{oStale}{HTML}{B8B8B8}
\tikzset{
  objbox/.style={draw=#1, line width=1.1pt},
  objtag/.style={fill=#1, text=white, font=\sffamily\bfseries\fontsize{5.5}{6}\selectfont, inner xsep=1.6pt, inner ysep=1pt, anchor=south west, outer sep=0pt},
  gdot/.style={circle, fill=#1, draw=white, line width=0.8pt, inner sep=0pt, minimum size=7pt},
  gnode/.style={rounded corners=2pt, fill=#1, draw=#1!70!black, line width=0.4pt, text=white, font=\sffamily\bfseries\scriptsize, inner xsep=3pt, inner ysep=2pt, minimum height=11pt},
  gnodestale/.style={rounded corners=2pt, fill=white, draw=oStale, densely dashed, line width=0.7pt, text=black!45, font=\sffamily\bfseries\scriptsize, inner xsep=3pt, inner ysep=2pt, minimum height=11pt},
  rel/.style={-{Latex[length=1.7mm]}, draw=black!75, line width=0.6pt},
  relnew/.style={-{Latex[length=1.7mm]}, draw=oPerson, line width=0.8pt},
  relstale/.style={-{Latex[length=1.7mm]}, draw=oStale, line width=0.7pt, densely dashed},
  rlab/.style={font=\sffamily\scriptsize, text=black!80, fill=white, fill opacity=0.92, text opacity=1, inner sep=1.2pt, rounded corners=1pt},
  panelt/.style={font=\footnotesize\bfseries, text=epiccolor},
  pnote/.style={font=\scriptsize, text=MutedText, align=center},
}
\newcommand{\scenepanel}[4]{\node[inner sep=0pt, outer sep=0pt, anchor=south west] (#1) at (#4) {\includegraphics[width=#3cm]{\figdir/scenes/#2}};}
\newenvironment{sceneframe}[3]{\pgfmathsetmacro{\sfH}{#2*#3}\begin{scope}[shift={(#1.south west)}, x={(#2cm,0cm)}, y={(0cm,\sfH cm)}]}{\end{scope}}
\newcommand{\objbox}[4]{\draw[objbox=#3] (#1-#2-sw) rectangle (#1-#2-ne); \node[objtag=#3] at (#1-#2-nw) {#4};}
\newcommand{\objboxonly}[3]{\draw[objbox=#3] (#1-#2-sw) rectangle (#1-#2-ne);}

%% file: figures/tikz/method_styles.tex
\tikzset{
  mlearn/.style={draw=Qthree, fill=HeaderBlue, rounded corners=2pt, align=center, font=\sffamily\scriptsize, inner xsep=3pt, inner ysep=2.5pt, minimum height=0.62cm},
  mfm/.style={draw=Amber, fill=Amber!13, rounded corners=2pt, align=center, font=\sffamily\scriptsize, inner xsep=3pt, inner ysep=2.5pt, minimum height=0.62cm},
  mdata/.style={draw=black!45, fill=white, align=center, font=\sffamily\scriptsize, inner xsep=3pt, inner ysep=2.5pt, minimum height=0.55cm},
  mloss/.style={draw=Amber, fill=white, dashed, rounded corners=2pt, align=center, font=\sffamily\scriptsize, inner xsep=3pt, inner ysep=2pt, minimum height=0.5cm},
  mfocus/.style={draw=Qfour, line width=0.9pt, densely dashed, rounded corners=3pt},
  fl/.style={-{Latex[length=1.6mm]}, draw=black!70, line width=0.55pt},
  flb/.style={{Latex[length=1.6mm]}-{Latex[length=1.6mm]}, draw=black!70, line width=0.55pt},
  fltrain/.style={-{Latex[length=1.6mm]}, draw=Amber, line width=0.6pt, densely dashed},
  flfeed/.style={-{Latex[length=1.6mm]}, draw=Qfour, line width=0.6pt},
  mpanel/.style={draw=RuleBlue, fill=white, rounded corners=3pt, line width=0.5pt},
  mptitle/.style={font=\sffamily\scriptsize\bfseries, text=epiccolor, anchor=north west, inner sep=0pt},
  mpcite/.style={font=\sffamily\tiny, text=MutedText, anchor=north west, inner sep=0pt},
  mnote/.style={font=\sffamily\tiny, text=MutedText, align=center, inner sep=1pt},
  mlab/.style={font=\sffamily\scriptsize, text=black!85, inner sep=1pt},
  gn/.style={circle, fill=#1, draw=white, line width=0.6pt, inner sep=0pt, minimum size=7pt},
  gnl/.style={circle, fill=#1, draw=#1!70!black, line width=0.4pt, inner sep=0pt, minimum size=11pt, text=white, font=\sffamily\bfseries\tiny},
  ge/.style={draw=black!55, line width=0.55pt},
  ged/.style={-{Latex[length=1.3mm]}, draw=black!60, line width=0.55pt},
  gepruned/.style={draw=black!25, line width=0.5pt, densely dotted},
  estate/.style={rectangle, fill=black!60, inner sep=0pt, minimum size=4pt},
  elab/.style={font=\sffamily\tiny, text=black!80, fill=white, inner sep=0.8pt, rounded corners=0.8pt},
  hyper/.style={fill=oPerson!12, draw=oPerson!60, line width=0.5pt, rounded corners=6pt},
  concept/.style={rounded corners=1.5pt, draw=black!40, fill=black!4, font=\sffamily\tiny, inner xsep=2pt, inner ysep=1.2pt},
  thumb/.style={inner sep=0pt, outer sep=0pt, draw=black!30, line width=0.4pt},
}
\newcommand{\featvec}[2]{%
  \begin{scope}[shift={(#1)}]
    \foreach \k in {0,1,2}{\draw[draw=#2!70!black, fill=#2!35, line width=0.3pt] (-0.07,{0.105*\k-0.16}) rectangle (0.07,{0.105*\k-0.055});}
  \end{scope}}
\newcommand{\mtitle}[3]{%
  \node[mptitle] (#1-t) at ($(#1.north west)+(0.17,-0.17)$) {#2};}
\newcommand{\mthumb}[4]{\node[thumb, anchor=center] (#1) at (#4) {\includegraphics[width=#3cm]{\figdir/scenes/#2}};}

%% file: figures/tikz/fig_teaser.tikz
\begin{tikzpicture}[font=\scriptsize,
  halo/.style={preaction={draw=white, line width=1.9pt}},
  e/.style={draw=black!80, line width=0.6pt, halo},
  estale/.style={draw=black!40, line width=0.6pt, densely dashed, halo},
  ehot/.style={draw=epiccolor, line width=1.2pt, halo},
  dot/.style={circle, fill=#1, draw=white, line width=0.5pt, inner sep=0pt, minimum size=5.6pt},
  ghost/.style={circle, draw=black!50, densely dashed, fill=white, line width=0.6pt, inner sep=0pt, minimum size=5.6pt},
  sn/.style={gnode=#1, font=\sffamily\bfseries\tiny, inner xsep=2pt, inner ysep=1.2pt, minimum height=8pt},
  cam/.pic={\draw[fill=black!70, draw=black!70, rounded corners=0.6pt] (-0.13,-0.09) rectangle (0.13,0.09); \fill[white] (0,0) circle (0.045); \fill[black!70] (0.13,-0.05) -- (0.21,-0.09) -- (0.21,0.09) -- (0.13,0.05) -- cycle;},
]
\def\aV{0.7500}\def\aI{0.9473}
\scenepanel{A}{viewAc.jpg}{4.3}{0,0}
\begin{sceneframe}{A}{4.3}{\aV}
  \input{\figdir/scenes/viewAc_coords}
  \foreach \o/\c in {lamp/oLamp,sofa/oSofa,shelf/oShelf,table/oTable,mug/oMug}{\objboxonly{vA}{\o}{\c}}
\end{sceneframe}
\pic at ($(A.south west)+(0.25,0.22)$) {cam};
\begin{scope}[shift={($(A.north west)+(0.42,-0.06)$)}]
  \draw[draw=RuleBlue, densely dashed, rounded corners=2pt, fill=white, fill opacity=0.88] (0,0) rectangle (3.25,-0.92);
  \node[sn=oLamp]  (gl) at (0.40,-0.27) {lamp};
  \node[sn=oSofa]  (gs) at (1.62,-0.27) {sofa};
  \node[sn=oShelf] (gh) at (2.84,-0.27) {shelf};
  \node[sn=oMug]   (gm) at (1.0,-0.68) {mug};
  \node[sn=oTable] (gt) at (2.25,-0.68) {table};
  \draw[-{Latex[length=1.2mm]}, black!75] (gl) -- node[above, font=\fontsize{4.5}{5}\selectfont, inner sep=0.6pt] {left of} (gs);
  \draw[-{Latex[length=1.2mm]}, black!75] (gh) -- node[above, font=\fontsize{4.5}{5}\selectfont, inner sep=0.6pt] {right of} (gs);
  \draw[-{Latex[length=1.2mm]}, black!75] (gm) -- node[above, font=\fontsize{4.5}{5}\selectfont, inner sep=0.6pt] {on} (gt);
\end{scope}
\scenepanel{B}{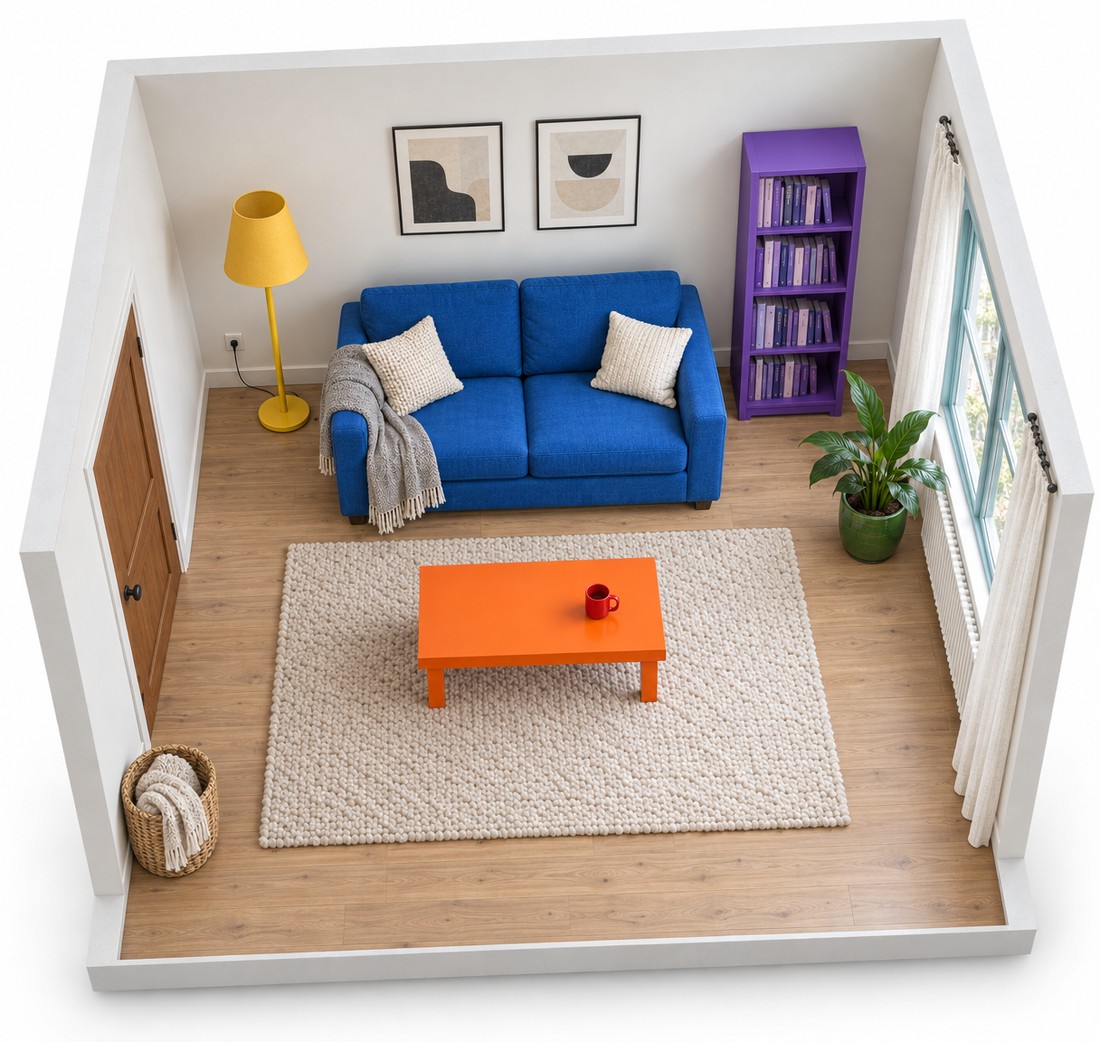}{3.6}{4.55,-0.1}
\begin{sceneframe}{B}{3.6}{\aI}
  \input{\figdir/scenes/isoT1_coords}
  \draw[e] (i1-lamp) -- (i1-sofa); \draw[e] (i1-shelf) -- (i1-sofa); \draw[e] ($(i1-table)+(0,-0.04)$) -- (i1-sofa);
  \draw[e] ($(i1-mug-n)+(0,0.035)$) -- ($(i1-table)+(0,-0.04)$); \draw[e] (i1-plant) -- (i1-window); \draw[e] (i1-door) -- (i1-lamp);
  \foreach \o/\c in {door/oDoor,lamp/oLamp,sofa/oSofa,shelf/oShelf,window/oWindow,plant/oPlant}{\node[dot=\c] at (i1-\o) {};}
  \node[dot=oTable] at ($(i1-table)+(0,-0.04)$) {}; \node[dot=oMug] at ($(i1-mug-n)+(0,0.035)$) {};
\end{sceneframe}
\pic[rotate=40, scale=0.9] at ($(B.south west)+(0.22,0.45)$) {cam};
\pic[rotate=140, scale=0.9] at ($(B.south east)+(-0.2,0.48)$) {cam};
\scenepanel{C}{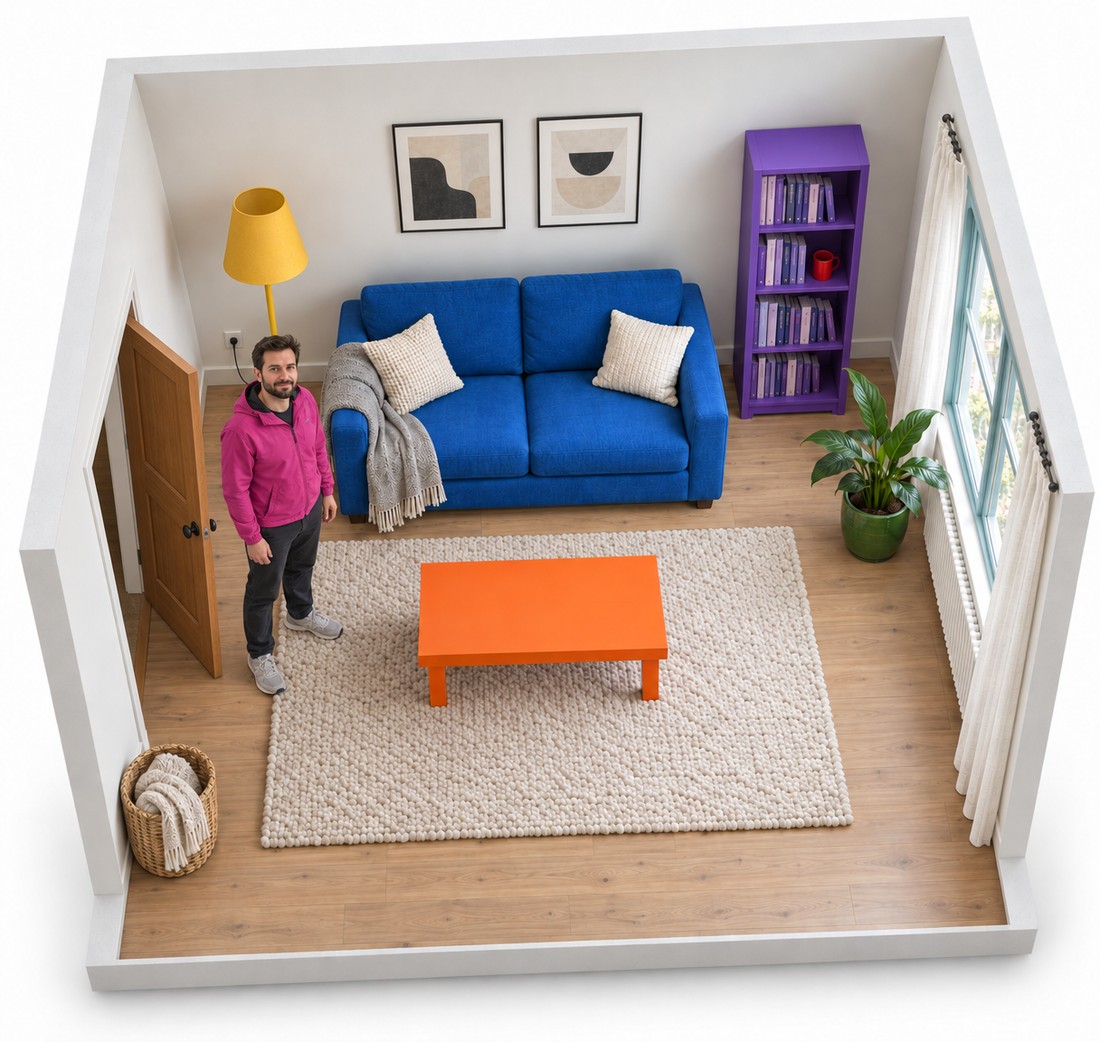}{3.6}{8.4,-0.1}
\begin{sceneframe}{C}{3.6}{\aI}
  \input{\figdir/scenes/isoT1_coords}
  \input{\figdir/scenes/isoT2_coords}
  \draw[e] (i2-lamp) -- (i2-sofa); \draw[e] (i2-shelf) -- (i2-sofa); \draw[e] ($(i2-table)+(0,-0.04)$) -- (i2-sofa);
  \draw[estale] ($(i1-mug-n)+(0,0.035)$) -- ($(i2-table)+(0,-0.04)$);
  \draw[ehot] ($(i2-mug-n)+(0,0.035)$) -- (i2-shelf);
  \draw[ehot] (i2-person) -- ($(i2-table)+(0,-0.04)$);
  \draw[e] (i2-plant) -- (i2-window); \draw[e] (i2-door) -- (i2-lamp);
  \node[ghost] at ($(i1-mug-n)+(0,0.035)$) {};
  \foreach \o/\c in {door/oDoor,lamp/oLamp,sofa/oSofa,shelf/oShelf,window/oWindow,plant/oPlant,person/oPerson}{\node[dot=\c] at (i2-\o) {};}
  \node[dot=oTable] at ($(i2-table)+(0,-0.04)$) {}; \node[dot=oMug] at ($(i2-mug-n)+(0,0.035)$) {};
  \draw[-{Latex[length=1.3mm]}, draw=black!55, densely dotted, line width=0.6pt] ($(i1-mug-n)+(0,0.035)$) to[bend left=25] ($(i2-mug-n)+(0,0.035)$);
\end{sceneframe}
\begin{scope}[shift={($(C.north west)+(0.3,-0.3)$)}]
  \draw[draw=black!70, fill=white, line width=0.5pt] (0,0) circle (0.14);
  \draw[draw=black!70, line width=0.6pt] (0,0) -- (0,0.1) (0,0) -- (0.08,0);
\end{scope}
\scenepanel{D}{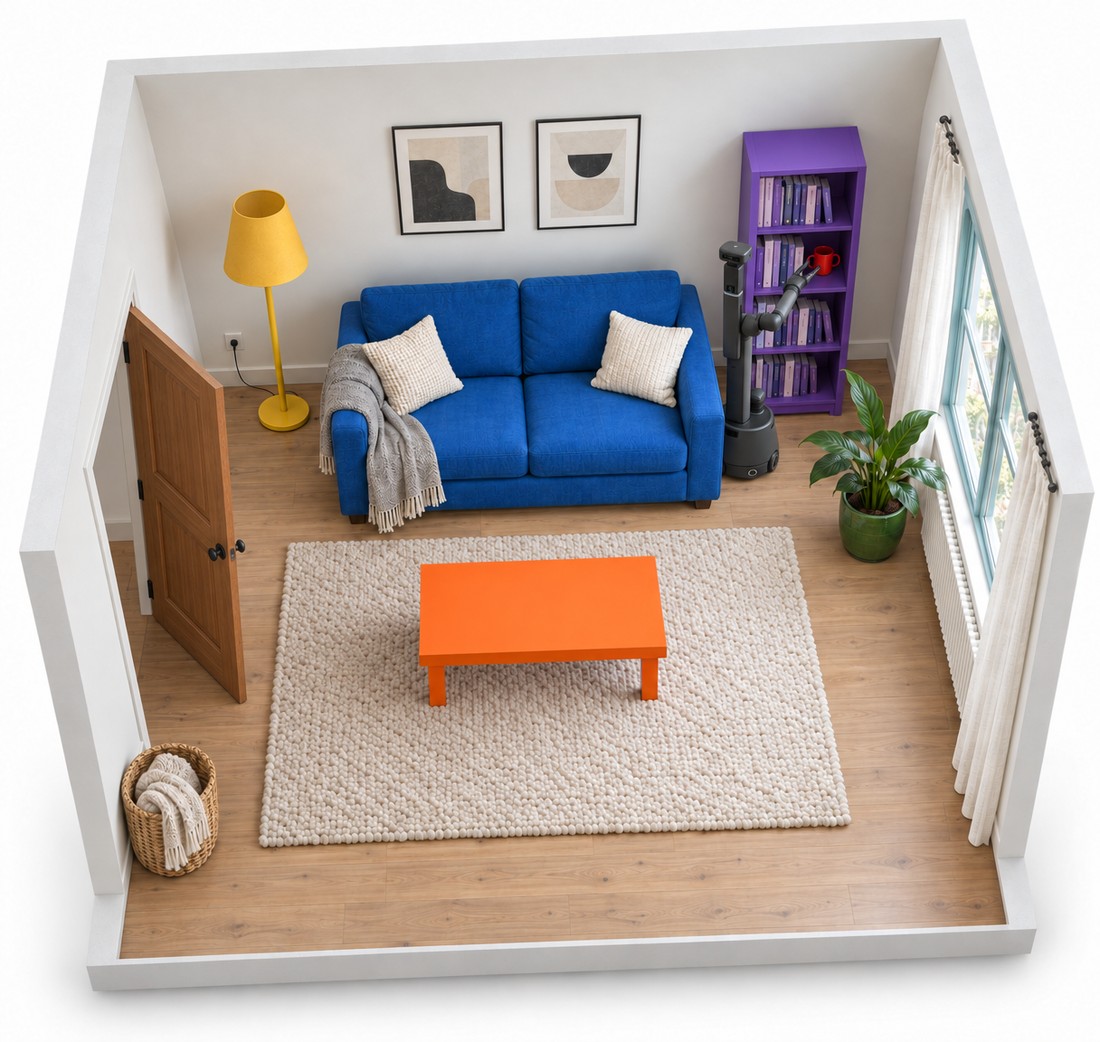}{3.6}{12.25,-0.1}
\begin{sceneframe}{D}{3.6}{\aI}
  \input{\figdir/scenes/isoR_coords}
  \draw[e] (ir-lamp) -- (ir-sofa); \draw[e] (ir-shelf) -- (ir-sofa); \draw[e] ($(ir-table)+(0,-0.04)$) -- (ir-sofa);
  \draw[e] (ir-plant) -- (ir-window); \draw[e] (ir-door) -- (ir-lamp);
  \draw[ehot] ($(ir-mug-n)+(0,0.035)$) -- (ir-shelf);
  \foreach \o/\c in {door/oDoor,lamp/oLamp,sofa/oSofa,shelf/oShelf,window/oWindow,plant/oPlant,robot/oRobot}{\node[dot=\c] at (ir-\o) {};}
  \node[dot=oTable] at ($(ir-table)+(0,-0.04)$) {}; \node[dot=oMug] at ($(ir-mug-n)+(0,0.035)$) {};
  \node[draw=epiccolor, fill=white, rounded corners=2pt, font=\sffamily\tiny, inner sep=2pt, align=center] (plan) at (0.30,0.93) {plan over $G_t$:\\ \textbf{pick}(mug, shelf)};
  \draw[-{Latex[length=1.6mm]}, draw=epiccolor, line width=0.8pt] (plan.south east) to[bend left=20] (ir-robot);
\end{sceneframe}
\coordinate (x0) at ($(A.west |- B.south)+(0,-0.1)$); \coordinate (x1) at ($(A.east |- B.south)+(0,-0.1)$);
\fill[epiccolor!14] (x0) -- (x1) -- ($(x1)+(0.2,-0.24)$) -- ($(x1)+(0,-0.48)$) -- ($(x0)+(0,-0.48)$) -- cycle;
\node[font=\sffamily\scriptsize\bfseries, text=epiccolor, inner sep=0pt] at ($(x0)!0.5!(x1)+(0.1,-0.24)$) {(a) describe an observation};
\coordinate (x0) at ($(B.west |- B.south)+(-0.02,-0.1)$); \coordinate (x1) at ($(B.east |- B.south)+(0,-0.1)$);
\fill[epiccolor!34] (x0) -- (x1) -- ($(x1)+(0.2,-0.24)$) -- ($(x1)+(0,-0.48)$) -- ($(x0)+(0,-0.48)$) -- ($(x0)+(0.2,-0.24)$) -- cycle;
\node[font=\sffamily\scriptsize\bfseries, text=epiccolor, inner sep=0pt] at ($(x0)!0.5!(x1)+(0.1,-0.24)$) {(b) describe an environment};
\coordinate (x0) at ($(C.west |- B.south)+(-0.02,-0.1)$); \coordinate (x1) at ($(C.east |- B.south)+(0,-0.1)$);
\fill[epiccolor!62] (x0) -- (x1) -- ($(x1)+(0.2,-0.24)$) -- ($(x1)+(0,-0.48)$) -- ($(x0)+(0,-0.48)$) -- ($(x0)+(0.2,-0.24)$) -- cycle;
\node[font=\sffamily\scriptsize\bfseries, text=white, inner sep=0pt] at ($(x0)!0.5!(x1)+(0.1,-0.24)$) {(c) keep up with change};
\coordinate (x0) at ($(D.west |- B.south)+(-0.02,-0.1)$); \coordinate (x1) at ($(D.east |- B.south)+(0,-0.1)$);
\fill[epiccolor!100] (x0) -- (x1) -- ($(x1)+(0.2,-0.24)$) -- ($(x1)+(0,-0.48)$) -- ($(x0)+(0,-0.48)$) -- ($(x0)+(0.2,-0.24)$) -- cycle;
\node[font=\sffamily\scriptsize\bfseries, text=white, inner sep=0pt] at ($(x0)!0.5!(x1)+(0.1,-0.24)$) {(d) support action};
\node[font=\sffamily\scriptsize\itshape, text=epiccolor, anchor=north west, inner sep=0pt] at ($(A.west |- B.south)+(0,-0.68)$) {visual relations};
\node[font=\sffamily\scriptsize\itshape, text=epiccolor, anchor=north east, inner sep=0pt] at ($(D.east |- B.south)+(0,-0.68)$) {world-state abstraction};
\end{tikzpicture}

%% file: src/01_introduction.tex
\section{Introduction}\label{sec:intro}
\suppressfloats[t]%

\subsection{From Image Descriptions to World-State Abstractions}\label{sec:intro-why}

\begin{figure*}[tp]%
  \centering
  \resizebox{\textwidth}{!}{\input{figures/tikz/fig_timeline.tikz}}
  \caption{Development of scene graphs (SGs) from 2015 to 2026 through the works that introduced a new kind of SG or a new use of it. SGs extend from single images and texts to whole environments, from one moment to recorded intervals and to the present, and from describing a scene to serving as a state for planning and prediction. LLM, large language model; MLLM, multimodal LLM.}
  \label{fig:timeline}
\end{figure*}
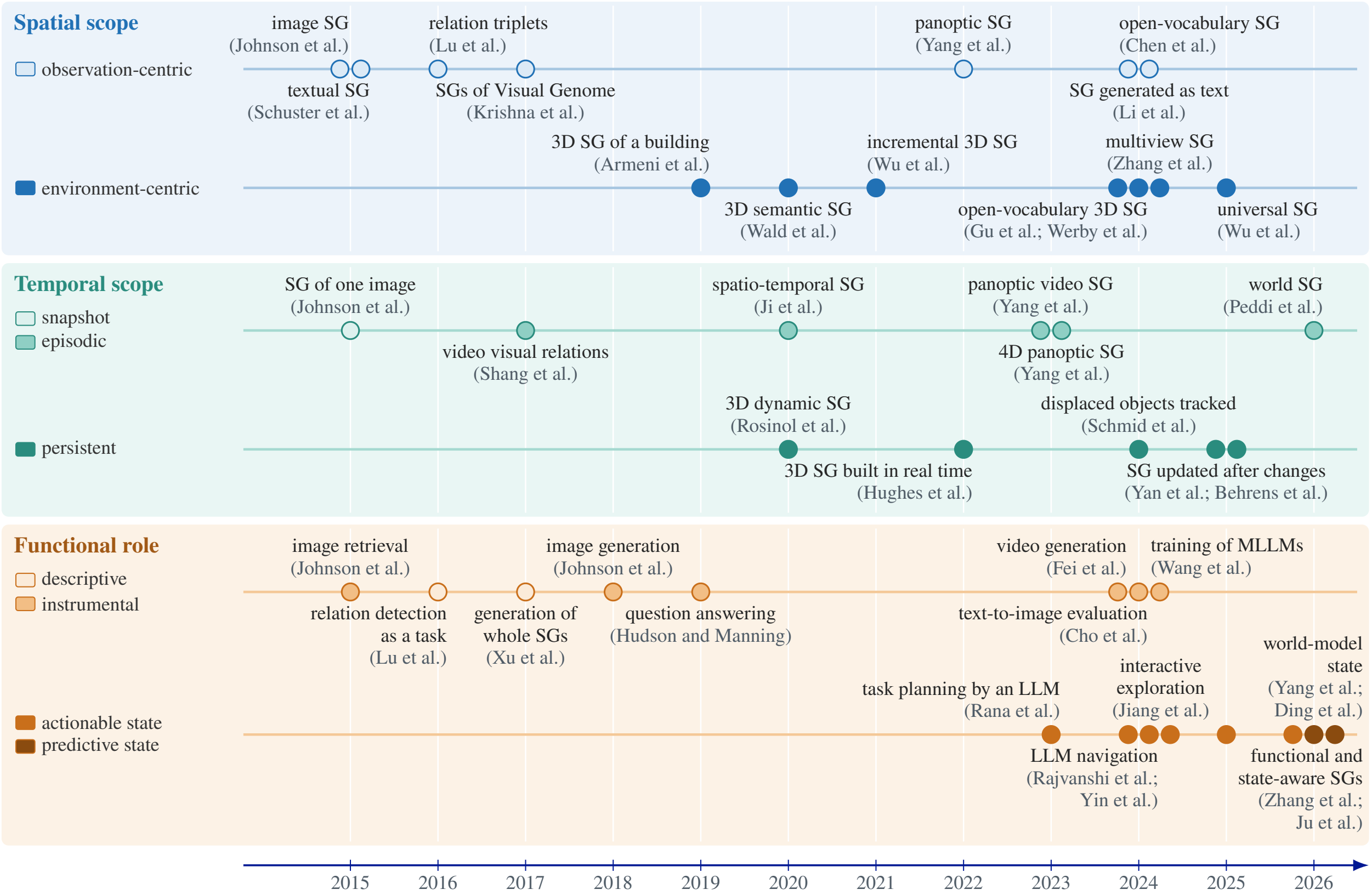

A scene graph (SG) represents a scene by its objects, their attributes, and the relations between the objects. In \Cref{fig:teaser}(a), for example, the mug and the table are two nodes of the SG, an edge labeled \emph{on} points from the mug to the table, and a bounding box ties each node to a region of the image. Early work used SGs to describe what is visible in a single image~\cite{johnson2015retrieval,lu2016vrd,krishna2017visualgenome,xu2017imp} and parsed SGs from textual descriptions of images~\cite{schuster2015parser}. Research has since widened the spatial extent that an SG represents, the time that it represents, and its uses, and we call these three aspects the \emph{spatial scope}, the \emph{temporal scope}, and the \emph{functional role} of an SG. \Cref{fig:timeline} places the works that introduced a new kind of SG or a new use of it on these three axes, and this survey follows SG research along them, from the description of a single image to an abstraction of the world state.

The \emph{spatial scope} of an SG is the part of the environment that the SG describes. A single image shows only part of an environment and a text mentions only part of it, so the SG derived from either holds only the objects that this one observation shows or mentions. We call such an SG \emph{observation-centric}. A system that observes one environment many times can merge its observations into an SG of the environment as a whole, which we call \emph{environment-centric} (\Cref{fig:teaser}(b)). Merging requires the system to recognize the same object in different observations, so that the mug is one node however many images show it. Existing environment-centric SGs range from the SG of one reconstructed room~\cite{wald2020threedssg} to layered SGs of a whole building, with layers for the building, its rooms, their objects, and the camera views~\cite{armeni2019threedsg}.

The \emph{temporal scope} of an SG is the moment or interval that the SG describes, together with whether the SG is updated as new observations arrive. The SG of an image is a \emph{snapshot} of one moment. An \emph{episodic} SG describes an interval that has already been recorded, such as a video, and each of its relations carries the moment or the interval in which it holds~\cite{shang2017vidvrd,ji2020actiongenome,cong2021sttran}. Such an SG describes the past, and nothing is added to it once the recording ends. For example, it can state that the mug was on the table and was later placed on the shelf. A \emph{persistent} SG, in contrast, describes the present, and a system keeps it up to date for as long as the system operates (\Cref{fig:teaser}(c)). While the mug is out of view, the SG retains the mug's last known position~\cite{rosinol2021kimera,hughes2022hydra}, and once the system observes that the mug has been moved, it corrects the position~\cite{yan2025dovsg,behrens2025lostfound}.

The \emph{functional role} of an SG is the way in which a system uses the SG. In scene graph generation (SGG), the SG itself is the output, and a method is evaluated by how well its SGs agree with human annotations~\cite{lu2016vrd,xu2017imp}. We call this use \emph{descriptive}, and we call a use \emph{instrumental} when another model takes the SG as input. Image retrieval matches the nodes of a query SG to regions of each image~\cite{johnson2015retrieval}, question answering finds in the SG the objects and relations that a question refers to~\cite{hudson2019nsm,zemskova2024threedgraphllm}, and an image generator can be conditioned on an SG that specifies the objects of an image and their relations~\cite{johnson2018sg2im}. When a system keeps an SG and reads it repeatedly to choose its actions, the SG becomes the state of the system. In robot navigation, a planner chooses a route from the connectivity between the rooms in the SG and finds the goal through the object nodes~\cite{rana2023sayplan,yin2024sgnav}, and we call an SG in this role an \emph{actionable state}, that is, the state on which the system acts. When a model also predicts how the SG will change under an action, the SG is a \emph{predictive state}~\cite{worldasgraph2026,pistilli2026glen}.

The three axes combine in what we call a \emph{world-state abstraction}, an SG that a system maintains of its environment up to the present and reads to decide its actions. The first two axes alone combine in the 4D SG, whose nodes are objects tracked in 3D and whose edges are relations with a temporal extent~\cite{yang2023fourdpsg,wu2025learning}. In 4D SG generation, such an SG describes a recorded color and depth (RGB-D) or point-cloud sequence, that is, the past. A world-state abstraction describes instead the present condition of the environment, that is, the objects it contains, where they are, and the state of each, which we call the state of the world. A system cannot read this state directly and has to estimate it from its observations, so the SG is the system's estimate of the state of the world (\Cref{fig:teaser}(d)). The estimate is an abstraction, because the SG keeps only objects, their attributes and states, and their relations, and it drops the rest of what the system has observed. Such an SG may hold the operable parts of objects~\cite{zhang2025openfungraph,momagraph2026} and object states such as open or closed~\cite{zhang2026chronograph}. The papers that build such SGs call them world representations, persistent world states, or world models~\cite{rotondi2026threedsg,momagraph2026,esca2025}. A world-state abstraction is an actionable state when a planner reads it, and it is a predictive state when a world model predicts from it the SG that follows an action.

\subsection{Research Questions in the Foundation Model Era}\label{sec:intro-revisit}

Foundation models, such as vision-language models (VLMs) and large language models (LLMs), have changed how SGs are constructed. Earlier methods predicted the objects of an image and the relations between them within a vocabulary that the dataset fixed in advance~\cite{xu2017imp,zellers2018motifs}. Current systems reuse the visual and linguistic knowledge of foundation models to extract objects and relations from each observation and to describe them with words outside the annotated vocabulary~\cite{chen2024ovsgtr,koch2024open3dsg,gu2024conceptgraphs,werby2024hovsg}, and a multimodal large language model (MLLM) can write an SG directly as text~\cite{chen2023gpt4sgg,li2024pgsg}. An open vocabulary widens what an SG can express, but whether the extracted objects and relations form one coherent SG depends on associating entities across observations and on updating their states. A model can recognize a mug in every view, for example, but to build an environment-centric SG, a system also has to decide whether these views show the same mug~\cite{gu2024conceptgraphs,werby2024hovsg}. To keep a persistent SG current, it further has to decide whether a new observation adds to what is known about the mug or shows that the mug has been moved~\cite{yan2025dovsg,behrens2025lostfound}. Existing systems make the first decision mainly from geometry, and they make the second decision from signals that do not come from a foundation model, such as relocalization or rendering residuals.

Foundation models have also changed how SGs are used, because the model that reads an SG is now often a foundation model. A video generator can be conditioned on SGs that specify how a scene unfolds, for example that the mug is first on the table and is then placed on the shelf~\cite{fei2024dysenvdm,shah2026graphvid}, and an LLM can write such a time-ordered sequence of SGs from a text prompt~\cite{fei2024dysenvdm}. A robot that searches for an object builds an SG while it explores, and an LLM reads the SG to decide where to search next~\cite{rajvanshi2023saynav,yin2024sgnav}. For manipulation, an MLLM decides from the SG which object to open or move~\cite{jiang2024roboexp}, or it predicts, from several views of a room, an SG of the objects, parts, and functional relations that a task needs and plans from this SG~\cite{momagraph2026}. In generation, the SG specifies what a scene should contain, and the generator supplies whatever the SG leaves unspecified. For a robot, the SG is instead the estimate of the current state, and a planner that reads the SG cannot use what the SG drops. If the task is to move the mug from the table to the shelf, \emph{mug on table} is the current state estimated from observations and \emph{mug on shelf} is the goal. To choose where on the shelf to place the mug, the robot also has to judge what will happen if it places the mug there.

Whether an explicit SG, written out as a data structure, is worth building depends on what it keeps of the observations, because a system can also answer and predict without building one. An MLLM trained on spatial question-answer data answers questions about spatial relations directly from an image~\cite{chen2024spatialvlm,spatialrgpt2024}, and latent world models learn a state representation from visual observations and predict, in the latent space, the state that follows an action~\cite{hafner2020dreamer,assran2025vjepa2}. Suppose that in two scenes the mug is on the table and a box is on the shelf, that the observations show the gap to the left of the box, and that this gap is wide enough for the mug in only one of them. An LLM planner that reads an SG as text receives only its categories and relations, and an SG that records only these two relations is then identical for both scenes. Such an SG tells the robot where to fetch the mug, but to judge whether the mug fits into the gap, the SG must also keep the size of the mug and the free space on the shelf. We call an SG \emph{state-sufficient} for a task when the best predictions and decisions that a system can make from the SG alone are as good as those that it can make from everything that it has observed (\Cref{sec:sufficiency}). A state-sufficient SG therefore separates any two histories of observations that call for different predictions or different actions. Such an SG is hard to obtain from image descriptions, because people leave out of a description much of what they see, such as counts and spatial relations~\cite{kamath2026pragmatics}, and a task may need exactly this information.

This survey therefore examines when an explicit SG is of value as an abstraction of the state of the world in the foundation model era. Two conditions decide this. The SG has to be state-sufficient for the task that it serves, and its explicit form has to offer what the implicit knowledge of a foundation model does not. VLMs fail systematically on compositional and spatial relations~\cite{yuksekgonul2023aro,thrush2022winoground,ma2023crepe,hsieh2023sugarcrepe,kamath2023whatsup}, MLLMs hallucinate relations as well as objects~\cite{reefknot2024}, in one benchmark more seriously than objects~\cite{wu2025trihe}, and an MLLM keeps no record of a scene from one query to the next. An SG that foundation models build inherits these errors, but it writes out each relation separately, so that each relation can be checked, corrected, and kept over time. For each kind of SG that the three axes distinguish, we therefore ask which problems of its construction foundation models have solved, what the model that reads the SG requires it to keep, and whether published experiments show that the SG is state-sufficient.

\subsection{Related Surveys, Contributions, and Scope}\label{sec:intro-contrib}

\Cref{tab:surveys} compares this survey with the closest reviews. Chang et~al.~\cite{chang2022survey} and Zhu et~al.~\cite{zhu2022sggsurvey} organize image, video, and early 3D SGG by modality and method family, and neither covers foundation models. Rotondi et~al.~\cite{rotondi2026threedsg} define 3D SGs and assess their construction, evaluation, and open problems for robotics, without image or textual SGs. Other surveys treat one use of SGs, in robotic navigation and human-robot interaction~\cite{threedsgrobotics2025} or in neurosymbolic visual reasoning~\cite{neurosymsg2026}, and a survey of 3D scene generation covers SGs as one technique among several~\cite{wen2025scenegen}. None of them follows SGs across modalities from image descriptions to world-state abstractions, or examines for each kind of SG what foundation models have changed and whether the SG is sufficient for the use that it serves. This survey does both, for work from 2015 to October 2026 that builds, maintains, or uses SGs.

\begin{table*}[!tp]
\centering
\caption{Comparison with existing surveys by topic. \cmark, a central topic; \pmark, discussed in part; \xmark, not covered.}
\label{tab:surveys}
\small
\setlength{\tabcolsep}{4pt}
\sgzebra
\sgmiddle
\begin{tabularx}{\textwidth}{R{2.75cm} M{0.9cm} M{1.25cm} M{1.25cm} M{1.25cm} M{1.7cm} M{1.6cm} Q}
\toprule
\rowcolor{HeaderBlue}
\colhead{Survey} & \colhead{Year} & \colhead{\mimage\ Image / text} & \colhead{\mvideo\ Video / 4D} & \colhead{\mthreed\ 3D / robotic} & \colhead{\mfm\ Foundation models} & \colhead{\mworld\ World state and sufficiency} & \colhead{Organizing principle} \\
\midrule
Zhu et~al.~\work{zhu2022sggsurvey} & 2022 & \cmark & \cmark & \pmark & \xmark & \xmark & modality and method family \\
Chang et~al.~\work{chang2022survey} & 2023 & \cmark & \pmark & \pmark & \xmark & \xmark & modality and method family \\
Khan et~al.~\work{neurosymsg2026} & 2025 & \cmark & \pmark & \xmark & \pmark & \xmark & reasoning with commonsense knowledge \\
Xie et~al.~\work{wen2025scenegen} & 2025 & \xmark & \xmark & \pmark & \cmark & \xmark & generation paradigm \\
Rotondi et~al.~\work{rotondi2026threedsg} & 2026 & \xmark & \pmark & \cmark & \pmark & \pmark & construction, modeling choices, evaluation \\
Catalano et~al.~\work{threedsgrobotics2025} & 2026 & \xmark & \pmark & \cmark & \pmark & \xmark & robotic applications \\
\subsep
This survey & 2026 & \cmark & \cmark & \cmark & \cmark & \cmark & spatial scope, temporal scope, functional role; state sufficiency \\
\bottomrule
\end{tabularx}
\end{table*}

This survey makes the following contributions.
\begin{itemize}
  \item \textbf{A line of development across modalities.} We order SG research from the description of one image to an abstraction of the state of the world along three axes that do not depend on the input modality.
  \item \textbf{A review by research problem.} We review image, textual, video, 3D, and 4D SGs by the problem that each work addresses, and separate what foundation models have solved from what remains open, such as associating entities across observations and updating their states. Few methods evaluate the association of entities across views on its own~\cite{gu2024conceptgraphs,werby2024hovsg}, and most persistent SGs handle one kind of change, each with an evaluation protocol of its own~\cite{yan2025dovsg,ge2025dynamicgsg,liao2026dsg}.
  \item \textbf{State sufficiency and an assessment against it.} We define when an SG is sufficient as the state for a task and grade the published evidence on four levels (\Cref{sec:sufficiency}). At L0, the SG does not represent the variables that the task needs. At L1, it represents them, but their values come from sources that the task does not allow, such as annotation or simulation. At L2, a system estimates the values from the inputs that the task allows, and at L3, controlled comparisons also attribute a gain to the SG. The evidence is strongest for retrieval, question answering, and generation, where the SG describes or specifies one scene and experiments with and without it show that it contributes to the result. It is weaker for embodied tasks, because navigation systems have been compared with and without an SG only in simulation and the object states that manipulation needs come mostly from annotation or simulators. No system yet learns to predict how an SG that it estimates itself changes under its own actions. In the few studies that test it, a model that reads the SG alone scores lower than one that reads the raw input. An explicit SG remains worth maintaining for content that a system has to check independently of a foundation model, query over time, edit, or reuse in more than one task.
\end{itemize}

\subsection{Organization of the Survey}\label{sec:intro-org}

\begin{figure}[!tp]
  \centering
  \resizebox{\linewidth}{!}{\input{figures/tikz/fig_organization.tikz}}
  \caption{Organization of the survey. \Cref{sec:ch4,sec:ch5,sec:ch6} each extend the scene graphs (SGs) of single observations along one of the three axes, and \Cref{sec:ch7,sec:ch8} assess explicit SGs in the foundation model era.}
  \label{fig:organization}
\end{figure}
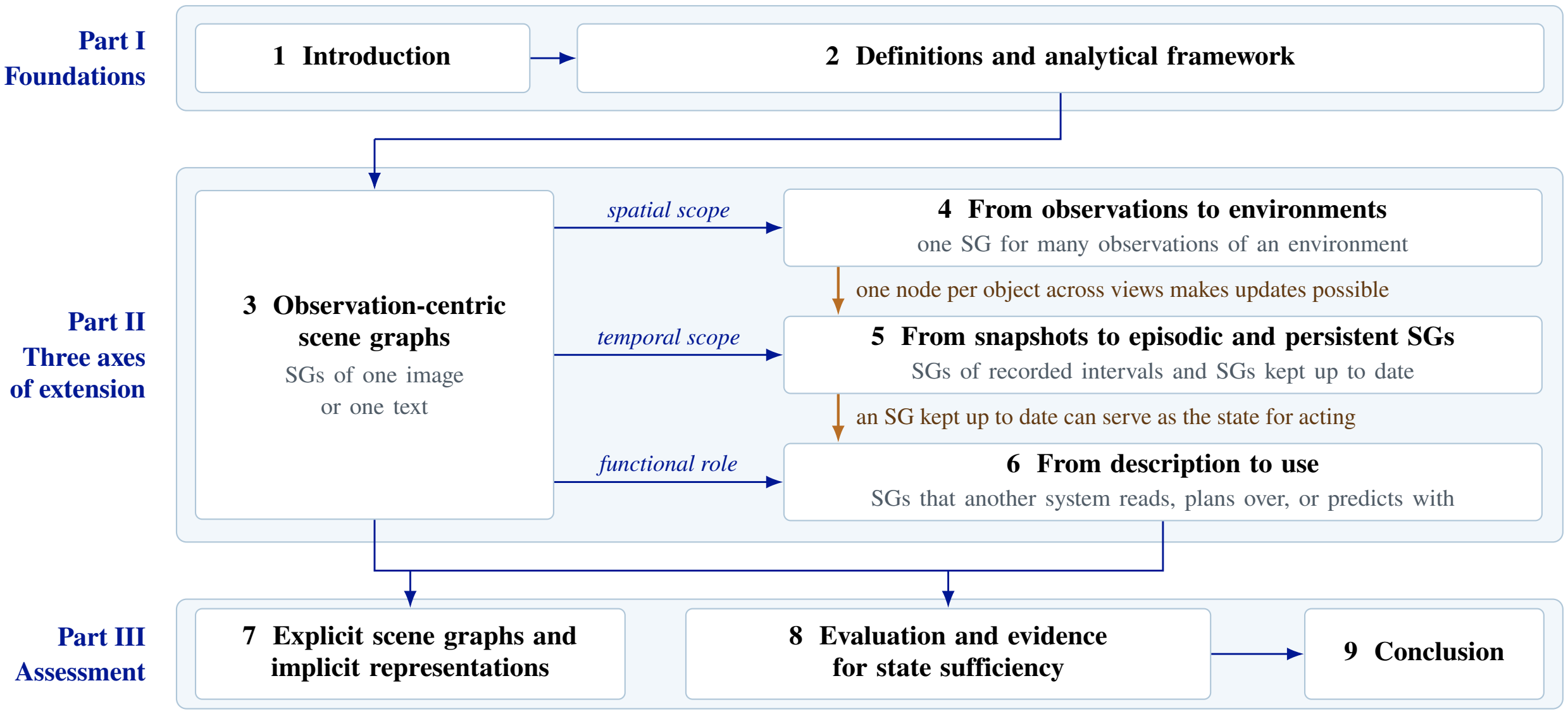

\Cref{fig:organization} shows the three parts of the survey. In Part~I, \Cref{sec:foundations} defines SGs, the three axes, and state sufficiency with its levels of evidence. Part~II reviews the methods and begins in \Cref{sec:ch3} with the SGs of one image or one text, from task-specific models to construction with foundation models. The next three sections each follow one axis. \Cref{sec:ch4} widens the spatial scope to an environment, where the entities of many observations have to be associated in one SG. The temporal scope extends in \Cref{sec:ch5} to recorded intervals and to the present, where a persistent SG has to be updated after changes. \Cref{sec:ch6} reviews the uses of SGs in reasoning, generation, planning, prediction, and the training and evaluation of foundation models, and states what each use requires an SG to keep. A work that concerns several axes is reviewed in the section of its main contribution. In Part~III, \Cref{sec:ch7} compares explicit SGs with the implicit relational knowledge of foundation models and with latent states, and states which variables of the state an SG should hold. \Cref{sec:ch8} reviews how SGs are evaluated and grades the evidence for each task. Each of \Cref{sec:ch3,sec:ch4,sec:ch5,sec:ch6,sec:ch7,sec:ch8} closes with the open challenges of its topic.

%% file: figures/tikz/fig_timeline.tikz
\begin{tikzpicture}[font=\scriptsize, execute at begin node={\hyphenpenalty=10000\exhyphenpenalty=10000},
  strip/.style={rounded corners=2.5pt, draw=none},
  axn/.style={font=\footnotesize\bfseries, anchor=north west, inner sep=0pt},
  lg/.style={font=\scriptsize, text=black!80, anchor=west, inner sep=0pt},
  sw/.style={draw=#1, line width=0.4pt, rounded corners=0.8pt, minimum width=2.4mm, minimum height=1.7mm, inner sep=0pt},
  mk/.style={circle, inner sep=0pt, minimum size=6.2pt, draw=#1, line width=0.6pt},
  lab/.style={font=\scriptsize, text=black!85, inner sep=0.6pt, align=center},
  track/.style={draw=#1, line width=0.9pt},
  ab/.style={anchor=south, yshift=1.5mm},
  bw/.style={anchor=north, yshift=-1.5mm},
  abl/.style={anchor=south west, yshift=1.5mm, xshift=-1.4mm, align=left},
  abr/.style={anchor=south east, yshift=1.5mm, xshift=1.4mm, align=right},
  bwl/.style={anchor=north west, yshift=-1.5mm, xshift=-1.4mm, align=left},
  bwr/.style={anchor=north east, yshift=-1.5mm, xshift=1.4mm, align=right},
]
\def\tlS{1.105}\def\tlX{4.40}\def\tlE{17.25}\def\tlT{3.05}
\def\tlyA{9.80}\def\tlyB{8.30}%
\def\tlyC{6.50}\def\tlyD{5.00}%
\def\tlyE{3.20}\def\tlyF{1.40}%
\newcommand{\tlau}[1]{{\color{MutedText}#1}}
\newcommand{\tlmk}[4]{\node[mk=#4, fill=#3] at ({\tlX+\tlS*((#1)-2015)},#2) {};}
\newcommand{\tllab}[4]{\node[lab, #3] at ({\tlX+\tlS*((#1)-2015)},#2) {#4};}
\newcommand{\tldfn}[6]{\tlmk{#1}{#2}{#3}{#4}\tllab{#1}{#2}{#5}{#6}}
\fill[strip, RefObs!55] (0,7.45) rectangle (\tlE,10.65);
\fill[strip, TimSnap!65] (0,4.15) rectangle (\tlE,7.35);
\fill[strip, FunDesc!65] (0,0) rectangle (\tlE,4.05);
\foreach \i in {0,...,11}{
  \draw[white, line width=0.5pt] ({\tlX+\tlS*\i},0.05) -- ({\tlX+\tlS*\i},4.00);
  \draw[white, line width=0.5pt] ({\tlX+\tlS*\i},4.20) -- ({\tlX+\tlS*\i},7.30);
  \draw[white, line width=0.5pt] ({\tlX+\tlS*\i},7.50) -- ({\tlX+\tlS*\i},10.60);
}
\node[axn, text=RefEnv] at (0.15,10.50) {Spatial scope};
\node[sw=RefEnv, fill=RefObs] at (0.3,\tlyA) {}; \node[lg] at (0.5,\tlyA) {observation-centric};
\node[sw=RefEnv, fill=RefEnv] at (0.3,\tlyB) {}; \node[lg] at (0.5,\tlyB) {environment-centric};
\node[axn, text=TimPers] at (0.15,7.20) {Temporal scope};
\node[sw=TimPers, fill=TimSnap] at (0.3,\tlyC+0.15) {}; \node[lg] at (0.5,\tlyC+0.15) {snapshot};
\node[sw=TimPers, fill=TimEpis] at (0.3,\tlyC-0.15) {}; \node[lg] at (0.5,\tlyC-0.15) {episodic};
\node[sw=TimPers, fill=TimPers] at (0.3,\tlyD) {}; \node[lg] at (0.5,\tlyD) {persistent};
\node[axn, text=FunAct!80!black] at (0.15,3.90) {Functional role};
\node[sw=FunAct, fill=FunDesc] at (0.3,\tlyE+0.15) {}; \node[lg] at (0.5,\tlyE+0.15) {descriptive};
\node[sw=FunAct, fill=FunInstr] at (0.3,\tlyE-0.15) {}; \node[lg] at (0.5,\tlyE-0.15) {instrumental};
\node[sw=FunAct, fill=FunAct] at (0.3,\tlyF+0.15) {}; \node[lg] at (0.5,\tlyF+0.15) {actionable state};
\node[sw=FunAct, fill=FunPred] at (0.3,\tlyF-0.15) {}; \node[lg] at (0.5,\tlyF-0.15) {predictive state};
\draw[track=RefEnv!40] (\tlT,\tlyA) -- (\tlE-0.15,\tlyA);
\draw[track=RefEnv!40] (\tlT,\tlyB) -- (\tlE-0.15,\tlyB);
\draw[track=TimEpis!80] (\tlT,\tlyC) -- (\tlE-0.15,\tlyC);
\draw[track=TimEpis!80] (\tlT,\tlyD) -- (\tlE-0.15,\tlyD);
\draw[track=FunInstr!85] (\tlT,\tlyE) -- (\tlE-0.15,\tlyE);
\draw[track=FunInstr!85] (\tlT,\tlyF) -- (\tlE-0.15,\tlyF);
\draw[-{Latex[length=2mm]}, draw=epiccolor, line width=0.7pt] (\tlT,-0.25) -- (\tlE,-0.25);
\foreach \i in {0,...,11}{
  \draw[draw=epiccolor] ({\tlX+\tlS*\i},-0.18) -- ({\tlX+\tlS*\i},-0.32);
  \node[font=\scriptsize, text=MutedText, anchor=north, inner sep=1.5pt] at ({\tlX+\tlS*\i},-0.32) {\the\numexpr 2015+\i\relax};
}
\tldfn{2014.88}{\tlyA}{RefObs}{RefEnv}{abr}{image SG\\ \tlau{(Johnson et al.)}}
\tldfn{2015.12}{\tlyA}{RefObs}{RefEnv}{bwr}{textual SG\\ \tlau{(Schuster et al.)}}
\tldfn{2016}{\tlyA}{RefObs}{RefEnv}{abl}{relation triplets\\ \tlau{(Lu et al.)}}
\tldfn{2017}{\tlyA}{RefObs}{RefEnv}{bw}{SGs of Visual Genome\\ \tlau{(Krishna et al.)}}
\tldfn{2022}{\tlyA}{RefObs}{RefEnv}{ab}{panoptic SG\\ \tlau{(Yang et al.)}}
\tldfn{2023.88}{\tlyA}{RefObs}{RefEnv}{abl}{open-vocabulary SG\\ \tlau{(Chen et al.)}}
\tldfn{2024.12}{\tlyA}{RefObs}{RefEnv}{bw}{SG generated as text\\ \tlau{(Li et al.)}}
\tldfn{2019}{\tlyB}{RefEnv}{RefEnv}{abr}{3D SG of a building\\ \tlau{(Armeni et al.)}}
\tldfn{2020}{\tlyB}{RefEnv}{RefEnv}{bw}{3D semantic SG\\ \tlau{(Wald et al.)}}
\tldfn{2021}{\tlyB}{RefEnv}{RefEnv}{abl}{incremental 3D SG\\ \tlau{(Wu et al.)}}
\tlmk{2023.76}{\tlyB}{RefEnv}{RefEnv}
\tldfn{2024}{\tlyB}{RefEnv}{RefEnv}{bwr}{open-vocabulary 3D SG\\ \tlau{(Gu et al.; Werby et al.)}}
\tldfn{2024.24}{\tlyB}{RefEnv}{RefEnv}{ab}{multiview SG\\ \tlau{(Zhang et al.)}}
\tldfn{2025}{\tlyB}{RefEnv}{RefEnv}{bwl}{universal SG\\ \tlau{(Wu et al.)}}
\tldfn{2015}{\tlyC}{TimSnap}{TimPers}{ab}{SG of one image\\ \tlau{(Johnson et al.)}}
\tldfn{2017}{\tlyC}{TimEpis}{TimPers}{bw}{video visual relations\\ \tlau{(Shang et al.)}}
\tldfn{2020}{\tlyC}{TimEpis}{TimPers}{ab}{spatio-temporal SG\\ \tlau{(Ji et al.)}}
\tldfn{2022.88}{\tlyC}{TimEpis}{TimPers}{ab}{panoptic video SG\\ \tlau{(Yang et al.)}}
\tldfn{2023.12}{\tlyC}{TimEpis}{TimPers}{bw}{4D panoptic SG\\ \tlau{(Yang et al.)}}
\tldfn{2026}{\tlyC}{TimEpis}{TimPers}{abr}{world SG\\ \tlau{(Peddi et al.)}}
\tldfn{2020}{\tlyD}{TimPers}{TimPers}{ab}{3D dynamic SG\\ \tlau{(Rosinol et al.)}}
\tldfn{2022}{\tlyD}{TimPers}{TimPers}{bwr}{3D SG built in real time\\ \tlau{(Hughes et al.)}}
\tldfn{2024}{\tlyD}{TimPers}{TimPers}{ab}{displaced objects tracked\\ \tlau{(Schmid et al.)}}
\tlmk{2024.88}{\tlyD}{TimPers}{TimPers}
\tlmk{2025.12}{\tlyD}{TimPers}{TimPers}
\tllab{2025}{\tlyD}{bw}{SG updated after changes\\ \tlau{(Yan et al.; Behrens et al.)}}
\tldfn{2015}{\tlyE}{FunInstr}{FunAct}{ab}{image retrieval\\ \tlau{(Johnson et al.)}}
\tldfn{2016}{\tlyE}{FunDesc}{FunAct}{bwr}{relation detection\\as a task\\ \tlau{(Lu et al.)}}
\tldfn{2017}{\tlyE}{FunDesc}{FunAct}{bw}{generation of\\whole SGs\\ \tlau{(Xu et al.)}}
\tldfn{2018}{\tlyE}{FunInstr}{FunAct}{ab}{image generation\\ \tlau{(Johnson et al.)}}
\tldfn{2019}{\tlyE}{FunInstr}{FunAct}{bw}{question answering\\ \tlau{(Hudson and Manning)}}
\tldfn{2023.76}{\tlyE}{FunInstr}{FunAct}{abr}{video generation\\ \tlau{(Fei et al.)}}
\tldfn{2024}{\tlyE}{FunInstr}{FunAct}{bwr}{text-to-image evaluation\\ \tlau{(Cho et al.)}}
\tldfn{2024.24}{\tlyE}{FunInstr}{FunAct}{abl}{training of MLLMs\\ \tlau{(Wang et al.)}}
\tldfn{2023}{\tlyF}{FunAct}{FunAct}{abr}{task planning by an LLM\\ \tlau{(Rana et al.)}}
\tlmk{2023.88}{\tlyF}{FunAct}{FunAct}
\tldfn{2024.12}{\tlyF}{FunAct}{FunAct}{bwr}{LLM navigation\\ \tlau{(Rajvanshi et al.;}\\ \tlau{Yin et al.)}}
\tldfn{2024.36}{\tlyF}{FunAct}{FunAct}{anchor=south, yshift=1.5mm, xshift=-1.2mm}{interactive\\ exploration\\ \tlau{(Jiang et al.)}}
\tlmk{2025}{\tlyF}{FunAct}{FunAct}
\tlmk{2025.76}{\tlyF}{FunAct}{FunAct}
\node[lab, anchor=north east, yshift=-1.5mm, align=right] at (\tlE-0.05,\tlyF) {functional and\\ state-aware SGs\\ \tlau{(Zhang et al.;}\\ \tlau{Ju et al.)}};
\tlmk{2026}{\tlyF}{FunPred}{FunPred}
\tlmk{2026.24}{\tlyF}{FunPred}{FunPred}
\node[lab, anchor=south east, yshift=1.5mm, align=right] at (\tlE-0.05,\tlyF) {world-model\\ state\\ \tlau{(Yang et al.;}\\ \tlau{Ding et al.)}};
\end{tikzpicture}

%% file: figures/tikz/fig_organization.tikz
\def\osub#1{{\scriptsize\color{MutedText}#1}}
\begin{tikzpicture}[execute at begin node={\hyphenpenalty=10000\exhyphenpenalty=10000}, font=\footnotesize,
  band/.style={draw=RuleBlue, fill=GroupBlue, rounded corners=3pt},
  part/.style={font=\footnotesize\bfseries, text=epiccolor, align=right, anchor=east},
  ch/.style={draw=RuleBlue, fill=white, rounded corners=2pt, align=center, inner sep=3pt},
  flow/.style={-{Latex[length=1.8mm]}, draw=epiccolor, line width=0.55pt},
  bus/.style={draw=epiccolor, line width=0.55pt},
  axlab/.style={font=\scriptsize\itshape, text=epiccolor, inner sep=1.5pt},
  dep/.style={-{Latex[length=1.8mm]}, draw=Amber!85!black, line width=0.8pt},
  deplab/.style={font=\scriptsize, text=Amber!45!black, inner sep=2pt, anchor=west},
]
\draw[band] (2.25,-0.55) rectangle (16.81,0.55);
\draw[band] (2.25,-5.08) rectangle (16.81,-1.15);
\draw[band] (2.25,-6.83) rectangle (16.81,-5.68);
\node[part] at (2.05,0)      {Part I\\[1pt] Foundations};
\node[part] at (2.05,-3.115) {Part II\\[1pt] Three axes\\ of extension};
\node[part] at (2.05,-6.255) {Part III\\[1pt] Assessment};
\node[ch, text width=3.30cm, minimum height=0.72cm] (C1) at (4.205,0) {\textbf{1\; Introduction}\strut};
\node[ch, text width=9.94cm, minimum height=0.72cm] (C2) at (11.535,0) {\textbf{2\; Definitions and analytical framework}\strut};
\draw[flow] (C1) -- (C2);
\node[ch, text width=3.55cm, minimum height=3.45cm] (C3) at (4.33,-3.115)
  {\textbf{3\; Observation-centric\\ scene graphs}\\[3pt] \osub{SGs of one image\\ or one text}};
\node[ch, text width=7.75cm, minimum height=0.74cm] (C4) at (12.61,-1.78)
  {\textbf{4\; From observations to environments}\\[0.5pt] \osub{one SG for many observations of an environment}};
\node[ch, text width=7.75cm, minimum height=0.74cm] (C5) at (12.61,-3.115)
  {\textbf{5\; From snapshots to episodic and persistent SGs}\\[0.5pt] \osub{SGs of recorded intervals and SGs kept up to date}};
\node[ch, text width=7.75cm, minimum height=0.74cm] (C6) at (12.61,-4.45)
  {\textbf{6\; From description to use}\\[0.5pt] \osub{SGs that another system reads, plans over, or predicts with}};
\draw[flow] (C3.east |- C4.west) -- node[axlab, above] {spatial scope} (C4.west);
\draw[flow] (C3.east |- C5.west) -- node[axlab, above] {temporal scope} (C5.west);
\draw[flow] (C3.east |- C6.west) -- node[axlab, above] {functional role} (C6.west);
\draw[dep] (9.2,0 |- C4.south) -- node[deplab, right=3pt] {one node per object across views makes updates possible} (9.2,0 |- C5.north);
\draw[dep] (9.2,0 |- C5.south) -- node[deplab, right=3pt] {an SG kept up to date can serve as the state for acting} (9.2,0 |- C6.north);
\draw[bus] (C2.south) -- (11.535,-0.85) -- (4.33,-0.85);
\draw[flow] (4.33,-0.85) -- (C3.north);
\node[ch, text width=4.30cm, minimum height=0.95cm] (C7) at (4.705,-6.255)  {\textbf{7\; Explicit scene graphs and\\ implicit representations}};
\node[ch, text width=5.30cm, minimum height=0.95cm] (C8) at (10.355,-6.255) {\textbf{8\; Evaluation and evidence\\ for state sufficiency}};
\node[ch, text width=2.30cm, minimum height=0.95cm] (C9) at (15.355,-6.255) {\textbf{9\; Conclusion}\strut};
\draw[bus] (C3.south) -- (4.33,-5.38) -- (12.61,-5.38) -- (C6.south);
\draw[flow] (4.705,-5.38) -- (C7.north);
\draw[flow] (10.355,-5.38) -- (C8.north);
\draw[flow] (C8) -- (C9);
\end{tikzpicture}

%% file: src/02_foundations.tex
\section{Definitions and Analytical Framework}\label{sec:foundations}

This section defines the SG formally and asks when an SG can serve as the state of the world in which a system acts. Every SG that this survey reviews is an instance of one definition, and the kinds of SGs differ in what their nodes are tied to, in how much of an environment they cover, and in whether they are updated over time. An SG can estimate the world state only if it is environment-centric and persistent, and whether it serves a use depends on whether it keeps the information that the use needs, which we call state sufficiency.

\subsection{Definitions of Scene Graphs}\label{sec:defs}

\paragraph{General definition.}
An SG is a directed, labeled graph $G = (\mathcal{V}, \mathcal{E})$. Each node $v \in \mathcal{V}$ is a tuple $v = (c_v, q_v, g_v)$ of a category $c_v$, a set of attributes $q_v$, and a grounding $g_v$. The grounding is the part of the input that shows the object, such as the pixels of a mug in an image, and it is the evidence for the node. The grounding is empty when the SG specifies or predicts a scene instead of describing an input, as when the SG conditions an image generator or is the predicted SG of the next step. Each edge $e \in \mathcal{E}$ is a tuple $e = (u, r, w)$ that states the relation $r$, also called the predicate, from a subject node $u$ to an object node $w$, so that the three form the subject-predicate-object triplet $\langle u, r, w\rangle$. Several edges may connect the same ordered pair of nodes, since a person can hold a cup and look at it at the same time. Most SGs record no grounding of an edge apart from a time interval in video SGs, so the evidence for a relation is only the regions of its two nodes. For the mug of \Cref{fig:teaser}(a), $c_v$ is \emph{mug}, $g_v$ is a box in the image, and the edge to the table is $\langle \textit{mug}, \textit{on}, \textit{table} \rangle$. The labels of categories, attributes, and relations come from vocabularies $\mathcal{C}$, $\mathcal{Q}$, and $\mathcal{R}$. A closed vocabulary is fixed in advance, and two of its labels agree only if they are identical~\cite{xu2017imp}, whereas an open vocabulary admits free text or embedding vectors as labels and compares them by similarity~\cite{koch2024open3dsg,gu2024conceptgraphs}. SGG is the task of predicting $G$ from an input, which may be an image, a text, a video, or a 3D scan. \Cref{tab:notation} collects the symbols used throughout the survey.

\begin{table}[!tp]
\centering
\caption{Symbols used throughout the survey. Rules separate the symbols of the scene graph (SG), of the state-estimation view, and of the sufficiency criterion.}
\label{tab:notation}
\small
\setlength{\tabcolsep}{4pt}
\sgzebra
\begin{tabularx}{\textwidth}{P{3.6cm} L}
\toprule
\rowcolor{HeaderBlue}
\colhead{Symbol} & \colhead{Meaning} \\
\midrule
$G=(\mathcal{V},\mathcal{E})$, $G_t$ & SG; SG that a system holds at time $t$ \\
$v=(c_v, q_v, g_v)$ & node with category, attribute set, and grounding \\
$e=(u, r, w)$, $\tau_e$ & edge from subject $u$ to object $w$ with relation $r$; temporal extent of an edge \\
$\mathcal{C}$, $\mathcal{Q}$, $\mathcal{R}$ & vocabularies of object categories, attributes, and relations \\
\subsep
$s_t$, $o_t$, $a_t$ & world state, observation, and action at time $t$ \\
$h_t$ & history, that is, all observations and actions up to time $t$ \\
$z_t$ & latent state of a model that does not build an SG \\
$\widehat{G}_{t+1}$ & predicted SG at the next step (\Cref{eq:predict}) \\
\subsep
$Y$, $\mathcal{A}$ & target that a use predicts; set of actions (\Cref{eq:sufficiency}) \\
$D$, $\varepsilon$ & divergence between two distributions; deviation that a task tolerates (\Cref{eq:sufficiency}) \\
L0--L3 & levels of evidence for sufficiency (\Cref{sec:sufficiency}) \\
\bottomrule
\end{tabularx}
\end{table}

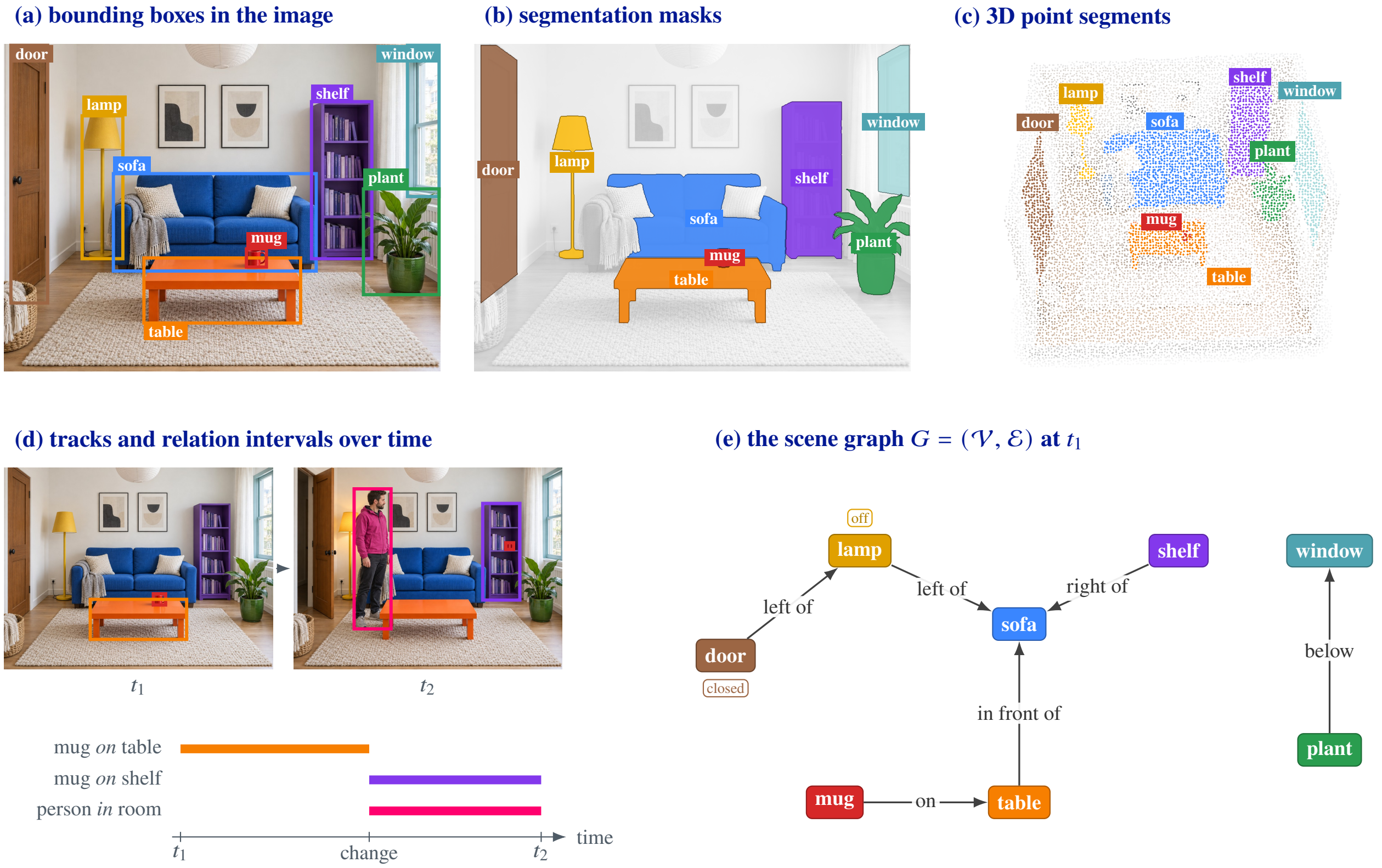
\begin{figure*}[!tp]
  \centering
  \resizebox{\textwidth}{!}{\input{figures/tikz/fig_grounding.tikz}}
  \caption{One scene graph of a room in four forms of grounding, with each object in one color throughout. (a) Bounding boxes in image coordinates; (b) segmentation masks; (c) 3D point segments in the frame of the room; (d) boxes tracked over two frames and the intervals of three relations; (e) the scene graph at time $t_1$, in which outlined tags give the attributes of the door and the lamp.}
  \label{fig:grounding}
\end{figure*}

\paragraph{Grounding in each modality.}
The form of the grounding depends on the modality of the input (\Cref{fig:grounding}). For an image, $g_v$ is a bounding box~\cite{krishna2017visualgenome,xu2017imp} or a segmentation mask, which also lets amorphous regions such as floor or sky become nodes~\cite{yang2022psg}, and for a text it is the span of words that mentions the object~\cite{schuster2015parser}. A video SG ties each node to a track, that is, to the box or the mask of the object in every frame~\cite{shang2017vidvrd,yang2023pvsg}, and a 3D SG ties it to a 3D extent in a metric frame, such as a segment of a point cloud, a region of a mesh, or an oriented box~\cite{armeni2019threedsg,wald2020threedssg}. What a node is grounded in decides which questions the SG answers directly, since a distance in meters is read directly from 3D groundings and the start of a contact from tracks.

\paragraph{Spatial scope.}
The spatial scope of an SG follows from the observations in which its nodes are grounded. In an \emph{observation-centric} SG, every $g_v$ is part of one observation, that is, of one image, one video frame, one depth frame, or one text. A node then stands for an object as this observation shows it, and the relations hold as they appear there, so a predicate such as \emph{left of} depends on the viewpoint. In an \emph{environment-centric} SG, $g_v$ collects the regions that show one entity in all observations of the environment, or it is a 3D extent in a frame that all observations share. Each node then denotes one entity of the environment however many observations show it, and the relations hold of the entities themselves. Building such an SG requires association, that is, deciding whether two regions in different observations show the same entity. For the part of the environment already observed, an environment-centric SG should therefore stay the same when this part is observed again from another position, and it should change only when the environment itself changes. A 3D input is one means of association but does not settle the spatial scope, since a method that emits one SG per RGB-D frame remains observation-centric and an SG can be environment-centric without a reconstruction~\cite{zhang2024msg}. For an environment as large as a building, a hierarchical SG adds nodes for rooms and for the building and edges that state which entity contains which~\cite{armeni2019threedsg,rosinol2021kimera,hughes2022hydra}.

\paragraph{Temporal scope.}
The temporal scope follows in the same way from the time to which the groundings and the edges are tied. A \emph{snapshot} SG describes the environment at one moment and carries no time index. An \emph{episodic} SG describes a recorded interval $[1, T]$, such as a video clip, and its nodes are grounded in tracks. Either each edge carries the interval $\tau_e \subseteq [1, T]$ during which its relation holds, written $e = (u, r, w, \tau_e)$~\cite{shang2017vidvrd,yang2023pvsg}, or the episodic SG is a sequence of SGs, one per frame~\cite{ji2020actiongenome,cong2021sttran}. Such an SG no longer changes once the interval has been observed. A 4D SG is episodic as well, with nodes that are objects tracked in 3D~\cite{yang2023fourdpsg}. A \emph{persistent} SG, written $G_t$, is the description of the environment that a system holds at the current time $t$. The system updates it after each action $a_t$ with the next observation $o_{t+1}$,
\begin{equation}
(G_t, a_t, o_{t+1}) \;\mapsto\; G_{t+1},
\label{eq:maintain}
\end{equation}
where $a_t$ is empty when the system does not act. An update has to keep the identity of each entity, retain content that is out of view~\cite{rosinol2021kimera,hughes2022hydra}, and correct content after the environment has changed~\cite{yan2025dovsg,behrens2025lostfound}. Content that has not been observed again may no longer hold, so a persistent SG can become stale, whereas an episodic SG, which describes the past, cannot. ConceptGraphs and HOV-SG build a 3D SG from a recorded RGB-D sequence on the assumption that the scene does not change~\cite{gu2024conceptgraphs,werby2024hovsg}, so their SG is a snapshot although its groundings come from many frames.

\paragraph{Schema and structural variants.}
The vocabularies and the structural choices of an SG together form its \emph{schema}, and \Cref{tab:form} lists the structural choices of a schema with their named variants. Besides objects, nodes may stand for parts of objects, places or rooms, agents, or events~\cite{hughes2022hydra,zhang2025openfungraph}, their attributes may include object states and affordances~\cite{zhang2025openfungraph,momagraph2026}, and a node may consist of 3D Gaussians~\cite{gaussiangraph2025}. Edges may state functional and causal relations as well as spatial and semantic ones~\cite{chen2025causalstruct,yu2025lina}, and a hyperedge connects more than two nodes~\cite{zhan2022hln,li2026relationr1}. Nodes and edges may carry probabilities, so that an SG can represent content that is uncertain or has not been observed~\cite{saucedo2024belief,probsg2026}, and the granularity of the nodes may be chosen for a task, as when objects are merged into regions~\cite{maggio2024clio}.

\begin{table*}[!tp]
\centering
\caption{Structural choices in the schema of a scene graph, with the values of each dimension and its named variants.}
\label{tab:form}
\small
\setlength{\tabcolsep}{4pt}
\sgzebra
\begin{tabularx}{\textwidth}{P{2.6cm} P{5.6cm} L}
\toprule
\rowcolor{HeaderBlue}
\colhead{Dimension} & \colhead{Values} & \colhead{Named variants} \\
\midrule
Grounding & box, mask, point segment, mesh, 3D Gaussian, text span, place & Gaussian scene graph \work{gaussiangraph2025} \\
Node semantics & object, part, place or room, event, agent, concept & functional, affordance, or state-aware graph \work{zhang2025openfungraph}, \work{momagraph2026}; topological or place graph \work{hughes2022hydra}, \work{zhang2024msg} \\
Edge arity and type & binary or hyperedge; spatial, semantic, functional, causal, temporal, support & hypergraph or higher-order relations \work{zhan2022hln}, \work{li2026relationr1}; causal scene graph \work{chen2025causalstruct}, \work{yu2025lina} \\
Hierarchy & flat or multi-level & hierarchical graph from building to object, or with parts within objects \work{armeni2019threedsg}, \work{rosinol2021kimera} \\
Certainty & deterministic or probabilistic over existence, attributes, and relations & belief scene graph with expected, unobserved content \work{saucedo2024belief}; probabilistic scene graph \work{probsg2026} \\
Vocabulary & closed or open; symbolic or embedding-valued & open-vocabulary or embedding-valued graph \work{gu2024conceptgraphs}, \work{koch2024open3dsg} \\
Granularity & coarse or fine; fixed or task-selected & task-driven or pruned graph \work{maggio2024clio} \\
\bottomrule
\end{tabularx}
\end{table*}

\subsection{Scene Graphs, World States, and World Models}\label{sec:worldstate}

\paragraph{World state and observations.}
The state-estimation view~\cite{kaelbling1998pomdp,thrun2005probabilistic} makes precise when an SG can be called a world state or a world model. In this view, the environment at time $t$ is in a state $s_t$, which holds whatever characterizes the environment, such as the identities and poses of its objects, its geometry and layout, physical and functional properties, the contents of regions that have not been observed, and conditions such as whether a door is locked. The system receives an observation $o_t$, which may be an image, a video frame, a depth scan, a point cloud, a text passage, or a combination of these, and each observation shows only part of $s_t$. When the system acts, its action $a_t$ changes the state from $s_t$ to $s_{t+1}$. The history $h_t = (o_1, a_1, \ldots, a_{t-1}, o_t)$ collects all observations and actions of the system up to time $t$.

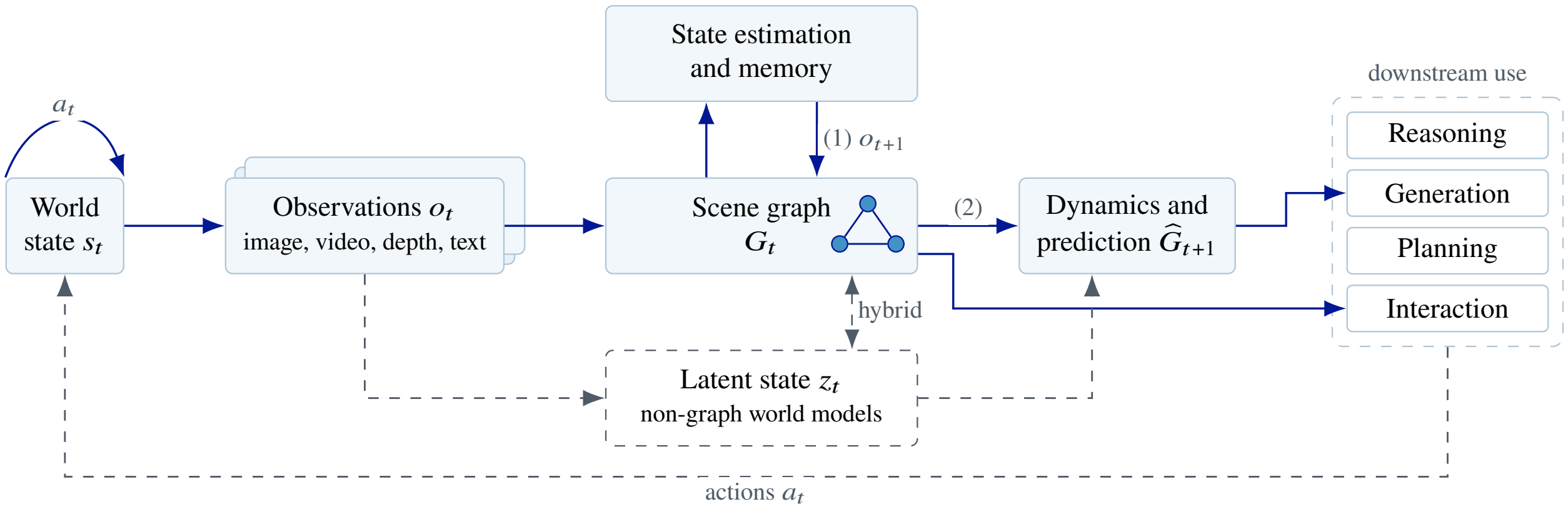
\begin{figure}[!tp]
  \centering
  \resizebox{\linewidth}{!}{\input{figures/tikz/fig_concept.tikz}}
  \caption{Position of a scene graph between the observations of the world and the systems that use it. Dashed arrows mark the paths through a latent state $z_t$, which bypass the scene graph or combine with it, and the return of actions $a_t$ to the world; numbers on the arrows refer to \Cref{eq:maintain,eq:predict}.}
  \label{fig:concept}
\end{figure}

\paragraph{SGs as estimates of the world state.}
Every SG is computed from the history $h_t$ (\Cref{fig:concept}), and image SGG is the special case of a single observation. The SG of an image describes the observation $o_t$ rather than the state $s_t$, because its nodes are regions of the image and another view of the same environment yields another SG. An SG is an estimate of $s_t$ when its nodes denote entities of the environment and the system maintains it up to the present by \Cref{eq:maintain}, that is, when it is environment-centric and persistent. Each update then integrates new evidence into an existing estimate, which is filtering in the terms of state estimation~\cite{wu2021scenegraphfusion,hughes2022hydra}. The estimate is also an abstraction, because the SG drops every part of $s_t$ that its schema cannot express. An SG whose nodes carry only categories and whose only spatial predicate is \emph{on}, for example, does not hold the free space on a shelf. The definition does not require $G_t$ to keep what a task needs.

\paragraph{Functional roles and SGs as states.}
The use of an SG decides what its correctness is measured against. In the \emph{descriptive} role, the SG is the output and is scored against an annotated SG~\cite{xu2017imp}. In the \emph{instrumental} role, another model takes the SG as input, and the output of that model shows the quality of the SG, as in retrieval~\cite{johnson2015retrieval}, question answering~\cite{hudson2019nsm}, generation conditioned on an SG~\cite{johnson2018sg2im}, or an MLLM that writes an SG into its own prompt before it answers~\cite{mitra2024ccot}. When a system keeps $G_t$ and reads it repeatedly to decide what to do, the SG is the state of the system, and it is judged by what the system achieves or predicts with it. The state is \emph{actionable} when an agent plans over $G_t$ and chooses its action $a_t$~\cite{rana2023sayplan}, and it is \emph{predictive} when a model predicts how $G_t$ changes under an action~\cite{worldasgraph2026,pistilli2026glen},
\begin{equation}
(G_t, a_t) \;\mapsto\; \widehat{G}_{t+1},
\label{eq:predict}
\end{equation}
or $G_t \mapsto \widehat{G}_{t+1}$ when no action is taken~\cite{worldgraph2026}. One SG can be both, as when a planner projects the effect of candidate actions on the SG with transition rules before it chooses one~\cite{li2026gig}. The measure decides what counts as an error. A missing edge lowers the recall of a descriptive SG, whereas for a planner the same omission is irrelevant or fatal depending on whether the task requires the edge.

\paragraph{World models.}
In model-based control and reinforcement learning, a world model approximates the transition of the state under actions, possibly together with a model of the observations~\cite{ha2018worldmodels,hafner2019planet}. By this definition, only a transition over SGs as in \Cref{eq:predict} is a world model. \Cref{eq:predict} predicts $G_{t+1}$ before the next observation arrives, whereas \Cref{eq:maintain} corrects the estimate of the present state with that observation, which is state estimation. Embodied systems that build an SG estimate it from observations and pass it to a separate planner or agent~\cite{rana2023sayplan,momagraph2026,esca2025}, and methods that implement \Cref{eq:predict} over semantic SGs remain rare (\Cref{sec:ch6-worldmodels}). Adding time to an SG does not make it a world model, since a robotic 3D SG can be maintained over the whole operation of a robot without predicting anything~\cite{hughes2022hydra,yan2025dovsg}. Conversely, a graph-based dynamics model predicts the interactions of objects over nodes that carry no semantics~\cite{battaglia2016interaction,sanchezgonzalez2020gns}. A transition model over SGs is useful only if the SG keeps the variables on which the outcome of an action depends and the model stays accurate over rollouts of several steps, and another component has to handle what the SG leaves out, such as continuous contact dynamics.

\subsection{State Sufficiency}\label{sec:sufficiency}

This survey also assesses each SG as an abstraction of the state of a scene, by whether the information that the SG drops matters for its use. That state is the observed scene for a descriptive SG, the scene to be generated for an SG that conditions a generator, and the present state of the environment for an SG that a robot maintains, and in the last case the SG is a world-state abstraction. Agreement with an annotation does not show what an SG keeps, since an SG can miss many annotated relations and keep every distinction that a task needs, or predict many relations correctly and miss the one on which the success of an action depends. The performance of a system does not show it either, because the SG and the model that reads the SG both contribute to that performance. Work on state abstraction in reinforcement learning judges an abstraction by whether it keeps the information that prediction and decision need. Li et~al.\ ask which aggregations of states preserve optimal behavior~\cite{li2006abstraction}, bisimulation metrics measure how far an aggregation departs from preserving rewards and transitions~\cite{ferns2004bisimulation}, and predictive state representations define a state as whatever suffices to predict future observations~\cite{littman2002psr}. We apply this standard to SGs and call it state sufficiency.

\paragraph{Definition.}
An SG is sufficient for a use when, for every action, the distribution of the target $Y$ predicted from the SG alone is close to the one predicted from the whole history $h_t$. The reference is the history and not the true state $s_t$, since a system can use only what it has observed, so the comparison measures the task-relevant information lost in building $G_t$, whether the schema cannot express it or the construction misses or merges it. Here $G_t$ stands for the content of the SG that its reader receives, so an LLM that reads an SG as text receives its labels and relations without the groundings. The distribution $P(Y \mid G_t, a)$ is the best prediction that this content allows, so sufficiency is a property of the SG and the task and not of a particular reader. The use decides the target, which is the answer in question answering, the ranking in retrieval, the success of a plan in planning, and the next SG or observation in prediction. In generation, $h_t$ is the description of the scene, such as a text prompt, and $Y$ is the image itself or only whether it satisfies the specified relations. The set $\mathcal{A}$ contains the actions available to the system, or a single null action when the system does not act. Formally, $G_t$ is \emph{$\varepsilon$-sufficient for $(Y, \mathcal{A})$} if, for every action $a \in \mathcal{A}$,
\begin{equation}
\mathbb{E}_{h_t}\!\left[\, D\!\left( P(Y \mid h_t, a) \,\|\, P(Y \mid G_t, a) \right) \right] \;\le\; \varepsilon,
\label{eq:sufficiency}
\end{equation}
where $D$ is a divergence between distributions, such as the Kullback-Leibler divergence, $\varepsilon$ is the deviation that the task tolerates, and the expectation runs over the histories that the system may receive. With the Kullback-Leibler divergence and $G_t$ computed from $h_t$, the left side of \Cref{eq:sufficiency} equals the conditional mutual information $I(Y; h_t \mid G_t, a)$, the information about $Y$ in the history that the SG drops. When $\varepsilon = 0$, $G_t$ is a sufficient statistic of $h_t$ for $Y$, and nothing in the history that the SG drops changes the prediction. In the example of \Cref{sec:intro-revisit}, the target is whether the mug fits into the gap to the left of the box. An SG that keeps only categories and the two support relations maps a gap that fits and one that does not to the same SG, so it is not sufficient with $\varepsilon = 0$, and keeping the size of the mug and the width of the gap removes this ambiguity. Sak\c{c}ak and Verdoja merge and prune the nodes of an SG and call the reduced SG sufficient for a planning task when its transitions remain deterministic and the task can be decided on its traces, which guarantees that plans found on it are feasible on the full system~\cite{sakcak2026sufficiency}. Their conditions are specific to planning, whereas \Cref{eq:sufficiency} bounds a divergence for any target and set of actions.

\begin{figure*}[!tp]
  \centering
  \resizebox{\textwidth}{!}{\input{figures/tikz/fig_sufficiency.tikz}}
  \caption{One detailed scene graph (SG) of a room and two coarser SGs derived from it for different tasks. (a) The room at time $t$; (b) the detailed SG; (c) the SG for navigation, in which gray nodes are places and merged furniture; (d) the SG for picking up the mug.}
  \label{fig:sufficiency}
\end{figure*}
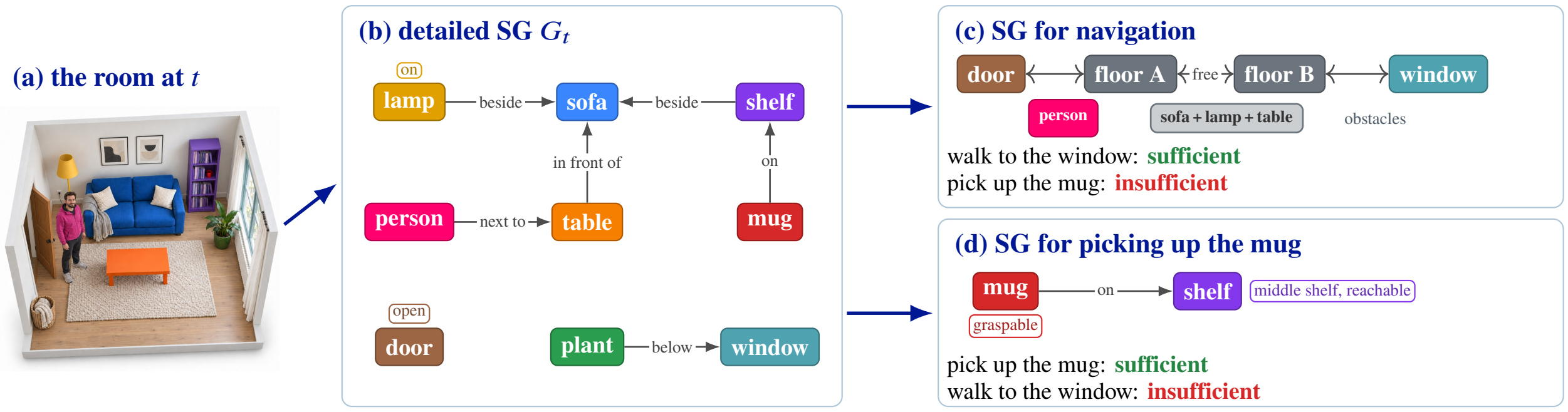

\paragraph{Dependence on the task.}
Sufficiency holds only for a given target and set of actions, so one environment admits several sufficient SGs, and a sufficient SG need not be complete. In \Cref{fig:sufficiency}, the SG for navigation keeps the places, the door and the window at their ends, their connections, and whether they can be traversed, and it keeps the furniture and the person only as obstacles. The SG for picking up the mug keeps only the mug, the level of the shelf that holds it, and whether the mug can be grasped. Each is sufficient only for its own task. When each is scored against all relations of the detailed SG, the relations that it omits on purpose count as misses, although they do not change the predictions that its task needs. The set of actions matters as well, since the attribute \emph{graspable} suffices to decide whether to call a grasping skill, whereas planning the pose and approach of the gripper also needs the shape and pose of the mug. Merging nodes or dropping attributes loses nothing for a task exactly when the dropped content carries no information about $Y$ beyond what the remaining content carries. The aim in constructing an SG is therefore to keep what the task needs at low cost. SayPlan has an LLM expand only the part of a collapsed hierarchy of the SG that a task needs~\cite{rana2023sayplan}, and Clio selects the objects, regions, and granularity for a list of tasks with the information bottleneck, which makes the execution of the tasks more accurate~\cite{maggio2024clio}. FOUND-IT changes the granularity with the task, from the knobs of a stove for manipulation to the whole stove for navigation~\cite{foundit2026}, and MomaGraph has a VLM predict an SG for the task at hand before it plans~\cite{momagraph2026}.

\paragraph{Kinds of insufficiency.}
We examine along the three axes which information an SG drops that the history contains and the task needs. In \emph{spatial insufficiency}, the history shows that two views contain the same mug, but the SG keeps regions of single observations or does not associate them, so it records two mugs and miscounts the mugs in the room. \emph{Temporal insufficiency} arises when the SG loses the identity of entities over time, keeps content that later observations contradict, or drops when its content was observed, so that a system may search the table for a mug that a later observation showed on the shelf. An SG has \emph{functional insufficiency} when it lacks the variables on which the prediction of its task or the effect of an action depends, because its schema has no sizes, free space, object states, or affordances, keeps them too coarse, or does not represent the action. The width of the gap in the example of the mug is such a variable, and so is the lock of a cabinet door, since an SG that records a locked door only as closed merges two states in which an attempt to open the door has different outcomes.

\paragraph{Levels of evidence.}
To apply this perspective to published work, we grade the published evidence for a family of methods on a task, separately for each kind of insufficiency. \Cref{eq:sufficiency} cannot be computed, because the distribution predicted from the whole history is unknown, so published work offers only comparisons that fix the model reading the SG and change its input. A ground-truth SG with the same schema tests the error of state estimation, an SG with added variables tests whether these variables help, and removing part or all of the SG shows what it contributes. Most papers report only the performance of the whole system. A comparison between a model that reads only the SG and one that reads the observations comes closest to the information loss of \Cref{eq:sufficiency}. Few studies make it (\Cref{sec:ch6-synthesis}). The four levels therefore grade the evidence on the way to sufficiency, and each level presupposes the levels below it.
\begin{itemize}
  \item \textbf{L0}: the schema does not represent the variables that the task needs.
  \item \textbf{L1}: the schema represents these variables. A family stays at L1 when their values come from sources that the task does not allow, such as annotation, simulation, or privileged state.
  \item \textbf{L2}: the values come from inputs that the task allows, such as observations at run time, and are estimated online where the task needs a maintained SG, but no experiment isolates what the SG contributes.
  \item \textbf{L3}: under the conditions of L2, ablations or controlled comparisons attribute a gain to the SG, which shows that the SG contributes but not that it suffices.
\end{itemize}
A family of methods reaches L3 only if one method meets the conditions of L2 and makes the controlled comparison in the same task setting, so online construction in one paper and an ablation on ground-truth SGs in another do not add up to L3. A level grades the published evidence, so a low level can reflect missing experiments. \Cref{sec:ch3,sec:ch4,sec:ch5,sec:ch6} assign the levels where they review the evidence.

\subsection{Inclusion Criterion and Related Representations}\label{sec:related}

\paragraph{Inclusion criterion.}
This survey reviews in depth every work that builds, maintains, or uses an SG in the sense defined above, that is, a graph written out as a data structure whose nodes stand for entities and whose edges stand for relations, each with a label from a vocabulary. The labels may be words or language-aligned embeddings, so that nodes and relations can be queried by category, checked one by one, and edited. Each neighboring representation lacks part of this definition. Geometric reconstructions and learned latent states also abstract the state of a scene, and programs over scenes can use an SG as the database that they query. We cite these representations only where a comparison with them shows what an SG keeps or drops.

\paragraph{Geometric reconstructions and maps.}
Geometric reconstructions and maps keep the geometry, appearance, and places on which an SG is built, but they hold no objects linked by labeled relations. Point clouds, meshes, and 3D Gaussians represent the geometry and appearance of an environment explicitly~\cite{kerbl2023gaussian}, neural radiance fields represent them implicitly~\cite{mildenhall2020nerf}, and the nodes of a 3D SG are grounded in segments of such reconstructions. In neural scene graphs, the nodes are radiance fields of objects and the edges are the transformations that place them, without semantic relations~\cite{ost2021neuralscenegraphs}. Dense language-aligned maps attach vision-language features to every cell of a metric map and answer open-vocabulary queries by similarity~\cite{huang2023vlmaps}, so they hold features at locations without objects or relations. Topological maps hold only places and their connections, and such a map can also be learned from experience~\cite{savinov2018sptm}. Many 3D SGs contain a topological map as their layer of places.

\paragraph{Learned latent states.}
Models that represent entities or states by learned vectors can take the place of an SG as the state. They keep continuous content that an SG drops, such as dynamics, but their nodes and relations carry no labels, so they cannot be queried by category, checked, or edited. Object-centric models decompose a scene into slots without supervision~\cite{locatello2020slot} and learn the dynamics between slots~\cite{kipf2020cswm,wu2023slotformer}. A latent relational graph keeps relations as continuous tokens inside the model and never writes them out as a data structure~\cite{hypervis2026}. Latent world models learn a state and its transition under actions in a vector or token space~\cite{hafner2019planet,hafner2020dreamer,lecun2022jepa,assran2025vjepa2,bruce2024genie}.

\paragraph{Programs over scenes.}
Neurosymbolic programs represent the reasoning about a scene as structure, and an SG can serve as the database that such a program queries. Neural module networks assemble a network from a parse of the question~\cite{andreas2016nmn}, NS-VQA executes a program over a symbolic representation of the scene~\cite{yi2018nsvqa}, and recent systems generate programs that call perception models~\cite{gupta2023visprog,suris2023vipergpt}. We review SGs in this role and leave the reasoning engines to a recent survey of neurosymbolic visual reasoning~\cite{neurosymsg2026}.

%% file: figures/tikz/fig_grounding.tikz
\begin{tikzpicture}[font=\scriptsize]
\def\aV{0.7500}\def\aI{0.9473}\def\aT{0.7500}
\scenepanel{A}{viewAc.jpg}{5.2}{0,0}
\begin{sceneframe}{A}{5.2}{\aV}
  \input{\figdir/scenes/viewAc_coords}
  \objboxonly{vA}{door}{oDoor}\node[objtag=oDoor, anchor=north west] at (vA-door-nw) {door};
  \objbox{vA}{lamp}{oLamp}{lamp}
  \objbox{vA}{sofa}{oSofa}{sofa}
  \objbox{vA}{shelf}{oShelf}{shelf}
  \objboxonly{vA}{window}{oWindow}\node[objtag=oWindow, anchor=north east] at (vA-window-ne) {window};
  \objbox{vA}{plant}{oPlant}{plant}
  \objboxonly{vA}{table}{oTable}
  \node[objtag=oTable, anchor=north west] at (vA-table-sw) {table};
  \objbox{vA}{mug}{oMug}{mug}
\end{sceneframe}
\node[panelt, anchor=south west] at ($(A.north west)+(0,0.08)$) {(a) bounding boxes in the image};
\scenepanel{B}{viewAc_maskviz.png}{5.2}{5.6,0}
\begin{sceneframe}{B}{5.2}{\aV}
  \input{\figdir/scenes/viewAc_coords}
  \foreach \o/\c in {door/oDoor,lamp/oLamp,sofa/oSofa,shelf/oShelf,window/oWindow,plant/oPlant,table/oTable,mug/oMug}{
    \node[objtag=\c, anchor=center] at (vA-\o) {\o};}
\end{sceneframe}
\node[panelt, anchor=south west] at ($(B.north west)+(0,0.08)$) {(b) segmentation masks};
\scenepanel{C}{isoT1_points.png}{4.1}{11.85,0}
\begin{sceneframe}{C}{4.1}{\aI}
  \input{\figdir/scenes/isoT1_coords}
  \foreach \o/\c in {door/oDoor,lamp/oLamp,sofa/oSofa,shelf/oShelf,window/oWindow,plant/oPlant}{
    \node[objtag=\c, anchor=south] at (i1-\o-n) {\o};}
  \node[objtag=oTable, anchor=north west] at (i1-table-se) {table};
  \node[objtag=oMug, anchor=south east] at (i1-mug-nw) {mug};
\end{sceneframe}
\node[panelt, anchor=south west] at ($(C.north west)+(-0.65,0.08)$) {(c) 3D point segments};
\scenepanel{D1}{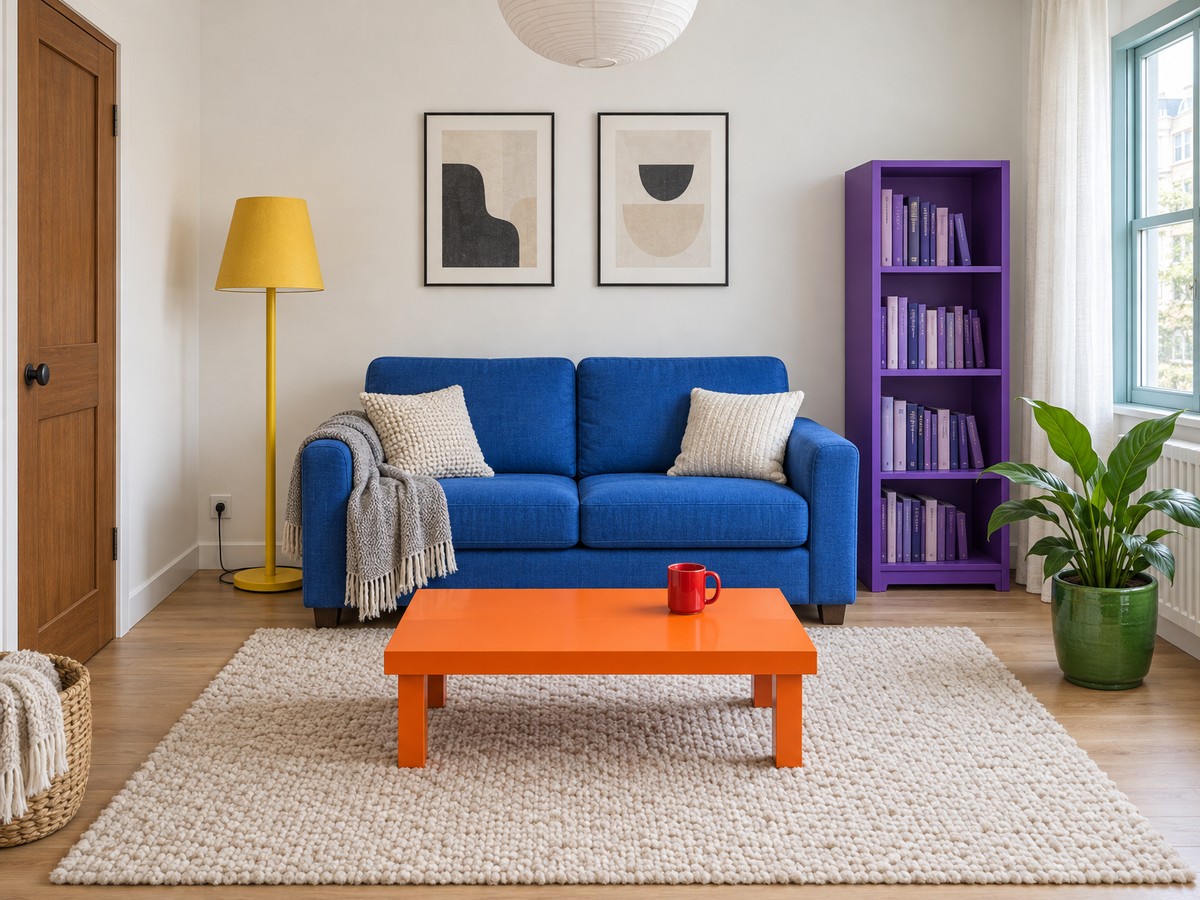}{3.2}{0,-3.55}
\scenepanel{D2}{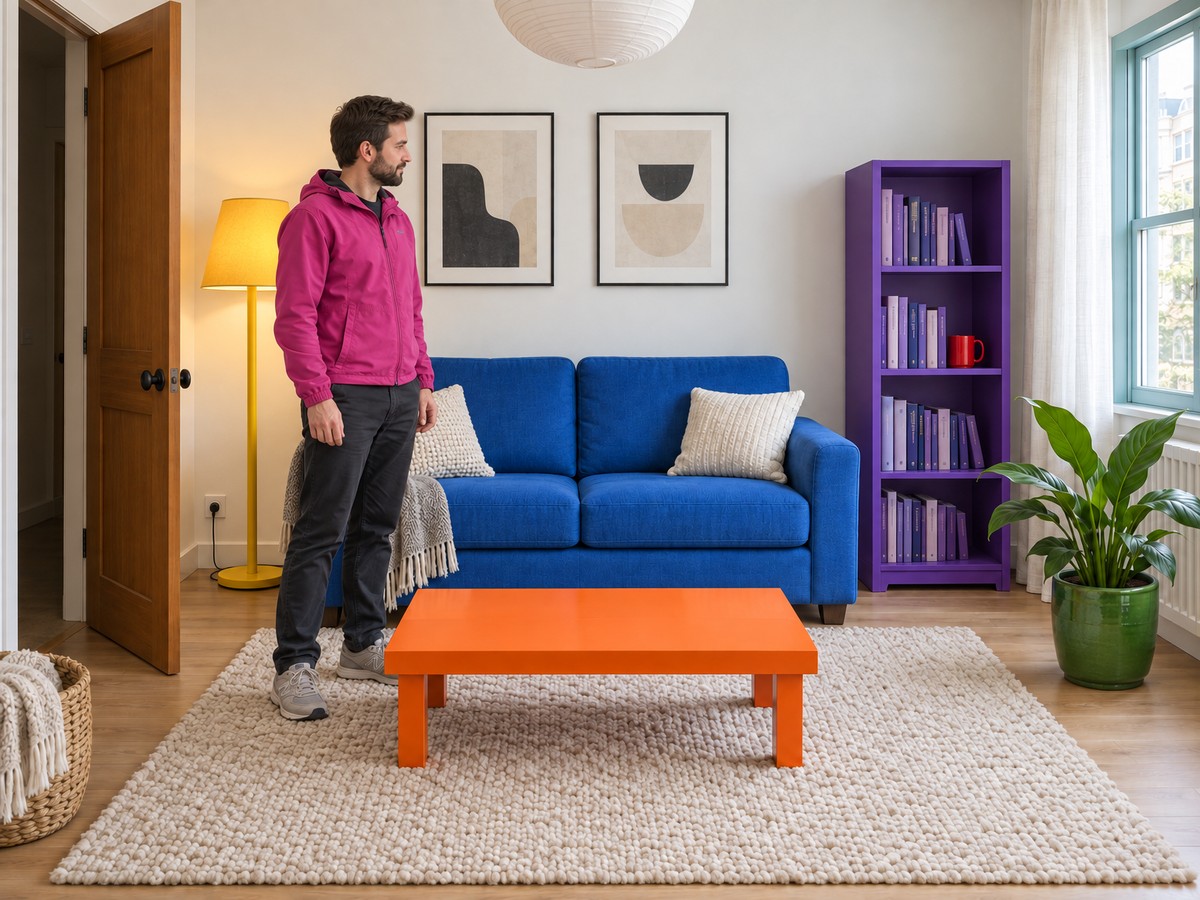}{3.2}{3.45,-3.55}
\begin{sceneframe}{D1}{3.2}{\aT}
  \input{\figdir/scenes/timeT1c_coords}
  \objboxonly{t1}{mug}{oMug}\objboxonly{t1}{table}{oTable}
\end{sceneframe}
\begin{sceneframe}{D2}{3.2}{\aT}
  \input{\figdir/scenes/timeT2c_coords}
  \objboxonly{t2}{mug}{oMug}\objboxonly{t2}{shelf}{oShelf}\objboxonly{t2}{person}{oPerson}
\end{sceneframe}
\node[pnote, anchor=north] at (D1.south) {$t_1$};
\node[pnote, anchor=north] at (D2.south) {$t_2$};
\draw[-{Latex[length=1.6mm]}, draw=MutedText] ($(D1.east)+(0.04,0)$) -- ($(D2.west)+(-0.04,0)$);
\begin{scope}[shift={(0.1,-5.55)}]
  \draw[-{Latex[length=1.6mm]}, draw=MutedText] (1.9,0) -- (6.6,0) node[right, pnote] {time};
  \draw[draw=MutedText] (2.0,0.06)--(2.0,-0.06) node[below, pnote, inner sep=1pt] {$t_1$};
  \draw[draw=MutedText] (4.25,0.06)--(4.25,-0.06) node[below, pnote, inner sep=1pt] {change};
  \draw[draw=MutedText] (6.3,0.06)--(6.3,-0.06) node[below, pnote, inner sep=1pt] {$t_2$};
  \node[pnote, anchor=east] at (1.9,1.05) {mug \emph{on} table};
  \node[pnote, anchor=east] at (1.9,0.68) {mug \emph{on} shelf};
  \node[pnote, anchor=east] at (1.9,0.31) {person \emph{in} room};
  \draw[line width=3pt, draw=oTable] (2.0,1.05) -- (4.25,1.05);
  \draw[line width=3pt, draw=oShelf] (4.25,0.68) -- (6.3,0.68);
  \draw[line width=3pt, draw=oPerson] (4.25,0.31) -- (6.3,0.31);
\end{scope}
\node[panelt, anchor=south west] at ($(D1.north west)+(0,0.08)$) {(d) tracks and relation intervals over time};
\begin{scope}[shift={(8.35,-3.45)}, yscale=1.25, node distance=0.5cm]
  \node[gnode=oDoor]   (gdoor)   at (0.25,0.05)  {door};
  \node[gnode=oLamp]   (glamp)   at (1.85,1.05)  {lamp};
  \node[gnode=oSofa]   (gsofa)   at (3.75,0.35)  {sofa};
  \node[gnode=oShelf]  (gshelf)  at (5.65,1.05)  {shelf};
  \node[gnode=oWindow] (gwindow) at (7.45,1.05)  {window};
  \node[gnode=oPlant]  (gplant)  at (7.45,-0.85) {plant};
  \node[gnode=oTable]  (gtable)  at (3.75,-1.35) {table};
  \node[gnode=oMug]    (gmug)    at (1.55,-1.35) {mug};
  \draw[rel] (glamp) -- node[rlab] {left of} (gsofa);
  \draw[rel] (gshelf) -- node[rlab] {right of} (gsofa);
  \draw[rel] (gtable) -- node[rlab] {in front of} (gsofa);
  \draw[rel] (gmug) -- node[rlab] {on} (gtable);
  \draw[rel] (gplant) -- node[rlab] {below} (gwindow);
  \draw[rel] (gdoor) -- node[rlab, pos=0.45] {left of} (glamp);
  \node[draw=oDoor, rounded corners=1.5pt, font=\sffamily\tiny, text=oDoor, inner sep=1.2pt, below=0.08cm of gdoor] {closed};
  \node[draw=oLamp, rounded corners=1.5pt, font=\sffamily\tiny, text=oLamp!80!black, inner sep=1.2pt, above=0.08cm of glamp] {off};
\end{scope}
\node[panelt, anchor=south west] at (8.35,-1.07) {(e) the scene graph $G=(\mathcal{V},\mathcal{E})$ at $t_1$};
\end{tikzpicture}

%% file: figures/tikz/fig_concept.tikz
\begin{tikzpicture}[
  font=\footnotesize,
  box/.style={draw=RuleBlue, fill=GroupBlue, rounded corners=2pt, align=center, minimum height=0.95cm, inner xsep=5pt, inner ysep=3pt},
  task/.style={draw=RuleBlue, fill=white, rounded corners=1.5pt, align=center, minimum width=2.0cm, minimum height=0.46cm, inner sep=2pt},
  flow/.style={-{Latex[length=2.2mm]}, draw=epiccolor, line width=0.6pt},
  dflow/.style={-{Latex[length=2.2mm]}, draw=MutedText, line width=0.5pt, dashed},
  eq/.style={font=\scriptsize, text=MutedText, inner sep=1.5pt, fill=white},
  gnode/.style={circle, fill=Qthree, draw=epiccolor, inner sep=0pt, minimum size=4.5pt},
  gedge/.style={draw=epiccolor, line width=0.5pt},
]
\node[box] (W) {World\\ state $s_t$};
\node[box, right=1.0cm of W] (O) {Observations $o_t$\\ {\scriptsize image, video, depth, text}};
\node[box, right=1.0cm of O, minimum width=3.1cm] (G) {Scene graph\\ $G_t$};
\node[box, right=1.0cm of G] (D) {Dynamics and\\ prediction $\widehat G_{t+1}$};
\begin{scope}[on background layer]
  \draw[draw=RuleBlue, fill=HeaderBlue, rounded corners=2pt] ($(O.south west)+(0.10,0.10)$) rectangle ($(O.north east)+(0.10,0.10)$);
  \draw[draw=RuleBlue, fill=HeaderBlue!60, rounded corners=2pt] ($(O.south west)+(0.20,0.20)$) rectangle ($(O.north east)+(0.20,0.20)$);
\end{scope}
\begin{scope}[shift={($(G.east)+(-0.5,0.0)$)}]
  \node[gnode] (a) at (0,0.22) {};
  \node[gnode] (b) at (-0.28,-0.18) {};
  \node[gnode] (c) at (0.28,-0.18) {};
  \draw[gedge] (a)--(b) (a)--(c) (b)--(c);
\end{scope}
\node[task, right=1.1cm of D, yshift=0.90cm] (T1) {Reasoning};
\node[task, below=0.10cm of T1] (T2) {Generation};
\node[task, below=0.10cm of T2] (T3) {Planning};
\node[task, below=0.10cm of T3] (T4) {Interaction};
\node[draw=RuleBlue, dashed, rounded corners=3pt, inner sep=4pt, fit=(T1)(T4)] (Tbox) {};
\node[above=0.03cm of Tbox, font=\scriptsize, text=MutedText] {downstream use};
\node[box, above=0.75cm of G, minimum width=3.1cm] (M) {State estimation\\ and memory};
\node[box, below=0.75cm of G, minimum width=3.1cm, fill=white, draw=MutedText, dashed] (L) {Latent state $z_t$\\ {\scriptsize non-graph world models}};
\draw[flow] (W) -- (O);
\draw[flow] (O) -- (G);
\draw[flow] (G) -- node[eq, above] {(2)} (D);
\draw[flow] (W.north west) to[out=70, in=110, looseness=1.7] node[eq, above] {$a_t$} (W.north east);
\draw[flow] ([xshift=-0.55cm]G.north) -- ([xshift=-0.55cm]M.south);
\draw[flow] ([xshift=0.55cm]M.south) -- node[eq, right] {(1)\;$o_{t+1}$} ([xshift=0.55cm]G.north);
\draw[flow] (D.east) -- ++(0.5,0) |- (T2.west);
\draw[flow] ([yshift=-0.28cm]G.east) -- ++(0.35,0) |- (T4.west);
\draw[dflow] (O.south) |- (L.west);
\draw[dflow] (L.east) -| ([xshift=-0.35cm]D.south);
\draw[dflow, {Latex[length=2mm]}-{Latex[length=2mm]}] ([xshift=0.9cm]G.south) -- node[eq, right] {hybrid} ([xshift=0.9cm]L.north);
\coordinate (lowy) at ($(L.south)+(0,-0.3)$);
\draw[dflow] (Tbox.south) -- (Tbox.south |- lowy) -| node[eq, pos=0.25, below] {actions $a_t$} (W.south);
\end{tikzpicture}

%% file: figures/tikz/fig_sufficiency.tikz
\begin{tikzpicture}[font=\scriptsize,
  attr/.style={draw=#1, fill=white, rounded corners=1.5pt, font=\sffamily\tiny, text=#1!75!black, inner sep=1.1pt},
  sl/.style={font=\sffamily\tiny, text=black!75, fill=white, inner sep=0.8pt},
  r/.style={-{Latex[length=1.5mm]}, draw=black!70, line width=0.5pt},
  place/.style={gnode=oPlace},
  merged/.style={rounded corners=2pt, fill=oPlace!35, draw=oPlace, line width=0.5pt, text=black!80, font=\sffamily\bfseries\tiny, inner xsep=3pt, inner ysep=2pt, align=center},
  big/.style={-{Latex[length=2.4mm]}, draw=epiccolor, line width=1.0pt},
  frame/.style={draw=RuleBlue, rounded corners=3pt},
  verdict/.style={font=\scriptsize, anchor=north west, align=left, inner sep=1pt},
]
\def\aI{0.9473}
\scenepanel{H}{isoT2.jpg}{2.9}{0,-3.75}
\node[panelt, anchor=south west] at ($(H.north west)+(0,0.05)$) {(a) the room at $t$};
\draw[frame] (3.55,0.05) rectangle (8.75,-4.12);
\node[panelt, anchor=north west] at (3.6,0.02) {(b) detailed SG $G_t$};
\node[gnode=oLamp]   (lamp)   at (4.25,-0.95) {lamp};
\node[gnode=oSofa]   (sofa)   at (6.10,-0.95)  {sofa};
\node[gnode=oShelf]  (shelf)  at (8.00,-0.95)  {shelf};
\node[gnode=oPerson] (person) at (4.25,-2.2) {person};
\node[gnode=oTable]  (table)  at (6.10,-2.2)  {table};
\node[gnode=oMug]    (mug)    at (8.00,-2.2)  {mug};
\node[gnode=oDoor]   (door)   at (4.25,-3.5) {door};
\node[gnode=oPlant]  (plant)  at (6.10,-3.5)  {plant};
\node[gnode=oWindow] (window) at (8.00,-3.5)  {window};
\node[attr=oLamp, above=0.04cm of lamp] {on};
\node[attr=oDoor, above=0.04cm of door] {open};
\draw[r] (lamp) -- node[sl] {beside} (sofa);
\draw[r] (shelf) -- node[sl] {beside} (sofa);
\draw[r] (table) -- node[sl] {in front of} (sofa);
\draw[r] (mug) -- node[sl] {on} (shelf);
\draw[r] (person) -- node[sl] {next to} (table);
\draw[r] (plant) -- node[sl] {below} (window);
\draw[big] ($(H.east)+(0.05,0.15)$) -- (3.5,-1.8);
\draw[frame] (9.75,0.05) rectangle (16.25,-2.05);
\node[panelt, anchor=north west] at (9.8,0.02) {(c) SG for navigation};
\node[gnode=oDoor]   (n-door)   at (10.3,-0.66) {door};
\node[place]         (n-p1)     at (11.75,-0.66) {floor A};
\node[place]         (n-p2)     at (13.3,-0.66) {floor B};
\node[gnode=oWindow] (n-win)    at (14.95,-0.66) {window};
\node[gnode=oPerson, font=\sffamily\bfseries\tiny] (n-per) at (11.05,-1.12) {person};
\node[merged]        (n-furn)   at (12.75,-1.12) {sofa\,+\,lamp\,+\,table};
\node[font=\sffamily\tiny, text=MutedText, anchor=west] at (13.85,-1.12) {obstacles};
\draw[r, <->] (n-door) -- (n-p1); \draw[r, <->] (n-p1) -- node[sl] {free} (n-p2); \draw[r, <->] (n-p2) -- (n-win);
\node[verdict] at (9.8,-1.38) {walk to the window: \textcolor{oPlant!85!black}{\textbf{sufficient}}\\
  pick up the mug: \textcolor{oMug}{\textbf{insufficient}}};
\draw[frame] (9.75,-2.17) rectangle (16.25,-4.12);
\node[panelt, anchor=north west] at (9.8,-2.2) {(d) SG for picking up the mug};
\node[gnode=oMug]   (f-mug)   at (10.45,-2.92) {mug};
\node[gnode=oShelf] (f-shelf) at (12.55,-2.92) {shelf};
\node[attr=oMug, anchor=north] at ($(f-mug.south)+(0,-0.04)$) {graspable};
\node[attr=oShelf, right=0.08cm of f-shelf] {middle shelf, reachable};
\draw[r] (f-mug) -- node[sl] {on} (f-shelf);
\node[verdict] at (9.8,-3.55) {pick up the mug: \textcolor{oPlant!85!black}{\textbf{sufficient}}\\
  walk to the window: \textcolor{oMug}{\textbf{insufficient}}};
\draw[big] (8.8,-1.0) -- (9.7,-1.0);
\draw[big] (8.8,-3.15) -- (9.7,-3.15);
\end{tikzpicture}

%% file: src/03_description.tex
\section{Observation-Centric Scene Graphs}\label{sec:ch3}

Research on SGs starts from a single observation, which is one image or one text that describes a static scene. The spatial scope of such an SG is limited to what this observation shows, its temporal scope is a snapshot, and its purpose is to describe the input. Foundation models broaden the vocabulary of these SGs, derive supervision from descriptions of images, and can generate a whole SG directly. We compare these methods by how they tie each predicted object and relation to evidence in the input, and we find that the image methods ground every object in a region, but none of their generators reports the image evidence for a relation.

\subsection{Single-Observation Scene Graphs}\label{sec:ch3-single}

An image and a text of the same scene can yield two SGs that are both faithful to their inputs and still differ, because the nodes of an image SG are grounded in what the image shows and those of a text SG in what the text states. Suppose that a photograph shows a mug, a table, and a shelf, and that its caption reads only \emph{a mug is on the table}. The image SG ties the mug, the table, and the shelf each to a region~\cite{krishna2017visualgenome}. If the photograph showed two mugs, their regions would keep the two nodes apart and decide which of them an edge connects. A parser of the caption works from words~\cite{schuster2015parser} and has to decide which words refer to the same entity and which two entities \emph{on} connects. The caption does not mention the shelf, so the text SG has no node for it, and the shelf in the photograph gives the parser no reason to add one. A comparison of the two SGs therefore has to separate content that an input does not provide from content that the construction missed.

\begin{figure*}[!tp]
  \centering
  \resizebox{\textwidth}{!}{\input{figures/tikz/fig_pipelines.tikz}}
  \caption{Pipeline designs for scene graph generation. The dashed box and arrows mark the reward of reinforcement learning (RL) that follows supervised training. MLLM, multimodal large language model.}
  \label{fig:pipelines}
\end{figure*}
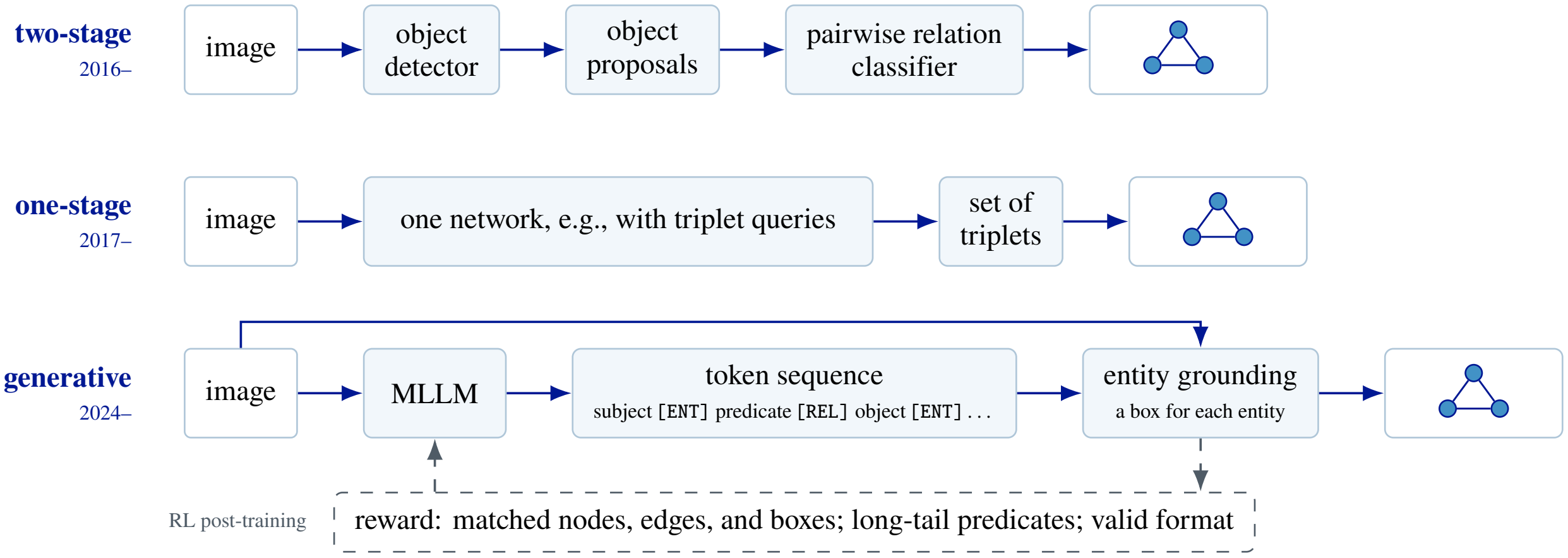

Before foundation models, networks trained for the task generated image SGs, and they predicted objects and relations from regions and their context within a closed vocabulary of annotated labels. Lu et~al.\ introduced visual relationship detection, the task of localizing pairs of objects in an image and predicting the predicate between them. They factored the visual phrases of earlier detectors~\cite{sadeghi2011phrases} into separate models of objects and predicates, so that each subject-predicate-object triplet combined separately predicted parts, and ranked the combinations with a language prior from word embeddings~\cite{lu2016vrd}. Visual Genome then supplied objects, attributes, and relations grounded in boxes~\cite{krishna2017visualgenome}. On these data, Xu et~al.\ defined SGG as the prediction of the whole graph of an image, introduced the VG150 split with 150 object and 50 predicate classes, and passed messages iteratively between the objects and relations of a candidate graph~\cite{xu2017imp}. Two-stage methods detect objects and then classify a predicate for every ordered pair~\cite{zhang2017vtranse,dai2017drnet,zhang2019reldn}. Context models make the labels of an image depend on one another, by message passing or attention~\cite{li2017msdn,yang2018graphrcnn,woo2018linknet,lin2020gpsnet}, by encoding the objects along a sequence or a tree~\cite{zellers2018motifs,tang2019vctree}, or through co-occurrence statistics and commonsense knowledge graphs~\cite{chen2019kern,zareian2020gbnet}. One-stage methods predict objects and relations in one network~\cite{newell2017pixels}, as a set of triplets from learned queries~\cite{li2022sgtr,khandelwal2022iterative,cong2023reltr}, or from the attention of a detector~\cite{im2024egtr}. Panoptic SGs use segmentation masks as nodes, so that \emph{stuff} regions such as sky and road become nodes as well~\cite{yang2022psg,zhou2023hilo,wang2024pairnet,lorenz2024dsformer}, and recent task-specific models aim at real-time speed~\cite{neau2025react,neau2026reactpp,lorenz2026dsflash}. \Cref{fig:pipelines} draws these pipelines, and the surveys of Chang et~al.~\cite{chang2022survey} and Zhu et~al.~\cite{zhu2022sggsurvey} review them in detail.

A model trained in this way can output a plausible relation from the co-occurrence of object categories alone, and metrics computed on sparse annotation cannot detect it. The analysis that accompanied MotifNet showed that a baseline predicting the most frequent predicate for each pair of subject and object categories nearly matched the trained models of the time~\cite{zellers2018motifs}. The predicate distribution of Visual Genome is long-tailed, and a few predicates such as \emph{on}, \emph{has}, and \emph{wearing} account for most annotated relations~\cite{krishna2017visualgenome,tang2020tde}. Model-side methods correct this bias at inference or in training~\cite{tang2020tde,li2021bgnn,yu2021cogtree,zheng2023penet,jung2026aligng,qu2026salience}. Label-side methods repair the annotation~\cite{li2022nice,zhang2022ietrans,goel2022informative}, because annotators record only a few salient relations per image and often write \emph{on} where \emph{sitting on} also holds. Training then treats a correct prediction on an unannotated pair as background, and evaluation counts it as a miss. Recall averaged over predicate classes has made the bias measurable since 2019~\cite{chen2019kern,tang2019vctree}, but it still cannot show whether a predicted relation is in the image.

\subsection{Foundation Models for Image Scene Graph Generation}\label{sec:ch3-fm}

Foundation models take part in image SGG either at training time, when they write the relation labels that human annotators wrote before, or at inference time, when they help produce the SG itself. One system can do both, as ROBIN is trained on graphs that a teacher model completed and then generates SGs itself~\cite{park2025svg}. \Cref{tab:ch3-methods} lists representative task-specific methods and methods built on foundation models, with the role that a foundation model plays in each.

\begin{table*}[!tp]
\centering
\caption{Representative methods for scene graph generation from images, with task-specific models in the first group and methods built on foundation models in the groups below it. Paradigm is two-stage (objects detected, then pairs classified), one-stage (triplets predicted directly), or generative (graph decoded as tokens); \empt{} marks a method that writes labels for other generators. Foundation model gives the role of a pretrained model in building the graph, which is text classifier (predicates scored against text), label writer (training graphs written or completed by the model), proposer (relations proposed by a language model and verified visually), or generator (graph or its relations decoded by a multimodal language model); \empt{} marks a method without one. The lock marks a vocabulary fixed at training time (closed) or extensible at inference (open). Supervision gives the label source of each paper's main setting, with full for human-annotated graphs, weak for pseudo-labels from captions or pretrained models, synthetic for model-generated labels, and zero-shot for no scene graph data. RL, reinforcement learning after supervised training; VG150, Visual Genome with 150 object and 50 predicate classes; LSTM, long short-term memory; LLM, large language model; MLLM, multimodal LLM; VQA, visual question answering; CoT, chain of thought; SVG, Synthetic Visual Genome.}
\label{tab:ch3-methods}
\footnotesize
\setlength{\tabcolsep}{3pt}
\sgzebra
\begin{tabularx}{\textwidth}{P{2.75cm} C{0.65cm} P{1.4cm} P{1.8cm} P{1.45cm} P{1.45cm} L}
\toprule
\rowcolor{HeaderBlue}
\colhead{Method} & \colhead{Year} & \colhead{Paradigm} & \colhead{Foundation model} & \colhead{Vocabulary} & \colhead{Supervision} & \colhead{Key idea} \\
\midrule
VRD \work{lu2016vrd} & 2016 & \tagchip{two-stage} & \empt & \vclosed & full & Predicate model with a language prior \\
IMP \work{xu2017imp} & 2017 & \tagchip{two-stage} & \empt & \vclosed & full & Iterative message passing; defines VG150 \\
MotifNet \work{zellers2018motifs} & 2018 & \tagchip{two-stage} & \empt & \vclosed & full & Global LSTM context; frequency baseline \\
TDE \work{tang2020tde} & 2020 & \tagchip{two-stage} & \empt & \vclosed & full & Counterfactual removal of context bias \\
PSG (PSGTR) \work{yang2022psg} & 2022 & \tagchip{one-stage} & \empt & \vclosed & full & Masks as nodes, including stuff regions \\
RelTR \work{cong2023reltr} & 2023 & \tagchip{one-stage} & \empt & \vclosed & full & Coupled subject and object queries \\
REACT++ \work{neau2026reactpp} & 2026 & \tagchip{two-stage} & \empt & \vclosed & full & Real-time decoupled relation head \\
\subsep
GPT4SGG \work{chen2023gpt4sgg} & 2023 & \empt & label writer & \vclosed & synthetic & LLM relates indexed boxes from image and region captions \\
LLM4SGG \work{kim2024llm4sgg} & 2024 & \empt & label writer & \vclosed & weak & LLM extracts and aligns caption triplets \\
ROBIN (SVG) \work{park2025svg} & 2025 & \tagchip{generative} & label writer, generator & \vopen & synthetic & Teacher-completed dense relations \\
\subsep
RECODE \work{li2023recode} & 2023 & \tagchip{two-stage} & text classifier & \vopen & zero-shot & LLM-written visual cues per predicate \\
OvSGTR \work{chen2024ovsgtr} & 2024 & \tagchip{one-stage} & text classifier & \vopen & full, weak & Text encoder scores nodes and edges \\
RelateAnything \work{neau2026relateanything} & 2026 & \tagchip{two-stage} & text classifier & \vopen & synthetic & Any region source; vocabulary as text \\
\subsep
PRISM-0 \work{elskhawy2025prism0} & 2025 & \tagchip{two-stage} & proposer & \vopen & zero-shot & Captioner, LLM proposer, VQA verifier \\
\subsep
PGSG \work{li2024pgsg} & 2024 & \tagchip{generative} & generator & \vopen & full & Graph decoded as a token sequence \\
OpenPSG \work{zhou2024openpsg} & 2024 & \tagchip{two-stage} & generator & \vopen & full & Segmenter masks; MLLM names the relation of each pair \\
R1-SGG \work{chen2025r1sgg} & 2025 & \tagchip{generative} & generator & \vclosed & full, RL & Rewards for nodes, edges, and format \\
SGG-R3 \work{feng2026sggr3} & 2026 & \tagchip{generative} & generator & \vclosed & full, RL & CoT tuning; frequency-weighted rewards \\
\bottomrule
\end{tabularx}
\end{table*}

\begin{figure*}[!tp]
  \centering
  \resizebox{\textwidth}{!}{\input{figures/tikz/fig_ovsgg.tikz}}
  \caption{Open-vocabulary and foundation-model-based scene graph generation, with each object in one color throughout. (a) Captions and LLMs as supervision; (b) synthetic graphs from a teacher; (c) text-embedding classifier; (d) hypothesize and verify. Blue boxes are trained modules and amber boxes pretrained models. Dashed blue edges in (b) mark relations that a model adds, and blue text and the dashed bar in (c) mark a predicate name added at inference. LLM, large language model; MLLM, multimodal large language model; sim, similarity.}
  \label{fig:ovsgg}
\end{figure*}
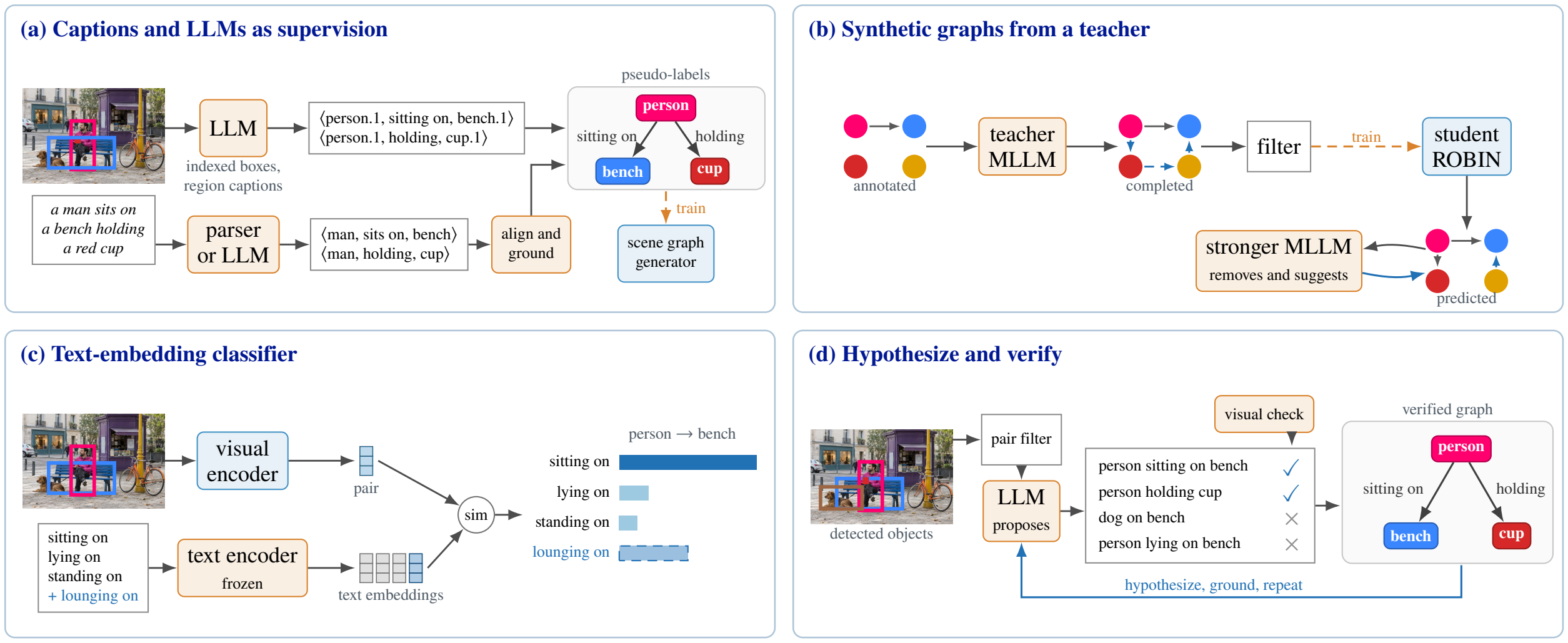

\paragraph{Training labels from language models.}
At training time, a language model turns descriptions of images into relation labels, and each relation in the text then has to be tied to a specific instance in the image. Weak supervision from captions predates LLMs. Ye and Kovashka use the linguistic structure of captions to supervise relations~\cite{ye2021linguistic}, Zhong et~al.\ match detected regions to concepts parsed from captions~\cite{zhong2021sgnls}, and VS3 grounds the noun phrases of parsed captions in image regions by aligning regions with words in a pretrained visual-semantic space~\cite{zhang2023vs3}. Rule-based parsers simplify fine-grained predicates into coarse ones and discard many triplets, so LLM4SGG prompts an LLM with chain-of-thought reasoning and few-shot examples to extract triplets and to align them with the target vocabulary~\cite{kim2024llm4sgg}. Its triplets still have to be grounded in regions afterwards. GPT4SGG starts from objects with boxes, taken from annotation or from a detector, and has an image captioner describe the whole image and each region. An LLM reads the objects, each listed with its category, an index, and its box, together with these descriptions, and outputs relations between indexed objects~\cite{chen2023gpt4sgg}. The index ties each relation to one box (\Cref{fig:ovsgg}(a)), so when several people appear in the image, it decides which person holds which mug. Generators trained on these synthesized graphs, such as OvSGTR~\cite{chen2024ovsgtr} and VS3, take only the image at test time~\cite{chen2023gpt4sgg}. CaCao trains a visually prompted language model to generate fine-grained predicates that strengthen the rare predicates~\cite{yu2023cacao}.

MLLMs also complete existing SGs and thereby generate whole training sets, in which the objects are already grounded and what needs checking is whether the added relations hold (\Cref{fig:ovsgg}(b)). Synthetic Visual Genome has a teacher MLLM complete the missing relations of selected objects in existing SGs, filters the result, and trains ROBIN on it~\cite{park2025svg}. To produce SGs for further images, SG-EDIT has a stronger MLLM revise the SGs that ROBIN predicts by removing unlikely relations and adding relevant ones~\cite{park2025svg}. Whether an added relation stays is decided by the filter and by the stronger model, without a return to human annotation.

\paragraph{Pretrained vision-language representations.}
Open-vocabulary methods compare a visual feature of an object pair with the text embeddings of object and predicate names, so a name added at inference is scored without retraining (\Cref{fig:ovsgg}(c)). He et~al.\ introduced the setting in which a model trained on base object classes must predict relations for unseen object classes, and they addressed it with prompt-based fine-tuning~\cite{he2022ovsgg}. OvSGTR distinguishes four settings by whether nodes, edges, or both are open. It learns an alignment of visual features with concepts for nodes and edges, pretrains on relations from image-caption data, and retains the alignment by knowledge distillation~\cite{chen2024ovsgtr}. RelateAnything takes no object labels as input, so its regions may come from any source, and it stores the predicate vocabulary, given as strings at inference, as a set of text embeddings~\cite{neau2026relateanything}. A predicate name says little about what the relation looks like, and several methods therefore have an LLM write the text that the encoder compares with the image. RECODE splits each predicate into subject, object, and spatial components, has an LLM write visual cues for each component, and detects relations with CLIP~\cite{radford2021clip} without training on relations~\cite{li2023recode}. SDSGG has an LLM play several roles to describe a scene and weights each description by its relevance to the image~\cite{chen2024sdsgg}, and RAHP adds subject-object information and LLM-written descriptions of regions to the prompts and selects among the prompts by visual content~\cite{liu2025rahp}.

Text embeddings separate related predicates poorly, so the choice between predicates such as \emph{holding} and \emph{touching} for a given pair has to come from the image. Contrastive text encoders embed even antonymous predicates at a cosine similarity of about 0.95, and RelateAnything therefore trains a text encoder that separates them~\cite{neau2026relateanything}. VLMs also distinguish the relative positions of objects poorly~\cite{kamath2023whatsup}. SPADE therefore predicts the relations of panoptic SGs from the representations of a pretrained diffusion model, with the largest gains on spatial relations~\cite{hu2025spade}. Only the image can also show which of several instances of one category takes part in an interaction, and ACC separates interacting from non-interacting instances of the same category both when it generates pseudo-labels and when it selects queries~\cite{li2025acc}.

\paragraph{Pipelines of foundation models.}
Zero-shot pipelines divide the construction of an SG into steps that different foundation models perform, some proposing relations and others verifying them, so the result of each step can be checked on its own (\Cref{fig:ovsgg}(d)). PRISM-0 filters the detected object pairs, has a VLM describe each pair, has an LLM derive fine- and coarse-grained predicates from the description, and validates each predicate with a visual question answering model~\cite{elskhawy2025prism0}. A pair that the filter removes is never described, so the filter bounds which pairs the SG can cover, and the verifier checks whether the details of a predicate are supported by the local image. Hallucinate, Ground, Repeat alternates between an LLM that proposes candidate SGs from the detected objects and a visual model trained to align these hypotheses with perceptual evidence~\cite{vellamcheti2025hgr}. Dutta et~al.\ obtain SGs from a pretrained VLM without any SGG training, through multimodal prompting, the alignment of embeddings, and the refinement of object pairs~\cite{dutta2025openworld}.

\paragraph{Generative decoding.}
Generative methods have an MLLM write the relations, or the whole SG, as a token sequence, so they need a separate mechanism that grounds each entity of the output in a region (bottom row of \Cref{fig:pipelines}). PGSG builds on a pretrained vision-language model and writes the graph as a sequence of units of the form \emph{subject}~\texttt{[ENT]} \emph{predicate}~\texttt{[REL]} \emph{object}~\texttt{[ENT]}~\cite{li2024pgsg}. An entity grounding module predicts a box from the hidden states of the tokens of each entity, and a category conversion module maps the generated words to the categories of the target vocabulary. The weights that PGSG trains for SGG also improve visual grounding, visual question answering, and captioning~\cite{li2024pgsg}. ASMv2 combines text generation, object localization, and relation comprehension in one task of relation conversation, which reduces the relation hallucinations of MLLMs~\cite{wang2024asmv2}. LLaVA-SpaceSGG instruction-tunes an MLLM to output open-vocabulary SGs with spatial relations~\cite{llavaspacesgg2024}. OpenPSG leaves the grounding to an open-set panoptic segmenter. A relation query transformer estimates whether two masks are related and filters out the other pairs, and a large multimodal model then generates and judges the relations autoregressively~\cite{zhou2024openpsg}. The MLLM thus names relations only for pairs that are already grounded, and the masks decide which of two mugs an edge connects.

\paragraph{Post-training with rewards.}
After supervised fine-tuning, generative methods use reinforcement learning to reward properties of the whole SG, and the rewards now serve the goals of debiasing and coverage that the design of losses and sampling served before. R1-SGG fine-tunes an MLLM on SG data and then trains it with graph-centric rewards~\cite{chen2025r1sgg}. Three recall-based rewards compare the predictions with the annotation in category and position at the level of objects and of relations, and a format reward keeps the output in the expected structure. SGG-R3 augments the relations of its supervised stage with an MLLM and filters them by embedding similarity. In reinforcement learning, its reward gives rarer predicates larger weights to counter the long tail and rewards coverage through semantic clusters of relations~\cite{feng2026sggr3}. Relation-R1 applies chain-of-thought supervision and group relative policy optimization to binary relations and to N-ary relations with several semantic roles, and its rewards favor visual-semantic grounding over language priors~\cite{li2026relationr1}. It targets errors such as \emph{person drinks milk} when the person only holds the milk.

\subsection{Scene Graphs Parsed from Text}\label{sec:ch3-text}

An SG built from a text has only what the text states as evidence, and its parser has to resolve which entity each mention refers to, which entity each attribute belongs to, the direction of each relation, and coreference across sentences. Given the text \emph{The mug is to the left of the plate. Its handle faces the window}, the parser must attach \emph{its} to the mug and keep the relation between the handle and the window. It may add \emph{plate right of mug}, which the first sentence implies, but it must leave the color of the mug unset. Parsers that handle each sentence separately and merge the results miss coreference across sentences, so one entity becomes several nodes in the merged graph~\cite{lin2025discosg}.

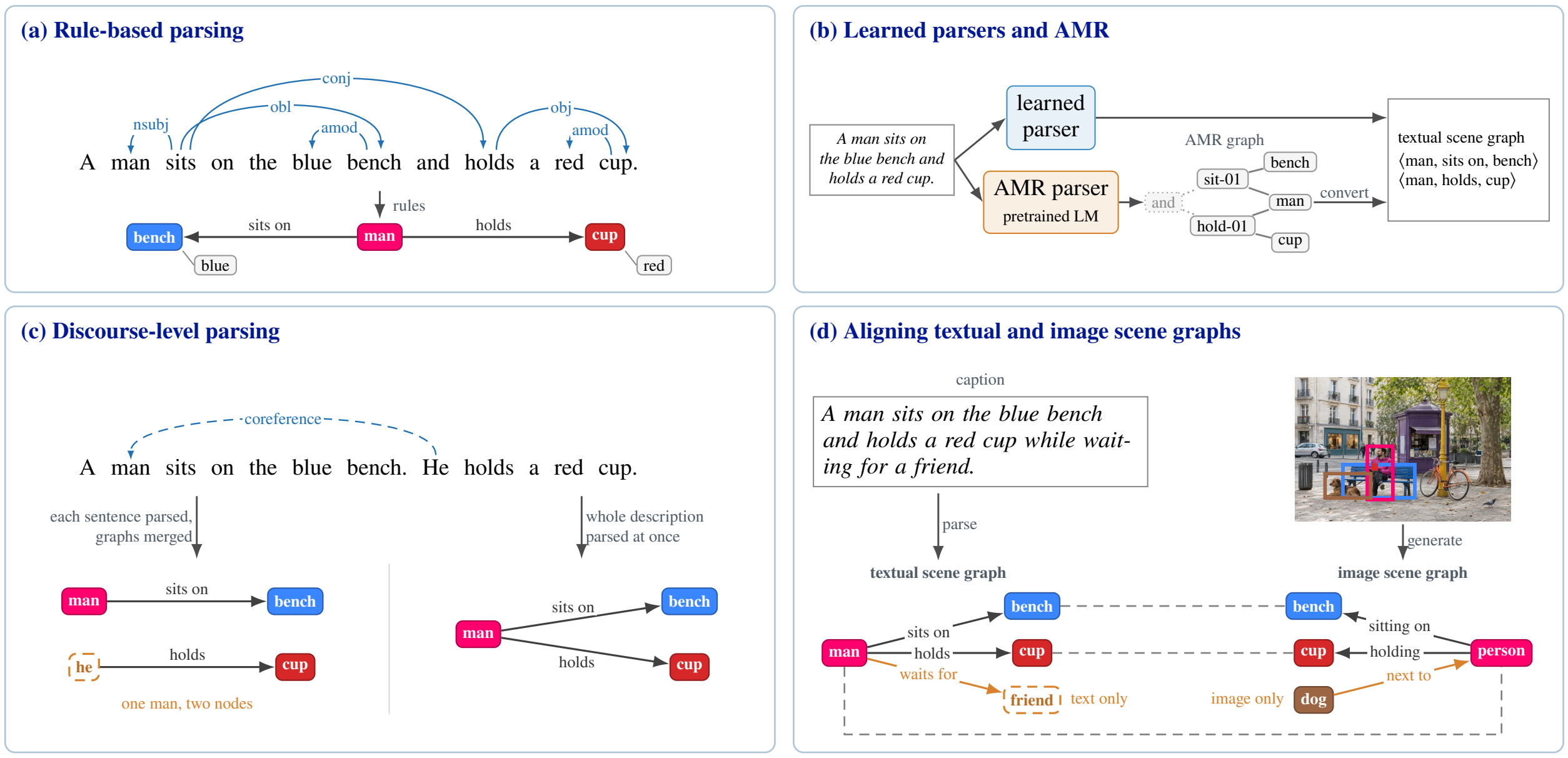
\begin{figure}[!tp]
  \centering
  \resizebox{\linewidth}{!}{\input{figures/tikz/fig_textsg.tikz}}
  \caption{Textual scene graph parsing and alignment. (a) Rule-based parsing; (b) learned parsers and abstract meaning representation (AMR); (c) discourse-level parsing; (d) aligning textual and image scene graphs. Solid blue arcs are dependency relations with Universal Dependencies labels, dotted elements in (b) are dropped in the conversion to a scene graph, dashed gray lines in (d) join corresponding nodes, and amber marks a second node for one entity in (c) and a node or relation found in only one of the two graphs in (d). LM, language model.}
  \label{fig:textsg}
\end{figure}

Parsing has moved from rules over dependency structures to language models that output the graph directly (\Cref{fig:textsg}(a) and (b)). Schuster et~al.\ map the dependency tree of a sentence to an SG with rules or with a classifier~\cite{schuster2015parser}, and Wang et~al.\ learn a parser from paired sentences and graphs, so their parser inherits the conventions of its training annotation~\cite{wang2018sgparser}. Choi et~al.\ parse region descriptions into abstract meaning representation (AMR) graphs with a pretrained AMR parser and convert these graphs into SGs with pretrained language models~\cite{choi2022amr}. A language model can also follow instructions and examples to output a graph in a given format, as LLM4SGG does when it extracts triplets from captions~\cite{kim2024llm4sgg}. TSG-Bench evaluates eleven LLMs and finds that they understand given SGs well but struggle to generate SGs from complex narratives, because they fail to decompose a narrative into discrete scenes~\cite{yang2025tsgbench}. DiscoSG extends parsing to the multi-sentence descriptions that VLMs produce (\Cref{fig:textsg}(c)). A large proprietary MLLM fine-tuned on its data exceeds a baseline that merges sentence-level parses by more than 40\% in SPICE, and its DiscoSG-Refiner, a lightweight open parser, drafts a graph and revises it with a learned graph-editing model~\cite{lin2025discosg}.

A parsed SG is useful only if it is faithful to its text, which means that it keeps every relation that the text states, keeps one node per entity, and adds no commonsense completion as if the text had stated it. Caption metrics and retrieval use the parsed graphs directly, so parsing errors enter their scores~\cite{anderson2016spice,johnson2015retrieval}. FACTUAL finds that the outputs of existing parsers and the existing annotations are often unfaithful to the caption and represent the same meaning by different graphs. It re-annotates the captions of Visual Genome with an intermediate representation, FACTUAL-MR, and a parser trained on these annotations is more faithful and more consistent and improves caption evaluation and zero-shot retrieval~\cite{li2023factual}.

A text SG and the SG of the image that the text describes share objects and predicates, so they can be aligned, but they record systematically different content (\Cref{fig:textsg}(d)). Captions use free text, and generators use a fixed or embedded set of labels. The granularity of a caption depends on what its writer found worth mentioning, so captions are sparse and cover only part of the image~\cite{chen2023gpt4sgg}. Text also omits obvious relations and includes content that cannot be seen, such as intentions or events outside the frame. Weak supervision from captions relies on this alignment~\cite{ye2021linguistic,zhong2021sgnls}. Lou et~al.\ induce, without supervision, a dependency structure that links image SGs with the structure of language~\cite{lou2022vlparse}, and USG aligns the objects of textual SGs with those of image, video, and 3D SGs in one structure~\cite{wu2025universal}.

\subsection{Synthesis and Open Challenges}\label{sec:ch3-synthesis}

Foundation models changed the vocabulary of image and text SGs, the source of their labels, and the generator itself, but these SGs still describe one observation and are still judged by agreement with annotation. Vocabularies moved from closed categories to text embeddings~\cite{chen2024ovsgtr,neau2026relateanything}, LLMs and MLLMs write part of the labels~\cite{kim2024llm4sgg,chen2023gpt4sgg,park2025svg}, and the generator can be an MLLM~\cite{li2024pgsg,chen2025r1sgg}. For queries about one image, such as retrieval and compositional question answering, the SG of that image covers everything that the query concerns, and ablations attribute gains in these uses to SGs~\cite{mitra2024ccot,jeong2026csclip,herzig2023incorporating}, which places them at L3 (\Cref{sec:sufficiency}). The SGs reviewed in this section do not keep what the placement in the example of \Cref{sec:intro-revisit} needs, because their schemas have no variables for sizes or free space, so this judgment is at L0 for functional insufficiency. If the image does not show the width of the gap, no SG built from it can settle the question, and a new observation is needed.

\paragraph{Coverage under sparse annotation.}
Image SGG has no way to measure, or to train for, the relations that an image shows but its annotation does not list. Training and test labels list only a few relations per image, so an edge that a generator adds beyond the annotation may be a correct addition or an error, and recall counts it as a miss in both cases (\Cref{sec:ch8-metrics}). The rewards of R1-SGG and SGG-R3 are computed against the same annotation~\cite{chen2025r1sgg,feng2026sggr3}, and labels written from captions inherit what the captions omit~\cite{chen2023gpt4sgg}. A direction is to annotate a subset of images exhaustively for a fixed set of predicates, as rendered scenes already are~\cite{lorenz2025copasg}. A few hundred real images annotated in this way would let a paper report the share of true relations that its SG recovers.

\paragraph{Relations grounded in visual evidence.}
Generators are not yet required to base a predicate on the image evidence for it, and no test shows whether they do. An SG can therefore connect two correctly grounded nodes with a wrong predicate or in the wrong direction, and open vocabularies and fluent relation names hide such errors. Text embeddings separate related predicates poorly~\cite{neau2026relateanything}, and MLLMs fall back on language priors~\cite{li2026relationr1}. Whether a person holds a mug or only has a hand near it depends on whether the fingers close around the mug, a difference confined to a small region around the hand. Zero-shot pipelines already separate a language proposer from a visual verifier~\cite{elskhawy2025prism0,vellamcheti2025hgr}, and a next step is a generator that outputs, with each relation, the image region that supports it. Removing the contact between the hand and the mug by inpainting should then make the generator drop \emph{holding}.

%% file: figures/tikz/fig_pipelines.tikz
\begin{tikzpicture}[font=\scriptsize,
  box/.style={draw=RuleBlue, fill=GroupBlue, rounded corners=2pt, align=center, minimum height=0.75cm, inner xsep=5pt},
  img/.style={draw=RuleBlue, fill=white, rounded corners=1.5pt, minimum width=0.95cm, minimum height=0.75cm, align=center},
  outb/.style={draw=RuleBlue, fill=white, rounded corners=2pt, minimum width=1.5cm, minimum height=0.75cm},
  flow/.style={-{Latex[length=1.8mm]}, draw=epiccolor, line width=0.55pt},
  rowlab/.style={font=\scriptsize\bfseries, text=epiccolor, anchor=east, align=right},
  note/.style={font=\tiny, text=MutedText},
  gnode/.style={circle, fill=Qthree, draw=epiccolor, inner sep=0pt, minimum size=4pt},
  gedge/.style={draw=epiccolor, line width=0.45pt},
  graphicon/.pic={\node[gnode] (a) at (0,0.17) {}; \node[gnode] (b) at (-0.22,-0.13) {}; \node[gnode] (c) at (0.22,-0.13) {}; \draw[gedge] (a)--(b) (a)--(c) (b)--(c);},
]
\node[rowlab] at (-0.2,0) {two-stage\\ {\normalfont\tiny 2016--}};
\node[img] (i1) at (0.6,0) {image};
\node[box, right=0.55cm of i1] (d1) {object\\ detector};
\node[box, right=0.55cm of d1] (p1) {object\\ proposals};
\node[box, right=0.55cm of p1] (r1) {pairwise relation\\ classifier};
\node[outb, right=0.55cm of r1] (g1) {}; \pic at (g1.center) {graphicon};
\draw[flow] (i1)--(d1); \draw[flow] (d1)--(p1); \draw[flow] (p1)--(r1); \draw[flow] (r1)--(g1);
\node[rowlab] at (-0.2,-1.45) {one-stage\\ {\normalfont\tiny 2017--}};
\node[img] (i2) at (0.6,-1.45) {image};
\node[box, right=0.55cm of i2, minimum width=4.3cm] (t2) {one network, e.g., with triplet queries};
\node[box, right=0.55cm of t2] (s2) {set of\\ triplets};
\node[outb, right=0.55cm of s2] (g2) {}; \pic at (g2.center) {graphicon};
\draw[flow] (i2)--(t2); \draw[flow] (t2)--(s2); \draw[flow] (s2)--(g2);
\node[rowlab] at (-0.2,-2.9) {generative\\ {\normalfont\tiny 2024--}};
\node[img] (i3) at (0.6,-2.9) {image};
\node[box, right=0.55cm of i3, minimum width=1.2cm] (m3) {MLLM};
\node[box, right=0.55cm of m3, minimum width=3.0cm] (q3) {token sequence\\ {\tiny subject\,\texttt{[ENT]} predicate\,\texttt{[REL]} object\,\texttt{[ENT]}\,\ldots}};
\node[box, right=0.55cm of q3] (dec3) {entity grounding\\ {\tiny a box for each entity}};
\node[outb, right=0.55cm of dec3] (g3) {}; \pic at (g3.center) {graphicon};
\draw[flow] (i3)--(m3); \draw[flow] (m3)--(q3); \draw[flow] (q3)--(dec3); \draw[flow] (dec3)--(g3);
\draw[flow] (i3.north) -- ++(0,0.22) -| (dec3.north);
\node[box, fill=white, draw=MutedText, dashed, below=0.45cm of q3, minimum height=0.5cm] (rw) {reward: matched nodes, edges, and boxes; long-tail predicates; valid format};
\draw[flow, dashed, draw=MutedText] (dec3.south) -- (dec3.south |- rw.north);
\draw[flow, dashed, draw=MutedText] (m3.south |- rw.north) -- (m3.south);
\node[note, anchor=east] at ($(rw.west)+(-0.1,0)$) {RL post-training};
\end{tikzpicture}

%% file: figures/tikz/fig_ovsgg.tikz
\begin{tikzpicture}[font=\sffamily\scriptsize,
  hdr/.style={font=\sffamily\tiny, text=MutedText, inner sep=1pt},
  tline/.style={font=\sffamily\tiny, inner sep=1pt, anchor=west},
  gframe/.style={draw=black!22, fill=black!2, rounded corners=3pt, line width=0.4pt},
  sn/.style={gnode=#1, font=\sffamily\bfseries\tiny, inner xsep=2pt, inner ysep=1.2pt, minimum height=8pt},
  slab/.style={font=\sffamily\tiny, text=black!80, inner sep=1pt},
  newedge/.style={-{Latex[length=1.2mm]}, draw=Qfour, line width=0.55pt, densely dashed},
  oldedge/.style={-{Latex[length=1.2mm]}, draw=black!65, line width=0.55pt},
  ok/.style={font=\sffamily\scriptsize, text=Qfour},
  no/.style={font=\sffamily\scriptsize, text=black!45},
]
\def\aS{0.6667}\colorlet{cEmb}{black!35}
\def\pw{8.4}\def\ph{3.35}
\foreach \k/\x/\y in {a/0/0,b/8.6/0,c/0/-3.55,d/8.6/-3.55}{
  \node[mpanel, minimum width=\pw cm, minimum height=\ph cm, anchor=north west] (P\k) at (\x,\y) {};}
\mtitle{Pa}{(a) Captions and LLMs as supervision}{Ye and Kovashka, Zhong et al., VS3, LLM4SGG, GPT4SGG}
\begin{scope}[shift={(0,0)}]
  \scenepanel{aI}{streetB.jpg}{1.55}{0.2,-1.95}
  \begin{sceneframe}{aI}{1.55}{\aS}
    \input{\figdir/scenes/streetB_coords}
    \objboxonly{sb}{man}{oPerson}\objboxonly{sb}{cup}{oCup}\objboxonly{sb}{bench}{oBench}
  \end{sceneframe}
  \node[mfm] (aL1) at (2.5,-1.35) {LLM};
  \draw[fl] (aI.east |- aL1) -- (aL1.west);
  \node[hdr, anchor=north, align=center] at (2.5,-1.66) {indexed boxes,\\ region captions};
  \node[mdata, align=left, font=\sffamily\tiny] (aT1) at (4.5,-1.35) {$\langle$person.1, sitting on, bench.1$\rangle$\\ $\langle$person.1, holding, cup.1$\rangle$};
  \draw[fl] (aL1.east) -- (aT1.west);
  \node[mdata, align=center, font=\sffamily\tiny\itshape, anchor=north] (aC) at (0.975,-2.08) {a man sits on\\ a bench holding\\ a red cup};
  \node[mfm] (aL2) at (2.5,-2.62) {parser\\ or LLM};
  \draw[fl] (aC.east |- aL2) -- (aL2.west);
  \node[mdata, align=left, font=\sffamily\tiny] (aT2) at (4.2,-2.62) {$\langle$man, sits on, bench$\rangle$\\ $\langle$man, holding, cup$\rangle$};
  \draw[fl] (aL2.east) -- (aT2.west);
  \node[mfm, font=\sffamily\tiny] (aG) at (5.75,-2.62) {align and\\ ground};
  \draw[fl] (aT2.east) -- (aG.west);
  \draw[gframe] (6.15,-0.9) rectangle (8.3,-2.02);
  \node[hdr, anchor=south] at (7.22,-0.9) {pseudo-labels};
  \node[sn=oPerson] (aP) at (7.22,-1.13) {person};
  \node[sn=oBench] (aS) at (6.75,-1.82) {bench};
  \node[sn=oCup] (aM) at (7.7,-1.82) {cup};
  \draw[rel] (aP) -- (aS);
  \draw[rel] (aP) -- (aM);
  \node[slab, anchor=east] at (6.95,-1.45) {sitting on};
  \node[slab, anchor=west] at (7.5,-1.45) {holding};
  \draw[fl] (aT1.east) -- (aT1.east -| 6.13,0);
  \draw[fl] (aG.north) |- (6.13,-1.75);
  \node[mlearn, font=\sffamily\tiny] (aN) at (7.22,-2.72) {scene graph\\ generator};
  \draw[fltrain] (7.22,-2.04) -- node[hdr, text=Amber, right=2pt] {train} (aN.north);
\end{scope}
\mtitle{Pb}{(b) Synthetic graphs from a teacher}{Synthetic Visual Genome and ROBIN}
\begin{scope}[shift={(8.86,0)}]
  \def\glyph#1#2{%
    \begin{scope}[shift={(#1)}]
      \node[gn=oPerson, minimum size=8pt] (#2p) at (-0.32,0.22) {};
      \node[gn=oBench, minimum size=8pt] (#2s) at (0.32,0.22) {};
      \node[gn=oCup, minimum size=8pt] (#2m) at (-0.32,-0.22) {};
      \node[gn=oLamp, minimum size=8pt] (#2l) at (0.32,-0.22) {};
    \end{scope}}
  \glyph{0.75,-1.55}{s1}
  \draw[oldedge] (s1p) -- (s1s);
  \node[hdr, anchor=north] at (0.75,-1.87) {annotated};
  \node[mfm] (dT) at (2.25,-1.55) {teacher\\ MLLM};
  \draw[fl] (1.2,-1.55) -- (dT.west);
  \glyph{3.75,-1.55}{s2}
  \draw[oldedge] (s2p) -- (s2s);
  \draw[newedge] (s2p) -- (s2m);
  \draw[newedge] (s2l) -- (s2s);
  \draw[newedge] (s2m) -- (s2l);
  \node[hdr, anchor=north] at (3.75,-1.87) {completed};
  \draw[fl] (dT.east) -- (3.3,-1.55);
  \node[mdata] (dF) at (5.05,-1.55) {filter};
  \draw[fl] (4.2,-1.55) -- (dF.west);
  \node[mlearn] (dS) at (7.1,-1.55) {student\\ ROBIN};
  \draw[fltrain] (dF.east) -- node[hdr, text=Amber, above] {train} (dS.west);
  \glyph{7.1,-2.8}{s3}
  \draw[oldedge] (s3p) -- (s3s);
  \draw[oldedge] (s3p) -- (s3m);
  \draw[newedge] (s3l) -- (s3s);
  \draw[fl] (dS.south) -- (7.1,-2.47);
  \node[hdr, anchor=north] at (7.1,-3.1) {predicted};
  \node[mfm] (dR) at (5.05,-2.8) {stronger MLLM\\ {\tiny removes and suggests}};
  \draw[fl] (6.65,-2.67) to[bend right=12] ($(dR.east)+(0,0.13)$);
  \draw[flfeed] ($(dR.east)+(0,-0.13)$) to[bend right=12] (6.65,-2.93);
\end{scope}
\mtitle{Pc}{(c) Text-embedding classifier}{He et al., OvSGTR, RECODE}
\begin{scope}[shift={(0,-3.55)}]
  \scenepanel{cI}{streetB.jpg}{1.55}{0.2,-1.95}
  \begin{sceneframe}{cI}{1.55}{\aS}
    \input{\figdir/scenes/streetB_coords}
    \objboxonly{sb}{bench}{oBench}\objboxonly{sb}{man}{oPerson}
  \end{sceneframe}
  \node[mlearn] (cV) at (2.6,-1.43) {visual\\ encoder};
  \draw[fl] (cI.east |- cV) -- (cV.west);
  \featvec{3.95,-1.43}{Qthree}
  \node[hdr, anchor=north] at (3.95,-1.62) {pair};
  \draw[fl] (cV.east) -- (3.83,-1.43);
  \node[mdata, align=left, font=\sffamily\tiny] (cP) at (0.97,-2.6) {sitting on\\ lying on\\ standing on\\ \textcolor{Qfour}{+ lounging on}};
  \node[mfm] (cT) at (2.6,-2.6) {text encoder\\ {\tiny frozen}};
  \draw[fl] (cP.east) -- (cT.west);
  \foreach \x in {3.95,4.13,4.31}{\featvec{\x,-2.6}{cEmb}}
  \featvec{4.49,-2.6}{Qfour}
  \node[hdr, anchor=north] at (4.22,-2.79) {text embeddings};
  \draw[fl] (cT.east) -- (3.83,-2.6);
  \node[circle, draw=black!55, fill=white, inner sep=1.2pt, font=\sffamily\tiny] (cSim) at (5.15,-2.02) {sim};
  \draw[fl] (4.08,-1.43) -- (cSim);
  \draw[fl] (4.62,-2.6) -- (cSim);
  \node[hdr] at (7.4,-1.15) {person $\rightarrow$ bench};
  \foreach \l/\w/\c/\t [count=\i] in {sitting on/1.5/Qfour/black, lying on/0.32/Qone/black, standing on/0.2/Qone/black, lounging on/0.75/Qfour!45/Qfour}{
    \pgfmathsetmacro{\yy}{-1.45-0.33*(\i-1)}
    \node[tline, anchor=east, text=\t] at (6.65,\yy) {\l};
    \fill[\c] (6.71,\yy-0.08) rectangle (6.71+\w,\yy+0.08);}
  \draw[Qfour, densely dashed, line width=0.4pt] (6.71,-2.52) rectangle (7.46,-2.36);
  \draw[fl] (cSim.east) -- (5.66,-2.02);
\end{scope}
\mtitle{Pd}{(d) Hypothesize and verify}{PRISM-0, Hallucinate, Ground, Repeat}
\begin{scope}[shift={(8.6,-3.55)}]
  \scenepanel{dI}{streetB.jpg}{1.55}{0.2,-2.12}
  \begin{sceneframe}{dI}{1.55}{\aS}
    \input{\figdir/scenes/streetB_coords}
    \objboxonly{sb}{bench}{oBench}\objboxonly{sb}{man}{oPerson}\objboxonly{sb}{dog}{oDog}\objboxonly{sb}{cup}{oCup}
  \end{sceneframe}
  \node[hdr, anchor=north] at (dI.south) {detected objects};
  \node[mdata, font=\sffamily\tiny] (dP) at (2.5,-1.2) {pair filter};
  \draw[fl] (dI.east |- dP) -- (dP.west);
  \node[mfm] (dL) at (2.5,-1.98) {LLM\\ {\tiny proposes}};
  \draw[fl] (dP.south) -- (dL.north);
  \node[mdata, minimum width=2.5cm, minimum height=1.25cm] (dB) at (4.45,-1.92) {};
  \foreach \t/\m [count=\i] in {person sitting on bench/ok, person holding cup/ok, dog on bench/no, person lying on bench/no}{
    \pgfmathsetmacro{\yy}{-1.5-0.28*(\i-1)}
    \node[tline] at (3.3,\yy) {\t};
    \ifnum\pdfstrcmp{\m}{ok}=0 \node[ok] at (5.45,\yy) {$\checkmark$}; \else \node[no] at (5.45,\yy) {$\times$}; \fi}
  \draw[fl] (dL.east) -- (dB.west |- dL);
  \node[mfm, font=\sffamily\tiny, minimum height=0.4cm] (dV) at (5.15,-0.92) {visual check};
  \draw[fl] (5.45,-1.12) -- (5.45,-1.27);
  \draw[gframe] (6.0,-1.0) rectangle (8.3,-2.55);
  \node[hdr, anchor=south] at (7.15,-1.0) {verified graph};
  \node[sn=oPerson] (dQ) at (7.3,-1.3) {person};
  \node[sn=oBench] (dS) at (6.75,-2.25) {bench};
  \node[sn=oCup] (dM) at (7.85,-2.25) {cup};
  \draw[rel] (dQ) -- (dS);
  \draw[rel] (dQ) -- (dM);
  \node[slab, anchor=east] at (6.93,-1.75) {sitting on};
  \node[slab, anchor=west] at (7.64,-1.75) {holding};
  \draw[fl] (dB.east |- 0,-1.92) -- (5.98,-1.92);
  \draw[flfeed] (7.3,-2.57) -- (7.3,-2.92) -- (2.5,-2.92) -- (dL.south);
  \node[hdr, text=Qfour, anchor=south] at (4.6,-2.92) {hypothesize, ground, repeat};
\end{scope}
\end{tikzpicture}

%% file: figures/tikz/fig_textsg.tikz
\begin{tikzpicture}[font=\sffamily\scriptsize,
  word/.style={font=\sffamily\scriptsize, inner xsep=1.2pt, inner ysep=1pt, anchor=base west},
  dep/.style={-{Latex[length=1mm]}, draw=Qfour, line width=0.45pt},
  deplab/.style={font=\sffamily\tiny, text=Qfour, inner sep=0.6pt, fill=white},
  hdr/.style={font=\sffamily\tiny, text=MutedText, inner sep=1pt},
  sn/.style={gnode=#1, font=\sffamily\bfseries\tiny, inner xsep=2pt, inner ysep=1.2pt, minimum height=8pt},
  snfree/.style={rounded corners=2pt, fill=white, draw=Amber, densely dashed, line width=0.6pt, text=Amber!85!black, font=\sffamily\bfseries\tiny, inner xsep=2pt, inner ysep=1.2pt, minimum height=8pt},
  elabs/.style={font=\sffamily\tiny, text=black!80, fill=white, inner sep=0.8pt},
  corr/.style={draw=black!50, densely dashed, line width=0.5pt},
  amr/.style={concept, font=\sffamily\tiny},
  attr/.style={concept, font=\sffamily\tiny},
]
\def\aS{0.6667}
\def\pw{8.2}
\node[mpanel, minimum width=\pw cm, minimum height=3.05cm, anchor=north west] (Pa) at (0,0) {};
\node[mpanel, minimum width=\pw cm, minimum height=3.05cm, anchor=north west] (Pb) at (8.4,0) {};
\node[mpanel, minimum width=\pw cm, minimum height=4.75cm, anchor=north west] (Pc) at (0,-3.2) {};
\node[mpanel, minimum width=\pw cm, minimum height=4.75cm, anchor=north west] (Pd) at (8.4,-3.2) {};
\mtitle{Pa}{(a) Rule-based parsing}{Schuster et al., SPICE}
\begin{scope}[shift={(0,0)}]
  \node[word] (w1) at (0.75,-1.75) {A};
  \foreach \t [count=\i from 2, evaluate=\i as \j using int(\i-1)] in {man,sits,on,the,blue,bench,and,holds,a,red,cup.}{
    \node[word] (w\i) at ($(w\j.base east)+(0.06,0)$) {\t};}
  \def\arc#1#2#3#4#5#6{\draw[dep] ($(#1.north)+(#3,0)$) .. controls +(0,#5) and +(0,#5) .. node[deplab, pos=0.5] {#6} ($(#2.north)+(#4,0)$);}
  \arc{w3}{w2}{-0.1}{0}{0.38}{nsubj}
  \arc{w3}{w7}{0.0}{0.07}{0.62}{obl}
  \arc{w7}{w6}{-0.08}{0}{0.32}{amod}
  \arc{w3}{w9}{0.1}{-0.07}{1.0}{conj}
  \arc{w9}{w12}{0.07}{0.08}{0.62}{obj}
  \arc{w12}{w11}{-0.08}{0}{0.32}{amod}
  \draw[fl] (4.0,-1.98) -- (4.0,-2.28);
  \node[hdr, anchor=west] at (4.1,-2.13) {rules};
  \node[sn=oPerson] (aM) at (4.0,-2.47) {man};
  \node[sn=oBench] (aS) at (1.6,-2.47) {bench};
  \node[sn=oCup] (aG) at (6.4,-2.47) {cup};
  \draw[rel] (aM) -- node[elabs, above=1pt] {sits on} (aS);
  \draw[rel] (aM) -- node[elabs, above=1pt] {holds} (aG);
  \node[attr, anchor=west] (aB) at ($(aS.east)+(0.12,-0.3)$) {blue};
  \draw[draw=black!45, line width=0.4pt] (aS.south east) -- (aB.west);
  \node[attr, anchor=west] (aR) at ($(aG.east)+(0.12,-0.3)$) {red};
  \draw[draw=black!45, line width=0.4pt] (aG.south east) -- (aR.west);
\end{scope}
\mtitle{Pb}{(b) Learned parsers and AMR}{Wang et al., Choi et al.}
\begin{scope}[shift={(8.4,-0.15)}]
  \node[mdata, align=center, font=\sffamily\tiny\itshape] (bX) at (0.95,-1.5) {A man sits on\\ the blue bench and\\ holds a red cup.};
  \node[mlearn] (bP) at (2.75,-1.05) {learned\\ parser};
  \node[mfm] (bA) at (2.75,-1.95) {AMR parser\\ {\tiny pretrained LM}};
  \draw[fl] (bX.east) -- (bP.west);
  \draw[fl] (bX.east) -- (bA.west);
  \node[amr, draw=black!35, densely dotted, text=black!45] (rAnd) at (3.95,-1.95) {and};
  \node[amr] (rSit) at (4.58,-1.7) {sit-01};
  \node[amr] (rHold) at (4.58,-2.2) {hold-01};
  \node[amr] (rSofa) at (5.3,-1.52) {bench};
  \node[amr] (rMan) at (5.3,-1.95) {man};
  \node[amr] (rMug) at (5.3,-2.38) {cup};
  \node[hdr, anchor=south] at (4.6,-1.42) {AMR graph};
  \foreach \a/\b in {rAnd/rSit,rAnd/rHold}{\draw[ge, draw=black!35, densely dotted] (\a) -- (\b);}
  \foreach \a/\b in {rSit/rSofa,rSit/rMan,rHold/rMan,rHold/rMug}{\draw[ge, draw=black!50] (\a) -- (\b);}
  \draw[fl] (bA.east) -- (rAnd.west);
  \node[mdata, align=left, font=\sffamily\tiny, minimum height=1.3cm] (bG) at (7.2,-1.5) {textual scene graph\\[1pt] $\langle$man, sits on, bench$\rangle$\\ $\langle$man, holds, cup$\rangle$};
  \draw[fl] (bP.east) -- (bP.east -| bG.west);
  \draw[fl] (5.55,-1.95) -- node[hdr, above, pos=0.42] {convert} (5.55,-1.95 -| bG.west);
\end{scope}
\mtitle{Pc}{(c) Discourse-level parsing}{DiscoSG}
\begin{scope}[shift={(0,-3.2)}]
  \node[word] (x1) at (0.75,-1.8) {A};
  \foreach \t [count=\i from 2, evaluate=\i as \j using int(\i-1)] in {man,sits,on,the,blue,bench.,He,holds,a,red,cup.}{
    \node[word] (x\i) at ($(x\j.base east)+(0.06,0)$) {\t};}
  \draw[dep, densely dashed] ($(x8.north)+(0,0)$) .. controls +(0,0.55) and +(0,0.55) .. node[deplab, pos=0.5] {coreference} ($(x2.north)+(0,0)$);
  \draw[fl] (2.05,-2.03) -- node[hdr, left, align=right] {each sentence parsed,\\ graphs merged} (2.05,-2.7);
  \draw[fl] (6.15,-2.03) -- node[hdr, right, align=left] {whole description\\ parsed at once} (6.15,-2.7);
  \node[sn=oPerson] (cM) at (0.85,-3.15) {man};
  \node[sn=oBench] (cS) at (3.1,-3.15) {bench};
  \node[snfree] (cH) at (0.85,-3.85) {he};
  \node[sn=oCup] (cG) at (3.1,-3.85) {cup};
  \draw[rel] (cM) -- node[elabs, above=1pt] {sits on} (cS);
  \draw[rel] (cH) -- node[elabs, above=1pt] {holds} (cG);
  \node[hdr, text=Amber, anchor=north] at (1.95,-4.13) {one man, two nodes};
  \node[sn=oPerson] (cM2) at (5.05,-3.5) {man};
  \node[sn=oBench] (cS2) at (7.3,-3.15) {bench};
  \node[sn=oCup] (cG2) at (7.3,-3.85) {cup};
  \draw[rel] (cM2) -- node[elabs, above=1pt, pos=0.45] {sits on} (cS2);
  \draw[rel] (cM2) -- node[elabs, below=1pt, pos=0.45] {holds} (cG2);
  \draw[draw=black!15, line width=0.4pt] (4.1,-2.75) -- (4.1,-4.35);
\end{scope}
\mtitle{Pd}{(d) Aligning textual and image scene graphs}{Ye and Kovashka, Zhong et al., Lou et al., USG}
\begin{scope}[shift={(8.4,-3.2)}]
  \node[hdr, anchor=south] at (2.0,-0.92) {caption};
  \node[mdata, align=left, text width=3.35cm, font=\sffamily\scriptsize\itshape] (cX) at (2.0,-1.45) {A man sits on the blue bench and holds a red cup while waiting for a friend.};
  \scenepanel{cI}{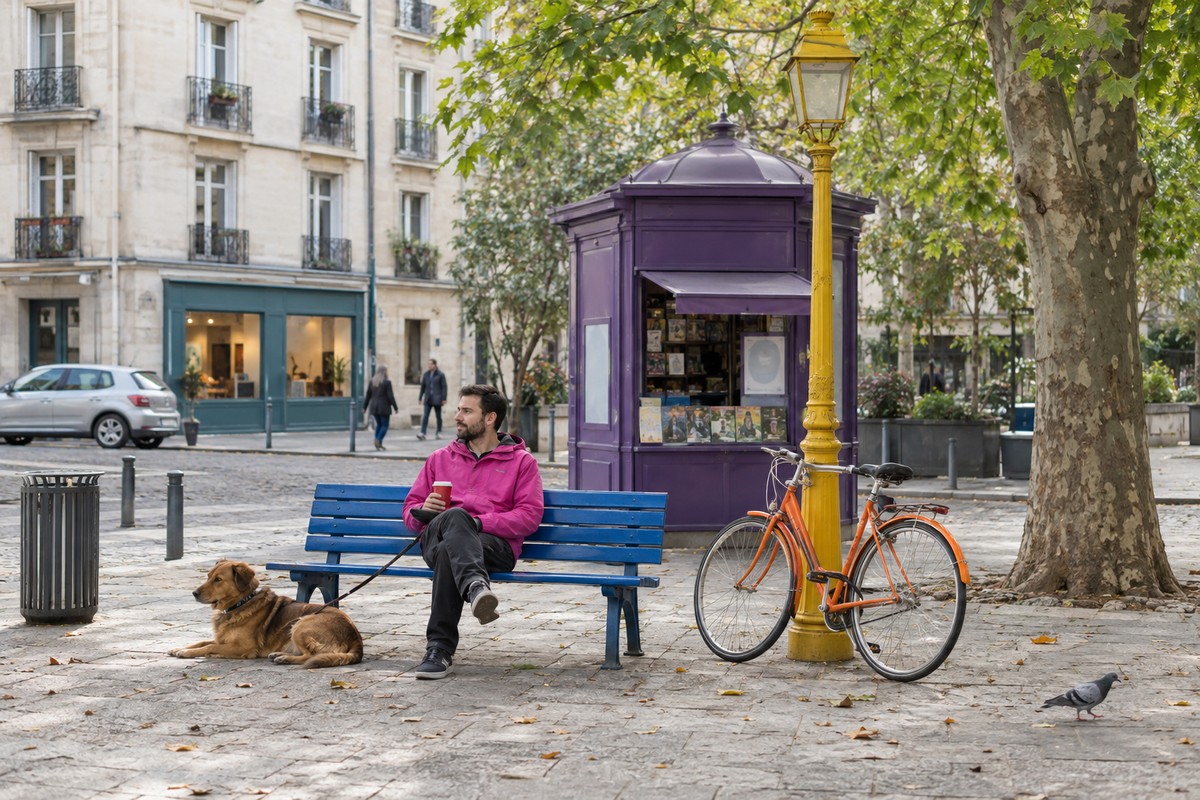}{2.3}{5.35,-2.3}
  \begin{sceneframe}{cI}{2.3}{\aS}
    \input{\figdir/scenes/streetA_coords}
    \objboxonly{st}{bench}{oBench}\objboxonly{st}{man}{oPerson}\objboxonly{st}{dog}{oDog}\objboxonly{st}{cup}{oCup}
  \end{sceneframe}
  \draw[fl] (1.55,-2.0) -- node[hdr, right] {parse} (1.55,-2.72);
  \draw[fl] (6.5,-2.33) -- node[hdr, right] {generate} (6.5,-2.72);
  \node[hdr, font=\sffamily\tiny\bfseries, anchor=north] at (1.55,-2.74) {textual scene graph};
  \node[hdr, font=\sffamily\tiny\bfseries, anchor=north] at (6.5,-2.74) {image scene graph};
  \node[sn=oPerson] (tM) at (0.55,-3.7) {man};
  \node[sn=oBench] (tS) at (2.55,-3.2) {bench};
  \node[sn=oCup] (tG) at (2.55,-3.7) {cup};
  \node[snfree] (tF) at (2.55,-4.2) {friend};
  \draw[rel] (tM) -- node[elabs, pos=0.45] {sits on} (tS);
  \draw[rel] (tM) -- node[elabs, pos=0.45] {holds} (tG);
  \draw[rel, draw=Amber] (tM) -- node[elabs, pos=0.45, text=Amber] {waits for} (tF);
  \node[sn=oPerson] (vP) at (7.55,-3.7) {person};
  \node[sn=oBench] (vS) at (5.55,-3.2) {bench};
  \node[sn=oCup] (vG) at (5.55,-3.7) {cup};
  \node[sn=oDog] (vL) at (5.55,-4.2) {dog};
  \draw[rel] (vP) -- node[elabs, pos=0.55] {sitting on} (vS);
  \draw[rel] (vP) -- node[elabs, pos=0.55] {holding} (vG);
  \draw[rel, draw=Amber] (vL) -- node[elabs, pos=0.55, text=Amber] {next to} (vP);
  \draw[corr] (tS) -- (vS);
  \draw[corr] (tG) -- (vG);
  \draw[corr] (tM.south) -- ++(0,-0.72) -| (vP.south);
  \node[hdr, text=Amber, anchor=west] at ($(tF.east)+(0.06,0)$) {text only};
  \node[hdr, text=Amber, anchor=east] at ($(vL.west)+(-0.06,0)$) {image only};
\end{scope}
\end{tikzpicture}

%% file: src/04_environments.tex
\section{From Observations to Environments}\label{sec:ch4}

The SG of one image cannot tell whether the mug in this photograph is the mug in another photograph, so two observation-centric SGs of one room may count two mugs where the room holds one. This section reviews SGs that give each entity of an environment one node across all observations and state relations in a frame that does not change with the camera. Foundation models now supply the vocabulary of these SGs and, in some pipelines, their relations, but the correspondence between observations still comes from a reconstruction or from 3D overlap and feature similarity, and few methods test it directly.

\subsection{Environment-Centric Scene Graphs}\label{sec:ch4-env}

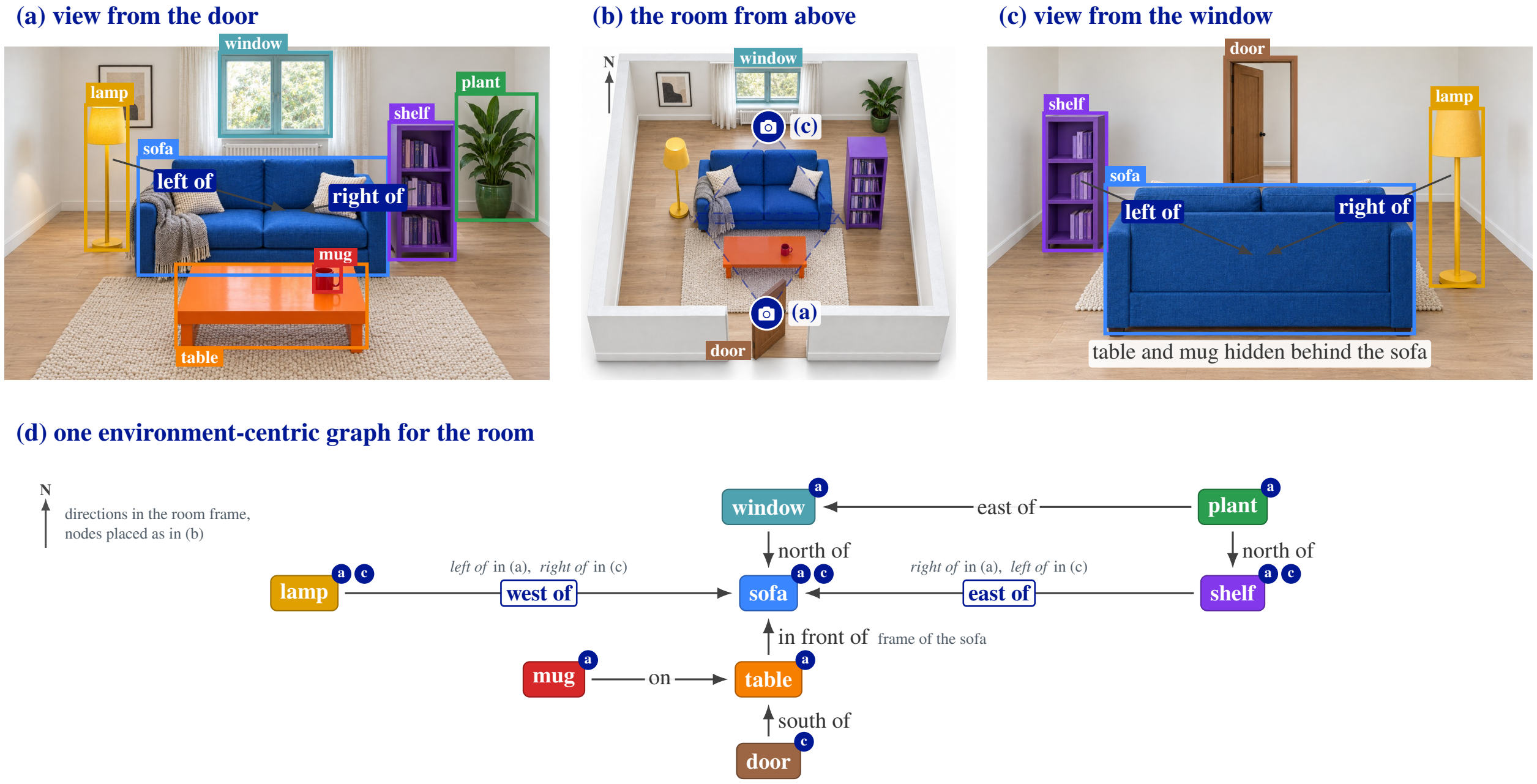
\begin{figure*}[!tp]
  \centering
  \resizebox{\textwidth}{!}{\input{figures/tikz/fig_viewpoints.tikz}}
  \caption{One living room observed from two positions. (a) View from the door; (b) the room from above, with the cameras of (a) and (c) and their fields of view; (c) view from the window; (d) one environment-centric scene graph for the room, with nodes placed as in (b). Boxes and graph nodes mark objects in their fixed colors. The highlighted predicates swap between (a) and (c), and the framed predicates in (d) state the same relations in the room frame, with the predicate of each view in gray above them. A letter at a node of (d) names a view that shows the object. N, north.}
  \label{fig:viewpoints}
\end{figure*}

An environment-centric SG requires that one entity be the same node in every observation that shows it and that each relation hold in a frame that does not change with the camera. Many predicates of image datasets such as Visual Genome~\cite{krishna2017visualgenome}, among them \emph{left of}, \emph{right of}, \emph{in front of}, and \emph{behind}, are defined relative to the camera, so they flip when the camera moves to the other side of the objects. \Cref{fig:viewpoints} shows two photographs of one living room, taken from the door and from the window. Each SG describes its view correctly, yet the two disagree on the side relations. Neither records whether its \emph{sofa} node denotes the same object as the other or in which frame its side relations hold, so the two SGs cannot be merged. In the SG of the room in \Cref{fig:viewpoints}(d), the nodes are objects identified across the views, and the relations hold in the frame of the room or of an object.

A directional predicate is defined only once a reference frame is chosen, and the camera is one of several candidates. SpatialSense gives the example of a chair that appears to a person's left in the image but is behind the person in the person's own frame~\cite{yang2019spatialsense}. Sun et~al.\ show that a 3D input does not remove this choice~\cite{sun2026oar}. They separate observer-dependent directional predicates from approximately observer-independent contact and support predicates, and in their experiments, models that assume one scene-aligned frame lost accuracy on the directional predicates when 3DSSG~\cite{wald2020threedssg} scenes were reoriented. VIZOR instead states directional relations relative to the front of each object, which makes them independent of the reference view~\cite{madhavaram2026vizor}.

\begin{figure*}[!tp]
  \centering
  \resizebox{\textwidth}{!}{\input{figures/tikz/fig_recon.tikz}}
  \caption{Scene graphs over a reconstructed 3D scene. (a) Geometry-first prediction from point-cloud segments; (b) distillation from 2D models; (c) a hierarchy of places, rooms, and a building. In (c), gray dots are places, and dashed lines link room nodes to their rooms. Blue boxes are trained modules, and amber boxes are pretrained models. RGB-D, color and depth.}
  \label{fig:recon}
\end{figure*}
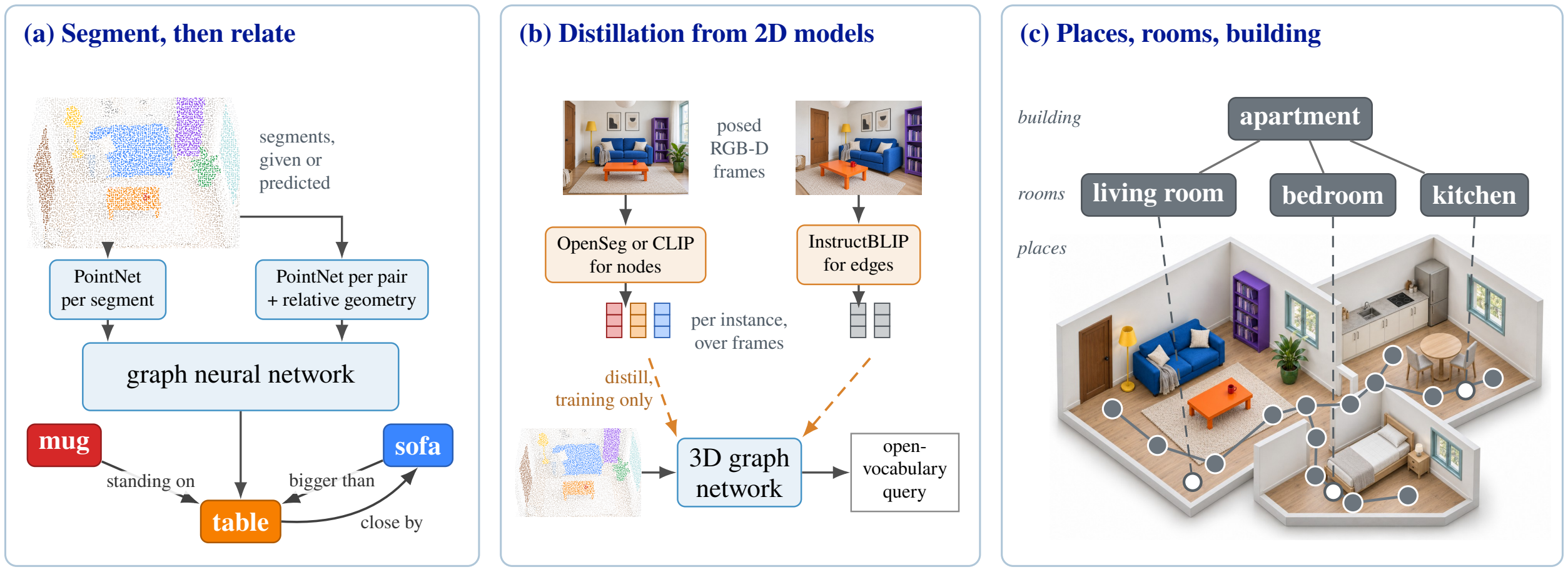

Task-specific methods first built environment-centric SGs over reconstructions, because a reconstruction has already fused many frames into one frame, and each of its segments is an object that many frames observe. Armeni et~al.\ introduced the 3D SG in 2019 with layers for the building, its rooms, their objects, and the cameras~\cite{armeni2019threedsg}. They built it semi-automatically by running 2D detectors on registered panoramas, enforcing consistency across views, and attaching the detections to the mesh, from which they computed relations such as occlusion and relative volume. The 3DSSG dataset of Wald et~al.\ made SG prediction a learning problem in 2020 by annotating semantic SGs over the indoor reconstructions of 3RScan~\cite{wald2019rio,wald2020threedssg}. Their network, SGPN, embeds each segment and each pair of segments with a point-set encoder, and a graph neural network passes messages over the candidate edges and classifies nodes and predicates (\Cref{fig:recon}(a)). Later methods give edges their own features~\cite{zhang2021edgegcn} or pretrain the network without relation labels by reconstructing the scene from a graph bottleneck~\cite{koch2024sgrec3d}. In the same year as 3DSSG, SceneCAD passed messages over a graph of the objects and the layout elements of a scan to align CAD models with it~\cite{avetisyan2020scenecad}.

Robotic systems build such SGs while they operate, and their correspondence comes from their own simultaneous localization and mapping (SLAM) or from fusing the predictions of single frames. Kimera reconstructs a metric-semantic mesh from visual-inertial data~\cite{rosinol2020kimera,rosinol2021kimera}, and its 3D dynamic SG organizes the result into layers for the mesh, objects and agents, places and structures, rooms, and the building~\cite{rosinol2020dsg}. Hydra builds this hierarchy in real time, extracts places from the free space of the reconstruction, groups them into rooms (\Cref{fig:recon}(c)), and corrects all layers after loop closures~\cite{hughes2022hydra}. SceneGraphFusion segments a posed RGB-D sequence online and predicts objects and relations with a graph network whose features are fused over time~\cite{wu2021scenegraphfusion}, and Wu et~al.\ predict such SGs from RGB sequences alone~\cite{wu2023incremental}. FROSS builds no dense reconstruction~\cite{hou2025fross}. It lifts the 2D SG of each frame into 3D, represents each object by one 3D Gaussian, merges Gaussians of the same class by their statistical distance, and keeps for each pair the relation that most views predict. NoPA replaces the single Gaussian with a set of particles to reduce wrong merges~\cite{yeo2026nopa}, and PUF turns the association of nodes into a likelihood over semantic and spatial factors~\cite{yang2026puf}.

Two SGs of one environment that were built separately can be aligned only if a method decides which of their nodes are the same object, which makes alignment the most direct test of node identity. SGAligner matches nodes across partially overlapping or changed scans of 3RScan and estimates the transformation between them~\cite{sarkar2023sgaligner}. Wald et~al.\ retrieve the reference scan of a changed rescan by the similarity of their SGs~\cite{wald2020threedssg}, and MA3DSG merges the partial SGs of several agents without training by matching triplets outward from anchor nodes of the same label~\cite{kim2026ma3dsg}.

These methods use small closed vocabularies and sparse relation labels, and their correspondence holds only within one reconstruction or one run. Evaluation on 3DSSG uses 160 object classes and 26 predicates~\cite{wald2020threedssg}, online methods often reduce them to 20 object classes and 7 or 8 predicates~\cite{wu2023incremental,hou2025fross}, and each object carries only a few annotated relations from a long-tailed distribution. Two scans of one room yield unrelated predictions unless a separate step aligns them. A relation lifted from frames exists only for a pair that appears together in some frame, and PUF completes the other pairs from a prior conditioned on their classes~\cite{yang2026puf}. Each dataset sets its own frame for directional predicates.

\subsection{Object-Level Scene Graphs}\label{sec:ch4-object}

Foundation models enter object-level 3D SGs along two routes, which differ in the spatial information that a system has when construction begins. One route starts from a fused point cloud, mesh, or Gaussian reconstruction, which supplies the correspondence, and takes the semantics from foundation models. The other receives separate observations, usually posed RGB-D frames, and decides itself which of its detections show the same object.

\subsubsection{Scene Graphs on 3D Reconstructions}\label{sec:s4-2-1}

Methods that build SGs on a reconstruction keep the frame and the correspondence that the reconstruction supplies and take their semantics from 2D models, which are trained on far more labeled data than any 3D dataset holds. VL-SAT guides a point-cloud graph network with a multimodal oracle during training only~\cite{wang2023vlsat}, Lang3DSG aligns 3D graph features with CLIP~\cite{radford2021clip} text embeddings of triplets~\cite{koch2024lang3dsg}, and 3D-VLAP pseudo-labels objects and relations by projecting point clouds into registered images~\cite{wang2024vlap}. Open3DSG needs no 3D relation labels, because it distills node and edge features from 2D vision-language models into a 3D graph network~\cite{koch2024open3dsg} (\Cref{fig:recon}(b)). At inference it queries object classes from an open vocabulary and lets an LLM name each relation from its edge embedding.

Foundation models can also label the objects of a reconstruction without distillation, and a language model can write the whole SG. GaussianGraph attaches the attributes and relations that 2D foundation models extract to objects clustered from a 3D Gaussian splatting reconstruction~\cite{kerbl2023gaussian} and filters implausible relations by their spatial consistency in 3D~\cite{gaussiangraph2025}. GraphWrit3R fine-tunes a small language model, initialized from a 3D LLM, to write the complete SG of a reconstructed scene as a structured script~\cite{milivojevic2026graphwrit3r}. Yeo et~al.\ start from multi-view RGB images and build a pseudo point cloud by SLAM over depth that a foundation model predicts~\cite{yeo2025statistical}. They predict the SG on this point cloud and rescore uncertain predictions with co-occurrence statistics of the training set.

\subsubsection{Scene Graphs by Association across Views}\label{sec:s4-2-2}

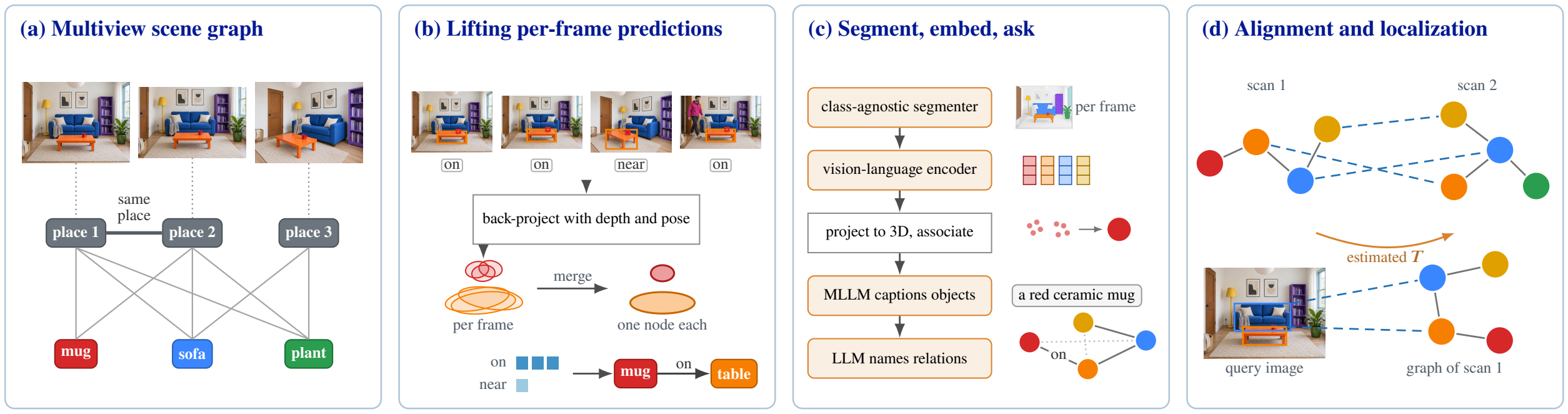
\begin{figure*}[!tp]
  \centering
  \resizebox{\textwidth}{!}{\input{figures/tikz/fig_multiobs.tikz}}
  \caption{Scene graphs from multiple observations. (a) Multiview scene graph over unposed images; (b) lifting of per-frame predictions; (c) a foundation-model pipeline; (d) alignment of two graphs by an estimated rigid transform $T$, and coarse localization of an image. Squares in (b) count the frames that support each relation, dotted pairs in (c) are never queried, dashed lines in (d) are node matches, and amber boxes are pretrained models. LLM, large language model; MLLM, multimodal LLM.}
  \label{fig:multiobs}
\end{figure*}

Methods that start without a reconstruction must decide for each new detection whether it belongs to an existing node or to a new object. ConceptGraphs set the template for such pipelines with foundation models~\cite{gu2024conceptgraphs} (\Cref{fig:multiobs}(c)). A class-agnostic segmenter proposes masks in each posed RGB-D frame, the masks are embedded with vision-language features and associated across frames into object nodes by 3D overlap and feature similarity, and an MLLM captions each object. An LLM then names the relation for the object pairs on a minimum spanning tree of spatially overlapping objects, given their captions and 3D positions. The pipeline thus separates recognizing a mug, which the vision-language features do, from deciding that it is the mug seen before, which the association rule does, and from stating what the mug rests on, which the LLM does from the captions and positions of the two objects.

The association rule decides whether two observations of one object become one node or two, and most pipelines with foundation models merge by 3D overlap and feature similarity. HOV-SG merges by overlap alone but merges densely connected groups in a graph of overlap ratios, so that one new segment can join several existing ones, for example when it fills the gap between them~\cite{werby2024hovsg}. TrackGraph tracks segments in the image by mask overlap and feature similarity and associates them on revisits by shared mesh vertices~\cite{hellesylt2026trackgraph}. It computes masks and vision-language features only at sparse keyframes, so that it runs online on a robot. DeWorldSG represents each object as a 3D Gaussian distribution, aggregates the relational evidence for each pair across frames, and adds priors from a video world model when this evidence is uncertain~\cite{kim2026deworldsg,assran2025vjepa2} (\Cref{fig:multiobs}(b)). MSG takes unposed images and has one node per image, which stands for a place, and one node per object~\cite{zhang2024msg} (\Cref{fig:multiobs}(a)). Its edges record only which images and objects match, and its metric, the intersection over union between the predicted and the annotated adjacency matrix, measures directly whether the method identifies objects across views.

Querying a model for relations avoids the closed vocabulary and the sparse labels of trained relation classifiers but introduces problems of cost and evidence. A query for each candidate edge scales with the number of object pairs. ConceptGraphs therefore restricts its queries to a spanning tree, and KeySG stores no edges between objects and lets a language model infer relations from retrieved descriptions and keyframes when a question arrives~\cite{werby2026keysg}. A foundation model also returns relations that are plausible given its input whether or not an observation supports them. The problem is sharper for the functional relations that OpenFunGraph adds, from an operable part to the object it affects, because almost no training data exist for them~\cite{zhang2025openfungraph}. OP3DSG fuses object parts across views and initializes part-level and functional relations from geometry before a foundation model refines them~\cite{kim2026op3dsg}.

A new image or the SG of another robot must likewise be matched to the nodes of an existing SG, and features from foundation models now serve as the evidence for the match. MR-COGraphs compresses the open-vocabulary feature of each node for limited communication between robots and merges their local SGs by matching nodes with similar features and choosing the translation that merges the most nodes~\cite{gu2025mrcographs}. SceneGraphLoc compares the patch features of a query image with learned embeddings of object nodes to find the scene that the image shows~\cite{miao2024scenegraphloc} (\Cref{fig:multiobs}(d)).

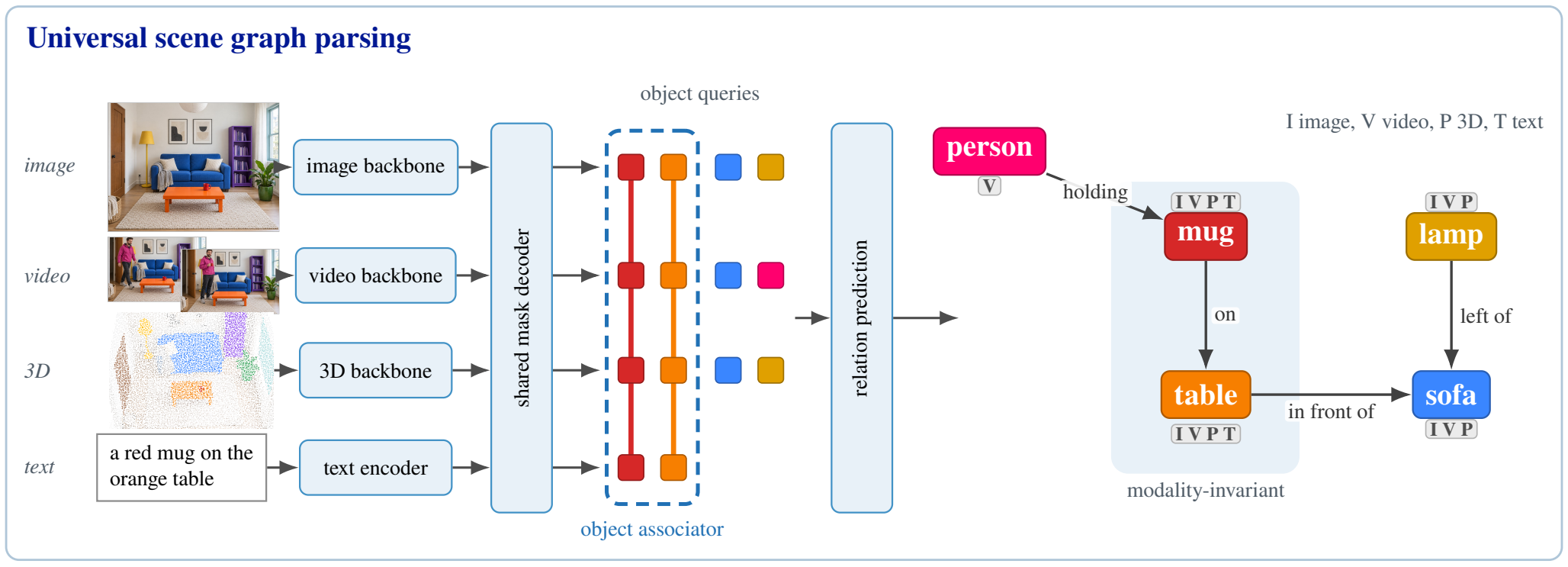
\begin{figure*}[!tp]
  \centering
  \resizebox{0.82\textwidth}{!}{\input{figures/tikz/fig_usg.tikz}}
  \caption{Universal scene graph parsing with USG-Par. Squares are object queries in the colors of their objects, a vertical line joins the queries that the associator assigns to one object, and the badges at a node list the inputs in which its object appears.}
  \label{fig:usg}
\end{figure*}

When images, videos, point clouds, and texts describe one scene, association must also cross modalities, so that one node merges the image region, video tube, point-cloud segment, and noun phrase that denote one object. A universal SG (USG) represents a scene from any combination of these inputs, merges the objects that several inputs show into one node, and keeps the masks of every modality~\cite{wu2025universal}. Its parser, USG-Par, encodes each modality with a pretrained encoder and extracts object queries for each modality (\Cref{fig:usg}). An object associator projects the queries of one modality into the feature space of another, decides by their similarity which objects are the same entity, and is trained on annotated associations. The paper reports the accuracy of this association with an ablation of the associator, and this accuracy tests directly whether each merged node denotes one object.

\subsection{Hierarchical Scene-Level Graphs}\label{sec:ch4-hier}

Object nodes answer which object is the coffee machine, but a query for the coffee machine in the lounge on the second floor also needs the room of each object and the floor of each room. Hierarchical SGs therefore add nodes for rooms, floors, and buildings, with edges that state which region contains which. The task-specific hierarchies derive rooms from geometry, from the room segmentation of a mesh~\cite{armeni2019threedsg} or from the places of the free space~\cite{rosinol2020dsg,hughes2022hydra}, and Hydra detects rooms but cannot label one as a kitchen or a bedroom~\cite{hughes2022hydra}. With foundation models, the regions still come from geometry, and their names come from vision-language features.

Hierarchical SGs built with foundation models segment regions by geometry and describe each region with vision-language features, in most systems by comparing CLIP~\cite{radford2021clip} features of its views with the text features of a list of room categories. HOV-SG builds floors, rooms, and objects offline from a posed RGB-D sequence~\cite{werby2024hovsg}. It separates floors at the peaks of a height histogram of the point cloud, segments rooms with the watershed algorithm on a bird's-eye map of walls, and names each room by a vote among its representative views. Point2Graph works from a point cloud alone, detects rooms with a learned region detector, names them by the same kind of vote over rendered snapshots, and labels objects with a 3D foundation model~\cite{xu2024point2graph}. KeySG takes floors and rooms as HOV-SG does, stores keyframes and their descriptions by a VLM at the room nodes, and keeps the functional elements of each object as its sub-nodes~\cite{werby2026keysg}. Terra extends hierarchical SGs outdoors, builds places separately for each type of terrain, and clusters them into regions at several scales, which it represents by the mean CLIP embedding of their children and leaves unnamed~\cite{samuelson2025terra}. Edges between layers state only containment, and HOV-SG and KeySG store no relations between objects.

\begin{table*}[!tp]
\centering
\caption{Representative methods for environment-centric scene graphs, grouped into task-specific methods, methods on reconstructions, methods that associate observations, and hierarchical methods; icons repeat the input modality. \emph{Identity from} names what establishes that two observations show the same entity, \emph{Vocabulary} a \vclosed{} or \vopen{} label set (with the numbers of object classes and predicates), \emph{Relations from} how relations between objects are obtained (none, no relations between objects), and \emph{Grounding} the form of a node in the input. \emph{Consistency test} records whether the paper evaluates agreement across views, scans, or modalities (\cmark), only enforces it during construction (\pmark), or does neither (\xmark). GNN, graph neural network; LLM, large language model; RGB-D, color and depth; SGG, scene graph generation; SLAM, simultaneous localization and mapping.}
\label{tab:ch4-compare}
\renewcommand{\arraystretch}{1.0}
\footnotesize
\setlength{\tabcolsep}{3.5pt}
\sgzebra
\begin{tabularx}{\textwidth}{P{2.4cm} P{2.5cm} P{2.1cm} P{1.45cm} P{2.3cm} L C{1.5cm}}
\toprule
\rowcolor{HeaderBlue}
\colhead{Method} & \colhead{Input} & \colhead{Identity from} & \colhead{Vocabulary} & \colhead{Relations from} & \colhead{Grounding} & \colhead{Consistency test} \\
\midrule
3D Scene Graph \work{armeni2019threedsg} & \mthreed~mesh, panoramas & reconstruction & \vclosed & computed from the mesh & mesh & \pmark \\
3DSSG / SGPN \work{wald2020threedssg} & \mthreed~3RScan point cloud & reconstruction & \vclosed{} 160/26 & GNN & point-cloud segment & \cmark \\
Hydra \work{hughes2022hydra} & \mthreed~own SLAM, online & reconstruction & \vclosed & inclusion, adjacency & places, rooms & \pmark \\
SceneGraphFusion \work{wu2021scenegraphfusion} & \mrgbd~posed RGB-D, online & reconstruction & \vclosed & GNN & segment & \pmark \\
Wu et~al.\ \work{wu2023incremental} & \mimage~RGB sequence, online & map-point labels & \vclosed{} 20/8 & GNN & sparse map points & \cmark \\
FROSS \work{hou2025fross} & \mrgbd~posed RGB-D, online & Gaussian distance & \vclosed{} 20/7 & 2D SGG, majority vote & 3D Gaussian & \pmark \\
SGAligner \work{sarkar2023sgaligner} & \mthreed~graph pairs & node matching & \vclosed & given & point-cloud segment & \cmark \\
\subsep
Open3DSG \work{koch2024open3dsg} & \mthreed~point cloud, RGB-D & reconstruction & \vopen & LLM on edge embedding & point-cloud segment & \xmark \\
GaussianGraph \work{gaussiangraph2025} & \mthreed~3D Gaussians & reconstruction & \vopen & 2D models, 3D filter & Gaussian clusters & \pmark \\
Yeo et~al.\ \work{yeo2025statistical} & \mimage~multi-view RGB & SLAM on predicted depth & \vclosed{} 20/8 & GNN, co-occurrence & pseudo point cloud & \xmark \\
\subsep
ConceptGraphs \work{gu2024conceptgraphs} & \mrgbd~posed RGB-D & 3D overlap, features & \vopen & LLM, spanning tree & object point cloud & \pmark \\
TrackGraph \work{hellesylt2026trackgraph} & \mrgbd~RGB-D, odometry, online & masks, features, vertices & \vopen & none & mesh segment & \pmark \\
DeWorldSG \work{kim2026deworldsg} & \mrgbd~posed RGB-D & Gaussian distance, class & \vclosed & 2D SGG, world-model prior & 3D Gaussian & \pmark \\
MSG \work{zhang2024msg} & \mimage~unposed images & embedding similarity & no labels & none & none (topological) & \cmark \\
OP3DSG \work{kim2026op3dsg} & \mrgbd~RGB-D frames & part fusion & \vopen{} parts & geometry, then a foundation model & object and part segments & \pmark \\
MR-COGraphs \work{gu2025mrcographs} & \mrgbd~RGB-D, several robots & feature similarity & \vopen & none & object point cloud & \pmark \\
USG-Par \work{wu2025universal} & \mimage\,\mvideo\,\mthreed\,\mtext~four modalities & learned associator & \vclosed{} per dataset & trained head & mask, tube, segment, span & \cmark \\
\subsep
HOV-SG \work{werby2024hovsg} & \mrgbd~posed RGB-D, offline & 3D overlap & \vopen & containment only & segment; Voronoi graph & \pmark \\
KeySG \work{werby2026keysg} & \mrgbd~posed RGB-D, offline & 3D overlap & \vopen & at query time & point cloud, keyframes & \pmark \\
Clio \work{maggio2024clio} & \mrgbd~RGB-D stream, online & Hydra, task clusters & \vopen{} by task & none & segment clusters, places & \pmark \\
\bottomrule
\end{tabularx}
\end{table*}

The granularity of each layer is also a choice, which most systems leave to a segmentation threshold or a clustering cutoff~\cite{werby2024hovsg,samuelson2025terra} and Clio leaves to the task. Given a list of tasks in natural language, Clio runs online on places built as in Hydra and uses the information bottleneck to cluster open-set 3D segments into the objects that the tasks need and places into regions~\cite{maggio2024clio,hughes2022hydra}.

\subsection{Synthesis and Open Challenges}\label{sec:ch4-synthesis}

Foundation models changed where the vocabulary and the relations of environment-centric SGs come from, but not where the correspondence comes from (\Cref{tab:ch4-compare}). The task-specific methods use closed vocabularies, and most methods with foundation models draw open vocabularies from CLIP-like features or language models. Correspondence comes from a reconstruction, from SLAM, or from 3D overlap and feature similarity, and foundation models supply only the features compared, with the learned associator of USG-Par as the exception~\cite{wu2025universal}. Relations come from trained classifiers or from queries to an LLM or MLLM, and several systems that cover a floor or a building store no relations between objects at all~\cite{hughes2022hydra,werby2024hovsg,maggio2024clio,hellesylt2026trackgraph}. Most methods enforce consistency across observations during construction and do not report it. Among the construction methods, only Wu et~al.\ score association on its own~\cite{wu2023incremental}, and the other papers that test identity directly are those whose task is to match images, scans, or modalities~\cite{zhang2024msg,sarkar2023sgaligner,wu2025universal}, and \Cref{sec:ch8-consistency} describes a direct test of agreement across views. Every construction method in the table also assumes that objects stay in place while they are observed, as does Kimera, which models only the robot and people as moving~\cite{rosinol2020dsg}.

For spatial insufficiency, the evidence places navigation and manipulation in static environments at L2 (\Cref{sec:sufficiency}). Navigation needs places, traversability, room membership, and object locations. Hydra and Clio estimate these variables online from sensor data~\cite{hughes2022hydra,maggio2024clio}, and HOV-SG estimates them offline from a recorded sequence, as a task with a prior map allows~\cite{werby2024hovsg}. Other systems are compared in simulation with an image memory or with the frontiers of a metric map under one planner~\cite{huang2026msgnav,loo2024osg}, and no study that we found runs one planner on an SG with and without the association across views, for example with one node per view. Manipulation in a static environment needs one node per object and the object that supports it, which pipelines in the style of ConceptGraphs estimate from posed RGB-D frames~\cite{gu2024conceptgraphs}, and the experiment that would isolate the association is missing for this task as well.

\paragraph{Correspondence among similar instances.}
Deciding whether two detections in different views show the same object remains unsolved when several instances look alike. Construction without a reconstruction depends on a merge step that decides the identity of each object from the object's own geometry and appearance. One wrong merge either duplicates an object or fuses two objects into one node whose relations all inherit the error, and recent online methods aim mainly at reducing such merges~\cite{yeo2026nopa,yang2026puf}. Two identical mugs on either side of a table, for example, look alike and may overlap after a pose error, but their relations to the table and to the window keep them apart. A pipeline could use the relations of a node as evidence of its identity, as alignment across scans and agents already does~\cite{sarkar2023sgaligner,kim2026ma3dsg}, and could split a node again when the views that follow contradict the merge that created it.

\paragraph{Predicates with explicit reference frames.}
Directional predicates do not yet keep their meaning across viewpoints and datasets, and most SGs reviewed above do not record the reference frame in which such a predicate holds. Datasets fix one scene-aligned frame by convention or leave the frame implicit, so \emph{left of} changes meaning when a scene is reoriented~\cite{sun2026oar}, and SGs built under different conventions cannot be merged. Object frames~\cite{madhavaram2026vizor} and observer frames~\cite{sun2026oar} show that the frame can be modeled. An SG could store the frame with each directional edge, so that \emph{left of} relative to the camera, the room, or the front of the sofa become three distinct edges, and a planner converts each into the frame that its query needs.

\paragraph{Object relations at building scale.}
Keeping the relations between objects at the scale of a building remains an open problem. SGs that cover a floor or a building mostly hold no relations between objects, and the SGs that hold them mostly cover one room or one scan. The number of object pairs grows with the square of the number of objects, so large systems keep only containment~\cite{hughes2022hydra,werby2024hovsg} or infer relations only when a question arrives~\cite{werby2026keysg}. A planner that has to put a mug into a cabinet then cannot read which cabinet holds which mugs. Support and containment between nearby objects follow cheaply from contact and vertical order, as a part-level method already computes them within one room~\cite{kim2026op3dsg}. A building-scale SG could compute these relations from geometry for every pair of neighboring objects and query a model only where geometry cannot decide.

%% file: figures/tikz/fig_viewpoints.tikz
\begin{tikzpicture}[font=\scriptsize,
  flip/.style={rlab, text=white, fill=epiccolor, fill opacity=1, font=\sffamily\bfseries\scriptsize},
  cam/.style={circle, fill=epiccolor, draw=white, line width=0.6pt, inner sep=1.3pt, text=white, font=\tiny},
  camlab/.style={font=\sffamily\bfseries\scriptsize, text=epiccolor, inner sep=1pt, fill=white, fill opacity=0.9, text opacity=1, rounded corners=1pt},
  cone/.style={fill=epiccolor, fill opacity=0.13, draw=epiccolor, draw opacity=0.55, line width=0.5pt, densely dashed},
  shorten >=2pt, shorten <=2pt]
\def\aV{0.6117}\def\aR{0.8891}
\def\wV{6.0}\def\wR{4.129}
\scenepanel{A}{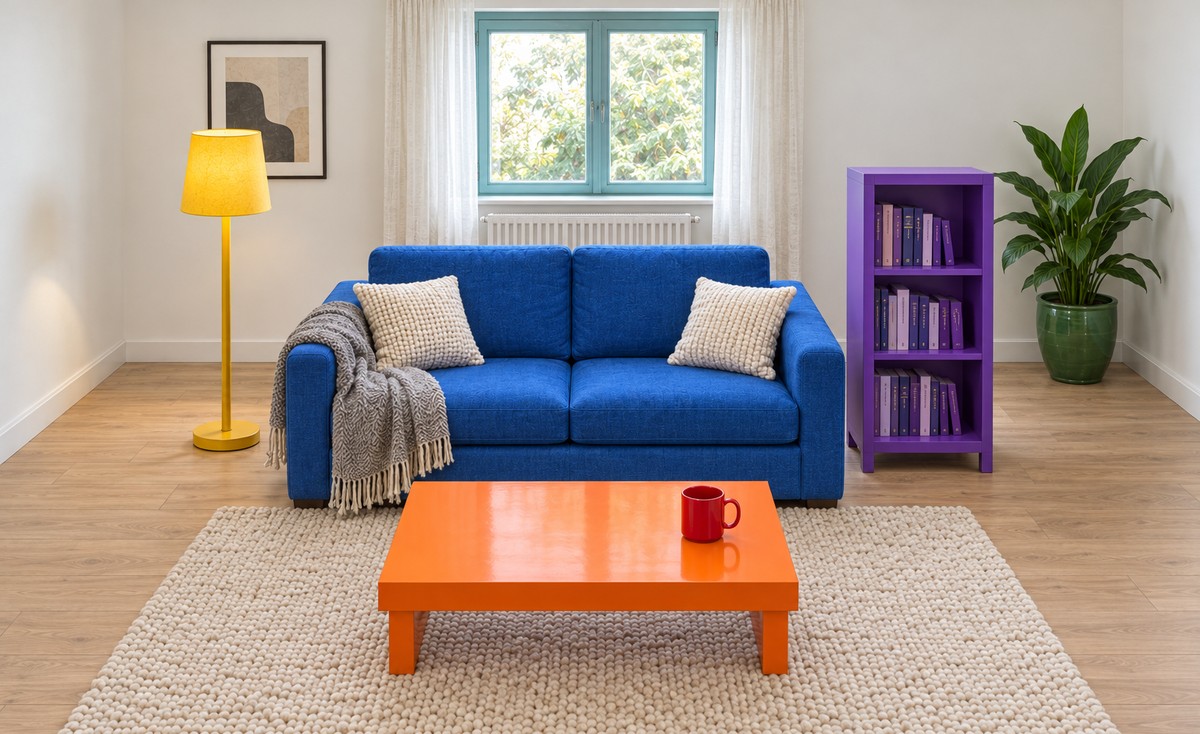}{\wV}{0,0}
\begin{sceneframe}{A}{\wV}{\aV}
  \input{\figdir/scenes/vDoor_coords}
  \objbox{vD}{window}{oWindow}{window}\objbox{vD}{lamp}{oLamp}{lamp}\objbox{vD}{sofa}{oSofa}{sofa}
  \objbox{vD}{shelf}{oShelf}{shelf}\objbox{vD}{plant}{oPlant}{plant}
  \objboxonly{vD}{table}{oTable}\node[objtag=oTable, anchor=north west] at (vD-table-sw) {table};
  \objbox{vD}{mug}{oMug}{mug}
  \draw[rel] (vD-lamp) -- node[flip, pos=0.42] {left of} (vD-sofa);
  \draw[rel] (vD-shelf) -- node[flip, pos=0.42] {right of} (vD-sofa);
\end{sceneframe}
\node[panelt, anchor=south west] at ($(A.north west)+(0,0.08)$) {(a) view from the door};
\scenepanel{R}{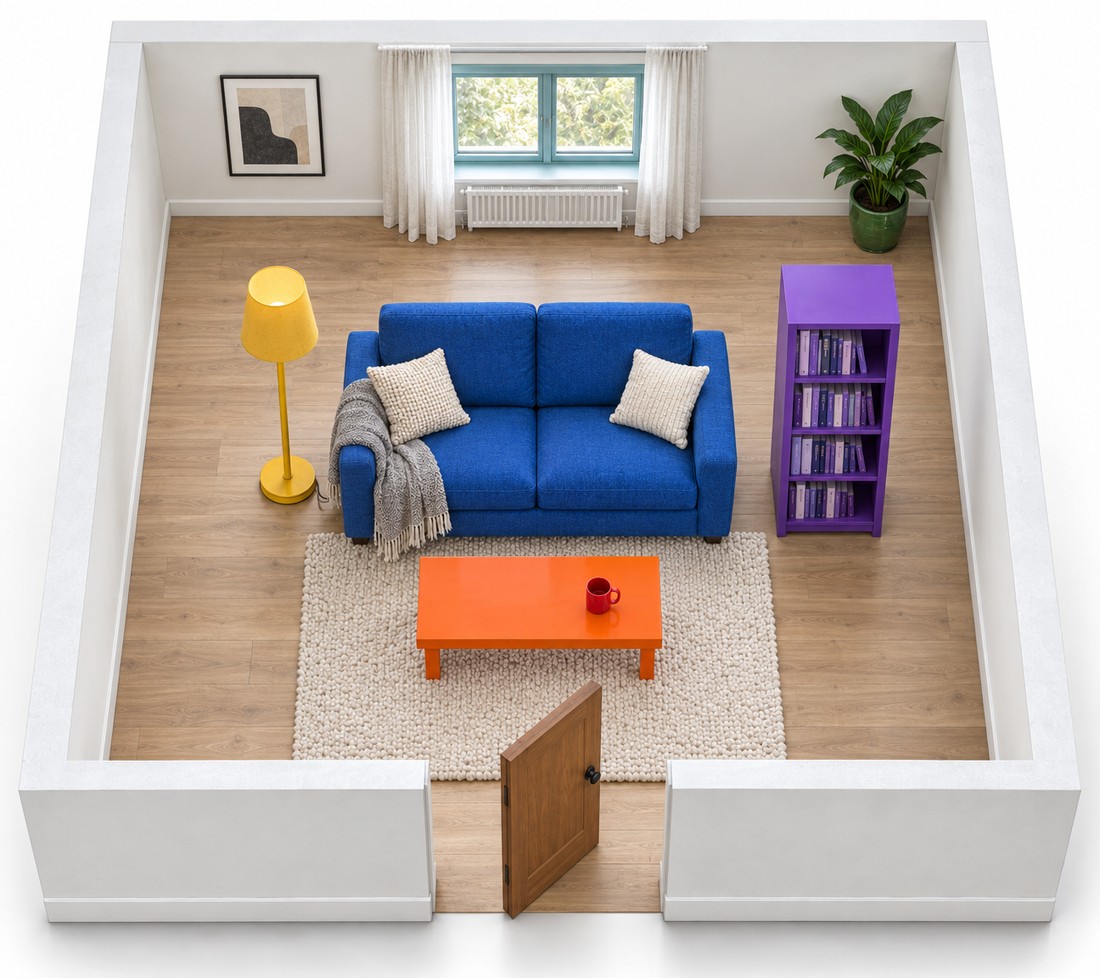}{\wR}{6.35,0}
\begin{sceneframe}{R}{\wR}{\aR}
  \input{\figdir/scenes/vRoom_coords}
  \fill[cone] (0.495,0.20) -- (0.30,0.50) -- (0.69,0.50) -- cycle;
  \fill[cone] (0.500,0.76) -- (0.30,0.47) -- (0.70,0.47) -- cycle;
  \node[cam] (camA) at (0.495,0.20) {\faCamera};
  \node[cam] (camB) at (0.500,0.76) {\faCamera};
  \node[camlab, anchor=west] at ($(camA.east)+(0.01,0)$) {(a)};
  \node[camlab, anchor=west] at ($(camB.east)+(0.01,0)$) {(c)};
  \node[objtag=oWindow] at (vR-window-nw) {window};
  \node[objtag=oDoor, anchor=south east] at (vR-door-sw) {door};
  \draw[-{Latex[length=1.4mm]}, draw=black!70, line width=0.6pt, shorten >=0pt, shorten <=0pt] (0.075,0.80) -- (0.075,0.93);
  \node[font=\sffamily\bfseries\tiny, text=black!75, anchor=south, inner sep=0.5pt] at (0.075,0.93) {N};
\end{sceneframe}
\node[panelt, anchor=south west] at ($(R.north west)+(0,0.08)$) {(b) the room from above};
\scenepanel{C}{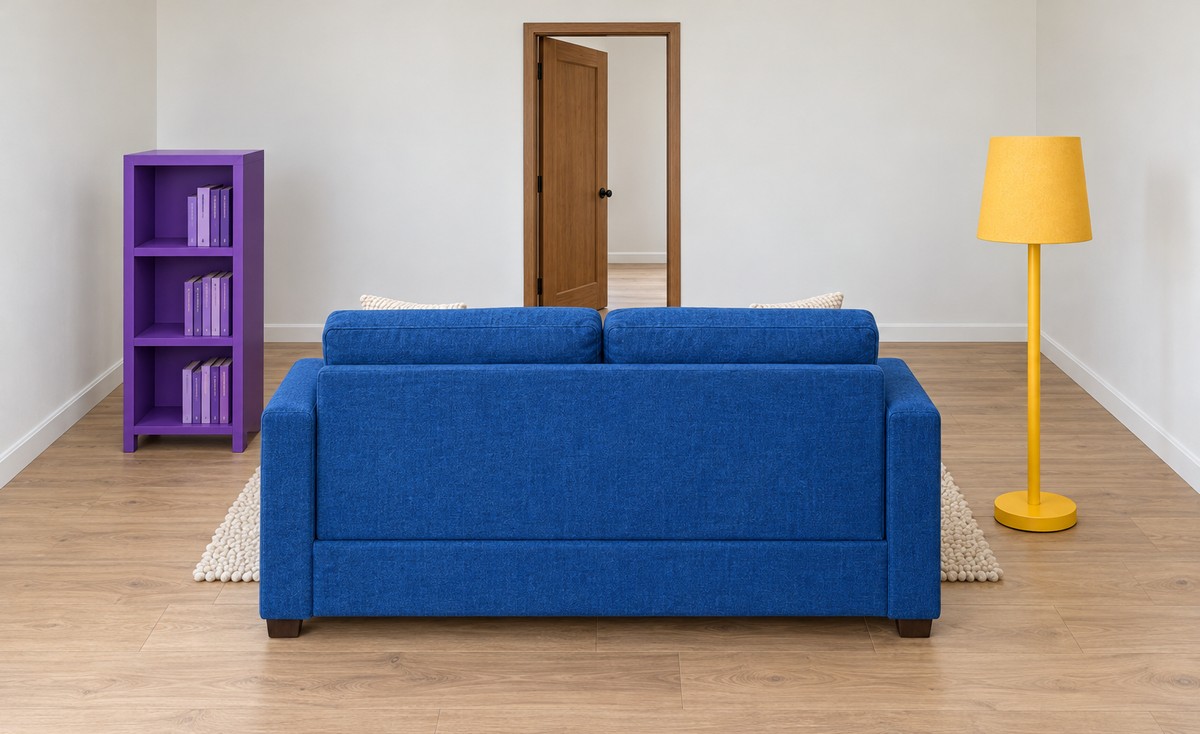}{\wV}{10.829,0}
\begin{sceneframe}{C}{\wV}{\aV}
  \input{\figdir/scenes/vWin_coords}
  \objbox{vW}{door}{oDoor}{door}\objbox{vW}{shelf}{oShelf}{shelf}\objbox{vW}{sofa}{oSofa}{sofa}\objbox{vW}{lamp}{oLamp}{lamp}
  \draw[rel] (vW-lamp) -- node[flip, pos=0.42] {right of} (vW-sofa);
  \draw[rel] (vW-shelf) -- node[flip, pos=0.42] {left of} (vW-sofa);
  \node[rlab, anchor=south] at (0.5,0.035) {table and mug hidden behind the sofa};
\end{sceneframe}
\node[panelt, anchor=south west] at ($(C.north west)+(0,0.08)$) {(c) view from the window};
\begin{scope}[shift={(0,-0.35)},
  stable/.style={rlab, fill opacity=1, draw=epiccolor, line width=0.5pt, text=epiccolor, font=\sffamily\bfseries\scriptsize, inner sep=1.6pt},
  sub/.style={font=\sffamily\tiny, text=MutedText, inner sep=1pt},
  vb/.style={circle, fill=epiccolor, text=white, font=\sffamily\bfseries\fontsize{4.6}{5}\selectfont, inner sep=0pt, minimum size=6.2pt}]
  \node[panelt, anchor=north west] at (0,0) {(d) one environment-centric graph for the room};
  \def\xW{3.3}\def\xC{8.415}\def\xE{13.53}
  \def\yA{-1.05}\def\yB{-2.0}\def\yC{-2.95}\def\yD{-3.85}
  \node[gnode=oWindow] (window) at (\xC,\yA) {window};
  \node[gnode=oPlant]  (plant)  at (\xE,\yA) {plant};
  \node[gnode=oLamp]   (lamp)   at (\xW,\yB) {lamp};
  \node[gnode=oSofa]   (sofa)   at (\xC,\yB) {sofa};
  \node[gnode=oShelf]  (shelf)  at (\xE,\yB) {shelf};
  \node[gnode=oMug]    (mug)    at (6.05,\yC) {mug};
  \node[gnode=oTable]  (table)  at (\xC,\yC) {table};
  \node[gnode=oDoor]   (door)   at (\xC,\yD) {door};
  \draw[rel] (lamp) -- node[stable] {west of} node[sub, above=4.5pt] {\emph{left of} in (a),\; \emph{right of} in (c)} (sofa);
  \draw[rel] (shelf) -- node[stable] {east of} node[sub, above=4.5pt] {\emph{right of} in (a),\; \emph{left of} in (c)} (sofa);
  \draw[rel] (window) -- node[rlab, right=1.5pt] {north of} (sofa);
  \draw[rel] (table) -- node[rlab, right=1.5pt] {in front of\, {\tiny\color{MutedText}frame of the sofa}} (sofa);
  \draw[rel] (door) -- node[rlab, right=1.5pt] {south of} (table);
  \draw[rel] (mug) -- node[rlab] {on} (table);
  \draw[rel] (plant) -- node[rlab] {east of} (window);
  \draw[rel] (plant) -- node[rlab, right=1.5pt] {north of} (shelf);
  \foreach \n/\l in {window/a, plant/a, table/a, mug/a, door/c}
    \node[vb, anchor=south west] at ($(\n.north east)+(-0.05,-0.07)$) {\l};
  \foreach \n in {lamp, sofa, shelf}{
    \node[vb, anchor=south west] (b\n) at ($(\n.north east)+(-0.05,-0.07)$) {a};
    \node[vb, anchor=west] at ($(b\n.east)+(0.02,0)$) {c};}
  \draw[-{Latex[length=1.4mm]}, draw=black!70, line width=0.6pt, shorten >=0pt, shorten <=0pt] (0.45,-1.5) -- (0.45,-0.95);
  \node[font=\sffamily\bfseries\tiny, text=black!75, anchor=south, inner sep=0.5pt] at (0.45,-0.95) {N};
  \node[sub, anchor=west, align=left] at (0.62,-1.25) {directions in the room frame,\\ nodes placed as in (b)};
\end{scope}
\end{tikzpicture}

%% file: figures/tikz/fig_recon.tikz
\begin{tikzpicture}[font=\sffamily\scriptsize,
  plab/.style={font=\sffamily\tiny, text=black!80, fill=white, fill opacity=0.9, text opacity=1, inner sep=0.8pt, rounded corners=0.8pt},
  tinylab/.style={font=\sffamily\tiny, text=MutedText, inner sep=1pt},
  place/.style={circle, fill=oPlace, draw=white, line width=0.5pt, inner sep=0pt, minimum size=5pt},
  pedge/.style={draw=oPlace, line width=0.7pt},
  roomlink/.style={draw=oPlace!80!black, line width=0.5pt, densely dashed},
  anchorring/.style={circle, draw=oPlace!80!black, fill=white, line width=0.7pt, inner sep=0pt, minimum size=4.5pt},
  layer/.style={font=\sffamily\tiny\itshape, text=MutedText, anchor=west, inner sep=0pt}]
\def\aI{0.9473}\def\aV{0.7500}\def\aP{0.6092}
\def\ph{5.15}
\node[mpanel, minimum width=4.35cm, minimum height=\ph cm, anchor=north west] (Pa) at (0,0) {};
\node[mpanel, minimum width=4.4cm, minimum height=\ph cm, anchor=north west] (Pb) at (4.55,0) {};
\node[mpanel, minimum width=5.15cm, minimum height=\ph cm, anchor=north west] (Pc) at (9.15,0) {};
\def\ptsimg#1{\includegraphics[width=#1cm, trim=45 196 65 146, clip]{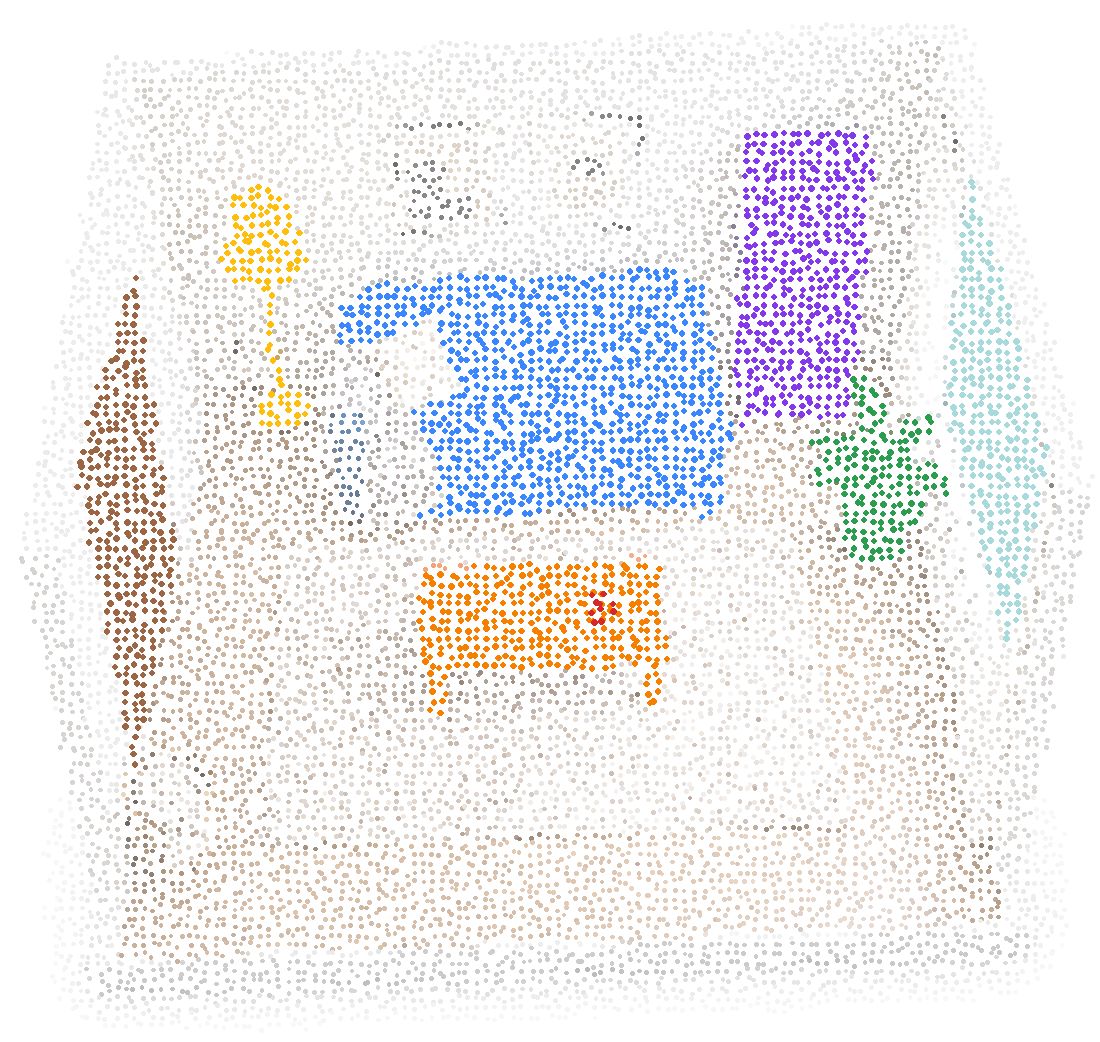}}
\mtitle{Pa}{(a) Segment, then relate}{3DSSG (SGPN), EdgeGCN, SGRec3D}
\begin{scope}[shift={(0,0)}]
  \node[inner sep=0pt, anchor=north west] (aP) at (0.2,-0.85) {\ptsimg{1.95}};
  \node[tinylab, anchor=west, align=left] at (2.3,-1.45) {segments,\\ given or\\ predicted};
  \node[mlearn, font=\sffamily\tiny, minimum height=0.5cm] (aE1) at (0.95,-2.62) {PointNet\\ per segment};
  \node[mlearn, font=\sffamily\tiny, minimum height=0.5cm] (aE2) at (3.1,-2.62) {PointNet per pair\\ + relative geometry};
  \draw[fl] (aP.south -| aE1) -- (aE1.north);
  \draw[fl] (aP.east |- 0,-1.95) -| (aE2.north);
  \node[mlearn, minimum width=2.9cm] (aG) at (2.17,-3.42) {graph neural network};
  \draw[fl] (aE1.south) -- (aE1.south |- aG.north);
  \draw[fl] (aE2.south) -- (aE2.south |- aG.north);
  \node[gnode=oMug] (aM) at (0.55,-4.05) {mug};
  \node[gnode=oTable] (aT) at (2.17,-4.75) {table};
  \node[gnode=oSofa] (aS) at (3.8,-4.05) {sofa};
  \draw[fl] (aG.south) -- (aT.north);
  \draw[rel] (aM) -- node[plab] {standing on} (aT);
  \draw[rel] (aS) -- node[plab] {bigger than} (aT);
  \draw[rel] (aT.east) to[bend right=25] node[plab, below right=0pt] {close by} (aS.south);
\end{scope}
\mtitle{Pb}{(b) Distillation from 2D models}{VL-SAT, Lang3DSG, 3D-VLAP, Open3DSG}
\begin{scope}[shift={(4.55,0)}]
  \scenepanel{bF1}{viewAc.jpg}{1.15}{0.58,-1.75}
  \scenepanel{bF2}{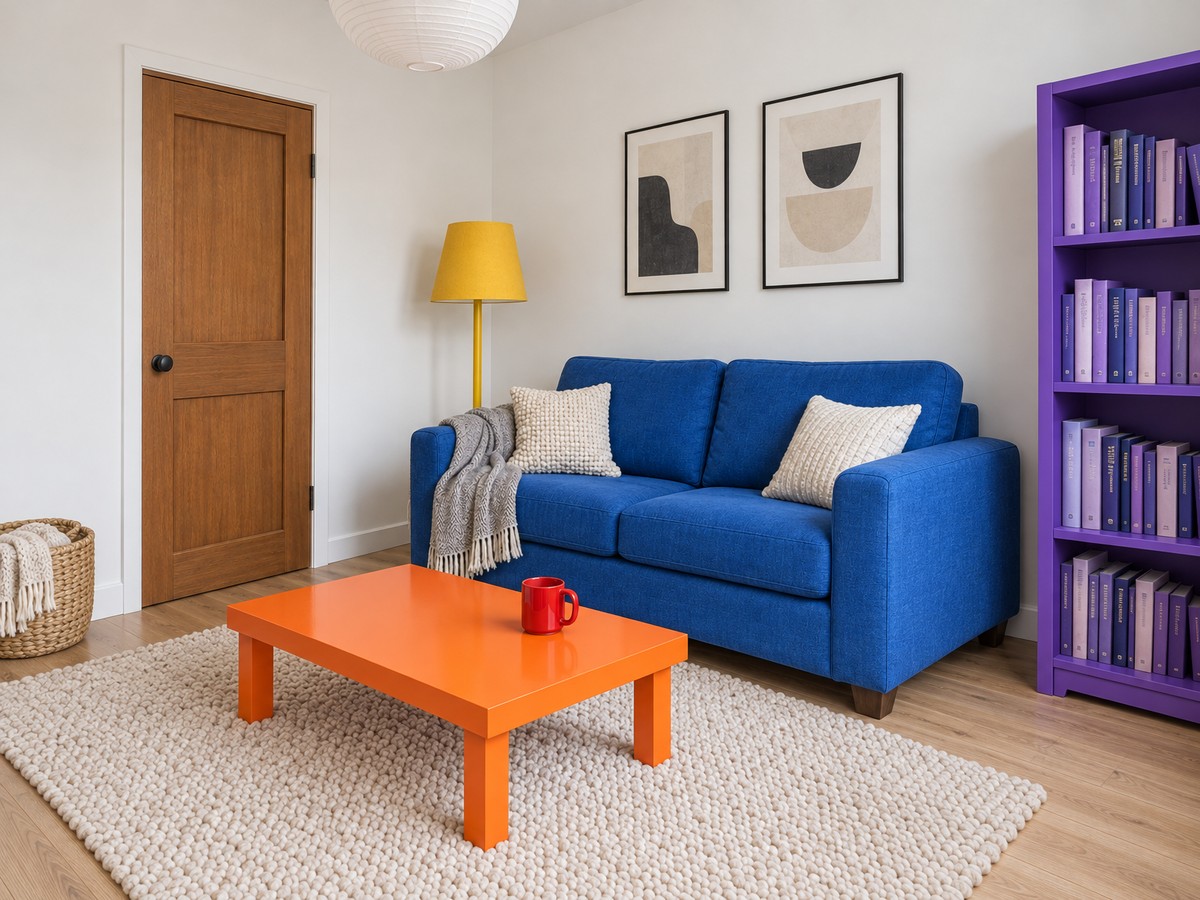}{1.15}{2.72,-1.75}
  \node[tinylab, align=center] at (2.2,-1.32) {posed\\ RGB-D\\ frames};
  \node[mfm, font=\sffamily\tiny, minimum height=0.5cm] (bN) at (1.155,-2.3) {OpenSeg or CLIP\\ for nodes};
  \node[mfm, font=\sffamily\tiny, minimum height=0.5cm] (bE) at (3.295,-2.3) {InstructBLIP\\ for edges};
  \draw[fl] (bF1.south) -- (bN.north);
  \draw[fl] (bF2.south) -- (bE.north);
  \foreach \c [count=\i] in {oMug,oTable,oSofa}{\featvec{{0.83+0.22*\i},-2.9}{\c}}
  \foreach \i in {1,2}{\featvec{{3.07+0.22*\i},-2.9}{oPlace}}
  \node[tinylab, align=center] at (2.2,-3.0) {per instance,\\ over frames};
  \draw[fl, shorten >=1pt] (bN.south) -- (bN.south |- 0,-2.83);
  \draw[fl, shorten >=1pt] (bE.south) -- (bE.south |- 0,-2.83);
  \node[inner sep=0pt] (bP) at (0.72,-4.3) {\ptsimg{1.15}};
  \node[mlearn] (bG) at (2.2,-4.3) {3D graph\\ network};
  \draw[fl] (bP.east) -- (bG.west);
  \draw[fltrain] (1.37,-3.25) -- (bG.north west) node[pos=0.4, left, align=right, font=\sffamily\tiny, text=Amber!80!black, inner sep=1.5pt] {distill,\\ training only};
  \draw[fltrain] (3.4,-3.25) -- (bG.north east);
  \node[mdata, font=\sffamily\tiny, align=center] (bQ) at (3.72,-4.3) {open-\\ vocabulary\\ query};
  \draw[fl] (bG.east) -- (bQ.west);
\end{scope}
\mtitle{Pc}{(c) Places, rooms, building}{Armeni et al., Kimera, Hydra, Clio}
\begin{scope}[shift={(9.15,0)}]
  \scenepanel{AP}{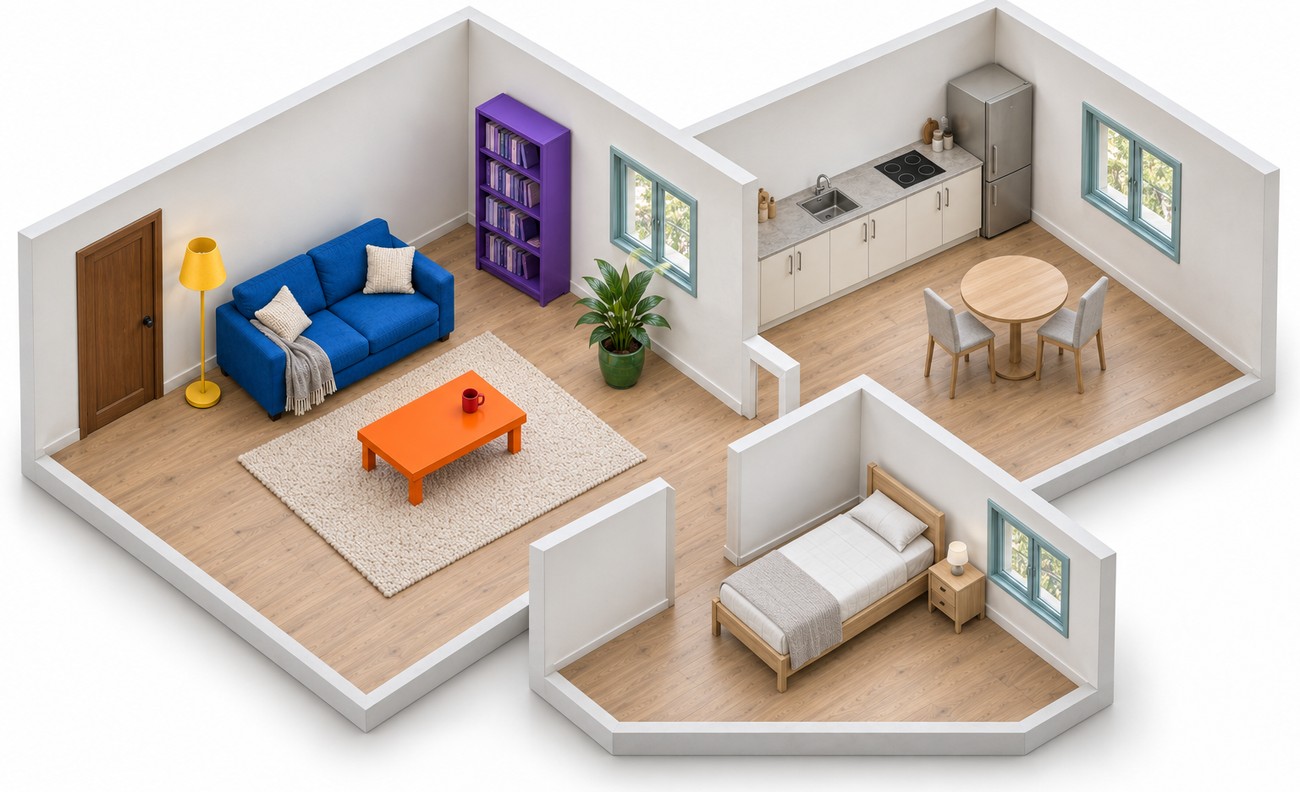}{4.6}{0.45,-4.92}
  \begin{sceneframe}{AP}{4.6}{\aP}
    \input{\figdir/scenes/aptA_rooms}
    \foreach \a/\b in {l1/l2,l2/l3,l3/l4,l4/l5,l5/d1,d1/k1,k1/k2,k1/k3,k3/k4,l5/d2,d2/b1,b1/b2,b2/b3}{\draw[pedge] (ap-place-\a) -- (ap-place-\b);}
    \foreach \p in {l1,l2,l3,l4,l5,d1,d2,k1,k2,k3,k4,b1,b2,b3}{\node[place] at (ap-place-\p) {};}
    \foreach \r in {living,kitchen,bedroom}{\node[anchorring] (ar-\r) at (ap-room-\r) {};}
  \end{sceneframe}
  \node[gnode=oPlace] (cB) at (2.75,-1.05) {apartment};
  \node[gnode=oPlace] (cRl) at (1.45,-1.75) {living room};
  \node[gnode=oPlace] (cRb) at (3.05,-1.75) {bedroom};
  \node[gnode=oPlace] (cRk) at (4.35,-1.75) {kitchen};
  \draw[ge] (cB) -- (cRl); \draw[ge] (cB) -- (cRb); \draw[ge] (cB) -- (cRk);
  \draw[roomlink] (cRl.south) -- (ar-living);
  \draw[roomlink] (cRk.south) -- (ar-kitchen);
  \draw[roomlink] (cRb.south) -- (ar-bedroom);
  \node[layer] at (0.15,-1.05) {building};
  \node[layer] at (0.15,-1.75) {rooms};
  \node[layer] at (0.15,-2.25) {places};
\end{scope}
\end{tikzpicture}

%% file: figures/tikz/fig_multiobs.tikz
\begin{tikzpicture}[font=\sffamily\scriptsize,
  plab/.style={font=\sffamily\tiny, text=black!80, fill=white, fill opacity=0.9, text opacity=1, inner sep=0.8pt, rounded corners=0.8pt},
  tinylab/.style={font=\sffamily\tiny, text=MutedText, inner sep=1pt},
  pnode/.style={gnode=oPlace, font=\sffamily\bfseries\tiny, minimum height=9pt, inner xsep=2pt},
  onode/.style={gnode=#1, font=\sffamily\bfseries\tiny, minimum height=9pt, inner xsep=2pt},
  vis/.style={draw=black!45, line width=0.45pt},
  match/.style={draw=Qfour, line width=0.55pt, densely dashed},
  pstep/.style={font=\sffamily\tiny, minimum height=0.44cm, minimum width=2.05cm, inner ysep=1.5pt},
  thinbox/.style={draw=#1, line width=0.55pt}]
\def\aV{0.7500}\def\aF{0.6530}
\def\pw{4.2}\def\ph{4.5}
\foreach \k/\x in {a/0,b/4.4,c/8.8,d/13.2}{
  \node[mpanel, minimum width=\pw cm, minimum height=\ph cm, anchor=north west] (P\k) at (\x,0) {};}
\mtitle{Pa}{(a) Multiview scene graph}{MSG}
\begin{scope}[shift={(0,0)}]
  \scenepanel{a1}{viewAc.jpg}{1.2}{0.2,-1.77}
  \scenepanel{a2}{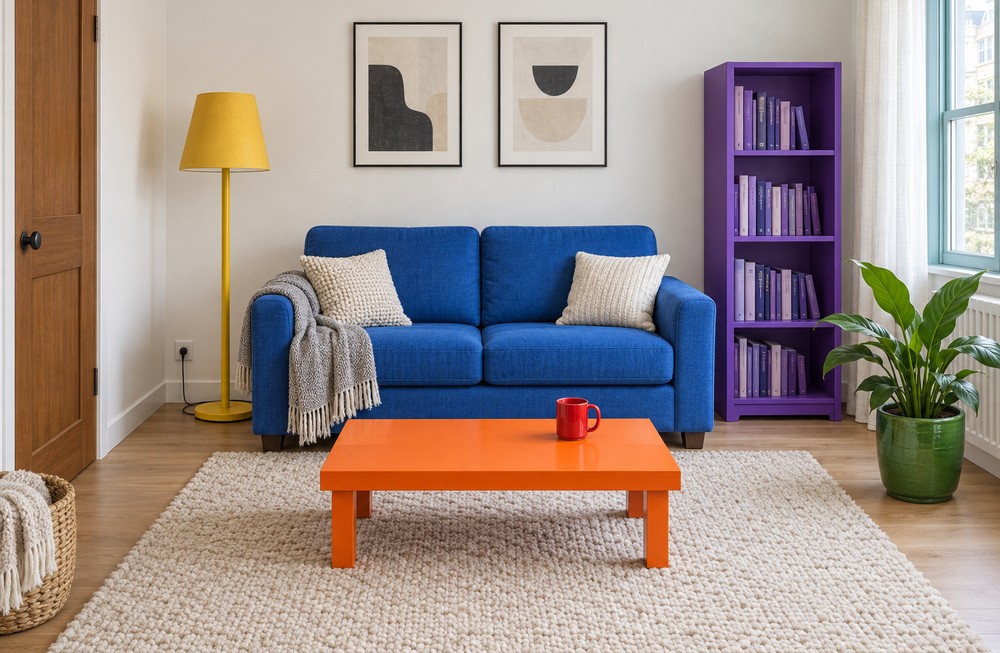}{1.2}{1.5,-1.71}
  \scenepanel{a3}{viewBc.jpg}{1.2}{2.8,-1.77}
  \node[pnode] (p1) at (0.8,-2.55) {place 1};
  \node[pnode] (p2) at (2.1,-2.55) {place 2};
  \node[pnode] (p3) at (3.4,-2.55) {place 3};
  \foreach \i in {1,2,3}{\draw[vis, densely dotted] (a\i.south) -- (p\i.north);}
  \draw[draw=oPlace!80!black, line width=1.1pt] (p1) -- node[plab, above=2.5pt, align=center, fill opacity=0, inner sep=0pt] {same\\[-1pt] place} (p2);
  \node[onode=oMug] (om) at (0.8,-3.9) {mug};
  \node[onode=oSofa] (os) at (2.1,-3.9) {sofa};
  \node[onode=oPlant] (op) at (3.4,-3.9) {plant};
  \foreach \p/\o in {p1/om,p1/os,p1/op,p2/om,p2/os,p2/op,p3/os,p3/op}{\draw[vis, draw=black!35] (\p.south) -- (\o.north);}
\end{scope}
\mtitle{Pb}{(b) Lifting per-frame predictions}{FROSS, DeWorldSG}
\begin{scope}[shift={(4.4,0)}]
  \foreach \f/\pre/\w/\x/\l in {viewAc/vA/0.749/0.15/on,vid1/f1/0.6532/1.15/on,viewBc/vB/0.749/2.15/near,vid2/f2/0.6532/3.15/on}{
    \scenepanel{b\pre}{\f.jpg}{0.9}{\x,{-1.65+0.45*(0.749-\w)}}
    \begin{sceneframe}{b\pre}{0.9}{\w}
      \input{\figdir/scenes/\f_coords}
      \draw[thinbox=oTable] (\pre-table-sw) rectangle (\pre-table-ne);
      \draw[thinbox=oMug] (\pre-mug-sw) rectangle (\pre-mug-ne);
    \end{sceneframe}
    \node[plab, anchor=north, draw=black!30] at (\x+0.45,-1.72) {\l};}
  \node[mdata, font=\sffamily\tiny] (bB) at (2.1,-2.4) {back-project with depth and pose};
  \draw[fl] (2.1,-1.98) -- (bB.north);
  \begin{scope}[shift={(0.95,-3.25)}]
    \foreach \dx/\dy/\a in {0/0/6,0.08/0.05/-8,-0.07/0.04/10}{
      \draw[oMug, line width=0.4pt, fill=oMug, fill opacity=0.15, rotate around={\a:(\dx,\dy+0.25)}] (\dx,\dy+0.25) ellipse (0.13 and 0.09);
      \draw[oTable, line width=0.4pt, fill=oTable, fill opacity=0.12, rotate around={\a:(\dx,\dy-0.08)}] (\dx,\dy-0.08) ellipse (0.36 and 0.12);}
  \end{scope}
  \node[tinylab, anchor=north] at (0.95,-3.47) {per frame};
  \draw[fl] (1.55,-3.17) -- node[tinylab, above] {merge} (2.35,-3.17);
  \begin{scope}[shift={(2.95,-3.25)}]
    \draw[oMug!80!black, line width=0.6pt, fill=oMug, fill opacity=0.45] (0,0.25) ellipse (0.13 and 0.09);
    \draw[oTable!80!black, line width=0.6pt, fill=oTable, fill opacity=0.4] (0,-0.08) ellipse (0.36 and 0.12);
  \end{scope}
  \node[tinylab, anchor=north] at (2.95,-3.47) {one node each};
  \draw[fl] (0.95,0 |- bB.south) -- (0.95,-2.84);
  \node[tinylab, anchor=east] at (1.25,-4.0) {on};
  \node[tinylab, anchor=east] at (1.25,-4.25) {near};
  \foreach \i in {0,1,2}{\fill[Qthree] ({1.32+0.17*\i},-4.07) rectangle ++(0.13,0.14);}
  \fill[Qone] (1.32,-4.32) rectangle ++(0.13,0.14);
  \draw[fl] (1.95,-4.12) -- (2.4,-4.12);
  \node[onode=oMug] (bM) at (2.65,-4.12) {mug};
  \node[onode=oTable] (bT) at (3.75,-4.12) {table};
  \draw[rel] (bM) -- node[plab, above=0.5pt] {on} (bT);
\end{scope}
\mtitle{Pc}{(c) Segment, embed, ask}{ConceptGraphs, OP3DSG}
\begin{scope}[shift={(8.8,0)}]
  \node[mfm, pstep] (c1) at (1.2,-1.15) {class-agnostic segmenter};
  \node[mfm, pstep] (c2) at (1.2,-1.85) {vision-language encoder};
  \node[mdata, pstep] (c3) at (1.2,-2.55) {project to 3D, associate};
  \node[mfm, pstep] (c4) at (1.2,-3.25) {MLLM captions objects};
  \node[mfm, pstep] (c5) at (1.2,-3.95) {LLM names relations};
  \foreach \a/\b in {c1/c2,c2/c3,c3/c4,c4/c5}{\draw[fl] (\a.south) -- (\b.north);}
  \node[thumb, anchor=west] (cM) at (2.5,-1.15) {\includegraphics[width=0.62cm]{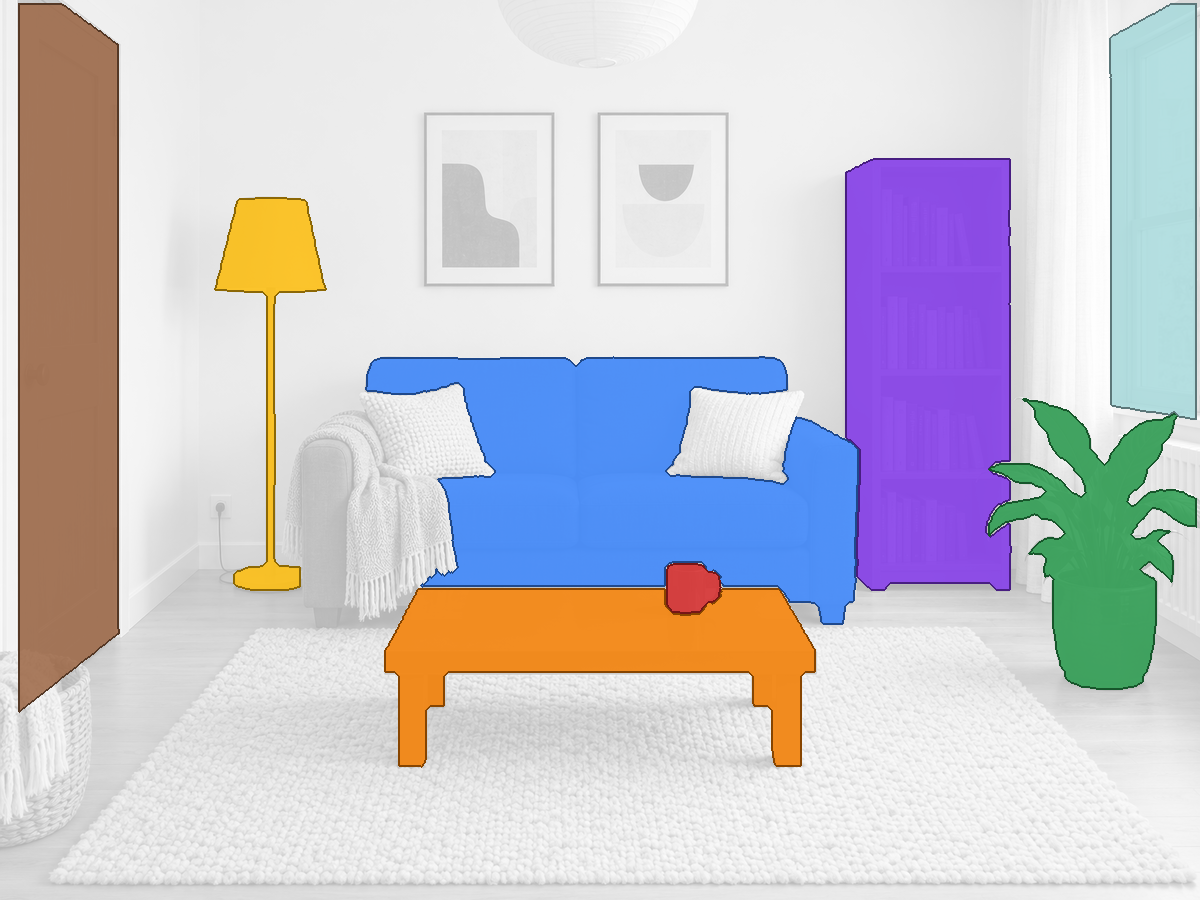}};
  \node[tinylab, anchor=west] at (cM.east) {per frame};
  \foreach \c [count=\i] in {oMug,oTable,oSofa,oLamp}{\featvec{{2.45+0.2*\i},-1.85}{\c}}
  \begin{scope}[shift={(2.85,-2.55)}]
    \foreach \p in {(-0.2,0.08),(-0.12,0.12),(-0.16,0.0),(-0.08,0.04)}{\fill[oMug!60] \p circle (0.03);}
    \foreach \p in {(0.12,-0.02),(0.18,0.08),(0.1,0.1),(0.22,0.0)}{\fill[oMug!60] \p circle (0.03);}
    \draw[-{Latex[length=1mm]}, draw=black!55, line width=0.4pt] (0.35,0.04) -- (0.62,0.04);
    \node[gn=oMug, minimum size=8pt] at (0.8,0.04) {};
  \end{scope}
  \node[concept, anchor=west] at (2.45,-3.25) {a red ceramic mug};
  \begin{scope}[shift={(2.65,-3.95)}]
    \node[gn=oMug, minimum size=7pt] (tM) at (0,0.18) {};
    \node[gn=oTable, minimum size=7pt] (tT) at (0.65,-0.12) {};
    \node[gn=oSofa, minimum size=7pt] (tS) at (1.3,0.2) {};
    \node[gn=oLamp, minimum size=7pt] (tL) at (0.6,0.4) {};
    \draw[gepruned] (tM) -- (tS); \draw[gepruned] (tL) -- (tT);
    \draw[ge] (tM) -- node[plab] {on} (tT);
    \draw[ge] (tT) -- (tS); \draw[ge] (tL) -- (tS);
  \end{scope}
\end{scope}
\mtitle{Pd}{(d) Alignment and localization}{SGAligner, MR-COGraphs, SceneGraphLoc}
\begin{scope}[shift={(13.2,0)}]
  \node[tinylab] at (0.9,-0.9) {scan 1};
  \node[tinylab] at (3.25,-0.9) {scan 2};
  \begin{scope}[shift={(1.05,-1.7)}, rotate=220]
    \node[gn=oSofa, minimum size=9pt] (A1) at (0,0.35) {};
    \node[gn=oLamp, minimum size=9pt] (A2) at (-0.6,0.1) {};
    \node[gn=oTable, minimum size=9pt] (A3) at (0.1,-0.3) {};
    \node[gn=oMug, minimum size=9pt] (A4) at (0.65,-0.45) {};
    \draw[ge] (A2) -- (A1) -- (A3) -- (A4);
  \end{scope}
  \begin{scope}[shift={(3.2,-1.8)}, rotate=300]
    \node[gn=oSofa, minimum size=9pt] (B1) at (0,0.35) {};
    \node[gn=oLamp, minimum size=9pt] (B2) at (-0.6,0.1) {};
    \node[gn=oTable, minimum size=9pt] (B3) at (0.1,-0.3) {};
    \node[gn=oPlant, minimum size=9pt] (B5) at (0.55,0.5) {};
    \draw[ge] (B2) -- (B1) -- (B3); \draw[ge] (B1) -- (B5);
  \end{scope}
  \foreach \i in {1,2,3}{\draw[match] (A\i) -- (B\i);}
  \draw[-{Latex[length=1.4mm]}, draw=Amber, line width=0.6pt] (1.45,-2.55) to[bend right=20] node[below, font=\sffamily\tiny, text=Amber!80!black, inner sep=1pt] {estimated $T$} (3.0,-2.55);
  \scenepanel{dQ}{viewAc.jpg}{1.35}{0.2,-3.95}
  \begin{sceneframe}{dQ}{1.35}{\aV}
    \input{\figdir/scenes/viewAc_coords}
    \draw[thinbox=oSofa] (vA-sofa-sw) rectangle (vA-sofa-ne);
    \draw[thinbox=oTable] (vA-table-sw) rectangle (vA-table-ne);
    \coordinate (qS) at (vA-sofa-ne); \coordinate (qT) at (vA-table-ne);
  \end{sceneframe}
  \node[tinylab, anchor=north] at (dQ.south) {query image};
  \begin{scope}[shift={(3.05,-3.35)}]
    \node[gn=oSofa, minimum size=9pt] (C1) at (-0.3,0.3) {};
    \node[gn=oLamp, minimum size=9pt] (C2) at (0.4,0.45) {};
    \node[gn=oTable, minimum size=9pt] (C3) at (-0.2,-0.3) {};
    \node[gn=oMug, minimum size=9pt] (C4) at (0.45,-0.4) {};
    \draw[ge] (C2) -- (C1) -- (C3) -- (C4);
  \end{scope}
  \draw[match] (qS) -- (C1);
  \draw[match] (qT) -- (C3);
  \node[tinylab, anchor=north] at (3.0,-3.95) {graph of scan 1};
\end{scope}
\end{tikzpicture}

%% file: figures/tikz/fig_usg.tikz
\begin{tikzpicture}[font=\sffamily\scriptsize,
  plab/.style={font=\sffamily\tiny, text=black!80, fill=white, fill opacity=0.9, text opacity=1, inner sep=0.8pt, rounded corners=0.8pt},
  tinylab/.style={font=\sffamily\tiny, text=MutedText, inner sep=1pt},
  modlab/.style={font=\sffamily\tiny\itshape, text=MutedText, anchor=west, inner sep=0pt},
  bb/.style={mlearn, font=\sffamily\tiny, minimum height=0.45cm, minimum width=1.25cm, inner ysep=1pt},
  tall/.style={mlearn, minimum width=0.5cm, inner sep=1pt},
  qtok/.style={rectangle, rounded corners=1pt, fill=#1, draw=#1!70!black, line width=0.3pt, minimum size=0.21cm, inner sep=0pt},
  badge/.style={rounded corners=1pt, fill=black!8, draw=black!30, line width=0.3pt, text=black!70, font=\sffamily\bfseries\fontsize{4.5}{5}\selectfont, inner xsep=1pt, inner ysep=0.6pt},
  wave/.style={line width=0.45pt, line join=round}]
\def\aV{0.7500}\def\aF{0.6530}
\def\ph{4.55}
\node[mpanel, minimum width=12.8cm, minimum height=\ph cm, anchor=north west] (Pa) at (0,0) {};
\mtitle{Pa}{Universal scene graph parsing}{USG-Par}
\def\yI{-1.33}\def\yV{-2.22}\def\yP{-3.0}\def\yT{-3.8}
\node[modlab] at (0.15,\yI) {image};
\node[modlab] at (0.15,\yV) {video};
\node[modlab] at (0.15,\yP) {3D};
\node[modlab] at (0.15,\yT) {text};
\node[thumb, anchor=west] (iI) at (0.85,\yI) {\includegraphics[width=1.4cm]{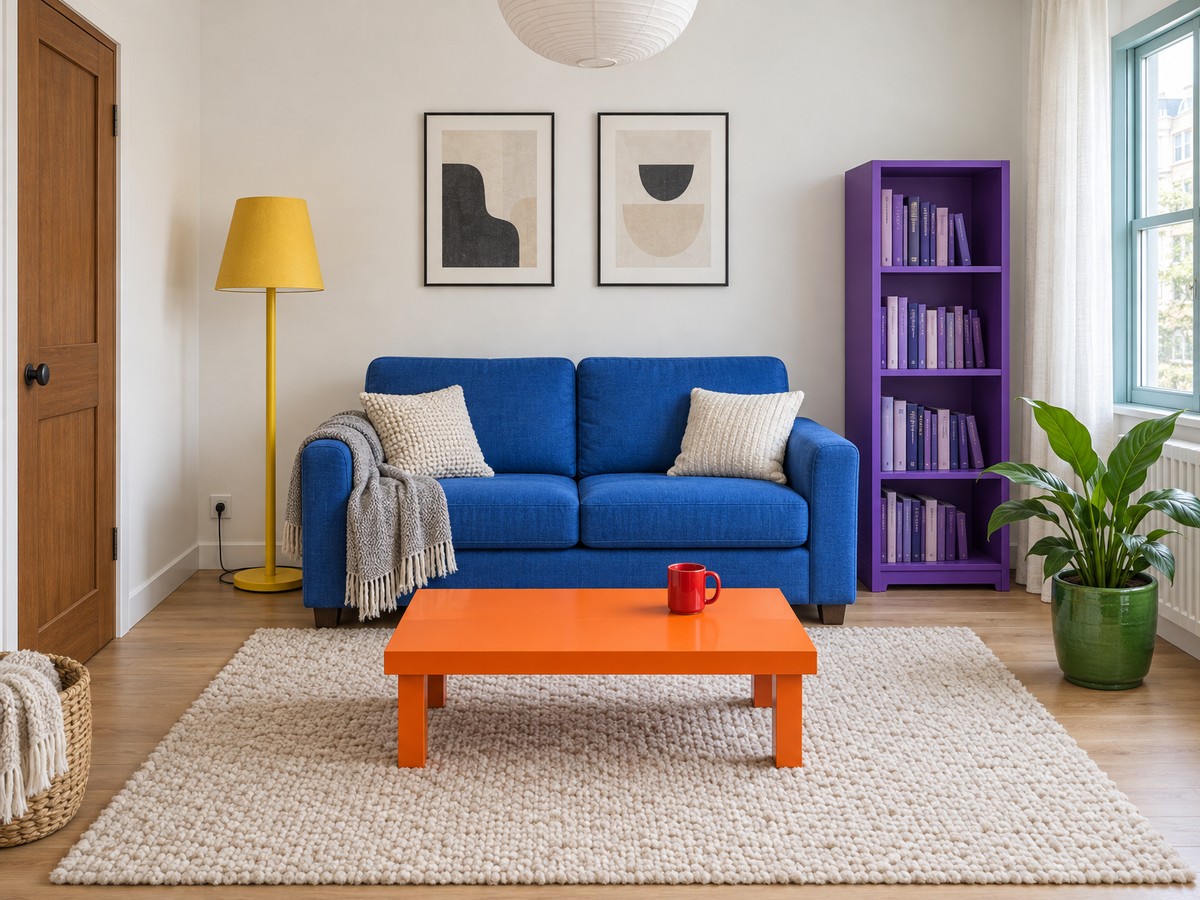}};
\node[thumb, anchor=west] (iV1) at (0.85,{\yV+0.05}) {\includegraphics[width=0.8cm]{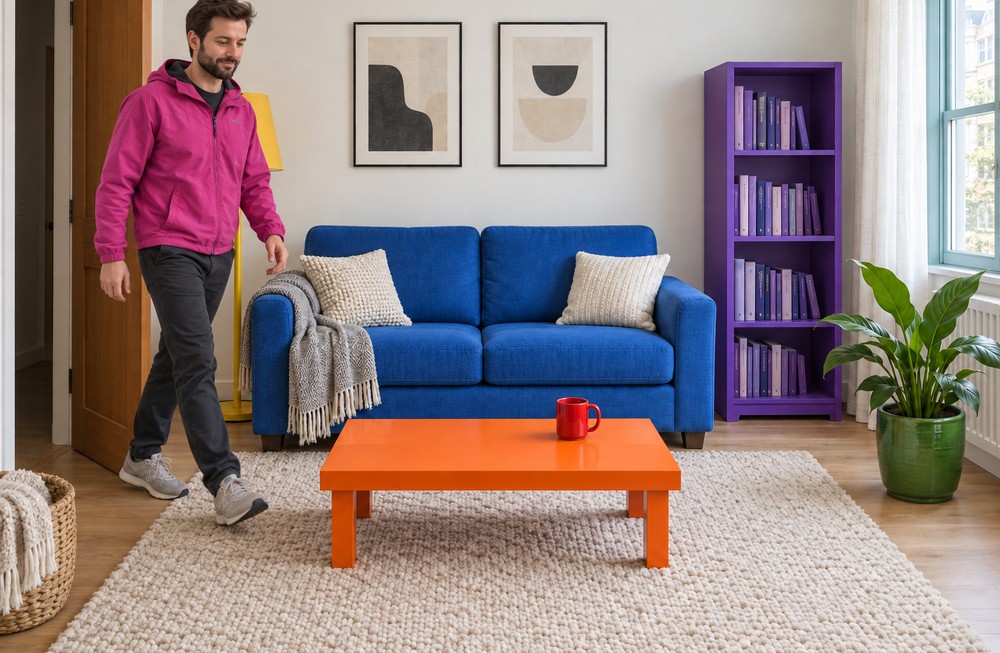}};
\node[thumb, anchor=west] (iV2) at (1.45,{\yV-0.05}) {\includegraphics[width=0.8cm]{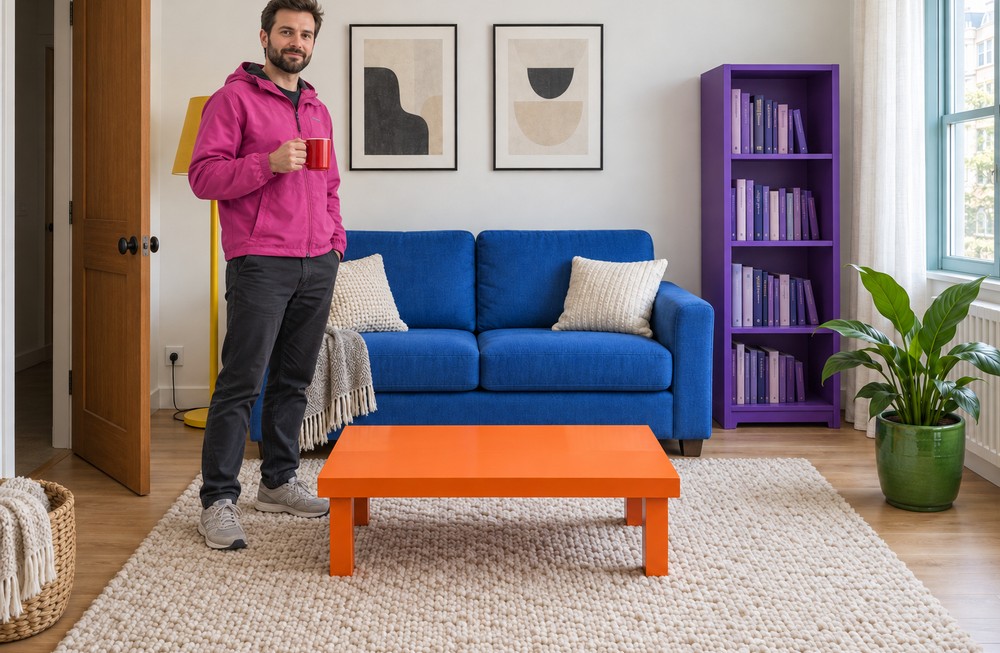}};
\node[inner sep=0pt, anchor=west] (iP) at (0.85,\yP) {\includegraphics[width=1.35cm, trim=45 196 65 146, clip]{\figdir/scenes/isoT1_points.png}};
\node[mdata, font=\sffamily\tiny, align=left, anchor=west, inner ysep=1.5pt] (iT) at (0.75,\yT) {a red mug on the\\ orange table};
\node[bb] (bI) at (3.05,\yI) {image backbone};
\node[bb] (bV) at (3.05,\yV) {video backbone};
\node[bb] (bP) at (3.05,\yP) {3D backbone};
\node[bb] (bT) at (3.05,\yT) {text encoder};
\draw[fl] (iI.east) -- (bI.west);
\draw[fl] (2.27,\yV) -- (bV.west);
\draw[fl] (iP.east) -- (bP.west);
\draw[fl] (iT.east) -- (bT.west);
\node[tall, minimum height=3.2cm] (dec) at (4.25,-2.57) {};
\node[rotate=90, font=\sffamily\tiny, align=center] at (dec.center) {shared mask decoder};
\foreach \r in {I,V,P,T}{\draw[fl] (b\r.east) -- (b\r.east -| dec.west);}
\def\qm{5.15}\def\qt{5.5}\def\qa{5.95}\def\qb{6.3}
\node[tinylab, anchor=south] at (5.72,-0.86) {object queries};
\foreach \y in {\yI,\yV,\yP,\yT}{\draw[fl] (dec.east |- 0,\y) -- (4.9,\y);}
\draw[oMug, line width=1.2pt] (\qm,\yI) -- (\qm,\yT);
\draw[oTable, line width=1.2pt] (\qt,\yI) -- (\qt,\yT);
\foreach \c/\x in {oMug/\qm,oTable/\qt,oSofa/\qa,oLamp/\qb}{\node[qtok=\c] at (\x,\yI) {};}
\foreach \c/\x in {oMug/\qm,oTable/\qt,oSofa/\qa,oPerson/\qb}{\node[qtok=\c] at (\x,\yV) {};}
\foreach \c/\x in {oMug/\qm,oTable/\qt,oSofa/\qa,oLamp/\qb}{\node[qtok=\c] at (\x,\yP) {};}
\foreach \c/\x in {oMug/\qm,oTable/\qt}{\node[qtok=\c] at (\x,\yT) {};}
\node[mfocus, fit={(\qm-0.2,\yI+0.3) (\qt+0.2,\yT-0.3)}, inner sep=0pt] (assoc) {};
\node[font=\sffamily\tiny, text=Qfour, anchor=north] at (assoc.south) {object associator};
\node[tall, minimum height=3.2cm] (rel) at (7.05,-2.57) {};
\node[rotate=90, font=\sffamily\tiny, align=center] at (rel.center) {relation prediction};
\draw[fl] (6.5,-2.57) -- (rel.west);
\begin{scope}[shift={(7.55,0)}]
  \fill[HeaderBlue, rounded corners=4pt] (1.55,-1.45) rectangle (3.1,-3.85);
  \node[tinylab, anchor=north] at (2.33,-3.88) {modality-invariant};
  \node[gnode=oMug] (gM) at (2.33,-1.9) {mug};
  \node[gnode=oTable] (gT) at (2.33,-3.2) {table};
  \node[gnode=oPerson] (gH) at (0.55,-1.2) {person};
  \node[gnode=oSofa] (gS) at (4.35,-3.2) {sofa};
  \node[gnode=oLamp] (gL) at (4.35,-1.9) {lamp};
  \draw[rel] (gM) -- node[plab, right=1pt] {on} (gT);
  \draw[rel] (gH) -- node[plab, pos=0.42] {holding} (gM);
  \draw[rel] (gT) -- node[plab, below=1pt] {in front of} (gS);
  \draw[rel] (gL) -- node[plab, right=1pt] {left of} (gS);
  \node[badge, anchor=south] at (gM.north) {I V P T};
  \node[badge, anchor=north] at ($(gT.south)+(0,-0.04)$) {I V P T};
  \node[badge, anchor=north] at (gH.south) {V};
  \node[badge, anchor=north] at (gS.south) {I V P};
  \node[badge, anchor=south] at (gL.north) {I V P};
  \node[tinylab, anchor=north east] at (5.15,-0.85) {I image, V video, P 3D, T text};
\end{scope}
\draw[fl] (rel.east) -- (7.85,-2.57);
\end{tikzpicture}

%% file: src/05_states.tex
\section{From Snapshots to Episodic and Persistent Scene Graphs}\label{sec:ch5}

The SGs of \Cref{sec:ch4} assume that objects stay in place while they are observed, so when a later view shows the mug on another table, the merge step cannot tell an error in the earlier position from a move. This section reviews SGs of scenes that change, which either describe a recorded interval or keep an estimate of the present up to date. Foundation models gave the former open labels and cheaper supervision and gave the latter open-vocabulary detection and commonsense priors. The identity of entities over time and the evidence of change still come from tracking, relocalization, and comparison with stored geometry, and each method evaluates its updated SG with a protocol of its own.

\subsection{Episodic and Persistent Scene Graphs}\label{sec:ch5-kinds}

\begin{figure*}[!tp]
  \centering
  \resizebox{\textwidth}{!}{\input{figures/tikz/fig_twoproblems.tikz}}
  \caption{Pipelines for episodic and persistent scene graphs. Top, description of a complete clip $o_{1:T}$ as one graph whose edges carry time intervals (bars); bottom, maintenance by an update at each new observation (\Cref{eq:maintain}). In $G_3$, gray marks stale content and the dashed node with a question mark marks uncertain content.}
  \label{fig:twoproblems}
\end{figure*}
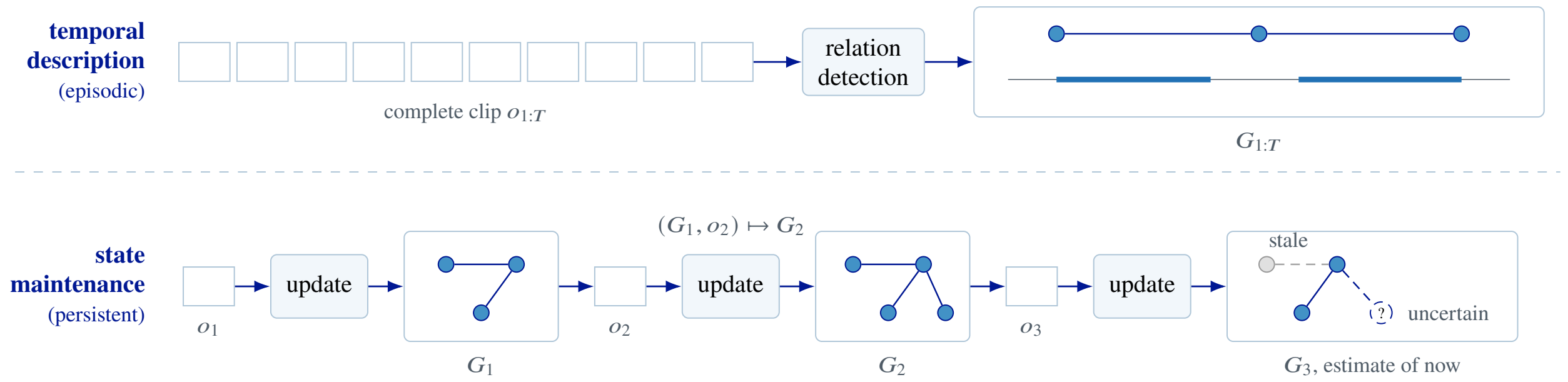

A move of the mug from the table to the shelf poses two research problems, and the time that an SG represents separates them. A method that describes a recorded episode receives the whole video and outputs one SG per frame or one SG whose edges carry time intervals, from which the time of the move can be read~\cite{cong2021sttran,shang2017vidvrd,yang2023pvsg}. The label of a relation at one frame may depend on later frames, and the SG is complete once the video ends. A system that maintains a persistent SG decides after each observation where the mug is now, through the update of \Cref{eq:maintain}. It has to keep content that is out of view, and this content may be wrong because the world has changed since it was last observed (\Cref{fig:twoproblems}). Whether frames arrive one at a time does not change this distinction. DiffVSGG conditions the SG of each new frame only on its predictions for earlier frames~\cite{chen2025diffvsgg}, and its SGs still describe the video up to the current frame, each holding only the objects detected in that frame.

The two problems differ in their methods, their evaluation, and their names. An offline video model reads the whole video and localizes relations in time. An online system cannot look ahead, so it needs data association, local updates, forgetting, and a representation of uncertainty. Episodic SGs are scored by recall against annotations of frames or intervals, and a persistent SG should instead be scored on whether its state is still correct after the world has changed. Video papers use \emph{dynamic scene graph generation} for the detection of relations in each frame of Action Genome~\cite{ji2020actiongenome,cong2021sttran}, and robotics papers use \emph{3D dynamic scene graph} for a layered 3D SG with moving agents~\cite{rosinol2020dsg}, so this survey names the two kinds of SG only by their temporal scope.

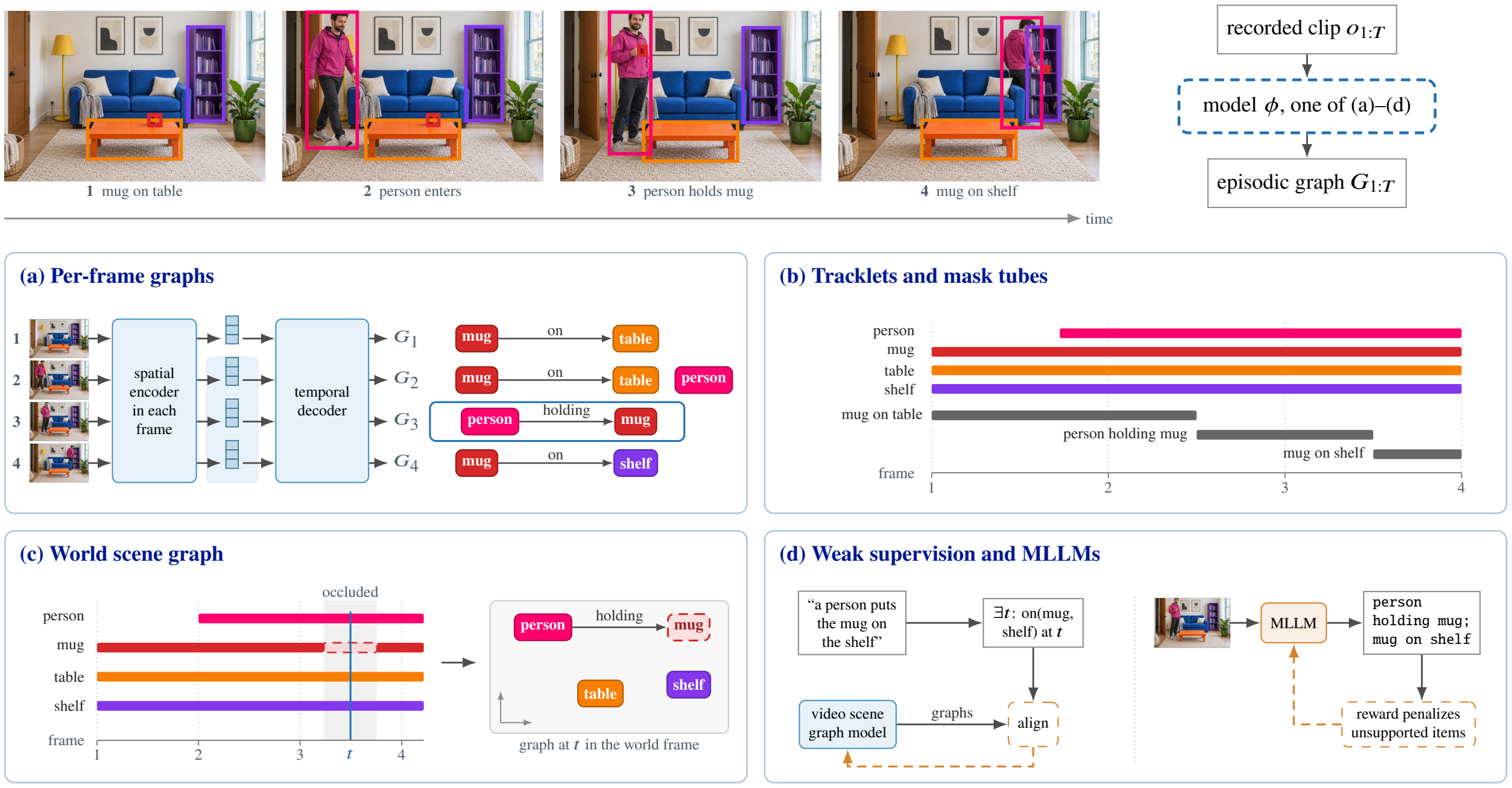
\begin{figure*}[!tp]
  \centering
  \resizebox{\textwidth}{!}{\input{figures/tikz/fig_vidsgg.tikz}}
  \caption{Families of video scene graph generation on one recorded clip (top). (a) Per-frame graphs; (b) tracklets and mask tubes; (c) a world scene graph; (d) weak supervision and MLLMs. Shading in (a) marks the context frames of the outlined graph of frame 3, colored bars in (b) and (c) are object tracks and dark bars relation intervals, and the dashed mug in (c) is occluded and kept in the graph. Blue boxes are trained modules and amber boxes pretrained models; dashed amber marks objectives and training-only signals. MLLM, multimodal large language model.}
  \label{fig:vidsgg}
\end{figure*}

Video SGG began with two formulations, and later models added temporal context and tracking to the per-frame one. ImageNet-VidVRD and VidOR annotate relation instances whose subject and object are trajectories and whose extent is a time interval, and VidVRD predicts relations on short segments and links them greedily into longer instances~\cite{shang2017vidvrd,shang2019vidor}. Action Genome annotates person-centered SGs on frames sampled from Charades videos~\cite{ji2020actiongenome}. Its annotation has no instance or track identifiers, so objects in different frames are linked only through their category, and most later methods adopt this per-frame formulation. STTran classifies the predicates of each frame with a spatial encoder within the frame and a temporal decoder over a sliding window of frames (\Cref{fig:vidsgg}(a))~\cite{cong2021sttran}. Later models aggregate context for each candidate relation along a hierarchical relation tree~\cite{teng2021trace}, counter the long tail of predicates with a memory of predicate prototypes or by masking the loss of frequent classes during training~\cite{nag2023tempura,peddi2025impartail}, track objects by Hungarian matching~\cite{feng2023dsgdetr}, or predict a set of relations from pair queries without a separate detection stage~\cite{wang2024oed}.

A second line replaced the boxes of these formulations with tracked masks and 3D segments. The nodes of PVSG are panoptic mask tubes that cover things and stuff, its relations carry time intervals, and its videos are third-person and egocentric (\Cref{fig:vidsgg}(b))~\cite{yang2023pvsg}. PSG4D extends this formulation to RGB-D and point-cloud videos, whose nodes are 4D masks tracked through time~\cite{yang2023fourdpsg}. Operating rooms were an early domain for 4D SGs, and 4D-OR annotates SGs on recordings of simulated knee replacements by six RGB-D cameras~\cite{ozsoy2022fouror}. T-STAR defines panoptic video SGG for satellite video, in which objects are small and relations depend on how the layout changes~\cite{wang2026tstar}, and egocentric action SGs describe the actions of the camera wearer as a graph that evolves over a long video~\cite{rodin2024easg}.

Persistent SGs without foundation models first represented moving agents and then moved objects, with evidence of change from tracking and geometry. In the 3D dynamic SG of Kimera, humans and the robot are agent nodes, humans are tracked as pose graphs with a body mesh at each pose, and objects and the higher layers stay static~\cite{rosinol2020dsg,rosinol2021kimera}. Hydra treats the robot as its only agent and has no mechanism for objects that change~\cite{hughes2022hydra}. Khronos keeps an object-level spatio-temporal map that its authors do not call an SG~\cite{schmid2024khronos}. A fast process in this map tracks motion within an active time window, a slow process infers changes between visits in a factor graph, and rays from the background to past robot positions test whether an object is still present, so that each object receives an interval of presence. Lost \& Found combines a 2D detector of hand-object contact with the 3D hand positions from Aria glasses to detect interactions, tracks the 6-DoF pose of the moved object, and updates the SG with a delay of about one second~\cite{behrens2025lostfound}. When an object is put into a drawer, the SG gains a containment edge, and a robot later retrieved the object from the closed drawer.

For content that has not been observed again or at all, these methods use statistics learned from annotated scenes. 3D VSG predicts for each node the probability of a long-term change in position, state, or instance with a graph network trained on 3RScan, and it uses these probabilities to choose which objects to revisit~\cite{looper2023threedvsg}. Belief SGs estimate with a graph convolutional network which object classes each room should contain and add blind nodes, linked to the room nodes, for the classes that the partial SG lacks~\cite{saucedo2024belief}. Hu et~al.\ predict the rooms of unexplored space and their connections by graph diffusion and then generate the objects of each room~\cite{hu2026sgprediction}. Probabilistic SGs define an SG as a posterior over graphs, but their system keeps a belief only over continuous geometry and holds only a point estimate of the discrete structure of the graph~\cite{probsg2026}.

These methods rest on tracking, geometry, and annotation, which fail most often when an object leaves the view or is moved. Per-frame SGs have no identity across frames, and trackers break under occlusion and when an object leaves the view. Video relations are expensive to annotate, and the vocabularies are closed, with 80 object categories and 50 predicates in VidOR~\cite{shang2019vidor}. Association in 3D tolerates long gaps because objects keep their positions in a shared frame, but once an object is moved, its geometry counts against the match unless the move itself is tracked, as in Lost \& Found. An episodic SG can localize the start and end of a relation after the fact, whereas a persistent SG sees a relation begin and may never see it end.

\subsection{Describing a Recorded Episode}\label{sec:ch5-episode}

Foundation models opened the vocabularies of episodic SGs, lowered the cost of their supervision and annotation, and let MLLMs write triplets with time intervals directly. Identity across frames still comes from a detector with a tracker, from mask propagation, or from 3D reconstruction (\Cref{tab:ch5-episodic}), and most methods are still scored by recall on Action Genome~\cite{ji2020actiongenome}, VidVRD~\cite{shang2017vidvrd}, VidOR~\cite{shang2019vidor}, and PVSG~\cite{yang2023pvsg}.

\begin{table*}[!tp]
\centering
\caption{Representative episodic scene graphs with foundation models, grouped into methods that label relations in individual frames, methods that relate object trajectories, and methods whose nodes are mask tubes or boxes in the world frame. \emph{Nodes} names what a node is grounded in, \emph{Foundation model and role} the pretrained models and what they do, and \emph{Identity across frames} what links a node in one frame to the same object in another (none, no link beyond the category). AG, Action Genome; LLM, large language model; MLLM, multimodal large language model.}
\label{tab:ch5-episodic}
\renewcommand{\arraystretch}{1.0}
\footnotesize
\setlength{\tabcolsep}{3.5pt}
\sgzebra
\begin{tabularx}{\textwidth}{P{2.5cm} P{2.3cm} L P{2.8cm} P{2.5cm}}
\toprule
\rowcolor{HeaderBlue}
\colhead{Method} & \colhead{Nodes} & \colhead{Foundation model and role} & \colhead{Identity across frames} & \colhead{Evaluation} \\
\midrule
NL-VSGG \work{kim2025nlvsgg} & boxes per frame & GPT-3.5 splits captions; a CLIP variant aligns sentences with frames & none & AG, VidHOI \\
Kang et~al.\ \work{kang2026revisiting} & boxes per frame & Grounding DINO localizes the referents of pseudo-labels & none & AG \\
OvDSGG \work{helsby2026ovdsgg} & boxes per frame & Grounding DINO backbone for open vocabularies & none & AG, base and novel classes \\
MoSA \work{wang2026mosa} & boxes per frame & CLIP features of pair regions; CLIP text embeddings of predicates & none & AG \\
VOST-SGG \work{sugandhika2025vostsgg} & boxes per frame & fine-tuned Qwen2.5-VL proposes queries & none & AG \\
SceneLLM \work{zhang2026scenellm} & boxes per frame & LLaMA reasons over quantized scene tokens & none & AG \\
HyperGLM \work{nguyen2025hyperglm} & boxes per frame & Mistral reads a hypergraph of entities and relation transitions & none & VSGR, PVSG, AG \\
SceneGraphVLM \work{makarov2026scenegraphvlm} & boxes per frame & Qwen3.5-0.8B writes each graph as text & none; identifiers restart in each frame & PSG, PVSG, AG \\
ORacle \work{ozsoy2024oracle} & triplets per time step & LLaVA writes each graph from multi-view images & text log of earlier triplets & 4D-OR \\
\subsep
RePro \work{gao2023repro} & trajectories & ALPro text encoder embeds relation prompts & closed-set detector and tracker & VidVRD, VidOR \\
OV-MMP \work{yang2024ovmmp} & trajectories & prompts on the image and text sides of CLIP & closed-set trajectory detector & VidVRD, VidOR \\
OpenVidVRD \work{liu2025openvidvrd} & trajectories & CLIP; region captions by BLIP-2 & closed-set detector and DeepSORT & VidVRD, VidOR \\
EOV-MMP \work{wang2025eovmmp} & trajectories & CLIP distilled into the detector; relation prompts & learned trajectory associator & VidVRD, VidOR \\
METOR \work{wang2025metor} & trajectories & frozen CLIP classifies objects and relations & trajectory regressed by each query & VidVRD, VidOR \\
LASER \work{huang2025laser} & trajectories & GPT-4 turns captions into specifications; fine-tuned CLIP or SigLIP labels & given tracks & OpenPVSG, 20BN, MUGEN \\
Cui et~al.\ \work{cui2026closer} & trajectories & fine-tuned MLLM writes tuples with times & SAM~3 after generation & AG, VidVRD, PVSG \\
TraSeR \work{gao2026svg2} & panoptic trajectories & Qwen2.5-VL writes relations with intervals & given trajectories & PVSG, VidOR, SVG2 \\
OVRE \work{tian2024ovre} & triplets per clip & CLIP encodes the clip; GPT-2 writes triplets & none & Moments-OVRE \\
\subsep
SAMJAM \work{li2025samjam} & masks per frame & Gemini writes each graph & SAM~2 masks matched by IoU & three EPIC-KITCHENS clips \\
Click2Graph \work{ruschel2025click2graph} & mask tubes & SAM~2.1 tracks the clicked subject & SAM~2.1 propagation & PVSG \\
4D-LLM \work{wu2025learning} & 4D mask tubes & LLM writes triplets with times; SAM~2 decodes masks & SAM~2 mask tubes & PSG4D-GTA, PSG4D-HOI \\
World SGG \work{worldsgg2026} & 3D boxes in the world frame & DINOv2 or DINOv3 features; data built with Grounding DINO and SAM~2 & annotated persistent 3D boxes & ActionGenome4D \\
\bottomrule
\end{tabularx}
\end{table*}

\paragraph{Relations in individual frames.}
Most video SGG methods with foundation models keep the per-frame formulation of Action Genome, and several are evaluated only on that dataset. NL-VSGG learns from video captions alone, with GPT-3.5 splitting each caption into temporally ordered sentences and a CLIP variant aligning each sentence with frames~\cite{kim2025nlvsgg}. Kang et~al.\ use Grounding DINO to find the instance that a pseudo-label refers to from a description of the relation, such as the cup that the person holds, and they learn how likely a pair of objects is to interact, which re-ranks triplets and gates attention between pairs~\cite{kang2026revisiting}. Methods for this formulation became open-vocabulary only recently. OvDSGG joins the open-vocabulary spatial backbone of OvSGTR, which is built on Grounding DINO, to the temporal module of OED~\cite{helsby2026ovdsgg,chen2024ovsgtr,wang2024oed}, and it splits the objects and predicates of Action Genome into base and novel classes for evaluation. MoSA adds features of the motion of each object pair and matches each relation feature to the CLIP text embeddings of the predicate classes~\cite{wang2026mosa}.

Language models have also entered the per-frame predictor, and some write the SG of each frame themselves. VOST-SGG initializes the queries of a one-stage model with the subjects, objects, predicates, and boxes that a fine-tuned Qwen2.5-VL proposes for each frame~\cite{sugandhika2025vostsgg}. SceneLLM quantizes the region features of each frame into scene tokens for an LLM and decodes the triplets from the output of the LLM with a Transformer predictor, so the LLM never writes text~\cite{zhang2026scenellm}. HyperGLM joins a graph of the entities in each frame and a graph of the transitions between relations into a hypergraph that Mistral-7B reads, so that one model both generates and anticipates SGs, and it contributes the VSGR dataset of third-person, egocentric, and aerial videos~\cite{nguyen2025hyperglm}. SceneGraphVLM has a VLM with 0.8 billion parameters write the SG of each frame as text, optionally conditioned on the SG of the previous frame, and trains it with rewards that penalize unsupported objects and relations (\Cref{fig:vidsgg}(d))~\cite{makarov2026scenegraphvlm}. It does not track objects, and its object identifiers restart from one in each frame. In operating rooms, ORacle has LLaVA write the SG of each time step from multi-view images and condenses the earlier SGs into a text log in its prompt, which is its only link between time steps~\cite{ozsoy2024oracle}. MM-OR and EgoExOR also build their SG models on LLaVA, MM-OR with audio, speech transcripts, robot logs, and tracking data in addition to multi-view RGB-D, and EgoExOR with egocentric and exocentric views recorded together~\cite{ozsoy2025mmor,ozsoy2025egoexor}.

\paragraph{Relations between trajectories.}
Open-vocabulary detection of video relations began earlier on VidVRD and VidOR, whose relations hold between two object trajectories over a time interval~\cite{shang2017vidvrd,shang2019vidor}. The first methods apply prompts only to the classification of relations and take the trajectories from a closed-set detector. RePro defined this task as Open-VidVRD and embeds learnable prompts, composed by the roles of subject and object and selected by the motion of the pair, with the text encoder of the video-language model ALPro~\cite{gao2023repro}. OV-MMP adds prompts on both the image and the text side of CLIP~\cite{yang2024ovmmp}, OpenVidVRD adds descriptions of regions written by BLIP-2~\cite{liu2025openvidvrd}, and Pei et~al.\ split the prompts of predicates into actions and spatial relations~\cite{pei2025decomposed}. Errors of the closed-set detector propagate to the relations~\cite{wang2025metor}, and later methods therefore make the objects open-vocabulary as well. EOV-MMP distills the visual encoder of CLIP into a query-based detector of objects in each frame and links its detections with a learned trajectory associator~\cite{wang2025eovmmp}, and METOR refines its object and relation queries against each other and regresses a whole trajectory from each object query~\cite{wang2025metor}.

Language models now write the relations of trajectories together with their intervals, and the trajectories still come from a tracker or are given. LASER has GPT-4 extract spatio-temporal logic specifications from captions as weak supervision and fine-tunes CLIP or SigLIP to label given object tracks and their relations~\cite{huang2025laser}. Cui et~al.\ fine-tune MLLMs to write the SG of a video as tuples with start and end times and then ground and track the objects with SAM~3~\cite{cui2026closer}. They also argue that recall alone hides low precision and add metrics such as a precision judged by an MLLM. TraSeR feeds a video and its panoptic trajectories to Qwen2.5-VL-3B through resamplers aligned with the trajectories and outputs all relations with their intervals in one pass~\cite{gao2026svg2}. OVRE gives up localization altogether, encoding a clip with CLIP and having GPT-2 write the action-centered relation triplets of the whole clip~\cite{tian2024ovre}.

\paragraph{Identity from masks.}
SAM~2 made mask tubes a source of identity across frames. SAMJAM has Gemini 2.0 Flash write the SG of each frame and matches each object by IoU to a mask that SAM~2 generates or propagates, so that object identifiers persist across frames, and it is evaluated on three egocentric kitchen clips~\cite{li2025samjam}. Click2Graph starts from one click on a subject, segments and tracks it with a frozen SAM~2.1, and then finds the objects that interact with it and labels their relations~\cite{ruschel2025click2graph}. The 4D-LLM of Wu et~al.\ generates 4D panoptic SGs end to end, with SAM~2 decoding the mask tube of each object that the LLM names, and it compensates for scarce 4D annotation by lifting 2D images with SG labels into pseudo-4D features for training~\cite{wu2025learning}.

\paragraph{Annotation by foundation models.}
Foundation models also produce the annotations of episodic SGs. SVG2 segments and tracks objects with SAM~2, describes each trajectory with Describe Anything, extracts names and attributes with GPT-4.1-nano, infers relations with GPT-5, and checks the labels with SAM~3~\cite{gao2026svg2}. This pipeline annotated over 636K videos, and human verification found 93.8\% of the objects and 85.4\% of the relations correct. SG-Ego annotates egocentric videos with spatio-temporal SGs, in which Qwen3.5 writes the triplets of each frame, Grounding DINO grounds them, and SAM~2 with DINOv2 matches objects across frames~\cite{pistilli2026glen}. In BARISTA, SAM~2 and SAM~3 only propose and propagate masks, and annotators review the masks and label the relations of 185 egocentric videos of coffee preparation~\cite{knab2026barista}. EASG-Bench has an LLM generate questions and answers from human-annotated egocentric action SGs~\cite{rodin2025easgbench,rodin2024easg}. SAM~2 also turns box annotations into masks, which lets TraSeR train on VidOR and VidVRD and USG-Par train one mask-based parser for text, images, videos, and 3D scenes~\cite{gao2026svg2,wu2025universal}.

\paragraph{Entities out of view.}
World SGG brings entities that are out of view into an episodic SG~\cite{worldsgg2026}. At each time step of a monocular video, it outputs an SG in the world frame that includes occluded and out-of-view objects (\Cref{fig:vidsgg}(c)), and one of its models implements object permanence with a buffer of features. Its dataset, ActionGenome4D, annotates world-frame boxes and relations for Action Genome videos, including those of temporarily unobserved objects, and it is built with feed-forward 3D reconstruction, Grounding DINO, and SAM~2 and corrected by hand. The models read the recorded video offline in both directions and assume that every object persists, so the SG keeps unobserved entities but never retracts any content.

\paragraph{Scene graphs as intermediate representations.}
Other systems build episodic SGs with foundation models as an intermediate step and score them only through the task that reads them (\Cref{sec:ch6}). Some answer questions about a video from an SG or an event graph that an MLLM writes~\cite{zhang2026chronograph,fei2024vot,cheng2026graphthinker,rege2026egagent,huang2025videomindpalace}, and others turn a human video of a manipulation task into a sequence of SGs that serves as the plan of the task~\cite{zhu2026orion,cui2025digknow,lee2026dexone2many}.

\subsection{Maintaining a Persistent Scene Graph}\label{sec:ch5-persistent}

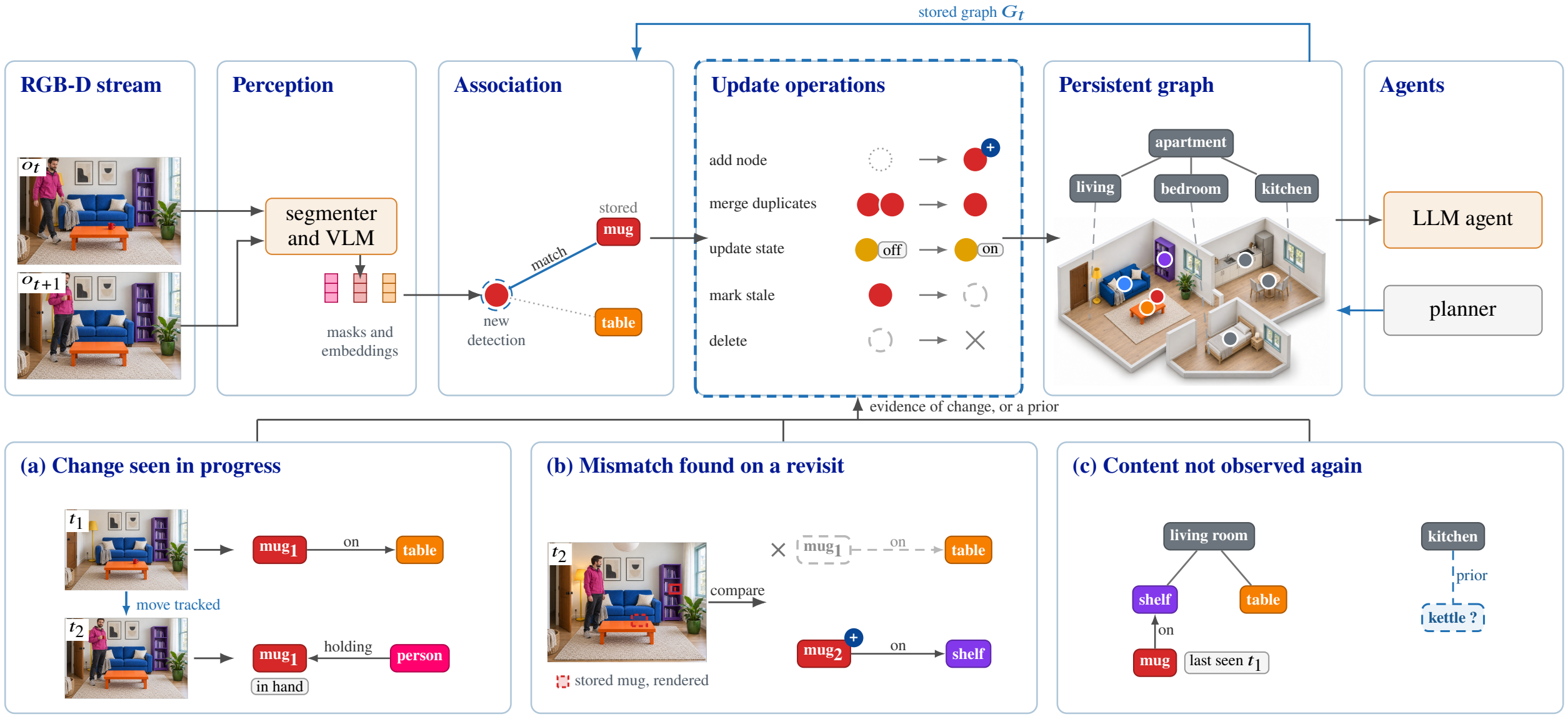
\begin{figure*}[!tp]
  \centering
  \resizebox{\textwidth}{!}{\input{figures/tikz/fig_online.tikz}}
  \caption{Online construction and maintenance of a persistent 3D scene graph. Top, the update loop of \Cref{eq:maintain}, with the update operations framed; bottom, the evidence for an update, (a) a change seen in progress, (b) a mismatch found on a revisit, and (c) content not observed again. Amber boxes are pretrained models, blue arrows feed the stored graph back to association and action outcomes back to the graph, and gray dashed nodes are no longer believed. Subscripts identify instances, + marks a created node, and the blue dashed node is placed by a prior. RGB-D, color and depth; VLM, vision-language model; LLM, large language model.}
  \label{fig:online}
\end{figure*}

A persistent SG raises the question of whether the content that it keeps still holds. Such an SG is built in the loop of \Cref{eq:maintain}, in which the system associates each new observation with the stored SG~\cite{wu2021scenegraphfusion,gu2024conceptgraphs,hughes2022hydra} and agents read the updated SG~\cite{wang2026thea,yin2024sgnav,ali2025graphpad} (\Cref{fig:online}, top). Nodes for objects out of view stay in the SG, and most systems update it as if only agents moved~\cite{rosinol2021kimera,hughes2022hydra}. How hard an update is depends on the evidence of change that the system has. The system may see a change as it happens, find on a revisit that the view contradicts the stored SG, or never observe an object again (\Cref{fig:online}, bottom).

\subsubsection{Changes Observed in Progress}\label{sec:s5-3-1}

When a change happens in view, a system can write it into the SG directly, and the difficulty is to keep the result (\Cref{fig:online}(a)). Hi-Dyna Graph fills dynamic subgraphs of human-object interactions from the video of environment cameras, with an open-vocabulary segmenter built on CLIP, a separate tracker, and a relation classifier as in PVSG~\cite{yang2023pvsg}, and an LLM reads the whole SG at regular intervals to decide whether to act~\cite{hou2025hidyna}. The dynamic part is cleared and rebuilt every 10 seconds while the global SG built offline stays fixed, so the system sees a person carry the mug away, but the result stays in the SG only until the next window. Social 3D SGs add humans with attributes, activities, and open-vocabulary relations to objects and to other humans with a VLM and an LLM, but they assume a nearly static scene and are not updated once built~\cite{bartoli2026social}.

Actions in view also change the states of objects. We call a condition that holds of an object now and changes with use, such as open, closed, or locked, an \emph{object state}. Embodied VideoAgent keeps a persistent memory of objects whose support and containment relations are computed from 3D boxes~\cite{fan2025embodiedvideoagent}. A video-language model narrates the action of the camera wearer every two seconds, GPT-4o extracts the objects from each narration, and a VLM matches each action to an object in the memory and sets the state of that object, for example to open, closed, or in hand.

The outcomes of a robot's own actions are also changes that the system sees. RoboEXP has GPT-4V propose which objects to open or move and the preconditions of each action, and it adds the edges from an action to the objects that the action revealed only after executing the action~\cite{jiang2024roboexp}. MessyMem has a VLM analyze frames before and after an interaction and writes the properties and outcomes that only interaction reveals, such as a locked cabinet, into a persistent SG, so that later tasks reuse them~\cite{banwasi2026messymem}. These systems record only the changes that happen while they observe.

\subsubsection{Changes Detected on Revisit}\label{sec:s5-3-2}

\begin{figure*}[!tp]
  \centering
  \resizebox{\textwidth}{!}{\input{figures/tikz/fig_twotimes.tikz}}
  \caption{One room at two times and its maintained graph. (a, b) The same view at $t_1$ and $t_2$; (c) the graph at $t_1$; (d) the graph at $t_2$, maintained from $t_1$. Colors identify objects, and attribute tags give object states. In (d), + marks added nodes and bold blue arrows added relations, whereas gray dashed elements are stale content to be retired.}
  \label{fig:twotimes}
\end{figure*}
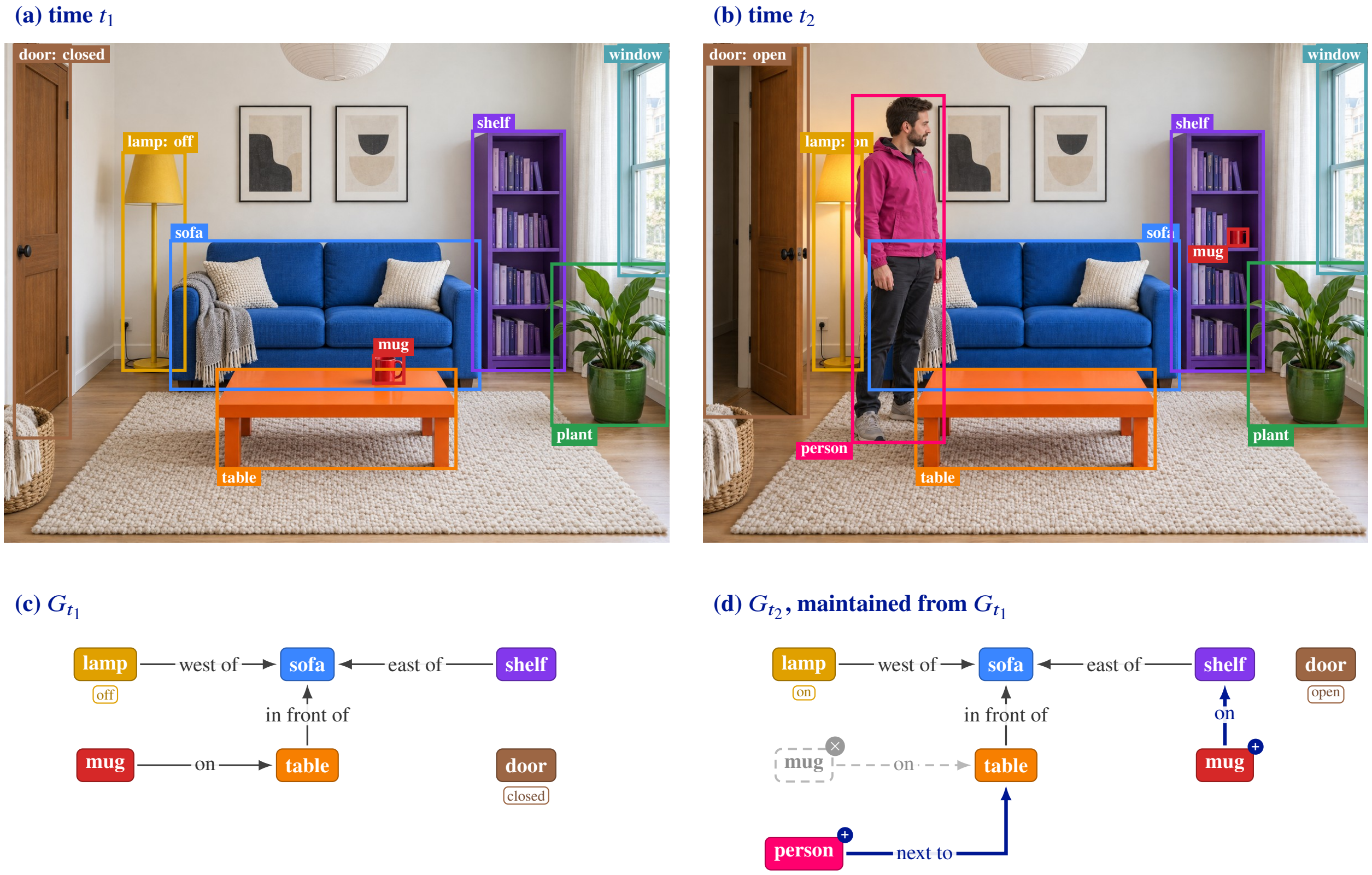

A system that finds on a revisit that its view contradicts its memory has to decide whether its earlier estimate was wrong or the environment has changed. Mapping pipelines that only add and merge nodes, such as that of ConceptGraphs~\cite{gu2024conceptgraphs}, have no step for objects that move. If the mug is moved to the shelf between two visits (\Cref{fig:twotimes}), such a pipeline adds a second mug node on the shelf and keeps the first with its \emph{on table} edge, which a maintained SG would retire. DovSG relocalizes the camera in its stored map, projects its stored voxels into the new view, deletes those whose depth or color differs beyond a threshold, and recomputes relations only for the affected objects and their parents and siblings~\cite{yan2025dovsg}.

SGs that represent objects with 3D Gaussians render each stored object into the current view and compare it with the image (\Cref{fig:online}(b)). DynamicGSG, DGSG-Mind, and DSG score the objects that are mostly in view by the structural similarity index (SSIM), which DGSG-Mind combines with depth and CLIP features, and they delete the objects that differ~\cite{ge2025dynamicgsg,ge2026dgsgmind,liao2026dsg}. DSG marks an object whose score falls between two thresholds as uncertain and checks it again from an optimized virtual viewpoint. LOST-3DSG compares objects by word and sentence embeddings of the labels and attributes that GPT-5-mini extracts, in place of CLIP features~\cite{ferraina2026lost3dsg}. When an object appears at a new position, it marks the object at the old position as uncertain and creates a new instance, and while tracking it deletes objects that should have been visible but were not detected. Olivastri et~al.\ use GPT-4 to parse what people say and combine the statements with the robot's own pick-and-place actions and with RGB-D comparisons to add, remove, or move nodes, and a time-decay prior flags objects to look at again~\cite{olivastri2024multimodal}.

Foundation models supply these methods with open-vocabulary detections, attributes, and relations, and the evidence of change still comes from relocalization, rendering, and geometric consistency, as in Khronos~\cite{schmid2024khronos}. The methods delete only objects that an observation in view contradicts and keep objects that are merely out of view. They separate an error in the earlier estimate from a real move only in part. After relocalization, a difference in view counts as a change, and an error in the earlier estimate and a real move both lead to deleting the old node and creating a new one. A moved object thus receives a new identity in DynamicGSG, DGSG-Mind, DSG, and LOST-3DSG~\cite{ge2025dynamicgsg,ge2026dgsgmind,liao2026dsg,ferraina2026lost3dsg}, and identity survives a move only where a method such as Lost \& Found tracks the move itself~\cite{behrens2025lostfound}.

\subsubsection{Beliefs about Unobserved Content}\label{sec:s5-3-3}

For content that has not been observed again or has never been observed, foundation models add commonsense priors to the statistics learned from annotated scenes (\Cref{fig:online}(c)). Saucedo et~al.\ ask an LLM which object classes each type of room contains and feed the resulting matrix of rooms and classes to a graph convolutional network, which estimates where in each room an unseen class may be~\cite{saucedo2025commonsense}. EPoG keeps known and unknown objects in a belief graph and has an LLM predict the room and receptacle of each unseen object~\cite{yang2026epog}. It estimates the location again when the object is not found there and derives its actions from the edits between the belief graph and a goal graph, and it is evaluated in simulated houses and in two real runs that leave perception out. Content that was observed and not seen again rarely carries a belief. An agent may record when each object was last seen~\cite{wang2026thea}, and the time-decay prior of Olivastri et~al.\ only flags objects to revisit and has not been evaluated~\cite{olivastri2024multimodal}.

\subsection{Synthesis and Open Challenges}\label{sec:ch5-synthesis}

Foundation models improved the labels and supervision of episodic SGs and gave persistent SGs open vocabularies and commonsense priors, but identity over time and the evidence of change still come from tracking, relocalization, and geometric comparison (\Cref{tab:ch5-episodic,tab:ch5-compare}). Most persistent SGs use one kind of evidence, a change seen as it happens, a mismatch found on a revisit, or a prior for content not observed. Olivastri et~al.\ combine statements, actions, and RGB-D comparisons but evaluate only in simulation~\cite{olivastri2024multimodal}, and a moved object keeps its node only where the move is tracked~\cite{behrens2025lostfound}. The systems that act record the outcome of an action only after executing it~\cite{jiang2024roboexp,banwasi2026messymem}. Each method evaluates its updated SG with a protocol of its own, and Dyn-THOR, the one benchmark for updates of 3D SGs that we found, scores only the SG that results from each update~\cite{liao2026dsg}.

\begin{table*}[!tp]
\centering
\caption{Representative persistent scene graphs that handle change or unobserved content, grouped into task-specific methods, methods with foundation models that see changes in progress or detect them on a revisit, and methods with foundation models that hold beliefs about unobserved content; icons repeat the input modality. \emph{Evidence} names what tells the system that something changed or what supplies its belief, \emph{Update} what the system does to the scene graph, and \emph{Moved object} whether an object moved between observations keeps its node (\cmark) or receives a new one (\xmark); \qmark, not stated; \empt, not applicable. SSIM, structural similarity; VLM, vision-language model; LLM, large language model.}
\label{tab:ch5-compare}
\renewcommand{\arraystretch}{1.0}
\footnotesize
\setlength{\tabcolsep}{3.5pt}
\sgzebra
\begin{tabularx}{\textwidth}{P{2.5cm} P{2.7cm} P{3.0cm} L C{1.15cm} P{3.0cm}}
\toprule
\rowcolor{HeaderBlue}
\colhead{Method} & \colhead{Input} & \colhead{Evidence} & \colhead{Update} & \colhead{Moved object} & \colhead{Evaluation of the update} \\
\midrule
Lost \& Found \work{behrens2025lostfound} & \mvideo~egocentric video, hand tracking & hand-object contact and hand positions & move node by 6-DoF pose, add containment edge & \cmark & pose error on own recordings; robot retrieval \\
3D VSG \work{looper2023threedvsg} & \mthreed~3RScan scans & learned change probability & none; chooses objects to revisit & \empt & 3RScan; planning time \\
Belief SG \work{saucedo2024belief} & \mthreed~partial 3D SG & learned class expectation per room & add blind nodes & \empt & object search in simulation; field test \\
Hu et~al.\ \work{hu2026sgprediction} & \mthreed~partial 3D SG & graph diffusion prior & add rooms, connections, objects & \empt & 3D-FRONT, Matterport3D \\
\subsep
Hi-Dyna Graph \work{hou2025hidyna} & \mvideo~environment cameras & tracked human-object interactions & rebuild dynamic subgraph every 10\,s & \qmark & robot deployment \\
Embodied VideoAgent \work{fan2025embodiedvideoagent} & \mvideo~egocentric video, depth, pose & narrated actions matched by a VLM & set object state & \qmark & Ego4D-VQ3D, OpenEQA, EnvQA \\
RoboEXP \work{jiang2024roboexp} & \mrgbd~RGB-D, own actions & outcomes of own actions; depth tests & add revealed objects and action edges & \qmark & real-robot exploration; graph edit distance \\
MessyMem \work{banwasi2026messymem} & \mrgbd~RGB-D, own actions & interaction outcomes judged by a VLM & write properties and outcomes & \qmark & 25-task simulation, real robot; ablation \\
DovSG \work{yan2025dovsg} & \mrgbd~RGB-D on revisit & relocalization; depth and color differences & delete, fuse, recompute local relations & \qmark & real robot, three kinds of change \\
DynamicGSG \work{ge2025dynamicgsg} & \mrgbd~RGB-D on revisit & rendering, SSIM & delete and re-create & \xmark & real lab, 30 scenes \\
DGSG-Mind \work{ge2026dgsgmind} & \mrgbd~RGB-D on revisit & rendering; depth, SSIM, CLIP & delete and re-create & \xmark & real robots, 50 changes \\
DSG \work{liao2026dsg} & \mrgbd~RGB-D on revisit & rendering, SSIM; second viewpoint & classify stable, uncertain, missing, appeared & \xmark & Dyn-THOR, 3RScan, real scenes \\
LOST-3DSG \work{ferraina2026lost3dsg} & \mrgbd~RGB-D on revisit & label match at a new position; missed detections & mark uncertain and add instance; delete & \xmark & real robot, three scenes \\
Olivastri et~al.\ \work{olivastri2024multimodal} & \mrgbd~RGB-D, statements, own actions & statements, actions, RGB-D comparison & add, remove, move & \qmark & simulation, one mission \\
\subsep
Saucedo et~al.\ \work{saucedo2025commonsense} & \mthreed~partial 3D SG & LLM ontology as prior & place nodes of unseen classes & \empt & distribution distances on Matterport3D \\
EPoG \work{yang2026epog} & \mthreed~belief graph & LLM prediction & update belief graph & \empt & simulated houses; two real runs \\
\bottomrule
\end{tabularx}
\end{table*}

For temporal insufficiency, navigation and manipulation with moved objects reach L2 (\Cref{sec:sufficiency}). DovSG, DynamicGSG, and DGSG-Mind update object positions online on real robots after relocalization~\cite{yan2025dovsg,ge2025dynamicgsg,ge2026dgsgmind}, but no experiment isolates what the SG contributes, and DovSG is compared only with another complete system. Questions about the current state of a video also reach L2, since Embodied VideoAgent updates its memory from the observations and no experiment removes the memory~\cite{fan2025embodiedvideoagent}. Beliefs about content not observed again or never observed stay at L1, because their priors come from annotated scenes or language models and no method uses the time of the last observation to revise a belief.

\paragraph{Identity of moved objects.}
Recognizing that an object found at a new place is one that the SG already holds remains open, and four of the five persistent SGs in \Cref{tab:ch5-compare} that state what happens to a moved object give it a new node. Change detection on a revisit compares each stored object only with its old position, and only Lost \& Found follows the move itself, by tracking the interaction of a hand with the object~\cite{behrens2025lostfound}. Before it creates a node for an object that has appeared, an SG could compare the object by appearance and attributes with the nodes that it deleted recently. The mug found on the shelf would then take over the node and history of the mug missing from the table.

\paragraph{Retirement of stale content.}
How long remembered content can be trusted without a new observation is an open question, and persistent SGs rarely decide when it stops being true. Change detectors remove a node only when its object should be visible and is missing, so a relation that is never observed again stays in the SG, and the time of the last observation is recorded~\cite{wang2026thea} but not used. Each node and edge could carry a belief and the time of its last confirmation, so that a planner can tell observed from remembered content. An SG could, for example, lower its belief in \emph{mug on table} as time passes, at a rate learned from how often such objects move, and look again before a plan depends on the edge.

\paragraph{Object states over repeated visits.}
Keeping object states up to date across visits is an open problem that lacks a shared evaluation, and few persistent SGs attempt it. States entered the schemas of persistent SGs only recently and are written from narrations or from the outcomes of interaction~\cite{fan2025embodiedvideoagent,banwasi2026messymem}. 3DSSG annotates the object states in each rescan of a room~\cite{wald2020threedssg}, but none of these systems is evaluated on it, so each estimator is tested on its own data and estimators cannot be compared. The state vocabulary could be chosen by what sensors can estimate online, and state annotation could be shared across tasks. One annotated recording of drawers opened and closed over several visits to a kitchen, for example, would allow one estimator to be scored for navigation, manipulation, and question answering on the same reference.

%% file: figures/tikz/fig_twoproblems.tikz
\begin{tikzpicture}[font=\scriptsize,
  frame/.style={draw=RuleBlue, fill=white, minimum width=0.58cm, minimum height=0.44cm, inner sep=0pt},
  box/.style={draw=RuleBlue, fill=GroupBlue, rounded corners=2pt, align=center, minimum height=0.72cm, inner xsep=5pt, font=\footnotesize},
  gbox/.style={draw=RuleBlue, fill=white, rounded corners=2pt, minimum width=1.75cm, minimum height=1.25cm},
  flow/.style={-{Latex[length=1.8mm]}, draw=epiccolor, line width=0.55pt},
  rowlab/.style={font=\footnotesize\bfseries, text=epiccolor, anchor=east, align=right},
  note/.style={font=\scriptsize, text=MutedText, align=center},
  gnode/.style={circle, fill=Qthree, draw=epiccolor, inner sep=0pt, minimum size=5pt},
  stale/.style={circle, fill=black!12, draw=black!40, inner sep=0pt, minimum size=5pt},
  unc/.style={circle, fill=white, draw=epiccolor, densely dashed, inner sep=0pt, minimum size=7pt, font=\tiny},
  gedge/.style={draw=epiccolor, line width=0.5pt},
  ival/.style={draw=Qfour, line width=1.8pt},
]
\node[rowlab] at (1.6,0) {temporal\\ description\\ {\normalfont\scriptsize(episodic)}};
\foreach \i in {0,...,9}{\node[frame] (f\i) at (2.15+0.66*\i,0) {};}
\node[note, below=0.12cm of f4, xshift=0.33cm] {complete clip $o_{1:T}$};
\node[box, right=0.55cm of f9] (parse) {relation\\ detection};
\node[gbox, right=0.55cm of parse, minimum width=6.475cm] (G) {};
\node[gnode] (ga) at ($(G.center)+(-2.3,0.32)$) {};
\node[gnode] (gb) at ($(G.center)+(0.0,0.32)$) {};
\node[gnode] (gc) at ($(G.center)+(2.3,0.32)$) {};
\draw[gedge] (ga)--(gb) (gb)--(gc);
\draw[draw=MutedText, line width=0.3pt] ($(G.center)+(-2.85,-0.2)$) -- ($(G.center)+(2.85,-0.2)$);
\draw[ival] ($(G.center)+(-2.3,-0.2)$) -- ($(G.center)+(-0.55,-0.2)$);
\draw[ival] ($(G.center)+(0.45,-0.2)$) -- ($(G.center)+(2.3,-0.2)$);
\node[note, below=0.04cm of G] {$G_{1:T}$};
\draw[flow] (f9)--(parse); \draw[flow] (parse)--(G);
\draw[draw=RuleBlue, dashed] (0,-1.25) -- (17.55,-1.25);
\node[rowlab] at (1.6,-2.55) {state\\ maintenance\\ {\normalfont\scriptsize(persistent)}};
\node[frame] (o1) at (2.2,-2.55) {}; \node[note, below=0.06cm of o1] {$o_1$};
\node[box, right=0.4cm of o1] (u1) {update};
\node[gbox, right=0.4cm of u1] (G1) {};
\node[gnode] (a1) at ($(G1.center)+(-0.4,0.25)$) {}; \node[gnode] (b1) at ($(G1.center)+(0.4,0.25)$) {}; \node[gnode] (c1) at ($(G1.center)+(0,-0.3)$) {};
\draw[gedge] (a1)--(b1) (b1)--(c1);
\node[note, below=0.04cm of G1] {$G_1$};
\node[frame, right=0.4cm of G1] (o2) {}; \node[note, below=0.06cm of o2] {$o_2$};
\node[box, right=0.4cm of o2] (u2) {update};
\node[note, above=0.08cm of u2] {$(G_1,o_2)\mapsto G_2$};
\node[gbox, right=0.4cm of u2] (G2) {};
\node[gnode] (a2) at ($(G2.center)+(-0.45,0.25)$) {}; \node[gnode] (b2) at ($(G2.center)+(0.35,0.25)$) {}; \node[gnode] (c2) at ($(G2.center)+(-0.05,-0.3)$) {}; \node[gnode] (d2) at ($(G2.center)+(0.6,-0.3)$) {};
\draw[gedge] (a2)--(b2) (b2)--(c2) (b2)--(d2);
\node[note, below=0.04cm of G2] {$G_2$};
\node[frame, right=0.4cm of G2] (o3) {}; \node[note, below=0.06cm of o3] {$o_3$};
\node[box, right=0.4cm of o3] (u3) {update};
\node[gbox, right=0.4cm of u3, minimum width=3.3cm] (G3) {};
\node[stale] (a3) at ($(G3.center)+(-1.2,0.25)$) {};
\node[gnode] (b3) at ($(G3.center)+(-0.4,0.25)$) {};
\node[gnode] (c3) at ($(G3.center)+(-0.8,-0.3)$) {};
\node[unc] (d3) at ($(G3.center)+(0.1,-0.3)$) {?};
\draw[gedge, draw=black!35, densely dashed] (a3)--(b3); \draw[gedge] (b3)--(c3); \draw[gedge, densely dashed] (b3)--(d3);
\node[note, anchor=west] at ($(a3)+(-0.1,0.28)$) {stale};
\node[note, anchor=west] at ($(d3)+(0.18,0)$) {uncertain};
\node[note, below=0.04cm of G3] {$G_3$, estimate of now};
\draw[flow] (o1)--(u1); \draw[flow] (u1)--(G1); \draw[flow] (G1)--(o2); \draw[flow] (o2)--(u2); \draw[flow] (u2)--(G2); \draw[flow] (G2)--(o3); \draw[flow] (o3)--(u3); \draw[flow] (u3)--(G3);
\end{tikzpicture}

%% file: figures/tikz/fig_vidsgg.tikz
\begin{tikzpicture}[font=\sffamily\scriptsize,
  gsm/.style={gnode=#1, font=\sffamily\bfseries\tiny, minimum height=0.3cm, inner xsep=2pt, inner ysep=1pt},
  gocc/.style={rounded corners=2pt, fill=#1!15, draw=#1, densely dashed, line width=0.6pt, text=#1!75!black, font=\sffamily\bfseries\tiny, minimum height=0.3cm, inner xsep=2pt, inner ysep=1pt},
  relsm/.style={-{Latex[length=1.2mm]}, draw=black!70, line width=0.5pt},
  elabt/.style={font=\sffamily\tiny, text=black!80, inner sep=0.8pt},
  trk/.style={draw=none, fill=#1, rounded corners=0.6pt},
]
\def\aF{0.6530}
\foreach \k/\x/\cap in {1/0/{mug on table},2/3.15/{person enters},3/6.3/{person holds mug},4/9.45/{mug on shelf}}{
  \scenepanel{F\k}{vid\k.jpg}{2.95}{\x,0}
  \node[mnote, anchor=north] at (F\k.south) {\textbf{\k}\enspace \cap};
}
\foreach \k in {1,2,3,4}{
  \begin{sceneframe}{F\k}{2.95}{\aF}
    \input{\figdir/scenes/vid\k_coords}
    \objboxonly{f\k}{table}{oTable}\objboxonly{f\k}{shelf}{oShelf}\objboxonly{f\k}{mug}{oMug}
  \end{sceneframe}}
\foreach \k in {2,3,4}{
  \begin{sceneframe}{F\k}{2.95}{\aF}
    \objboxonly{f\k}{person}{oPerson}
  \end{sceneframe}}
\draw[fl, draw=black!45] (0,-0.42) -- (12.2,-0.42) node[mnote, anchor=west] {time};
\node[mdata] (clip) at (14.75,1.72) {recorded clip $o_{1:T}$};
\node[mfocus, minimum width=2.9cm, minimum height=0.6cm, align=center] (phi) at (14.75,0.85) {model $\phi$, one of (a)--(d)};
\node[mdata] (out) at (14.75,-0.02) {episodic graph $G_{1:T}$};
\draw[fl] (clip) -- (phi); \draw[fl] (phi) -- (out);
\def\pw{8.4}
\foreach \k/\x/\y/\h in {a/0/-0.8/2.95,b/8.6/-0.8/2.95,c/0/-3.95/2.85,d/8.6/-3.95/2.85}{
  \node[mpanel, minimum width=\pw cm, minimum height=\h cm, anchor=north west] (P\k) at (\x,\y) {};}
\mtitle{Pa}{(a) Per-frame graphs}{STTran, TRACE, TEMPURA, DSG-DETR, OED}
\begin{scope}[shift={(0,-0.8)}]
  \fill[Qfour!10, rounded corners=2pt] (2.28,-1.18) rectangle (2.88,-2.62);
  \foreach \k/\y in {1/-0.98,2/-1.45,3/-1.92,4/-2.39}{
    \node[thumb] (a\k) at (0.62,\y) {\includegraphics[width=0.66cm]{\figdir/scenes/vid\k.jpg}};
    \node[font=\sffamily\bfseries\tiny, text=MutedText] at (0.14,\y) {\k};
    \featvec{2.58,{\y+0.1}}{Qthree}
  }
  \node[mlearn, minimum width=0.95cm, minimum height=1.85cm, font=\sffamily\tiny] (sp) at (1.7,-1.685) {spatial\\ encoder\\ in each\\ frame};
  \node[mlearn, minimum width=1.05cm, minimum height=1.85cm, font=\sffamily\tiny] (tp) at (3.6,-1.685) {temporal\\ decoder};
  \foreach \k/\y in {1/-0.98,2/-1.45,3/-1.92,4/-2.39}{
    \draw[fl] (a\k.east) -- (sp.west |- 0,\y);
    \draw[fl] (sp.east |- 0,\y) -- (2.46,\y);
    \draw[fl] (2.7,\y) -- (tp.west |- 0,\y);
    \draw[fl] (tp.east |- 0,\y) -- (4.35,\y);
  }
  \foreach \k/\y in {1/-0.98,2/-1.45,3/-1.92,4/-2.39}{\node[mnote, anchor=west] at (4.37,\y) {$G_{\k}$};}
  \node[gsm=oMug] (m1) at (5.35,-0.98) {mug};
  \node[gsm=oTable] (t1) at (7.15,-0.98) {table};
  \draw[relsm] (m1) -- node[elabt, above] {on} (t1);
  \node[gsm=oMug] (m2) at (5.35,-1.45) {mug};
  \node[gsm=oTable] (t2) at (7.15,-1.45) {table};
  \node[gsm=oPerson] (p2) at (7.92,-1.45) {person};
  \draw[relsm] (m2) -- node[elabt, above] {on} (t2);
  \node[gsm=oPerson] (p3) at (5.5,-1.92) {person};
  \node[gsm=oMug] (m3) at (7.15,-1.92) {mug};
  \draw[relsm] (p3) -- node[elabt, above] {holding} (m3);
  \node[gsm=oMug] (m4) at (5.35,-2.39) {mug};
  \node[gsm=oShelf] (s4) at (7.15,-2.39) {shelf};
  \draw[relsm] (m4) -- node[elabt, above] {on} (s4);
  \draw[draw=Qfour, rounded corners=2pt, line width=0.6pt] (4.82,-1.7) rectangle (7.7,-2.14);
\end{scope}
\mtitle{Pb}{(b) Tracklets and mask tubes}{VidVRD, VidOR, PVSG, PSG-4D}
\begin{scope}[shift={(8.6,-0.8)}]
  \foreach \k in {1,2,3,4}{\draw[draw=black!18, densely dotted] ({1.9+2.0*(\k-1)},-0.8) -- ({1.9+2.0*(\k-1)},-2.5);}
  \foreach \lab/\c/\s/\y in {person/oPerson/3.35/-0.92,mug/oMug/1.9/-1.13,table/oTable/1.9/-1.34,shelf/oShelf/1.9/-1.55}{
    \node[mlab, font=\sffamily\tiny, anchor=east] at (1.75,\y) {\lab};
    \fill[trk=\c] (\s,{\y-0.055}) rectangle (7.9,{\y+0.055});
  }
  \foreach \lab/\s/\e/\y in {{mug on table}/1.9/4.9/-1.85,{person holding mug}/4.9/6.9/-2.07,{mug on shelf}/6.9/7.9/-2.29}{
    \fill[trk=black!60] (\s,{\y-0.055}) rectangle (\e,{\y+0.055});
    \node[mlab, font=\sffamily\tiny, anchor=east] at ({\s-0.06},\y) {\lab};
  }
  \draw[draw=black!50, line width=0.4pt] (1.9,-2.5) -- (7.9,-2.5);
  \foreach \k in {1,2,3,4}{
    \draw[draw=black!50, line width=0.4pt] ({1.9+2.0*(\k-1)},-2.5) -- ({1.9+2.0*(\k-1)},-2.56);
    \node[font=\sffamily\tiny, text=MutedText, anchor=north, inner sep=1pt] at ({1.9+2.0*(\k-1)},-2.56) {\k};}
  \node[font=\sffamily\tiny, text=MutedText, anchor=east, inner sep=1pt] at (1.75,-2.5) {frame};
\end{scope}
\mtitle{Pc}{(c) World scene graph}{World SGG}
\begin{scope}[shift={(0,-3.95)}]
  \foreach \k in {1,2,3,4}{\draw[draw=black!18, densely dotted] ({1.05+1.15*(\k-1)},-0.8) -- ({1.05+1.15*(\k-1)},-2.38);}
  \fill[black!6] (3.62,-0.8) rectangle (4.22,-2.38);
  \node[font=\sffamily\tiny, text=MutedText, anchor=south, inner sep=1pt] at (3.92,-0.8) {occluded};
  \foreach \lab/\c/\s/\y in {person/oPerson/2.2/-1.0,table/oTable/1.05/-1.66,shelf/oShelf/1.05/-1.99}{
    \node[mlab, font=\sffamily\tiny, anchor=east] at (0.95,\y) {\lab};
    \fill[trk=\c] (\s,{\y-0.055}) rectangle (4.75,{\y+0.055});
  }
  \node[mlab, font=\sffamily\tiny, anchor=east] at (0.95,-1.33) {mug};
  \fill[trk=oMug] (1.05,-1.385) rectangle (3.62,-1.275);
  \draw[draw=oMug, fill=oMug!18, densely dashed, line width=0.5pt, rounded corners=0.6pt] (3.62,-1.385) rectangle (4.22,-1.275);
  \fill[trk=oMug] (4.22,-1.385) rectangle (4.75,-1.275);
  \draw[draw=Qfour, line width=0.6pt] (3.92,-0.92) -- (3.92,-2.38);
  \draw[draw=black!50, line width=0.4pt] (1.05,-2.38) -- (4.75,-2.38);
  \foreach \k in {1,2,3,4}{
    \draw[draw=black!50, line width=0.4pt] ({1.05+1.15*(\k-1)},-2.38) -- ({1.05+1.15*(\k-1)},-2.44);
    \node[font=\sffamily\tiny, text=MutedText, anchor=north, inner sep=1pt] at ({1.05+1.15*(\k-1)},-2.44) {\k};}
  \node[font=\sffamily\tiny, text=Qfour, anchor=north, inner sep=1pt] at (3.92,-2.44) {$t$};
  \node[font=\sffamily\tiny, text=MutedText, anchor=east, inner sep=1pt] at (0.95,-2.38) {frame};
  \draw[fl] (4.95,-1.5) -- (5.35,-1.5);
  \fill[black!3, draw=black!20, line width=0.4pt, rounded corners=2pt] (5.5,-0.8) rectangle (8.2,-2.3);
  \draw[-{Latex[length=1mm]}, draw=black!45, line width=0.4pt] (5.62,-2.18) -- (5.98,-2.18);
  \draw[-{Latex[length=1mm]}, draw=black!45, line width=0.4pt] (5.62,-2.18) -- (5.62,-1.82);
  \node[gsm=oPerson] (wp) at (6.1,-1.1) {person};
  \node[gocc=oMug] (wm) at (7.75,-1.1) {mug};
  \node[gsm=oTable] (wt) at (6.75,-1.85) {table};
  \node[gsm=oShelf] (ws) at (7.75,-1.75) {shelf};
  \draw[relsm] (wp) -- node[elabt, above] {holding} (wm);
  \node[mnote, anchor=north] at (6.85,-2.32) {graph at $t$ in the world frame};
\end{scope}
\mtitle{Pd}{(d) Weak supervision and MLLMs}{LASER, NL-VSGG, SceneGraphVLM}
\begin{scope}[shift={(8.6,-3.95)}]
  \draw[draw=RuleBlue, densely dotted] (4.2,-0.75) -- (4.2,-2.65);
  \node[mdata, font=\sffamily\tiny] (cap) at (1.0,-1.05) {``a person puts\\ the mug on\\ the shelf''};
  \node[mdata, font=\sffamily\tiny] (spec) at (3.05,-1.05) {$\exists t$: on(mug,\\ shelf) at $t$};
  \draw[fl] (cap) -- (spec);
  \node[mlearn, font=\sffamily\tiny, minimum height=0.45cm] (vm) at (0.95,-2.2) {video scene\\ graph model};
  \node[mloss, font=\sffamily\tiny] (al) at (3.05,-2.2) {align};
  \draw[fl] (spec) -- (al);
  \draw[fl] (vm) -- node[elabt, above] {graphs} (al);
  \draw[fltrain] (al.south) -- ++(0,-0.22) -| (vm.south);
  \node[thumb] (d3) at (4.85,-1.05) {\includegraphics[width=0.85cm]{\figdir/scenes/vid3.jpg}};
  \node[mfm, font=\sffamily\tiny, minimum height=0.45cm] (vlm) at (6.0,-1.05) {MLLM};
  \node[mdata, font=\ttfamily\tiny, align=left] (ser) at (7.45,-1.05) {person\\ holding mug;\\ mug on shelf};
  \draw[fl] (d3) -- (vlm); \draw[fl] (vlm) -- (ser);
  \node[mloss, font=\sffamily\tiny] (rw) at (7.3,-2.2) {reward penalizes\\ unsupported items};
  \draw[fl] (ser) -- (ser |- rw.north);
  \draw[fltrain] (rw.west) -| (vlm.south);
\end{scope}
\end{tikzpicture}

%% file: figures/tikz/fig_online.tikz
\begin{tikzpicture}[font=\sffamily\scriptsize,
  mproc/.style={draw=black!45, fill=black!4, rounded corners=2pt, align=center, font=\sffamily\scriptsize, inner xsep=3pt, inner ysep=2.5pt, minimum height=0.55cm},
  gsm/.style={gnode=#1, font=\sffamily\bfseries\tiny, minimum height=0.3cm, inner xsep=2pt, inner ysep=1pt},
  gempty/.style={circle, draw=black!40, densely dotted, line width=0.5pt, inner sep=0pt, minimum size=7pt},
  gstale/.style={circle, fill=white, draw=oStale, densely dashed, line width=0.7pt, inner sep=0pt, minimum size=7pt},
  badge/.style={circle, fill=Qfive, text=white, font=\sffamily\bfseries\tiny, inner sep=0pt, minimum size=6pt},
  stag/.style={concept, font=\sffamily\tiny, inner xsep=1.5pt, inner ysep=0.8pt},
  oplab/.style={font=\sffamily\tiny, text=black!85, anchor=west, inner sep=0pt},
  elabt/.style={font=\sffamily\tiny, text=black!80, inner sep=0.8pt},
  opar/.style={-{Latex[length=1.2mm]}, draw=black!55, line width=0.5pt},
  gdel/.style={rounded corners=2pt, fill=white, draw=oStale, densely dashed, line width=0.7pt, text=black!45, font=\sffamily\bfseries\tiny, minimum height=0.3cm, inner xsep=2pt, inner ysep=1pt},
  gprior/.style={rounded corners=2pt, fill=Qfour!8, draw=Qfour, densely dashed, line width=0.6pt, text=Qfour!80!black, font=\sffamily\bfseries\tiny, minimum height=0.3cm, inner xsep=2pt, inner ysep=1pt},
  relsm/.style={-{Latex[length=1.2mm]}, draw=black!70, line width=0.5pt},
  relold/.style={-{Latex[length=1.2mm]}, draw=oStale, densely dashed, line width=0.6pt},
  tlab/.style={font=\sffamily\tiny, fill=white, inner sep=1pt, anchor=north west},
]
\def\onlstage#1#2#3{%
  \node[mptitle] (#1-t) at ($(#1.north west)+(0.17,-0.17)$) {#2};
}
\def\aA{0.6092}\def\aF{0.6530}\def\aT{0.75}
\def\ph{3.7}
\foreach \k/\x/\w in {S1/0/2.1,S2/2.35/2.2,S3/4.8/2.6,S5/11.5/3.3,S6/15.05/2.2}{
  \node[mpanel, minimum width=\w cm, minimum height=\ph cm, anchor=south west] (\k) at (\x,0) {};}
\node[mpanel, minimum width=3.6cm, minimum height=\ph cm, anchor=south west] (S4) at (7.65,0) {};
\draw[mfocus] (S4.south west) rectangle (S4.north east);
\onlstage{S1}{RGB-D stream}{SceneGraphFusion,\\ Hydra}
\onlstage{S2}{Perception}{ConceptGraphs,\\ TrackGraph}
\onlstage{S3}{Association}{SceneGraphFusion,\\ ConceptGraphs, NoPA, PUF}
\onlstage{S4}{Update operations}{DovSG, DynamicGSG,\\ LOST-3DSG, Thea}
\onlstage{S5}{Persistent graph}{Hydra, Clio, PORTER}
\onlstage{S6}{Agents}{Thea, SG-Nav,\\ GraphPad}
\node[thumb] (o1) at (1.05,2.05) {\includegraphics[width=1.8cm]{\figdir/scenes/vid2.jpg}};
\node[thumb] (o2) at (1.05,0.78) {\includegraphics[width=1.8cm]{\figdir/scenes/vid3.jpg}};
\node[font=\sffamily\tiny, fill=white, inner sep=1pt, anchor=north west] at (o1.north west) {$o_t$};
\node[font=\sffamily\tiny, fill=white, inner sep=1pt, anchor=north west] at (o2.north west) {$o_{t+1}$};
\node[mfm, minimum width=1.45cm] (seg) at (3.62,1.88) {segmenter\\ and VLM};
\foreach \c [count=\i] in {oPerson,oMug,oTable}{\featvec{{3.3+0.32*\i},1.2}{\c}}
\node[mnote, anchor=north] at (3.94,0.82) {masks and\\ embeddings};
\draw[fl] (seg.south -| 3.94,0) -- (3.94,1.29);
\draw[fl] (o1.east) -- (seg.west |- o1.east);
\draw[fl] (o2.east) -- (2.58,0.78) -- (2.58,1.72) -- (seg.west |- 0,1.72);
\node[gn=oMug, minimum size=8pt] (det) at (5.45,1.12) {};
\draw[draw=Qfour, densely dashed, line width=0.5pt] (det) circle (0.17);
\node[mnote, anchor=north] at (5.45,0.9) {new\\ detection};
\node[gsm=oMug] (sm) at (6.8,1.82) {mug};
\node[gsm=oTable] (st) at (6.8,0.82) {table};
\node[mnote, anchor=south, text=black!55] at (6.8,1.99) {stored};
\draw[draw=Qfour, line width=0.7pt] (det) -- node[elabt, above, sloped] {match} (sm);
\draw[draw=black!35, densely dotted, line width=0.5pt] (det) -- (st);
\draw[fl] (4.42,1.12) -- (det.west);
\begin{scope}[shift={(7.65,0)}]
  \foreach \lab/\y in {{add node}/2.62,{merge duplicates}/2.12,{update state}/1.62,{mark stale}/1.12,{delete}/0.62}{
    \node[oplab] at (0.15,\y) {\lab};
    \draw[opar] (2.48,\y) -- (2.8,\y);}
  \node[gempty] at (2.05,2.62) {};
  \node[gn=oMug, minimum size=8pt] (ad) at (3.1,2.62) {};
  \node[badge] at ($(ad)+(0.17,0.13)$) {+};
  \node[gn=oMug, minimum size=8pt] at (1.92,2.12) {};
  \node[gn=oMug, minimum size=8pt] at (2.18,2.12) {};
  \node[gn=oMug, minimum size=8pt] at (3.1,2.12) {};
  \node[gn=oLamp, minimum size=8pt] at (1.9,1.62) {};
  \node[stag, anchor=west] at (2.02,1.62) {off};
  \node[gn=oLamp, minimum size=8pt] at (3.0,1.62) {};
  \node[stag, anchor=west] at (3.12,1.62) {on};
  \node[gn=oMug, minimum size=8pt] at (2.05,1.12) {};
  \node[gstale] at (3.1,1.12) {};
  \node[gstale] at (2.05,0.62) {};
  \draw[draw=black!50, line width=0.6pt] (3.0,0.52) -- (3.2,0.72) (3.0,0.72) -- (3.2,0.52);
\end{scope}
\scenepanel{AP}{aptA.jpg}{3.05}{11.62,0.12}
\begin{sceneframe}{AP}{3.05}{\aA}
  \input{\figdir/scenes/aptA_coords}
  \input{\figdir/scenes/aptA_rooms}
  \foreach \o/\c in {sofa/oSofa,table/oTable,shelf/oShelf}{\node[gn=\c, minimum size=4.6pt] at (ap-\o) {};}
  \node[gn=oMug, minimum size=4.6pt] at ($(ap-mug)+(0.012,0.03)$) {};
  \node[gn=oPlace, minimum size=4.6pt] at (ap-dining) {};
  \node[gn=oPlace, minimum size=4.6pt] at (ap-counter) {};
  \node[gn=oPlace, minimum size=4.6pt] at (ap-bed) {};
\end{sceneframe}
\node[gsm=oPlace] (RL) at (12.08,2.3) {living};
\node[gsm=oPlace] (RB) at (13.14,2.3) {bedroom};
\node[gsm=oPlace] (RK) at (14.2,2.3) {kitchen};
\begin{sceneframe}{AP}{3.05}{\aA}
  \draw[draw=oPlace!70, densely dashed, line width=0.45pt] (RL.south) -- (ap-tie-living);
  \draw[draw=oPlace!70, densely dashed, line width=0.45pt] (RK.south) -- (ap-tie-kitchen);
  \draw[draw=oPlace!70, densely dashed, line width=0.45pt] (RB.south) -- (ap-tie-bedroom);
\end{sceneframe}
\node[gsm=oPlace] (BU) at (13.14,2.8) {apartment};
\draw[ge] (BU) -- (RL) (BU) -- (RB) (BU) -- (RK);
\node[mfm, minimum width=1.75cm] (llm) at (16.15,1.95) {LLM agent};
\node[mproc, minimum width=1.75cm] (pln) at (16.15,0.95) {planner};
\draw[fl] (14.74,1.95) -- (llm.west);
\draw[flfeed] (pln.west) -- (14.74,0.95);
\draw[fl] (7.15,1.75) -- (7.8,1.75);
\draw[fl] (11.05,1.75) -- (11.7,1.75);
\draw[fl, draw=Qfour, line width=0.6pt] (14.45,3.7) -- (14.45,4.12) -| node[elabt, pos=0.25, above, text=Qfour] {stored graph $G_t$} (7.0,3.7);
\def\bw{5.6}\def\bh{3.0}\def\by{-0.5}
\foreach \k/\x in {a/0,b/5.825,c/11.65}{
  \node[mpanel, minimum width=\bw cm, minimum height=\bh cm, anchor=north west] (P\k) at (\x,\by) {};}
\mtitle{Pa}{(a) Change seen in progress}{Lost \& Found, Embodied VideoAgent, MessyMem}
\mtitle{Pb}{(b) Mismatch found on a revisit}{DovSG, DynamicGSG, DGSG-Mind, DSG, LOST-3DSG}
\mtitle{Pc}{(c) Content not observed again}{3D VSG, Belief SG, Saucedo et~al., EPoG}
\foreach \x in {2.8,8.625,14.45}{\draw[draw=black!70, line width=0.55pt] (\x,\by) -- (\x,-0.26);}
\draw[draw=black!70, line width=0.55pt] (2.8,-0.26) -- (14.45,-0.26);
\draw[fl] (9.45,-0.26) -- (9.45,0);
\node[elabt, anchor=west] at (9.55,-0.13) {evidence of change, or a prior};
\begin{scope}[shift={(0.5,\by)}]
  \mthumb{a1}{vid1.jpg}{1.35}{0.85,-1.2}
  \mthumb{a2}{vid3.jpg}{1.35}{0.85,-2.4}
  \node[tlab] at (a1.north west) {$t_1$};
  \node[tlab] at (a2.north west) {$t_2$};
  \draw[-{Latex[length=1.2mm]}, draw=Qfour, line width=0.7pt] (0.85,-1.66) -- (0.85,-1.94);
  \node[mnote, anchor=west, text=Qfour] at (0.92,-1.8) {move tracked};
  \node[gsm=oMug] (am1) at (2.55,-1.2) {mug\textsubscript{1}};
  \node[gsm=oTable] (at1) at (4.1,-1.2) {table};
  \draw[relsm] (am1) -- node[elabt, above] {on} (at1);
  \node[gsm=oMug] (am2) at (2.55,-2.4) {mug\textsubscript{1}};
  \node[gsm=oPerson] (ap2) at (4.1,-2.4) {person};
  \draw[relsm] (ap2) -- node[elabt, above] {holding} (am2);
  \node[stag, anchor=north] at ($(am2.south)+(0,-0.06)$) {in hand};
  \draw[fl] (1.6,-1.2) -- (2.05,-1.2);
  \draw[fl] (1.6,-2.4) -- (2.05,-2.4);
\end{scope}
\begin{scope}[shift={(5.825,\by)}]
  \mthumb{b1}{timeT2c.jpg}{1.75}{1.07,-1.78}
  \node[tlab] at (b1.north west) {$t_2$};
\end{scope}
\begin{sceneframe}{b1}{1.75}{\aT}
  \input{\figdir/scenes/timeT1c_coords}
  \input{\figdir/scenes/timeT2c_coords}
  \draw[draw=oMug, fill=oMug, fill opacity=0.18, dash pattern=on 1.3pt off 0.9pt, line width=0.7pt] ($(t1-mug-sw)+(-0.025,-0.02)$) rectangle ($(t1-mug-ne)+(0.025,0.02)$);
  \draw[draw=oMug, line width=0.7pt] ($(t2-mug-sw)+(-0.02,-0.02)$) rectangle ($(t2-mug-ne)+(0.02,0.02)$);
\end{sceneframe}
\begin{scope}[shift={(5.825,\by)}]
  \draw[draw=oMug, fill=oMug!18, dash pattern=on 1.3pt off 0.9pt, line width=0.6pt] (0.3,-2.72) rectangle (0.42,-2.6);
  \node[mnote, anchor=west] at (0.45,-2.66) {stored mug, rendered};
  \draw[fl] (1.97,-1.78) -- node[elabt, above] {compare} (2.62,-1.78);
  \node[gdel] (bm1) at (3.25,-1.2) {mug\textsubscript{1}};
  \node[gsm=oTable] (bt1) at (4.85,-1.2) {table};
  \draw[relold] (bm1) -- node[elabt, above, text=black!45] {on} (bt1);
  \draw[draw=black!55, line width=0.6pt] ($(bm1.west)+(-0.27,0.07)$) -- ++(0.14,-0.14) ($(bm1.west)+(-0.13,0.07)$) -- ++(-0.14,-0.14);
  \node[gsm=oMug] (bm2) at (3.25,-2.35) {mug\textsubscript{2}};
  \node[badge] at ($(bm2.north east)+(0.03,0.02)$) {+};
  \node[gsm=oShelf] (bs2) at (4.85,-2.35) {shelf};
  \draw[relsm] (bm2) -- node[elabt, above] {on} (bs2);
\end{scope}
\begin{scope}[shift={(11.89,\by)}]
  \node[gsm=oPlace] (cl) at (1.45,-1.05) {living room};
  \node[gsm=oPlace] (ck) at (4.15,-1.05) {kitchen};
  \node[gsm=oShelf] (cs) at (0.85,-1.75) {shelf};
  \node[gsm=oTable] (ct) at (2.05,-1.75) {table};
  \node[gsm=oMug] (cm) at (0.85,-2.45) {mug};
  \node[stag, anchor=west] at ($(cm.east)+(0.08,0)$) {last seen $t_1$};
  \node[gprior] (cp) at (4.15,-1.95) {kettle ?};
  \draw[ge] (cl) -- (cs) (cl) -- (ct);
  \draw[relsm] (cm) -- node[elabt, right] {on} (cs);
  \draw[draw=Qfour, densely dashed, line width=0.55pt] (ck) -- node[elabt, right, text=Qfour!80!black] {prior} (cp);
\end{scope}
\end{tikzpicture}

%% file: figures/tikz/fig_twotimes.tikz
\begin{tikzpicture}[font=\scriptsize, shorten >=1pt, shorten <=1pt,
  attr/.style={draw=#1, fill=white, rounded corners=1.5pt, font=\sffamily\tiny, text=#1!75!black, inner sep=1.2pt},
  newmark/.style={circle, fill=epiccolor, text=white, font=\sffamily\bfseries\tiny, inner sep=0.6pt},
  relnewb/.style={-{Latex[length=1.8mm]}, draw=epiccolor, line width=1.2pt},
]
\def\aT{0.7500}
\scenepanel{A}{timeT1c.jpg}{7.9}{0,0}
\begin{sceneframe}{A}{7.9}{\aT}
  \input{\figdir/scenes/timeT1c_coords}
  \objboxonly{t1}{door}{oDoor}\node[objtag=oDoor, anchor=north west] at (t1-door-nw) {door: closed};\objbox{t1}{lamp}{oLamp}{lamp: off}\objbox{t1}{sofa}{oSofa}{sofa}
  \objbox{t1}{shelf}{oShelf}{shelf}\objboxonly{t1}{plant}{oPlant}\node[objtag=oPlant, anchor=north west] at (t1-plant-sw) {plant};\objboxonly{t1}{window}{oWindow}\node[objtag=oWindow, anchor=north east] at (t1-window-ne) {window};
  \objboxonly{t1}{table}{oTable}\node[objtag=oTable, anchor=north west] at (t1-table-sw) {table};
  \objbox{t1}{mug}{oMug}{mug}
\end{sceneframe}
\node[panelt, anchor=south west] at ($(A.north west)+(0,0.08)$) {(a) time $t_1$};
\scenepanel{B}{timeT2c.jpg}{7.9}{8.3,0}
\begin{sceneframe}{B}{7.9}{\aT}
  \input{\figdir/scenes/timeT2c_coords}
  \objboxonly{t2}{door}{oDoor}\node[objtag=oDoor, anchor=north west] at (t2-door-nw) {door: open};\objboxonly{t2}{sofa}{oSofa}\node[objtag=oSofa, anchor=south east] at (t2-sofa-ne) {sofa};
  \objboxonly{t2}{lamp}{oLamp}\node[objtag=oLamp, anchor=south west] at ($(t2-lamp-nw)+(-0.02,0)$) {lamp: on};
  \objbox{t2}{shelf}{oShelf}{shelf}\objboxonly{t2}{plant}{oPlant}\node[objtag=oPlant, anchor=north west] at (t2-plant-sw) {plant};\objboxonly{t2}{window}{oWindow}\node[objtag=oWindow, anchor=north east] at (t2-window-ne) {window};
  \objboxonly{t2}{table}{oTable}\node[objtag=oTable, anchor=north west] at (t2-table-sw) {table};
  \objboxonly{t2}{mug}{oMug}\node[objtag=oMug, anchor=north east] at (t2-mug-sw) {mug};
  \objboxonly{t2}{person}{oPerson}\node[objtag=oPerson, anchor=north east] at (t2-person-sw) {person};
\end{sceneframe}
\node[panelt, anchor=south west] at ($(B.north west)+(0,0.08)$) {(b) time $t_2$};
\begin{scope}[shift={(0,-0.5)}]
  \node[panelt, anchor=north west] at (0,0) {(c) $G_{t_1}$};
  \node[gnode=oLamp]  (l1) at (1.2,-0.95) {lamp};
  \node[attr=oLamp, below=0.05cm of l1] {off};
  \node[gnode=oSofa]  (s1) at (3.6,-0.95) {sofa};
  \node[gnode=oShelf] (h1) at (6.2,-0.95) {shelf};
  \node[gnode=oTable] (t1) at (3.6,-2.15) {table};
  \node[gnode=oMug]   (m1) at (1.2,-2.15) {mug};
  \node[gnode=oDoor]  (d1) at (6.2,-2.15) {door};
  \node[attr=oDoor, below=0.05cm of d1] {closed};
  \draw[rel] (l1) -- node[rlab] {west of} (s1);
  \draw[rel] (h1) -- node[rlab] {east of} (s1);
  \draw[rel] (t1) -- node[rlab] {in front of} (s1);
  \draw[rel] (m1) -- node[rlab] {on} (t1);
\end{scope}
\begin{scope}[shift={(8.3,-0.5)}]
  \node[panelt, anchor=north west] at (0,0) {(d) $G_{t_2}$, maintained from $G_{t_1}$};
  \node[gnode=oLamp]  (l2) at (1.2,-0.95) {lamp};
  \node[attr=oLamp, below=0.05cm of l2] {on};
  \node[gnode=oSofa]  (s2) at (3.6,-0.95) {sofa};
  \node[gnode=oShelf] (h2) at (6.2,-0.95) {shelf};
  \node[gnode=oTable] (t2) at (3.6,-2.15) {table};
  \node[gnode=oMug]   (m2) at (6.2,-2.15) {mug};
  \node[gnodestale]   (g2) at (1.2,-2.15) {mug};
  \node[gnode=oDoor]  (d2) at (7.4,-0.95) {door};
  \node[attr=oDoor, below=0.05cm of d2] {open};
  \node[gnode=oPerson] (p2) at (1.2,-3.2) {person};
  \draw[rel] (l2) -- node[rlab] {west of} (s2);
  \draw[rel] (h2) -- node[rlab] {east of} (s2);
  \draw[rel] (t2) -- node[rlab] {in front of} (s2);
  \draw[relstale] (g2) -- node[rlab, text=black!45] {on} (t2);
  \draw[relnewb] (m2) -- node[rlab, text=epiccolor] {on} (h2);
  \draw[relnewb] (p2) -| node[rlab, text=epiccolor, pos=0.25] {next to} (t2);
  \node[newmark] at ($(p2.north east)+(0.02,0.02)$) {+};
  \node[newmark] at ($(m2.north east)+(0.02,0.02)$) {+};
  \node[circle, fill=black!40, text=white, font=\sffamily\bfseries\tiny, inner sep=0.6pt] at ($(g2.north east)+(0.02,0.02)$) {$\times$};
\end{scope}
\end{tikzpicture}

%% file: src/06_use.tex
\section{From Description to Use}\label{sec:ch6}

Up to this point, an SG has been judged as a description. The SG of \Cref{sec:ch3} is correct when its relations hold in the image, that of \Cref{sec:ch4} when each node stands for one object across all views, and that of \Cref{sec:ch5} when it has followed the changes of the scene. A correct description can still fail the system that reads it. An SG that rightly places the mug on the shelf lets a robot find the mug, but it does not tell the robot whether its gripper can lift the mug or where the mug will be after a push. This section therefore turns from the description to its uses and reports, for each use, the content that the SG has to keep, the source from which a system obtains this content when it runs, and the comparisons that published experiments made. Retrieval, question answering, and generation need only the objects, attributes, and relations of one image or one prompt, and they have the most controlled comparisons. Planning needs an SG kept up to the present, for which such comparisons are mostly run in simulation, and the object states and effects of actions that manipulation and prediction need come mostly from annotation, simulators, or hand-written rules. Wherever an experiment compared a model that reads only the SG with one that reads the raw input, the model with the SG alone scored lower, by 15 to 32 points in three studies.

\subsection{Retrieval and Reasoning}\label{sec:ch6-reasoning}

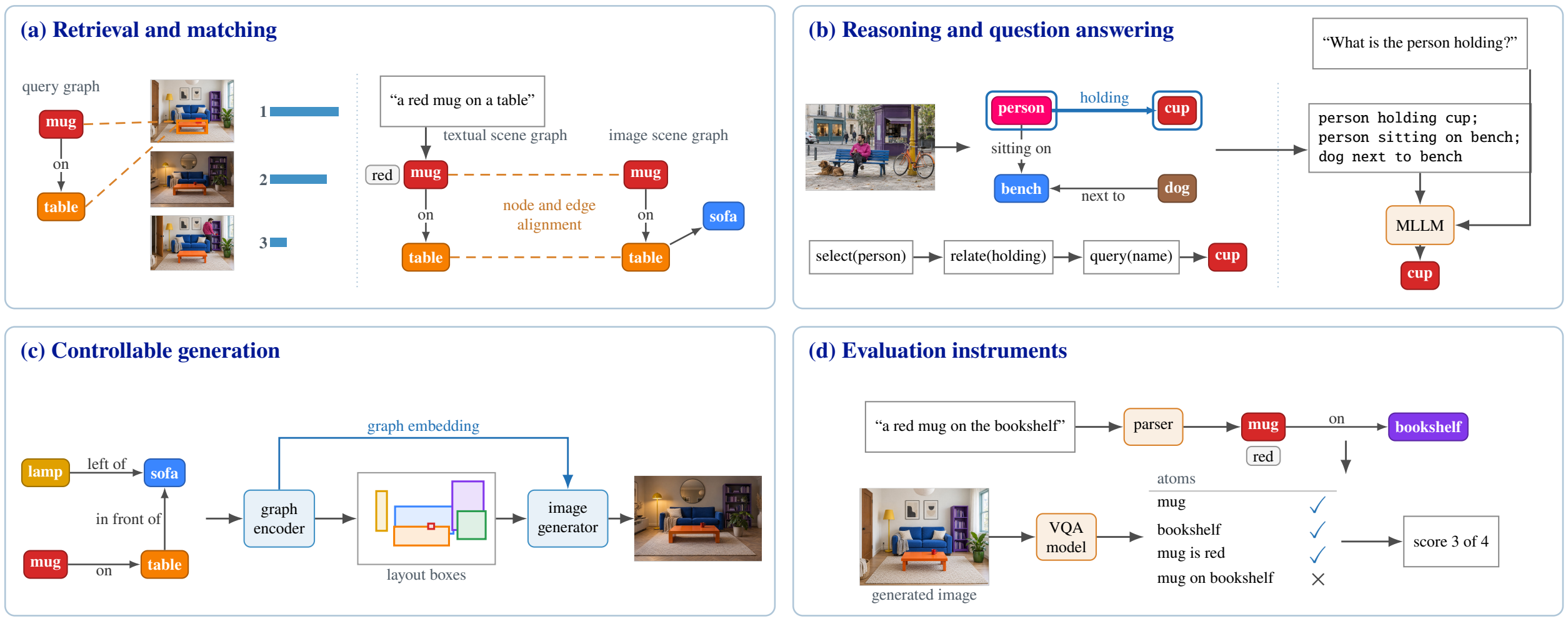
\begin{figure*}[!tp]
  \centering
  \resizebox{\textwidth}{!}{\input{figures/tikz/fig_consumers.tikz}}
  \caption{Uses of a scene graph by another model. (a) Retrieval with a query graph and matching of textual and image graphs; (b) question answering by a program or a multimodal large language model (MLLM); (c) generation through a layout or a graph embedding; (d) evaluation of a generated image against atoms parsed from its prompt. VQA, visual question answering. Dashed amber lines mark correspondences; blue boxes are trained modules and amber boxes are pretrained models.}
  \label{fig:consumers}
\end{figure*}

\paragraph{Retrieval and image-text matching.}
Retrieval and image-text matching must separate candidates that contain the same objects with subject and object exchanged, which is where bag-of-words embeddings fail most often~\cite{yuksekgonul2023aro}. For this purpose, an SG has to state only the objects, attributes, and directed relations of one image or one sentence. Johnson et~al.\ introduced the SG as a query. A conditional random field grounds the objects, attributes, and relations of the query SG in each candidate image, and the images are ranked by the likelihood of the best grounding (\Cref{fig:consumers}(a))~\cite{johnson2015retrieval}. The parser of Schuster et~al.\ converts a sentence into the same form, so a textual query can serve as a structured one~\cite{schuster2015parser}. Later work moved the matching into learned embedding spaces. SCENIR obtains SG embeddings from an autoencoder trained without labeled pairs~\cite{chaidos2025scenir}, SPAN aligns a graph transformer and an image transformer by contrastive learning~\cite{cong2026span}, Wang et~al.\ match an image SG with a textual SG at the level of objects and at the level of relations~\cite{wang2020sgm}, and CORA keeps a fast dual encoder and encodes only the caption as a graph~\cite{pham2024cora}. The same matching serves 3D scenes and driving. SceneGraphLoc aligns the patches of a query image with the nodes of 3D SGs and finds in a database of such SGs the scene that the image shows~\cite{miao2024scenegraphloc}, and Tian et~al.\ have GPT-4o write a road SG for each driving clip and retrieve traffic scenes by subgraph isomorphism~\cite{tian2025querybyexample}.

\paragraph{Visual question answering.}
Question answering has to follow the SG to the object, attribute, or relation that a question names. Neurosymbolic models execute reasoning steps over an explicit representation of the image~\cite{neurosymsg2026}. NS-VQA, in the line of neural module networks~\cite{andreas2016nmn}, executes a program parsed from the question over the structured representation that a scene parser outputs~\cite{yi2018nsvqa}, and the Neural State Machine predicts a probabilistic SG from the image and shifts attention over its nodes and edges according to instructions decoded from the question~\cite{hudson2019nsm}. Methods in which an LLM writes the program keep the execution step but call perception modules on demand and build no explicit SG~\cite{gupta2023visprog,suris2023vipergpt}. Benchmarks use SGs in the opposite direction, to write the questions. GQA generates each question from an annotated SG of Visual Genome~\cite{krishna2017visualgenome} and a program that fixes the reasoning steps (\Cref{fig:consumers}(b))~\cite{hudson2019gqa}, and AGQA generates questions about the order of actions and the duration of relations from the spatio-temporal SGs of Action Genome~\cite{ji2020actiongenome} and the action timestamps of Charades~\cite{grundemclaughlin2021agqa}. The SGs of these benchmarks come from annotation, and the models that the benchmarks evaluate need not read an SG.

\paragraph{Question answering with MLLMs.}
With MLLMs, the SG returned as an intermediate step before the answer. CCoT prompts an MLLM to write an SG from the image and the question and then to answer from the image together with this SG~\cite{mitra2024ccot}, and SpatialThinker trains a model to do so by reinforcement learning with spatial rewards~\cite{batra2025spatialthinker}. Other systems pass the SG to the model as embeddings whose relations carry no labels. LLaVA-SG runs message passing among the detected entities~\cite{wang2024llavasg}, and 3DGraphLLM gives each object of a 3D scene triplets with its nearest neighbors, in which the relation is a latent feature of a pretrained relation model~\cite{zemskova2024threedgraphllm}. HyperVis reports a negative result for explicit triplets~\cite{hypervis2026}. When the triplets of an off-the-shelf SG generator are given to LLaVA-1.5 as text, its accuracy on GQA falls from 60.4\% to 58.9\%, and HyperVis itself computes over image regions a relation tensor that yields no predicate labels and that the model reads during training but not when it answers the questions of GQA.

\paragraph{Video and 3D question answering.}
Video question answering reads the episodic SGs of \Cref{sec:ch5-episode} in the same ways. MotionEpic writes the trajectory of a target as a partial spatio-temporal SG in one step of its reasoning~\cite{fei2024vot}, GraphThinker has an MLLM build an event graph first~\cite{cheng2026graphthinker}, EGAgent gives an agent tools that query a graph of entities~\cite{rege2026egagent}, VideoMindPalace passes its graph to an LLM as text~\cite{huang2025videomindpalace}, and Chu et~al.\ parse the captions of the clips into graphs, merge them, and decode the merged graph into a description of the whole video~\cite{chu2025finegrained}. For 3D scenes, an SG gives an LLM a more compact representation of the environment than a sequence of views. View-on-Graph has an MLLM traverse, over several rounds, a graph of view nodes and object nodes and collect only the cues that it needs for zero-shot 3D visual grounding~\cite{liu2025viewongraph}. For questions about driving scenes, Wang et~al.\ first run a symbolic executor over a hierarchical SG built from annotation, and an LLM reads content retrieved from the same SG only when the executor cannot answer the question~\cite{wang2026scenegraphs}.

\paragraph{Evidence from experiments.}
Retrieval and question answering offer more controlled comparisons than any other use. Early retrieval work varied the content of the query under one model. Johnson et~al.\ obtain a recall among the ten highest-ranked images (R@10) of 0.347 from the objects of the query SG alone, 0.420 with attributes, and 0.433 with relations~\cite{johnson2015retrieval}, and the parser of Schuster et~al.\ reaches 27.1\% where SGs written by people reach 33.4\%~\cite{schuster2015parser}. On GQA, the Neural State Machine falls from 63.0\% to 58.8\% when its SG loses the relation types~\cite{hudson2019nsm}. CCoT compares one MLLM with and without the SG that it writes, and LLaVA-1.5-13B rises from 68.2\% to 69.7\% on SEED-Bench and from 17.3\% to 22.3\% on the group score of Winoground~\cite{mitra2024ccot}. Video and 3D scenes have comparisons of the same kind. GraphThinker answers 55.7\% of the questions of RexTime without added text, 62.9\% with dense captions, and 64.2\% with its event graph~\cite{cheng2026graphthinker}, the graph tool raises EGAgent from 48.6\% to 50.7\%~\cite{rege2026egagent}, and relations added to a list of objects raise 3DGraphLLM from 52.0\% to 54.3\% on ScanRefer~\cite{zemskova2024threedgraphllm}. These gains are small and unstable, since CCoT is 0.8 points below direct answering on GQA and HyperVis measures a loss of 7.3 points when it reruns CCoT with a smaller model~\cite{hypervis2026}. The conditions in which a model reads the SG alone show what the SG drops. In the ablation of CCoT, which leaves out the counting and text splits of SEED-Bench, the full method scores 72.1\%, the model without the SG 69.9\%, and the model that answers from its own SG without the image 46.0\%, and EGAgent reaches 37.6\% with the graph alone and 45.6\% with the speech transcripts alone. For functional insufficiency (\Cref{sec:sufficiency}), retrieval and question answering over images, video, and 3D scenes therefore reach L3, because the systems derive the SG from the test input and a comparison under one trained reader, the Neural State Machine, attributes a gain to the relations. For MLLMs that read an SG of their own, the gain is not stable across benchmarks and models.

\subsection{Controllable Generation}\label{sec:ch6-generation}

\paragraph{Sources of the specification.}
In generation, an SG specifies what the output must contain, so the history $h_t$ of \Cref{eq:sufficiency} is the user's prompt and the SG is judged by whether the output satisfies it. Early work takes the annotated SG of a dataset as the specification that a user would write~\cite{johnson2018sg2im,yang2022sgdiff,zhai2023commonscenes}. Recent work has an LLM write the SG from a text prompt~\cite{fei2024dysenvdm,gao2024graphdreamer,fang2026esg}, and editing methods predict an SG from an existing image and let the user change it~\cite{dhamo2020simsg,zhang2024sgedit,shah2026graphvid}. The generator fills in whatever the prompt leaves open, so the SG has to state the content that cannot be left to the generator, which is the number of objects, their attributes, and the layout for images, the order of events for video, and the shapes and physical attributes of objects for 3D scenes.

\paragraph{Images.}
The sg2im model embeds the input SG with a graph convolution network, predicts a layout from the object embeddings, and synthesizes the image from the layout (\Cref{fig:consumers}(c))~\cite{johnson2018sg2im}. SIMSG predicts an SG from an input image, and when the user changes a node or an edge, the corresponding part of the image changes~\cite{dhamo2020simsg}. Diffusion-based successors differ mainly in where the SG enters the generator. SGDiff conditions diffusion on an SG embedding pretrained with masked and contrastive objectives~\cite{yang2022sgdiff}, R3CD adds relation-aware contrastive control~\cite{r3cd2024}, Wang et~al.\ inject the layout and semantics derived from the SG through masked attention~\cite{wang2024disentanglement}, and SG-Adapter corrects the text embedding of a text-to-image model with the SG~\cite{shen2024sgadapter}. SGEdit has an MLLM predict the SG of an image for the user to edit~\cite{zhang2024sgedit}, and LAION-SG supplies image-text pairs at large scale whose SGs an MLLM annotated~\cite{li2024laionsg}.

\paragraph{Video.}
Video generation needs the order of events, which a prompt seldom states in full. Dysen-VDM has an LLM extract from the prompt the actions with their start and end times, convert them into one SG per frame, and add the details of each frame, and this sequence of SGs conditions a video diffusion model~\cite{fei2024dysenvdm}. In GraphVid, an MLLM predicts the initial SG from the input image and the user adds interaction edges, which replace hand-drawn trajectories as the control of image-to-video generation~\cite{shah2026graphvid}. VISAGE generates a short laparoscopic clip from one frame and a single triplet of instrument, action, and target~\cite{yeganeh2024visage}.

\paragraph{3D scenes.}
In 3D generation, the SG constrains both layout and shape. Graph-to-3D and CommonScenes generate a 3D scene end to end from an SG, so that editing the SG edits the scene~\cite{dhamo2021graphto3d,zhai2023commonscenes}. InstructScene places a semantic graph prior between a language instruction and a layout decoder~\cite{lin2024instructscene}, and GraphDreamer models each object separately according to an SG that an LLM writes from the text, where text-to-3D models tend to blend objects~\cite{gao2024graphdreamer}. Planner3D enriches the features of the input SG with an LLM and regularizes the generated layout against collisions between objects~\cite{wei2025planner3d}, and SceneLinker predicts an SG from an RGB sequence of the user's room and generates a 3D scene from it, so that mixed-reality content follows the real layout~\cite{kim2026scenelinker}. Physically consistent scenes need content beyond the layout. In ESG, an LLM writes the objects, spatial relations, and timed events, a rule-based verifier checks them, and an optimization then fits the physical parameters~\cite{fang2026esg}. In CausalStruct, an LLM writes a graph whose edges are dependencies and physical constraints, and the objects are placed and adjusted in causal order~\cite{chen2025causalstruct}.
ScanEdit extends graph-based generation to the functional editing of real-world 3D scans, using a hierarchical SG to decompose language instructions into local edits followed by physically constrained optimization~\cite{el2025scanedit}.

\paragraph{Human-scene interaction.}
An SG can also specify how a person interacts with a scene. PiGraphs learn from RGB-D recordings prototypical graphs that link body parts to scene geometry by contact and gaze, and they generate poses together with the objects involved~\cite{savva2016pigraphs}, while Pose2Room infers object layouts from human poses~\cite{nie2022pose2room}. COINS synthesizes bodies in a given 3D scene from compositions of action-object pairs~\cite{zhao2022coins}. HOI-PAGE has an LLM write a part affordance graph (PAG) that encodes contacts between human body parts and object parts and constrains the geometric realization of 4D interactions~\cite{li2026hoipage}.
Complementary approaches such as CG-HOI model contact through continuous surface distances rather than discrete part-level relations~\cite{diller2024cg}.

\paragraph{Evidence from experiments.}
Most generation work compares one generator with and without the SG. SG-Adapter raises the overlap between the SG and the output of the same Stable Diffusion model (SG-IoU) from 0.157 to 0.623, and an adapter of the same kind without the SG reaches 0.145~\cite{shen2024sgadapter}. The model of LAION-SG reaches 0.558 from the SG and 0.371 from the corresponding caption~\cite{li2024laionsg}. Without its SG module, the Fr\'echet video distance of Dysen-VDM on UCF-101 worsens from 255 to 346~\cite{fei2024dysenvdm}, and the CLIP score of GraphDreamer falls from 0.333 to 0.302 when one global prompt replaces the SG~\cite{gao2024graphdreamer}. Other comparisons change the content of the SG. The box recall of sg2im falls from 32.2 to 7.6 without relations~\cite{johnson2018sg2im}, and the contact score of HOI-PAGE falls from 0.76 to 0.26 without contacts at the level of parts~\cite{li2026hoipage}. Upper bounds are reported twice, with a ground-truth layout in sg2im and with a ground-truth SG in SIMSG, where the Fr\'echet inception distance is 7.5 against 16.7 for the predicted SG~\cite{dhamo2020simsg}. No work measures how much of the prompt an SG written by an LLM keeps, and Dysen-VDM checks only its extracted actions against manual annotation on 100 samples. CommonScenes and ESG take the SG as their only input and so have no condition without it~\cite{zhai2023commonscenes,fang2026esg}. The generation of images, video, and 3D object layouts reaches L3, since the SG is the specification that the task gives or that an LLM writes from the prompt, and comparisons under one generator attribute a gain to it. Physically consistent 3D scenes reach L2, because their SGs also come from the prompt but no comparison removes the SG.

\subsection{Navigation, Planning, and Manipulation}\label{sec:ch6-embodied}

\begin{figure*}[!tp]
  \centering
  \resizebox{\textwidth}{!}{\input{figures/tikz/fig_embodied.tikz}}
  \caption{Embodied uses of a scene graph. (a) Planning by a large language model (LLM) over a 3D scene graph; (b) navigation with a graph prompt. Dashed outlines mark collapsed or unobserved nodes, and blue lines mark feedback, the expanded part of the hierarchy, and the chosen frontier. Amber boxes are pretrained models.}
  \label{fig:embodied}
\end{figure*}
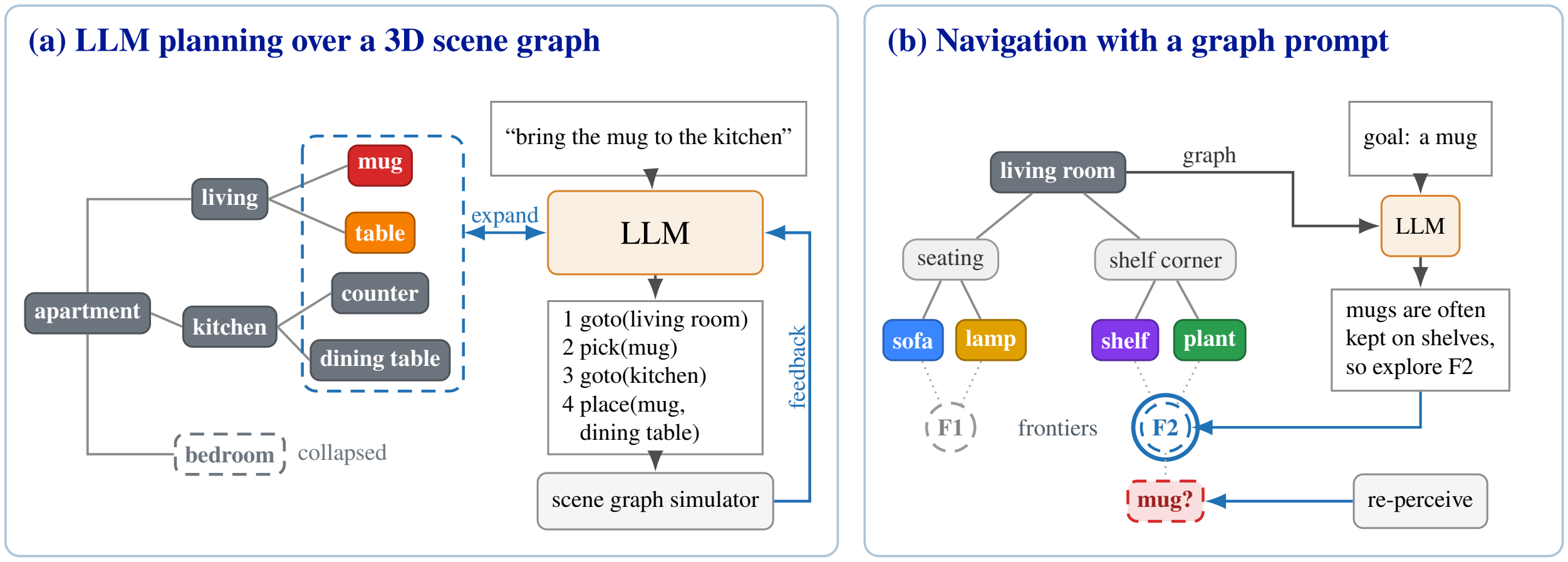

A planner reads an SG to decide what to do next, so the SG must describe the environment as it is now, with the entities of the environment as its nodes (\Cref{sec:ch4}) and kept up to the present (\Cref{sec:ch5}). Navigation asks the SG where the goal is and how to reach it from the current position, which requires places, rooms, their connectivity and traversability, and the room that each object is in. Manipulation also asks which part of an object an action applies to, how that part moves, and what state the object is in. The reader is in most cases an LLM or an MLLM, which usually also receives images, a map, or feedback from the skills (\Cref{fig:embodied}).

\subsubsection{Places and Objects for Navigation and Task Planning}\label{sec:s6-3-1}

\paragraph{Planning over a given 3D scene graph.}
SayPlan has an LLM plan over a building-scale 3D SG whose full text would not fit in the model context~\cite{rana2023sayplan}. The LLM first searches a collapsed hierarchy and expands only the floors and rooms that the task needs, and a simulator then checks every planned action against the predicates, states, and affordances of the SG and returns infeasible actions for replanning (\Cref{fig:embodied}(a)). Its two SGs are given before the task, and the states and affordances of their nodes are written by hand. DELTA has an LLM translate a given 3D SG and the task into the Planning Domain Definition Language (PDDL), prune the items that the goal does not involve, and split a long-term goal into subgoals for a classical planner~\cite{liu2025delta}. ConceptGraphs and HOV-SG name language-guided navigation as a target use, but the LLM planner of ConceptGraphs reads only a list of the object nodes, and HOV-SG uses an LLM only to split a query into floor, room, and object and plans the path on a Voronoi graph~\cite{gu2024conceptgraphs,werby2024hovsg}. Clio and FOUND-IT select the objects and regions of the SG by the tasks at hand~\cite{maggio2024clio,foundit2026}.

\paragraph{Navigation with a scene graph built online.}
More systems let the agent build the SG while it moves through an unknown environment. SayNav extends its SG with each observation and revises step by step the plan of an LLM for a search of several objects~\cite{rajvanshi2023saynav}. SG-Nav writes an online SG of objects, groups of objects, and rooms into the prompt of an LLM, which reasons along nodes and edges to choose the next frontier, and it re-perceives objects with the help of the SG to correct detection errors (\Cref{fig:embodied}(b))~\cite{yin2024sgnav}. UniGoal represents a goal given as an object category, an instance image, or a text as a goal graph and chooses its exploration strategy by how far the goal graph matches the SG of the scene~\cite{yin2025unigoal}. Open Scene Graphs configure a topological and semantic structure for each type of environment and serve open-world object search~\cite{loo2024osg}, MSGNav replaces the textual edges with images selected at run time~\cite{huang2026msgnav}, and object-path graphs support instance navigation on a topological graph of objects and paths that is built beforehand from a recorded sequence, without a dense metric map~\cite{zheng2026objectpath}.

\paragraph{Embodied question answering and perception.}
In embodied question answering, the SG enters the planner together with images. The VLM planner of GraphEQA reads a 3D SG that Hydra~\cite{hughes2022hydra} builds in real time, extended with room labels and frontier nodes, and a few images relevant to the question, and it chooses the next object or frontier to visit~\cite{saxena2025grapheqa}. HFLEX-EQA adds a given floorplan and steers exploration toward the room types that the floorplan shows and the agent has not yet seen~\cite{puigjaner2026hflexeqa}. Lan et~al.\ parse a complex question against a hierarchical SG whose layers of floors, rooms, and large objects are built from ground truth before the task, and they plan one step at a time~\cite{lan2025visual}. Yu et~al.\ store an open-world 3D SG in a vector database and answer questions, ground expressions, and plan by retrieval-augmented reasoning~\cite{yu2026openworld}. In ESCA, the SG is the perception input of an MLLM agent and no map of the environment, since at every step it holds, as text, the task-relevant entities, attributes, and relations estimated from the current views~\cite{esca2025}.

\paragraph{Driving.}
A driving planner would query lanes, the signals that control them, and the topology between them. T2SG defines its SG over lanes, traffic signals, and their topological relations~\cite{lv2025t2sg}, hazard-aware traffic SGs add relations between hazards and the ego vehicle~\cite{huang2026hazard}, and CURB-SG builds an SG with a lane graph and layered road areas from the LiDAR of several vehicles~\cite{greve2024curbsg}. All three are evaluated as constructions only, and no planner reads their SGs.

\paragraph{Evidence from experiments.}
Planners that read a given SG are evaluated at the level of the plan. Every condition of SayPlan and DELTA reads the same SG, and the robot runs of SayPlan are demonstrations. For navigation with an SG built online, three studies vary the SG under a fixed planner. SG-Nav reaches a success rate of 38.0\% on MP3D with the nodes alone and 40.1\% with the edges, against 25.7\% for a random choice of frontiers without the SG~\cite{yin2024sgnav}. On GOAT-Bench, MSGNav starts from a baseline that keeps a memory of images at 28.8\%, and the same VLM reaches 43.8\% with the SG~\cite{huang2026msgnav}. With ground-truth perception on HM3D, the LLM of Open Scene Graphs reaches 67.5\% from the object clusters at the frontiers of a metric map and 77.5\% from the SG, and 69.3\% once foundation models supply the perception~\cite{loo2024osg}. SayNav reports the upper bound of a ground-truth SG, 95.4\% against 71.3\% for the SG estimated from observations under the same LLM~\cite{rajvanshi2023saynav}. ESCA is above the same MLLM without the SG for four MLLMs in four environments of EmbodiedBench and above the MLLM with a detector alone in 15 of these 16 cases~\cite{esca2025}. GraphEQA compares the SG with the raw observations under one planner, which succeeds on 13.6\% of HM-EQA from the SG alone, 45.7\% from images alone, and 63.5\% from both~\cite{saxena2025grapheqa}. Object-goal navigation in simulation therefore reaches L3, since the agent estimates the SG online from its own observations and comparisons under one planner attribute a gain to the edges and layers of the SG. On real robots, these systems report only the success rate of the whole system.

\subsubsection{Affordances and Object States for Manipulation}\label{sec:s6-3-2}

\begin{figure*}[!tp]
  \centering
  \resizebox{\textwidth}{!}{\input{figures/tikz/fig_affordance.tikz}}
  \caption{Affordances and object states of the door of \Cref{fig:twotimes}. (a) Affordance as a node attribute; (b) affordance as a functional relation; (c) articulation; (d) object state. Light nodes are parts, amber tags are supplied by a language model, and blue tags are estimated from observation or interaction. The strip names what the action \texttt{open(door)} needs and the panel that supplies it.}
  \label{fig:affordance}
\end{figure*}
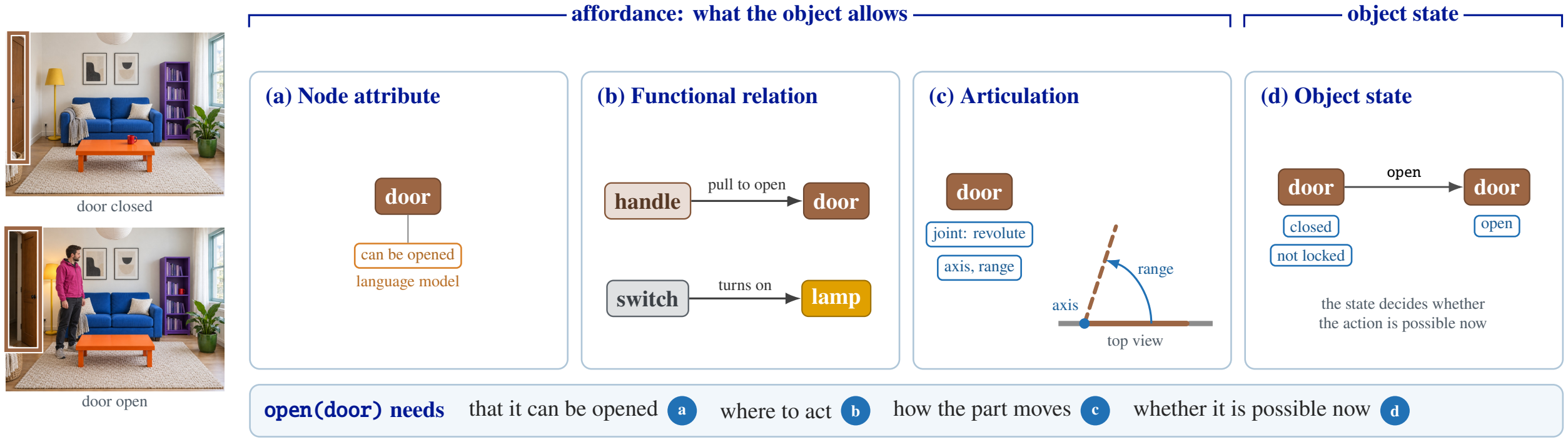

An SG that records only where objects are cannot represent whether a handle can be pulled or whether a drawer is open. An \emph{affordance} is an action that an object allows, such as opening a door. An object state such as open, closed, or locked changes with use (\Cref{sec:s5-3-1}). An action is defined over an SG only when the SG holds both, because the affordance says that the action exists, where to apply it, and how the part moves, and the object state says whether the action is possible now (\Cref{fig:affordance}). SGs represent an affordance in increasing detail, as an attribute of a node, as a functional relation between a part and the object that it affects, and with an articulation model of the part.

\paragraph{Node attributes and functional relations.}
The coarsest form attaches the allowed actions to a node or a region. TB-HSU learns a hierarchical SG whose region and object nodes carry affordances~\cite{xu2025tbhsu}, Saucedo et~al.\ estimate the affordance of an object from the context that the SG gives it~\cite{saucedo2024ceci}, O-STaR has an LLM annotate every location that can be searched with the way to inspect it~\cite{menon2026ostar}, Li et~al.\ add affordances to the receptacle nodes of household rearrangement~\cite{li2024rearrangement}, and Nguyen et~al.\ link the SG to a robot ontology~\cite{nguyen2025actionable}. Such an attribute says that a cabinet can be opened but not which part to pull. Earlier work predicts semantic part graphs from partial 3D scans to recover complete object parts~\cite{bokhovkin2021towards}. Functional 3D SGs name the part.
OpenFunGraph adds operable elements such as handles, knobs, and buttons as nodes and links each one by an edge to the object that it affects~\cite{zhang2025openfungraph}, with the functional elements of SceneFun3D as its reference~\cite{delitzas2024scenefun3d}. Such an edge, for example \emph{pull to open or close} between a handle and a cabinet, is a \emph{functional relation}, and it states where to act and what the action changes. Later work infers all functional edges jointly in a factor graph that calibrates their probabilities~\cite{fu2026funfact}, adds dense tabletop objects and a hierarchy of functional relations~\cite{hu2026hierfungraph}, detects parts finer than objects~\cite{rotondi2025fungraph}, and maintains the functional graph online within simultaneous localization and mapping, where an edge is written only once several frames agree~\cite{hu2026functionalslam}. Some functional relations can be learned only by acting, as when SpotLight operates light switches and writes into the SG which switch controls which lamp~\cite{engelbracht2025spotlight}. Fun3DU and AffordBot build no SG and locate the element directly from the instruction~\cite{corsetti2025fun3du,wang2025affordbot}.

\paragraph{Articulation models.}
A functional relation names the handle that opens a cabinet but not how the door moves. An \emph{articulation model} adds this motion to the node of the movable part, as a revolute or prismatic joint with its axis. ArtiSG estimates the axes from human demonstrations~\cite{gu2025artisg}, and Pandora recovers them from the egocentric recordings of a person who opens the parts while wearing camera glasses~\cite{yu2025pandora}. MoMa-SG estimates the joints offline from an RGB-D recording of interactions and links each container to the objects seen inside it while it is open~\cite{buchner2026momasg}, FunArt predicts movable parts, functional elements, and joint parameters from a static scan before any interaction is observed~\cite{rotondi2026funart}, and PhysGraph adds materials and mass to the parts with the help of an LLM~\cite{li2026physgraph}.

\paragraph{Affordances and object states as conditions of action.}
A plan can use only the actions that are possible now, which depends on the affordances of the objects and on their current states, and a language model alone knows neither for a particular scene. SayCan therefore weights each skill that an LLM proposes by a learned estimate of whether the skill can succeed from the current state~\cite{ahn2022saycan}. An SG can state the same information explicitly. In MoMa-LLM, an LLM searches for objects over an SG that grows during exploration and records which doors and drawers are open, and its actions are defined on the nodes, so it can open a cabinet to look inside~\cite{honerkamp2024momallm}. REFLECT writes object states into the nodes of an SG for each frame, and an LLM reads a summary of these SGs to explain a failure and to replan~\cite{liu2023reflect}. MomaGraph has a VLM predict, from multi-view images and an instruction, an SG of the task-relevant objects and parts with functional and spatial relations, and it plans from this SG~\cite{momagraph2026}. RelAfford6D links the part to be moved with the part that anchors it and solves the motion as a kinematic constraint~\cite{zhang2026relafford6d}, RoBoSR trains an LLM to plan manipulation as transitions between SGs and to predict the edges that each action changes~\cite{hu2026robosr}, and domain-conditioned SGs classify the predicates of a PDDL domain directly, so that the SG is the initial state of a classical planner~\cite{herzog2025domain}. Agentic Scene Policies store no affordances and have a VLM find the part to act on in the image of an object when a skill is called~\cite{morin2026asp}.

\paragraph{Skills and demonstrations.}
Other systems connect the SG to the skills of a robot. Compose by Focus gives the policy of each skill only the objects and relations of the current subgoal, and a VLM planner sequences the skills~\cite{qi2026compose}. GraSP-VLA extracts SGs from human demonstration videos, converts them into PDDL action descriptions with preconditions and effects, and at run time checks the preconditions on the current SG before it calls each trained policy~\cite{neau2025graspvla}. GF-VLA extracts SGs of hand-object and object-object relations from demonstrations and has its model generate a behavior tree whose subtasks the action head of the same model executes~\cite{li2025gfvla}. GiG stores past tasks as sequences of SG states, retrieves structurally similar sequences when it plans, and projects candidate actions with symbolic transition rules~\cite{li2026gig}. The methods that extract a sequence of SGs from human demonstration videos build the same kind of SG for the robot's current view at test time and match it against the demonstrated ones~\cite{zhu2026orion,cui2025digknow,lee2026dexone2many}.

\paragraph{Evidence from experiments.}
On its own multiple-choice benchmark, MomaGraph lets one model plan directly or plan after it has generated the SG, and accuracy rises from 65.1\% to 71.6\% for its own model and from 66.5\% to 71.6\% for GPT-5, with 59.9\% from spatial relations alone and 64.9\% from functional relations alone~\cite{momagraph2026}. On a real dual-arm robot, the success rates of GF-VLA on two tasks fall from 0.88 and 0.92 to 0.48 and 0.35 without the SG~\cite{li2025gfvla}. MoMa-LLM compares two ways of writing the same SG into the prompt and takes its open and closed states as correct, from ground-truth perception in simulation and from a pre-annotated map on the robot~\cite{honerkamp2024momallm}. Functional relations and articulation models are evaluated against annotation alone~\cite{zhang2025openfungraph,fu2026funfact,rotondi2026funart}, and ArtiSG and Pandora add robot demonstrations without success rates~\cite{gu2025artisg,yu2025pandora}. Every condition of GiG and RoBoSR reads the SG, which a text simulation or the benchmark supplies~\cite{li2026gig,hu2026robosr}, and no work compares a predicted with an annotated SG as the input of a planner. Task planning with functional relations therefore reaches L3 on the question-answering benchmark of MomaGraph, where the model predicts the SG from the test images, and this result is no evidence about execution. For object states, most systems reviewed here read given values (L1), REFLECT estimates them from real images with CLIP only to explain a failure afterwards~\cite{liu2023reflect}, and the one L3 result concerns object properties that only interaction reveals. With perception, planner, and skills fixed, MessyMem reaches 65.2\% task progress over a simulated sequence of 25 tasks with interaction outcomes in its SG and 49.1\% with the same SG without them, and in real trials the variants with these outcomes stop retrying a locked drawer~\cite{banwasi2026messymem}. The effects of actions are written by hand or learned over given SGs (L1).

\subsubsection{Exploration and Memory of Agents}\label{sec:s6-3-3}

\paragraph{Exploration for the scene graph.}
When a robot decides where to look, the construction of the SG becomes part of its policy. Zapata et~al.\ run asynchronous concept agents for rooms and for doors, each of which instantiates and maintains the entities of its concept~\cite{zapata2026concept}, and Salanova et~al.\ choose waypoints by their value both for semantic search and for a mission given in temporal logic~\cite{salanovagaspar2026concurrent}. Other methods explore by acting. RoboEXP opens or moves objects and sees what they hid~\cite{jiang2024roboexp}, IVE rearranges tabletop objects to reach configurations of the SG that it has not yet visited, so its set of objects stays fixed and only the edges change~\cite{lee2025imagine}, and EPoG plans exploration and manipulation together over a belief graph that holds known as well as unknown objects~\cite{yang2026epog}.

\paragraph{Scene graphs as memory of agents.}
Some agents keep an SG as the state that persists across calls to a language model. Thea maintains an object-centric SG, updates it from perception and from the action outcomes that an evaluator confirms, and places a brief of it in the model context before each call~\cite{wang2026thea}. KARMA uses a 3D SG as the long-term memory of an LLM planner, next to a short-term memory for changes in the positions and states of objects~\cite{wang2025karma}. GraphPad lets a question-answering agent edit an SG through API calls~\cite{ali2025graphpad}, and VL-KnG builds a spatio-temporal knowledge graph from monocular egocentric video without 3D reconstruction, associates object identities across chunks with an LLM, and answers without returning to the frames~\cite{almdfaa2025vlkng}. An SG that enters the context of a model or the storage of a robot is limited in size. KeySG stores keyframes and descriptions written by a VLM on its nodes in place of relation edges and reads relations from the retrieved content at query time~\cite{werby2026keysg}. PORTER keeps lightweight anchors on the robot, moves the detailed data of objects between robot and cloud, and evicts the data whose loss affects the current task least~\cite{chang2026porter}, and Yggdrasil is a storage and query layer for 3D SGs whose positional and semantic queries return within microseconds, fast enough for a perception loop~\cite{akhavan2026yggdrasil}.

\paragraph{Evidence from experiments.}
The comparisons for SGs as memory use question-answering benchmarks. On OpenEQA, GraphPad reaches 55.3\% from five frames and its SG where the same VLM reaches 52.3\% from 25 frames~\cite{ali2025graphpad}. VL-KnG scores between 50.7 and 55.2 from its graph memory and 69.8 when the same VLM reads the raw frames, and a query takes 0.8 seconds from the memory and 6.8 seconds from the frames~\cite{almdfaa2025vlkng}. On Nr3D, KeySG grounds 49.8\% of the expressions when relations are read from retrieved keyframes and 44.1\% from explicit edges~\cite{werby2026keysg}. Thea, PORTER, and IVE report no condition without the SG.

\subsection{Prediction and World Models}\label{sec:ch6-worldmodels}

\begin{figure*}[!tp]
  \centering
  \resizebox{\textwidth}{!}{\input{figures/tikz/fig_prediction.tikz}}
  \caption{Predictions over a scene graph and, for contrast, its maintenance. (a) Completion of the unobserved part of the present scene graph. (b) Forecast of a later scene graph without an action as input. (c) Transition to the scene graph that follows a given action. (d) Update of the scene graph after the action is executed and its outcome observed. Dashed nodes and edges are predicted; blue boxes are trained modules and amber boxes are pretrained models.}
  \label{fig:prediction}
\end{figure*}
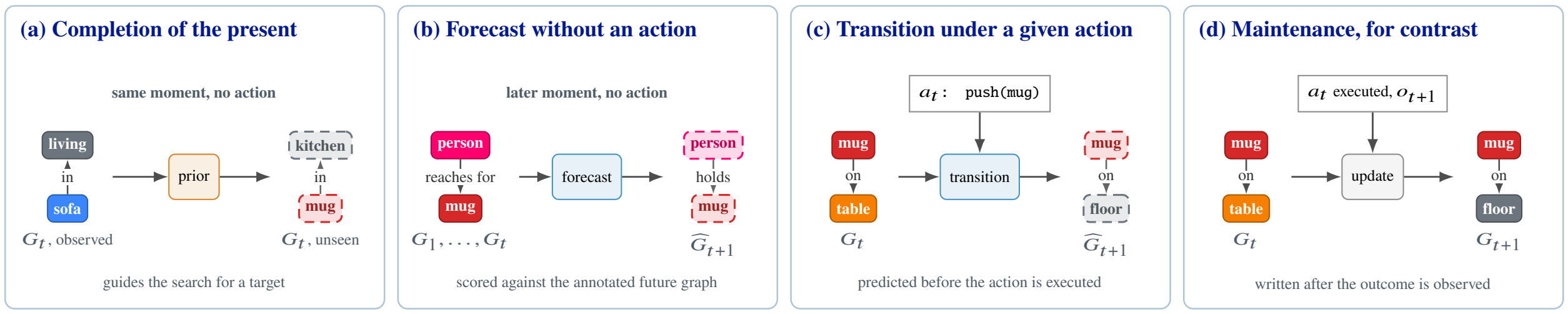

A system can predict the part of the present SG that it has not observed, a future SG without any action as input, or the SG that follows a given action (\Cref{eq:predict}; \Cref{fig:prediction}). Only the last is a world model in the sense of \Cref{sec:worldstate}, and each of these predictions needs evidence of its own. Prediction also differs from maintenance. RoboEXP and Thea write the outcome of an action into the SG after the action is executed and its outcome is confirmed~\cite{jiang2024roboexp,wang2026thea}, which corrects the estimate of the present state with a new observation.

\paragraph{Completion of the present and forecasts without actions.}
Some systems complete the unobserved part of an SG from priors. SGImagineNav has an MLLM imagine the regions of a hierarchical SG that the agent has not yet seen, so that it can judge where a target is likely to be before it sees the target~\cite{hu2026sgimaginenav}. The graph diffusion of Hu et~al.\ and belief SGs complete the present state from priors in the same way~\cite{hu2026sgprediction,saucedo2024belief}, and DeWorldSG refines the relations of a 3D SG with priors from a pretrained video world model~\cite{kim2026deworldsg,assran2025vjepa2}. Other methods forecast. SceneSayer anticipates the relations among objects in frames that are not yet observed~\cite{peddi2024scenesayer}, FDSG also forecasts new entities and their boxes~\cite{yang2025fdsg}, and OOTSM has fine-tuned small LLMs read the observed SGs as text and predict first the objects that will appear and then the relations of each object~\cite{zhu2025ootsm}. None of the three takes an action as input.

\paragraph{Dynamics models over graphs without semantics.}
Models that learn a transition over a graph are older than this use of SGs. Interaction Networks compute an effect on every edge between objects and update the object states from the aggregated effects~\cite{battaglia2016interaction}, graph network simulators apply the same message passing to particles~\cite{sanchezgonzalez2020gns}, C-SWM learns an action-conditioned transition between object slots with a contrastive objective~\cite{kipf2020cswm}, and SlotFormer rolls out object slots autoregressively with a transformer~\cite{wu2023slotformer}. World-as-Graph induces time-varying latent graphs over object slots and predicts them autoregressively~\cite{worldasgraph2026}, and WorldGraph predicts the next change of a graph on a benchmark of temporal graphs~\cite{worldgraph2026}. Message passing as a transition function, action conditioning on nodes, and training for several steps transfer from these models to SGs. Their semantics does not transfer, because the nodes are bodies, particles, slots without labels, or entities unrelated to a scene such as countries and users, and the edges carry no predicates.

\paragraph{Transitions under a given action.}
Where a system implements a transition over a semantic SG, the transition is in most cases written by hand, as in the simulator of SayPlan and the symbolic rules of GiG~\cite{rana2023sayplan,li2026gig}. A hand-written transition is exact where its rules apply and undefined elsewhere, including for the continuous effects of manipulation. In IVE, one MLLM imagines the target SG of an exploration step and another predicts the SG that the proposed sequence of skills would produce, and this prediction is prompted, without training and without a score~\cite{lee2025imagine}. Learned transitions over semantic SGs are few. GLEN learns to predict the insertions and deletions of nodes and edges from the current SG and a text description of the coming activity. Its SGs are estimated from egocentric video by foundation models, and the predicted SG is scored by triplet recall, 36.7 at R@20 against 25.9 for a copy of the current SG~\cite{pistilli2026glen}. ChronoGraph trains a VLM to write future actions and the state changes that they cause, conditioned on a goal and scored only through question answering~\cite{zhang2026chronograph}. RoBoSR makes the prediction of the edges that an action changes one of the training tasks of its LLM and reports no accuracy for it~\cite{hu2026robosr}. SonoGraph-WM predicts future anatomical SGs from the history of SGs and probe poses, a candidate motion of the ultrasound probe, and goal SGs, and it plans by imagining candidate trajectories. Its SGs are read from annotated label maps, and each holds at most seven anatomical nodes from a fixed set~\cite{li2026sonographwm}.

\begin{table*}[!tp]
\centering
\caption{Systems that are described as scene graph world models or that predict over graphs, checked against the definitions of maintenance and prediction in \Cref{sec:worldstate}. From the top, the groups contain models whose nodes are not grounded scene entities, systems with semantic nodes and no action input, and systems with semantic nodes that take an action as input, act, or plan. \cmark, yes; \xmark, no; \pmark, partial. In the column on maintenance, \pmark{} marks a scene graph that only grows with new observations of a static scene. In the column on prediction, \pmark{} marks a prediction without an action as input, one made by prompting or by rules without a trained transition, or an effect that is recorded only after the action has been executed.}
\label{tab:transitions}
\footnotesize
\setlength{\tabcolsep}{4pt}
\renewcommand{\arraystretch}{1.0}
\sgzebra
\begin{tabularx}{\textwidth}{L C{2.2cm} C{2.6cm} C{2.9cm} C{2.2cm}}
\toprule
\rowcolor{HeaderBlue}
\colhead{System} & \colhead{Semantic nodes} & \colhead{Maintains graph \eqref{eq:maintain}} & \colhead{Predicts under action \eqref{eq:predict}} & \colhead{Multi-step rollout} \\
\midrule
Interaction Networks \work{battaglia2016interaction} & \xmark & \xmark & \pmark & \cmark \\
Graph network simulator \work{sanchezgonzalez2020gns} & \xmark & \xmark & \pmark & \cmark \\
SlotFormer \work{wu2023slotformer} & \xmark & \xmark & \pmark & \cmark \\
World-as-Graph \work{worldasgraph2026} & \xmark & \pmark & \pmark & \cmark \\
WorldGraph \work{worldgraph2026} & \pmark & \xmark & \pmark & \pmark \\
\subsep
SGImagineNav \work{hu2026sgimaginenav} & \cmark & \pmark & \xmark & \xmark \\
3D scene graph prediction \work{hu2026sgprediction} & \cmark & \xmark & \xmark & \xmark \\
DeWorldSG \work{kim2026deworldsg} & \cmark & \pmark & \xmark & \xmark \\
SceneSayer \work{peddi2024scenesayer} & \cmark & \xmark & \pmark & \cmark \\
FDSG \work{yang2025fdsg} & \cmark & \xmark & \pmark & \cmark \\
OOTSM \work{zhu2025ootsm} & \cmark & \xmark & \pmark & \cmark \\
\subsep
GLEN \work{pistilli2026glen} & \cmark & \xmark & \cmark & \pmark \\
ChronoGraph \work{zhang2026chronograph} & \cmark & \xmark & \pmark & \cmark \\
RoBoSR \work{hu2026robosr} & \cmark & \xmark & \cmark & \xmark \\
SonoGraph-WM \work{li2026sonographwm} & \cmark & \xmark & \cmark & \cmark \\
IVE \work{lee2025imagine} & \cmark & \pmark & \pmark & \xmark \\
SayPlan \work{rana2023sayplan} & \cmark & \xmark & \pmark & \cmark \\
RoboEXP \work{jiang2024roboexp} & \cmark & \cmark & \pmark & \xmark \\
Thea \work{wang2026thea} & \cmark & \cmark & \pmark & \xmark \\
\bottomrule
\end{tabularx}
\end{table*}

\paragraph{Affordances and partial models.}
A transition model does not have to cover every state and every action. Khetarpal et~al.\ prove that an agent which achieves intents given in language holds a predictive model of the part of the world that affordances link to those intents, and they use such partial models to reduce the branching of a planner's search~\cite{khetarpal2026affordances}. AGWM tracks in a graph of prerequisites which actions are executable at each step, because a transition model that ignores preconditions compounds its error over a rollout~\cite{zhang2026agwm}. For SGs, both results indicate that affordances and the object states on which an action depends are the content that an SG used for prediction has to keep first.

\paragraph{Evidence from experiments.}
Most systems with semantic nodes estimate, complete, or refine the present SG, one of them as a posterior over SGs~\cite{probsg2026}, and pass it to a separate planner (\Cref{tab:transitions}). The forecasting methods compare detected with ground-truth inputs. The R@10 of SceneSayer is 27.3 from raw frames and 45.0 from ground-truth boxes and labels, that of FDSG is 28.3 and 51.1, and FDSG also compares with a pipeline that generates video and then parses it into SGs, which is better at short horizons~\cite{peddi2024scenesayer,yang2025fdsg}. SGImagineNav reports a full set of conditions on HM3D, with a success rate of 55.8\% without the SG, 57.3\% with it, 67.0\% for the full system with imagination, and 72.3\% with a ground-truth SG~\cite{hu2026sgimaginenav}. SonoGraph-WM and IVE have no condition that changes the SG. In the literature that we reviewed, no work estimates an SG with object states from the system's own sensors, learns a transition conditioned on the system's own actions, scores the predicted SG as a transition, and plans with it. A paper that calls its system a scene graph world model should state whether the system maintains or predicts the SG, whether its transition is learned or written by hand, and over which variables the transition is defined. Prediction without actions reaches L2, since the SGs are estimated from video and the forecasts are scored as SGs but no comparison tests them in a downstream task. Prediction under the system's own actions is at L1, because learned transitions exist only over annotated or given SGs, and none of the reviewed transitions under an action carries uncertainty over the SG that it predicts (L0).

\subsection{Training and Evaluation of Foundation Models}\label{sec:ch6-eval}

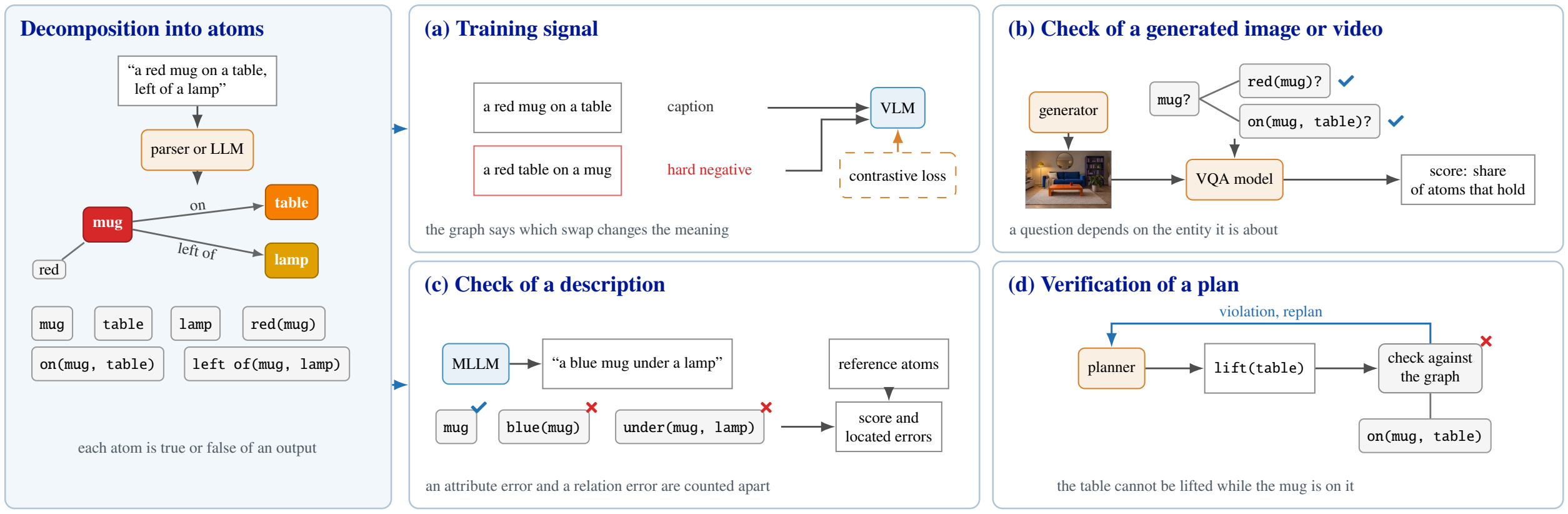
\begin{figure*}[!tp]
  \centering
  \resizebox{\textwidth}{!}{\input{figures/tikz/fig_supervision.tikz}}
  \caption{Scene graphs as instruments that train or check another model. Left: a text is parsed into a scene graph whose objects, attributes, and relations are atoms. (a) Hard negative captions for contrastive training. (b) Questions that check a generated image or video. (c) Atoms of a description matched against reference atoms. (d) A planned action checked against the scene graph. Blue boxes are trained modules and amber boxes are pretrained models; a check or a cross marks an atom that holds or fails. LLM, large language model; MLLM, multimodal large language model; VLM, vision-language model; VQA, visual question answering.}
  \label{fig:supervision}
\end{figure*}

In this use, the model that is trained or checked is another model, in most cases a foundation model, and the SG breaks a caption, a prompt, or an output into objects, attributes, and relations, each of which is true or false of the output and can be checked on its own (\Cref{fig:supervision}). This requires an SG only to express the content of one image or one sentence, with no shared frame and no upkeep over time, so it applies to models that never build an SG themselves.

\paragraph{Training signal.}
Most of this work builds training data or training objectives from SGs. ERNIE-ViL adds the prediction of the objects, attributes, and relations of a caption as pretraining tasks~\cite{yu2021ernievil}, Structure-CLIP and CS-CLIP construct hard negatives from the SG of a caption, so that a contrastive model must tell apart sentences with the same words and a different structure~\cite{huang2024structureclip,jeong2026csclip}, and Herzig et~al.\ improve the structured understanding of a pretrained VLM with a small SG dataset and dedicated SG tokens~\cite{herzig2023incorporating}. ASMv2 casts generation, localization, and relation comprehension as one relation conversation task~\cite{wang2024asmv2}, Synthetic Visual Genome supplies an instruction-tuning corpus with SG annotation~\cite{park2025svg}, and STEP self-trains a video MLLM on multi-step questions derived from video SGs~\cite{qiu2024step}. GBC and BACON give the caption itself the form of a graph, in GBC with nodes for the image, its objects, and their compositions and relations, as a format for training data~\cite{hsieh2024gbc,yang2024bacon}. Generate Any Scene enumerates SGs from a taxonomy and converts each into a caption that trains and tests generators and into question-answer pairs that train a reward model~\cite{gao2026generateanyscene}. Most of these works report a comparison without the SG signal. On SugarCrepe, CS-CLIP scores 85.9 with randomly placed negatives and 88.5 with negatives placed by the SG. In the study of Herzig et~al., the Winoground group score of BLIP rises from 15.0 to 16.0 with added captions and to 21.5 with SGs, and ASMv2 falls from 64.5 to 55.3 on its relation benchmark without the relation conversation data.

\paragraph{Evaluation of text-to-image and text-to-video generation.}
Checking whether a generated image follows its prompt requires breaking the prompt into facts that can be verified. TIFA has an LLM generate question-answer pairs from the prompt and scores an image by the share of questions that a visual question answering model answers correctly~\cite{hu2023tifa}. Davidsonian Scene Graph writes this decomposition as a dependency graph of atomic propositions (\Cref{fig:consumers}(d)). When the question about an entity fails, the questions about its attributes and relations count as failed too, which raises the agreement of the per-question results with human judgment from 64.7\% to 72.1\%~\cite{cho2024dsg}. PSGEval generates no questions and matches the panoptic SG of the generated image with an SG of the prompt~\cite{deng2025psgeval}. Scene-Bench has an MLLM score objects and relations and feeds the missing elements back to correct the image~\cite{chen2024scenebench}, CAST rewards each atom of a causal SG separately while it fine-tunes a diffusion model~\cite{yu2026cast}, and LINA diagnoses with interventions on a causal SG whether diffusion models respect physical structure~\cite{yu2025lina}. For text-to-video models, ETVA parses the prompt into an SG from which it generates atomic questions~\cite{guan2025etva}, and Generate Any Scene tests video generators with captions written from SGs~\cite{gao2026generateanyscene} (\Cref{tab:sgbench}).

\begin{table*}[!tp]
\centering
\caption{Scene-graph-based instruments that evaluate, reward, or verify another model. The Instrument column tags the roles of each work. In the last column, \protect\tagchip{element check} means that a model checks each object, attribute, or relation of the graph against the output, through questions, a judge, or an alignment score; \protect\tagchip{graph matching} that a graph parsed from the output is matched with a reference graph; \protect\tagchip{item generation} that graphs are enumerated, sampled, or annotated to write prompts, probes, or training data; and \protect\tagchip{constraint check} that a planned action is checked against the graph.}
\label{tab:sgbench}
\footnotesize
\setlength{\tabcolsep}{4pt}
\sgzebra
\begin{tabularx}{\textwidth}{P{3.0cm} L P{4.0cm} P{4.6cm}}
\toprule
\rowcolor{HeaderBlue}
\colhead{Evaluated model} & \colhead{Work} & \colhead{Instrument} & \colhead{Use of the graph} \\
\midrule
Image generator & Davidsonian Scene Graph \work{cho2024dsg} & \tagchip{metric} & \tagchip{element check} \\

 & PSGEval \work{deng2025psgeval} & \tagchip{benchmark} \tagchip{metric} & \tagchip{graph matching} \\

 & Scene-Bench \work{chen2024scenebench} & \tagchip{benchmark} \tagchip{metric} \tagchip{feedback} & \tagchip{element check} \\

 & CAST \work{yu2026cast} & \tagchip{reward} & \tagchip{item generation} \tagchip{element check} \\

 & LINA \work{yu2025lina} & \tagchip{diagnostic probe} & \tagchip{item generation} \\

 & Generate Any Scene \work{gao2026generateanyscene} & \tagchip{training data} \tagchip{reward} & \tagchip{item generation} \tagchip{element check} \\
\subsep
Video generator & ETVA \work{guan2025etva} & \tagchip{metric} & \tagchip{element check} \\

 & Generate Any Scene \work{gao2026generateanyscene} & \tagchip{benchmark} & \tagchip{item generation} \\
\subsep
Caption model or MLLM & SPICE \work{anderson2016spice} & \tagchip{metric} & \tagchip{graph matching} \\

 & CAPTURE \work{dong2024capture} & \tagchip{metric} & \tagchip{graph matching} \\

 & CompreCap \work{lu2025comprecap} & \tagchip{benchmark} & \tagchip{graph matching} \\

 & PoSh \work{ananthram2026posh} & \tagchip{metric} & \tagchip{element check} \\

 & SC-Captioner \work{zhang2025sccaptioner} & \tagchip{reward} & \tagchip{graph matching} \\

 & Reefknot \work{reefknot2024} & \tagchip{benchmark} & \tagchip{item generation} \\

 & Tri-HE \work{wu2025trihe} & \tagchip{benchmark} & \tagchip{element check} \\

 & CESG \work{jiang2026cesg} & \tagchip{benchmark} \tagchip{metric} & \tagchip{graph matching} \\

 & Neau et~al.\ \work{neau2025imagerelation} & \tagchip{metric} & \tagchip{element check} \\

 & ASMv2 \work{wang2024asmv2} & \tagchip{training data} \tagchip{benchmark} & \tagchip{item generation} \\

 & VQS \work{heakl2026vqs} & \tagchip{verifier} \tagchip{training signal} & \tagchip{item generation} \tagchip{element check} \\
\subsep
Planner & VeriGraph \work{ekpo2026verigraph} & \tagchip{verifier} & \tagchip{constraint check} \\

 & SayPlan \work{rana2023sayplan} & \tagchip{verifier} & \tagchip{constraint check} \\

 & MomaGraph-Bench \work{momagraph2026} & \tagchip{benchmark} & \tagchip{item generation} \\
\bottomrule
\end{tabularx}
\end{table*}

\paragraph{Evaluation of captions and hallucination.}
SPICE parses a candidate caption and its references into graphs and scores the candidate by an F-measure over matched tuples~\cite{anderson2016spice}. Tuple matching serves the long descriptions of MLLMs poorly, because they contain many modifiers and an error is useful only when it is located in the text. CAPTURE matches objects, attributes, and relations in stages~\cite{dong2024capture}, CompreCap scores object coverage, attributes, and relations against a directed SG with segmentation masks~\cite{lu2025comprecap}, PoSh uses the graphs as a rubric that guides an LLM judge to the text spans with errors~\cite{ananthram2026posh}, and SC-Captioner takes as its reward the graph elements that a self-correction step adds or removes~\cite{zhang2025sccaptioner}. Neau et~al.\ propose a reference-free metric for open-vocabulary relation predictions, which closed-vocabulary annotation cannot score~\cite{neau2025imagerelation}. Benchmarks for hallucination and negation build their probes from graphs. Reefknot tests relation hallucination with the relation triplets of Visual Genome~\cite{reefknot2024}, Tri-HE compares hallucination at the level of triplets within one benchmark and finds relation hallucination more severe than object hallucination~\cite{wu2025trihe}, and CESG scores the understanding of negation in safety contexts with a graph that carries polarity~\cite{jiang2026cesg}.

\paragraph{Verification of plans and outputs.}
Verification methods check the output of another model against an SG. VeriGraph has a VLM write an initial SG and a goal SG from the input images, checks each action that the planner proposes against the constraints of the SG, and returns a violation to the planner for replanning~\cite{ekpo2026verigraph}. Its evaluation is symbolic, since the actions are applied to the initial SG and the result is compared with a goal SG corrected by hand, and robot execution is shown only qualitatively. In VQS, the model parses an image into a structured record, which is an SG for photographs, fixed programs write the questions and compute the answers, and the model has only to confirm the single facts that a program reads. The answers that annotators judge correct rise from 76\% under majority voting to 94\%~\cite{heakl2026vqs}.

\subsection{Synthesis and Open Challenges}\label{sec:ch6-synthesis}

The content that a use requires of an SG grows from use to use, and the number of controlled comparisons follows the source of this content. The objects, attributes, and relations that retrieval, question answering, and generation need come directly from the test input or the prompt, and these uses have the most comparisons. Planning needs places, connectivity, and object locations kept up to the present, and the studies with comparisons all build the SG online in simulation. The object states that manipulation needs and the effects of actions that prediction needs come mostly from annotation, simulators, or hand-written rules. In question answering with MLLMs, an SG added to the raw input brings a gain of a few points, and the gains are larger where the SG is the specification of an image or guides the actions of a robot~\cite{johnson2018sg2im,li2025gfvla}. A model that reads the SG alone scores lower than one that reads the raw input. CCoT scores 46.0\% from its SG alone against 69.9\% from the image alone~\cite{mitra2024ccot}, the planner of GraphEQA succeeds on 13.6\% of the questions from the SG and on 45.7\% from images~\cite{saxena2025grapheqa}, and VL-KnG scores at most 55.2 from its graph memory against 69.8 from raw frames~\cite{almdfaa2025vlkng}. The SG shortens the context and speeds up the query, which takes 0.8 seconds from the memory of VL-KnG and 6.8 seconds from the frames. The published evidence therefore supports that SGs contribute and does not support that they suffice. For the mug of \Cref{fig:teaser}, current SGs can say where it is, estimated from observation and with a contribution that comparisons support. Whether the mug can be grasped depends on affordances and states that most systems take as given, and where the mug will be after a push is something that no system has yet learned over an SG that it estimates itself.

\paragraph{Learned graph transitions.}
Learning how a semantic SG with object states changes under the system's own actions remains open, because no data exist to train and score such transitions. In the existing data, the actions of GLEN are narrated activities and its SGs hold no object states~\cite{pistilli2026glen}, the benchmark of ChronoGraph annotates state transitions with their actions but conditions the task on a goal and scores only answers~\cite{zhang2026chronograph}, and the transition data of RoBoSR come from annotation and simulation and its transitions are not scored~\cite{hu2026robosr}. Graph edits are also hard prediction targets, because one changed edge can change what the whole SG means. A direction is to log the SG before and after every action in simulation and on robots and to score the predicted edits, so that a model learns, for example, that opening a drawer sets its state to \emph{open} and that the objects inside it can then be observed.

\paragraph{Granularity chosen by the task.}
The granularity that a task needs from an SG cannot yet be determined, because no method measures what a coarser SG loses for that task. The systems that select content by task therefore set their granularity with heuristics tuned for each system. Hierarchical SGs offer several levels and no rule for choosing among them, and a formal criterion of sufficiency exists only for one given planning task with deterministic transitions~\cite{sakcak2026sufficiency}. The ablation of SG-Nav over the layers of its SG is an early form of such a measurement, with a success rate of 38.3\% from object nodes, 39.0\% with the room layer, and 40.1\% with groups of objects as well~\cite{yin2024sgnav}. A direction is a multi-resolution SG from which each query selects its level at run time, reported with the task success at each level. A kitchen benchmark could run one planner on SGs of rooms, objects, and parts and report the level beyond which success stops improving.

\paragraph{Attribution of downstream gains.}
Separating the contribution of an SG from that of the system around it remains open outside question-answering benchmarks and simulated navigation, and systems on real robots are still compared as whole pipelines. Removing the SG often removes the reasoning built on it, and a baseline without the SG often uses another prompt, so the gain cannot be assigned cleanly to the SG, and few papers report the upper bound of a ground-truth SG. A paper could fix the model that reads the SG and run it on the SG that the system estimates, on a list of the same detected objects without relations, on the annotated SG, and on the raw observations from which the SG was built. The gap between the estimated SG and the object list is the contribution of the relations, the gap to the annotated SG is the error of construction, and the gap to the raw observations is the information that the SG drops. GraphEQA already runs its planner on the SG alone, on the images alone, and on both~\cite{saxena2025grapheqa}, and a run on the annotated SG would divide its errors between construction and the planner.

%% file: figures/tikz/fig_consumers.tikz
\begin{tikzpicture}[font=\sffamily\scriptsize,
  gsm/.style={gnode=#1, font=\sffamily\bfseries\tiny, minimum height=0.3cm, inner xsep=2pt, inner ysep=1pt},
  relsm/.style={-{Latex[length=1.2mm]}, draw=black!70, line width=0.5pt},
  elabt/.style={font=\sffamily\tiny, text=black!80, inner sep=0.8pt},
  elabf/.style={font=\sffamily\tiny, text=black!80, inner sep=0.8pt, fill=white},
  pstep/.style={mdata, font=\sffamily\tiny, minimum height=0.36cm, inner ysep=1pt, inner xsep=2pt},
  atom/.style={font=\sffamily\tiny, anchor=west, inner sep=1pt},
  corr/.style={draw=Amber, densely dashed, line width=0.55pt},
  hl/.style={draw=Qfour, line width=1.1pt},
]
\def\aV{0.7500}\def\aG{0.6667}
\def\pw{8.4}
\foreach \k/\x/\y/\h in {a/0/0/3.3,b/8.6/0/3.3,c/0/-3.5/3.15,d/8.6/-3.5/3.15}{
  \node[mpanel, minimum width=\pw cm, minimum height=\h cm, anchor=north west] (P\k) at (\x,\y) {};}
\mtitle{Pa}{(a) Retrieval and matching}{Johnson et al., SCENIR, SPAN, SGM}
\begin{scope}[shift={(0,0)}]
  \node[mnote, anchor=south] at (0.62,-1.02) {query graph};
  \node[gsm=oMug] (qm) at (0.62,-1.3) {mug};
  \node[gsm=oTable] (qt) at (0.62,-2.2) {table};
  \draw[relsm] (qm) -- node[elabf] {on} (qt);
  \node[thumb, anchor=north west] (k1) at (1.6,-0.82) {\includegraphics[width=0.9cm]{\figdir/scenes/viewAc.jpg}};
  \node[thumb, anchor=north west] (k2) at (1.6,-1.6) {\includegraphics[width=0.9cm]{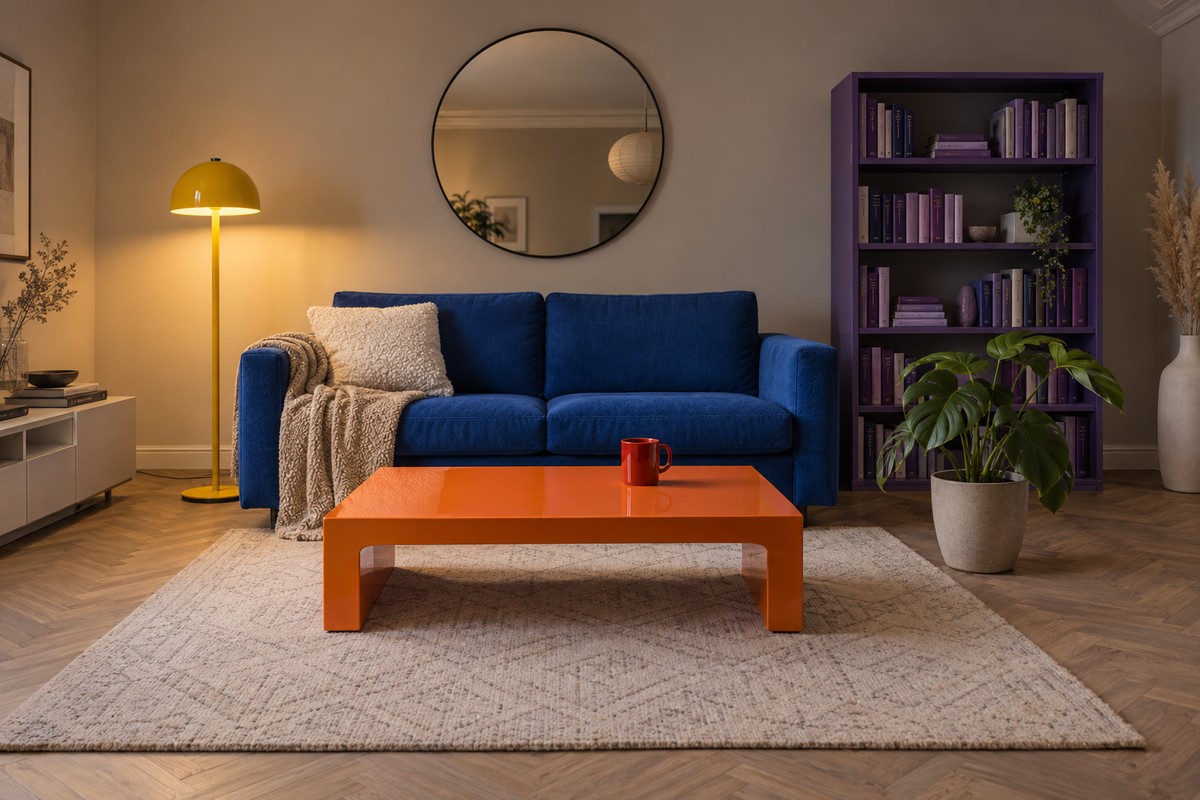}};
  \node[thumb, anchor=north west] (k3) at (1.6,-2.3) {\includegraphics[width=0.9cm]{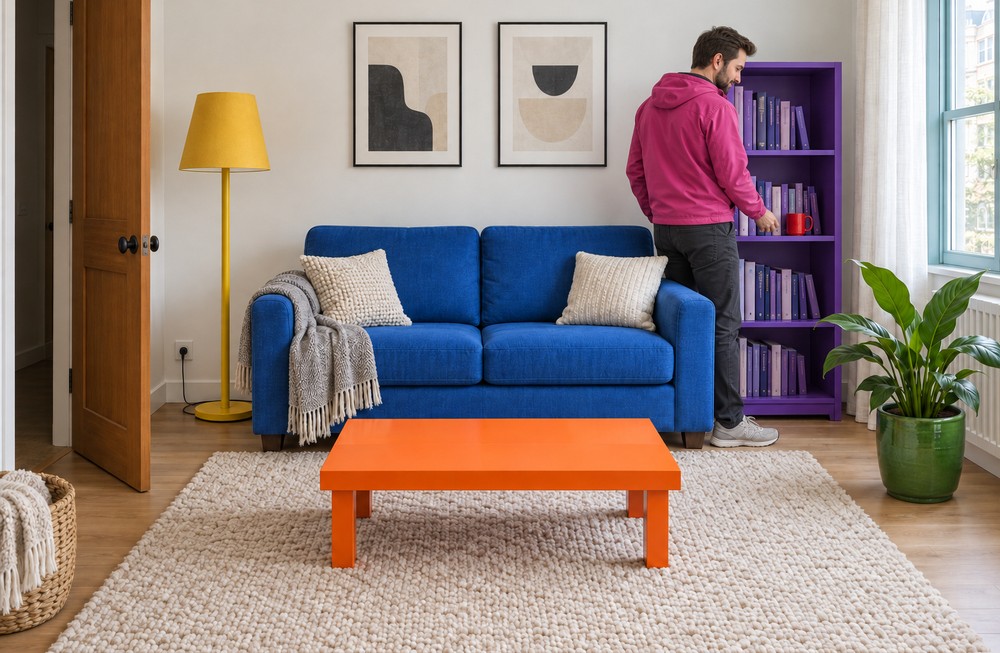}};
  \begin{sceneframe}{k1}{0.9}{\aV}
    \input{\figdir/scenes/viewAc_coords}
    \draw[draw=oMug, line width=0.7pt] (vA-mug-sw) rectangle (vA-mug-ne);
    \draw[draw=oTable, line width=0.7pt] (vA-table-sw) rectangle (vA-table-ne);
    \coordinate (k1m) at (vA-mug-sw |- vA-mug); \coordinate (k1t) at (vA-table-sw |- vA-table);
  \end{sceneframe}
  \draw[corr] (qm.east) -- (k1m);
  \draw[corr] (qt.east) -- (k1t);
  \foreach \i/\y/\l in {1/-1.16/0.75,2/-1.9/0.62,3/-2.59/0.18}{
    \node[font=\sffamily\bfseries\tiny, text=MutedText, anchor=west] at (2.66,\y) {\i};
    \fill[Qthree] (2.9,{\y-0.05}) rectangle ({2.9+\l},{\y+0.05});}
\end{scope}
\draw[draw=RuleBlue, densely dotted] (3.85,-0.75) -- (3.85,-3.1);
\begin{scope}[shift={(0,0)}]
  \node[mdata, font=\sffamily\tiny] (sen) at (5.0,-1.05) {``a red mug on a table''};
  \node[mnote] at (7.25,-1.43) {image scene graph};
  \node[gsm=oMug] (tm) at (4.6,-1.85) {mug};
  \node[gsm=oTable] (tt) at (4.6,-2.75) {table};
  \draw[relsm] (tm) -- node[elabf] {on} (tt);
  \node[concept, anchor=east] at ($(tm.west)+(-0.04,0)$) {red};
  \draw[fl] (sen.south -| 4.6,0) -- (tm.north);
  \node[mnote, anchor=west] at (4.75,-1.43) {textual scene graph};
  \node[gsm=oMug] (im) at (7.0,-1.85) {mug};
  \node[gsm=oTable] (it) at (7.0,-2.75) {table};
  \node[gsm=oSofa] (is) at (7.85,-2.3) {sofa};
  \draw[relsm] (im) -- node[elabf] {on} (it);
  \draw[relsm] (it) -- (is);
  \draw[corr] (tm) -- (im);
  \draw[corr] (tt) -- (it);
  \node[mnote, text=Amber!90!black] at (5.95,-2.3) {node and edge\\ alignment};
\end{scope}
\mtitle{Pb}{(b) Reasoning and question answering}{GQA, NSM, CCoT, LLaVA-SG}
\begin{scope}[shift={(8.6,0)}]
  \node[mdata, font=\sffamily\tiny] (q) at (6.85,-0.42) {``What is the person holding?''};
  \node[thumb] (sa) at (0.85,-1.55) {\includegraphics[width=1.4cm]{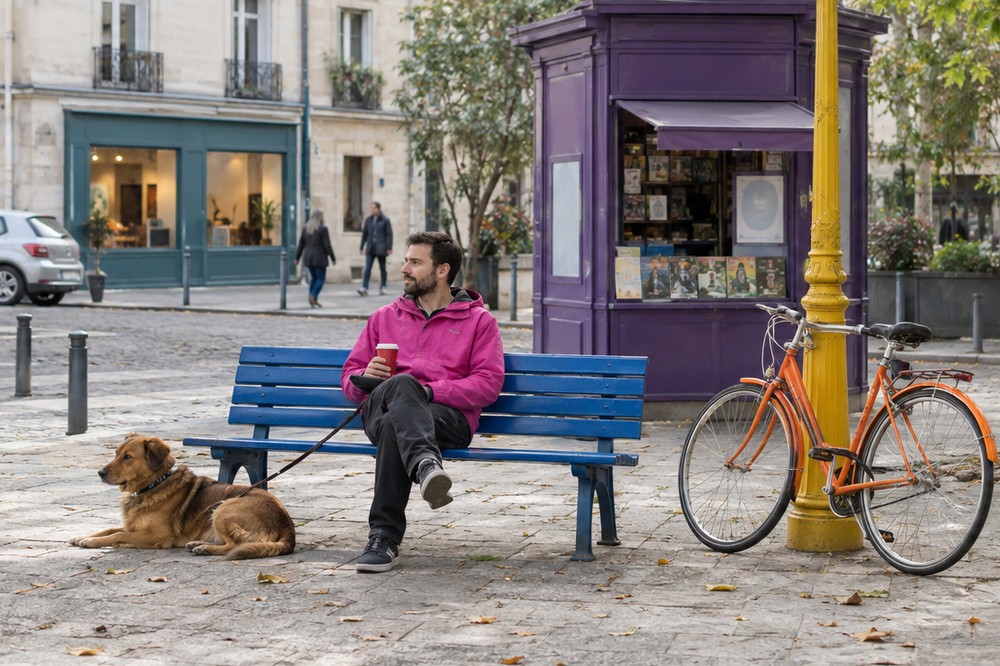}};
  \draw[fl] (sa.east) -- (1.95,-1.55);
  \node[gsm=oPerson] (bp) at (2.5,-1.15) {person};
  \node[gsm=oCup] (bm) at (4.2,-1.15) {cup};
  \node[gsm=oBench] (bs) at (2.5,-2.0) {bench};
  \node[gsm=oDog] (bt) at (4.2,-2.0) {dog};
  \draw[relsm, hl] (bp) -- node[elabt, above, text=Qfour] {holding} (bm);
  \draw[relsm] (bp) -- node[elabf] {sitting on} (bs);
  \draw[relsm] (bt) -- node[elabt, below] {next to} (bs);
  \draw[draw=Qfour, line width=0.7pt, rounded corners=2pt] ($(bp.south west)+(-0.05,-0.05)$) rectangle ($(bp.north east)+(0.05,0.05)$);
  \draw[draw=Qfour, line width=0.7pt, rounded corners=2pt] ($(bm.south west)+(-0.05,-0.05)$) rectangle ($(bm.north east)+(0.05,0.05)$);
  \node[pstep] (s1) at (0.75,-2.75) {select(person)};
  \node[pstep] (s2) at (2.25,-2.75) {relate(holding)};
  \node[pstep] (s3) at (3.7,-2.75) {query(name)};
  \node[gsm=oCup] (ans1) at (4.75,-2.75) {cup};
  \draw[fl] (s1) -- (s2); \draw[fl] (s2) -- (s3); \draw[fl] (s3) -- (ans1);
  \draw[draw=RuleBlue, densely dotted] (5.3,-0.85) -- (5.3,-3.1);
  \node[mdata, font=\ttfamily\tiny, align=left] (ser) at (6.85,-1.45) {person holding cup;\\ person sitting on bench;\\ dog next to bench};
  \node[mfm, font=\sffamily\tiny, minimum height=0.42cm] (mllm) at (6.85,-2.4) {MLLM};
  \node[gsm=oCup] (ans2) at (6.85,-2.95) {cup};
  \draw[fl] (ser) -- (mllm); \draw[fl] (mllm) -- (ans2);
  \draw[fl] (q.south -| 8.05,0) -- (8.05,-2.4) -- (mllm.east);
  \draw[fl] (4.62,-1.58) -- (ser.west |- 0,-1.58);
\end{scope}
\mtitle{Pc}{(c) Controllable generation}{sg2im, SGDiff, LAION-SG}
\begin{scope}[shift={(0,-3.7)}]
  \node[gsm=oLamp] (gl) at (0.45,-1.4) {lamp};
  \node[gsm=oSofa] (gs) at (1.75,-1.4) {sofa};
  \node[gsm=oMug] (gm) at (0.45,-2.4) {mug};
  \node[gsm=oTable] (gt) at (1.75,-2.4) {table};
  \draw[relsm] (gl) -- node[elabt, above] {left of} (gs);
  \draw[relsm] (gt) -- node[elabt, left] {in front of} (gs);
  \draw[relsm] (gm) -- node[elabt, below] {on} (gt);
  \node[mlearn, font=\sffamily\tiny] (enc) at (3.0,-1.9) {graph\\ encoder};
  \draw[fl] (2.2,-1.9) -- (enc.west);
  \node[draw=black!40, fill=white, minimum width=1.5cm, minimum height=1.0cm, inner sep=0pt, anchor=west] (lay) at (3.85,-1.9) {};
  \begin{scope}[shift={(lay.south west)}, x={(1.5cm,0cm)}, y={(0cm,1.0cm)}]
    \input{\figdir/scenes/genA_coords}
    \foreach \o/\c in {lamp/oLamp,sofa/oSofa,shelf/oShelf,table/oTable,plant/oPlant,mug/oMug}{
      \draw[draw=\c, fill=\c!15, line width=0.6pt] (gA-\o-sw) rectangle (gA-\o-ne);}
  \end{scope}
  \node[mnote, anchor=north] at (lay.south) {layout boxes};
  \draw[fl] (enc.east) -- (lay.west);
  \node[mlearn, font=\sffamily\tiny] (gen) at (6.15,-1.9) {image\\ generator};
  \draw[fl] (lay.east) -- (gen.west);
  \node[thumb, anchor=west] (out) at (6.88,-1.9) {\includegraphics[width=1.38cm]{\figdir/scenes/genA.jpg}};
  \draw[fl] (gen.east) -- (out.west);
  \draw[fl, draw=Qfour] (enc.north) -- (3.0,-1.02) -- node[elabt, above, text=Qfour] {graph embedding} (6.15,-1.02) -- (gen.north);
\end{scope}
\mtitle{Pd}{(d) Evaluation instruments}{SPICE, TIFA, DSG, Reefknot}
\begin{scope}[shift={(9.19,-3.5)}]
  \node[mdata, font=\sffamily\tiny] (pr) at (1.35,-1.1) {``a red mug on the bookshelf''};
  \node[mfm, font=\sffamily\tiny, minimum height=0.4cm] (par) at (3.35,-1.1) {parser};
  \draw[fl] (pr) -- (par);
  \node[gsm=oMug] (dm) at (4.55,-1.1) {mug};
  \node[gsm=oShelf] (ds) at (6.35,-1.1) {bookshelf};
  \draw[relsm] (dm) -- node[elabt, above] {on} (ds);
  \node[concept, anchor=north] at ($(dm.south)+(0,-0.05)$) {red};
  \draw[fl] (par) -- (dm);
  \node[thumb] (img) at (0.85,-2.3) {\includegraphics[width=1.4cm]{\figdir/scenes/viewAc.jpg}};
  \node[mnote, anchor=north] at (img.south) {generated image};
  \node[mfm, font=\sffamily\tiny, minimum height=0.4cm] (vqa) at (2.4,-2.3) {VQA\\ model};
  \draw[fl] (img) -- (vqa);
  \foreach \t/\y/\m in {{mug}/-1.95/1,{bookshelf}/-2.22/1,{mug is red}/-2.49/1,{mug on bookshelf}/-2.76/0}{
    \node[atom] at (3.35,\y) {\t};
    \ifnum\m=1 \node[font=\sffamily\bfseries\scriptsize, text=Qfour, inner sep=0pt] at (5.15,\y) {$\checkmark$};
    \else \node[font=\sffamily\bfseries\scriptsize, text=black!75, inner sep=0pt] at (5.15,\y) {$\times$};\fi}
  \draw[draw=black!25] (3.3,-1.8) -- (5.35,-1.8);
  \node[atom, text=MutedText] at (3.35,-1.67) {atoms};
  \draw[fl] (vqa.east) -- (3.25,-2.3);
  \draw[fl] (5.45,-1.25) -- (5.45,-1.62);
  \node[mdata, font=\sffamily\tiny] (sc) at (6.6,-2.35) {score 3 of 4};
  \draw[fl] (5.4,-2.35) -- (sc.west);
\end{scope}
\end{tikzpicture}

%% file: figures/tikz/fig_embodied.tikz
\begin{tikzpicture}[font=\sffamily\scriptsize,
  mproc/.style={draw=black!45, fill=black!4, rounded corners=2pt, align=center, font=\sffamily\scriptsize, inner xsep=3pt, inner ysep=2.5pt, minimum height=0.55cm},
  gsm/.style={gnode=#1, font=\sffamily\bfseries\tiny, minimum height=0.3cm, inner xsep=2pt, inner ysep=1pt},
  gcoll/.style={rounded corners=2pt, fill=white, draw=oPlace, densely dashed, line width=0.6pt, text=oPlace, font=\sffamily\bfseries\tiny, minimum height=0.3cm, inner xsep=2pt, inner ysep=1pt},
  gfut/.style={rounded corners=2pt, fill=#1!15, draw=#1, densely dashed, line width=0.6pt, text=#1!75!black, font=\sffamily\bfseries\tiny, minimum height=0.3cm, inner xsep=2pt, inner ysep=1pt},
  ggrp/.style={rounded corners=3pt, fill=black!6, draw=black!40, font=\sffamily\tiny, text=black!80, minimum height=0.3cm, inner xsep=3pt, inner ysep=1pt},
  gfront/.style={circle, draw=Qfour, densely dashed, fill=white, line width=0.6pt, font=\sffamily\bfseries\tiny, text=Qfour, inner sep=0pt, minimum size=0.36cm},
  relsm/.style={-{Latex[length=1.2mm]}, draw=black!70, line width=0.5pt},
  relfut/.style={-{Latex[length=1.2mm]}, draw=black!60, densely dashed, line width=0.5pt},
  elabt/.style={font=\sffamily\tiny, text=black!80, inner sep=0.8pt},
  elabf/.style={font=\sffamily\tiny, text=black!80, inner sep=0.8pt, fill=white},
  tree/.style={draw=black!45, line width=0.5pt},
]
\def\ph{4.1}\def\aI{0.9473}
\node[mpanel, minimum width=6.2cm, minimum height=\ph cm, anchor=north west] (Pa) at (0,0) {};
\node[mpanel, minimum width=5.2cm, minimum height=\ph cm, anchor=north west] (Pb) at (6.4,0) {};
\mtitle{Pa}{(a) LLM planning over a 3D scene graph}{SayPlan}
\begin{scope}[shift={(0,0)}]
  \node[gsm=oPlace] (ha) at (0.62,-2.3) {apartment};
  \node[gsm=oPlace] (hl) at (1.68,-1.45) {living};
  \node[gsm=oPlace] (hk) at (1.68,-2.4) {kitchen};
  \node[gcoll] (hb) at (1.68,-3.35) {bedroom};
  \draw[tree] (ha.north) |- (hl.west);
  \draw[tree] (ha.east) -- (hk.west);
  \draw[tree] (ha.south) |- (hb.west);
  \node[gsm=oMug] (hm) at (2.8,-1.2) {mug};
  \node[gsm=oTable] (ht) at (2.8,-1.7) {table};
  \node[gsm=oPlace] (hc) at (2.8,-2.15) {counter};
  \node[gsm=oPlace] (hd) at (2.8,-2.65) {dining table};
  \draw[tree] (hl.east) -- (hm.west); \draw[tree] (hl.east) -- (ht.west);
  \draw[tree] (hk.east) -- (hc.west); \draw[tree] (hk.east) -- (hd.west);
  \node[mnote, anchor=west, text=oPlace] at ($(hb.east)+(0.05,0)$) {collapsed};
  \node[mdata, font=\sffamily\tiny] (ins) at (4.8,-1.0) {``bring the mug to the kitchen''};
  \node[mfm, minimum width=1.6cm] (llm) at (4.85,-1.7) {LLM};
  \node[mdata, font=\sffamily\tiny, align=left, inner ysep=2pt] (plan) at (4.85,-2.78) {1 goto(living room)\\ 2 pick(mug)\\ 3 goto(kitchen)\\ 4 place(mug,\\ \hphantom{4 }dining table)};
  \node[mproc, font=\sffamily\tiny, minimum height=0.42cm] (sim) at (4.85,-3.7) {scene graph simulator};
  \draw[fl] (ins) -- (llm);
  \draw[fl] (llm) -- (plan);
  \draw[fl] (plan) -- (sim);
  \draw[flfeed] (sim.east) -- (6.0,-3.7) -- (6.0,-1.7) -- (llm.east);
  \node[elabt, text=Qfour, rotate=90, anchor=south] at (6.0,-2.7) {feedback};
  \draw[draw=Qfour, densely dashed, rounded corners=3pt, line width=0.6pt] (2.22,-0.98) rectangle (3.42,-2.88);
  \draw[flb, draw=Qfour] (3.42,-1.7) -- node[elabt, above, text=Qfour] {expand} (llm.west);
\end{scope}
\mtitle{Pb}{(b) Navigation with a graph prompt}{SG-Nav, SayNav}
\begin{scope}[shift={(6.4,0)}]
  \node[gsm=oPlace] (nr) at (1.45,-1.25) {living room};
  \node[ggrp] (g1) at (0.65,-1.9) {seating};
  \node[ggrp] (g2) at (2.25,-1.9) {shelf corner};
  \draw[tree] (nr) -- (g1); \draw[tree] (nr) -- (g2);
  \node[gsm=oSofa] (ns) at (0.37,-2.5) {sofa};
  \node[gsm=oLamp] (nl) at (0.95,-2.5) {lamp};
  \node[gsm=oShelf] (nh) at (1.95,-2.5) {shelf};
  \node[gsm=oPlant] (np) at (2.58,-2.5) {plant};
  \draw[tree] (g1) -- (ns); \draw[tree] (g1) -- (nl);
  \draw[tree] (g2) -- (nh); \draw[tree] (g2) -- (np);
  \node[gfront, draw=black!40, text=black!50] (f1) at (0.65,-3.15) {F1};
  \node[gfront] (f2) at (2.25,-3.15) {F2};
  \draw[draw=black!35, densely dotted] (ns) -- (f1) (nl) -- (f1) (nh) -- (f2) (np) -- (f2);
  \draw[draw=Qfour, line width=0.9pt] (f2) circle (0.24);
  \node[mnote] at (1.45,-3.15) {frontiers};
  \node[gfut=oMug] (cand) at (2.25,-3.7) {mug?};
  \draw[draw=black!35, densely dotted] (f2) -- (cand);
  \node[mdata, font=\sffamily\tiny] (goal) at (4.15,-1.0) {goal: a mug};
  \node[mfm, font=\sffamily\tiny, minimum height=0.45cm] (nllm) at (4.15,-1.65) {LLM};
  \node[mdata, font=\sffamily\tiny, align=left] (cot) at (4.15,-2.5) {mugs are often\\ kept on shelves,\\ so explore F2};
  \draw[fl] (goal) -- (nllm);
  \draw[fl] (nllm) -- (cot);
  \draw[fl] (nr.east) -- node[elabt, above] {graph} (3.2,-1.25) |- (nllm.west);
  \draw[fl, draw=Qfour] (cot.south) |- (f2.east);
  \node[mproc, font=\sffamily\tiny, minimum height=0.4cm] (rp) at (4.15,-3.7) {re-perceive};
  \draw[flfeed] (rp.west) -- (cand.east);
\end{scope}

\end{tikzpicture}

%% file: figures/tikz/fig_affordance.tikz
\begin{tikzpicture}[font=\sffamily\scriptsize,
  pnode/.style={rounded corners=2pt, fill=#1!22, draw=#1!85!black, line width=0.45pt, font=\sffamily\bfseries\scriptsize, text=#1!55!black, inner xsep=3pt, inner ysep=2pt, minimum height=11pt},
  atag/.style={draw=#1, fill=white, rounded corners=1.5pt, font=\sffamily\tiny, text=#1!80!black, inner xsep=2pt, inner ysep=1.5pt, line width=0.5pt},
  src/.style={font=\sffamily\tiny, text=#1!85!black, inner sep=1pt},
  need/.style={font=\sffamily\scriptsize, text=black!85, inner sep=1pt, anchor=west},
  ltr/.style={circle, fill=Qfour, text=white, font=\sffamily\bfseries\tiny, inner sep=0.9pt, minimum size=9pt},
  grp/.style={font=\sffamily\scriptsize\bfseries, text=epiccolor, inner sep=1.5pt, fill=white},
  grpsub/.style={font=\sffamily\tiny, text=MutedText, inner sep=1pt},
]
\def\aT{0.7500}
\def\pw{3.42}\def\ph{3.2}
\scenepanel{T1}{timeT1c.jpg}{2.35}{0,-1.4}
\begin{sceneframe}{T1}{2.35}{\aT}
  \input{\figdir/scenes/timeT1c_coords}
  \draw[draw=white, line width=1.9pt] (t1-door-sw) rectangle (t1-door-ne);
  \draw[objbox=oDoor] (t1-door-sw) rectangle (t1-door-ne);
\end{sceneframe}
\node[mnote, anchor=north] at (T1.south) {door closed};
\scenepanel{T2}{timeT2c.jpg}{2.35}{0,-3.5}
\begin{sceneframe}{T2}{2.35}{\aT}
  \input{\figdir/scenes/timeT2c_coords}
  \draw[draw=white, line width=1.9pt] (t2-door-sw) rectangle (t2-door-ne);
  \draw[objbox=oDoor] (t2-door-sw) rectangle (t2-door-ne);
\end{sceneframe}
\node[mnote, anchor=north] at (T2.south) {door open};
\draw[draw=epiccolor, line width=0.6pt] (2.62,0.42) -- (2.62,0.55) -- (13.18,0.55) -- (13.18,0.42);
\node[grp] at (7.9,0.55) {affordance: what the object allows};
\draw[draw=epiccolor, line width=0.6pt] (13.33,0.42) -- (13.33,0.55) -- (16.75,0.55) -- (16.75,0.42);
\node[grp] at (15.04,0.55) {object state};
\foreach \k/\x in {a/2.62,b/6.19,c/9.76,d/13.33}{
  \node[mpanel, minimum width=\pw cm, minimum height=\ph cm, anchor=north west] (P\k) at (\x,-0.05) {};}
\mtitle{Pa}{(a) Node attribute}{TB-HSU, Saucedo et al., O-STaR}
\begin{scope}[shift={(2.62,-0.05)}]
  \node[gnode=oDoor] (aD) at (1.71,-1.35) {door};
  \node[atag=Amber, anchor=north] (aA) at ($(aD.south)+(0,-0.3)$) {can be opened};
  \node[src=Amber, anchor=north] at ($(aA.south)+(0,-0.03)$) {language model};
  \draw[draw=black!45, line width=0.4pt] (aD.south) -- (aA.north);
\end{scope}
\mtitle{Pb}{(b) Functional relation}{OpenFunGraph, FunGraph, SpotLight}
\begin{scope}[shift={(6.19,-0.05)}]
  \node[pnode=oDoor] (bH) at (0.72,-1.4) {handle};
  \node[gnode=oDoor] (bD) at (2.75,-1.4) {door};
  \draw[rel] (bH) -- node[rlab, above=1pt, font=\sffamily\tiny] {pull to open} (bD);
  \node[pnode=oPlace] (bS) at (0.72,-2.45) {switch};
  \node[gnode=oLamp] (bL) at (2.75,-2.45) {lamp};
  \draw[rel] (bS) -- node[rlab, above=1pt, font=\sffamily\tiny] {turns on} (bL);
\end{scope}
\mtitle{Pc}{(c) Articulation}{ArtiSG, Pandora, MoMa-SG, FunArt}
\begin{scope}[shift={(9.76,-0.05)}]
  \node[gnode=oDoor] (cD) at (0.72,-1.3) {door};
  \node[atag=Qfour, anchor=north] (cJ) at ($(cD.south)+(0,-0.12)$) {joint: revolute};
  \node[atag=Qfour, anchor=north] (cA) at ($(cJ.south)+(0,-0.08)$) {axis, range};
  \coordinate (H) at (1.85,-2.72);
  \draw[draw=black!45, line width=1.6pt] ($(H)+(-0.28,0)$) -- (H);
  \draw[draw=black!45, line width=1.6pt] ($(H)+(1.12,0)$) -- ($(H)+(1.38,0)$);
  \draw[draw=oDoor, line width=1.7pt, line cap=round] (H) -- ++(0:1.1);
  \draw[draw=oDoor, line width=1.2pt, densely dashed, line cap=round] (H) -- ++(72:1.1);
  \draw[-{Latex[length=1.5mm]}, draw=Qfour, line width=0.6pt] ($(H)+(0:0.72)$) arc (0:72:0.72);
  \node[font=\sffamily\tiny, text=Qfour!85!black, inner sep=1pt] at ($(H)+(36:0.95)$) {range};
  \fill[Qfour] (H) circle (1.6pt);
  \node[font=\sffamily\tiny, text=Qfour!85!black, inner sep=1pt, anchor=east] at ($(H)+(-0.02,0.2)$) {axis};
  \node[mnote, anchor=north] at ($(H)+(0.55,-0.08)$) {top view};
\end{scope}
\mtitle{Pd}{(d) Object state}{MoMa-LLM, MomaGraph, MessyMem}
\begin{scope}[shift={(13.33,-0.05)}]
  \node[gnode=oDoor] (dA) at (0.72,-1.25) {door};
  \node[atag=Qfour, anchor=north] (dA1) at ($(dA.south)+(0,-0.1)$) {closed};
  \node[atag=Qfour, anchor=north] (dA2) at ($(dA1.south)+(0,-0.07)$) {not locked};
  \node[gnode=oDoor] (dB) at (2.72,-1.25) {door};
  \node[atag=Qfour, anchor=north] at ($(dB.south)+(0,-0.1)$) {open};
  \draw[fl] (dA) -- node[above=1pt, font=\ttfamily\tiny, inner sep=1pt] {open} (dB);
  \node[mnote, anchor=north, align=center] at (1.71,-2.4) {the state decides whether\\ the action is possible now};
\end{scope}
\node[draw=RuleBlue, fill=GroupBlue, rounded corners=3pt, line width=0.5pt, minimum width=14.13cm, minimum height=0.56cm, anchor=north west] (S) at (2.62,-3.42) {};
\node[need, font=\sffamily\scriptsize\bfseries, text=epiccolor] (n0) at ($(S.west)+(0.12,0)$) {\texttt{open(door)} needs};
\node[need] (n1) at ($(n0.east)+(0.18,0)$) {that it can be opened};
\node[ltr, anchor=west] (l1) at ($(n1.east)+(0.05,0)$) {a};
\node[need] (n2) at ($(l1.east)+(0.2,0)$) {where to act};
\node[ltr, anchor=west] (l2) at ($(n2.east)+(0.05,0)$) {b};
\node[need] (n3) at ($(l2.east)+(0.2,0)$) {how the part moves};
\node[ltr, anchor=west] (l3) at ($(n3.east)+(0.05,0)$) {c};
\node[need] (n4) at ($(l3.east)+(0.2,0)$) {whether it is possible now};
\node[ltr, anchor=west] (l4) at ($(n4.east)+(0.05,0)$) {d};
\end{tikzpicture}

%% file: figures/tikz/fig_prediction.tikz
\begin{tikzpicture}[font=\sffamily\scriptsize,
  mproc/.style={draw=black!45, fill=black!4, rounded corners=2pt, align=center, font=\sffamily\tiny, inner xsep=3pt, inner ysep=2.5pt, minimum height=0.5cm},
  gsm/.style={gnode=#1, font=\sffamily\bfseries\tiny, minimum height=0.3cm, inner xsep=2pt, inner ysep=1pt},
  gfut/.style={rounded corners=2pt, fill=#1!15, draw=#1, densely dashed, line width=0.6pt, text=#1!75!black, font=\sffamily\bfseries\tiny, minimum height=0.3cm, inner xsep=2pt, inner ysep=1pt},
  relsm/.style={-{Latex[length=1.2mm]}, draw=black!70, line width=0.5pt},
  relfut/.style={-{Latex[length=1.2mm]}, draw=black!60, densely dashed, line width=0.5pt},
  elabf/.style={font=\sffamily\tiny, text=black!80, inner sep=0.8pt, fill=white},
  glab/.style={font=\sffamily\tiny, text=MutedText, inner sep=1pt, anchor=north},
  tag/.style={font=\sffamily\tiny\bfseries, text=#1, inner sep=1pt},
]
\def\pw{4.2}\def\ph{3.35}
\foreach \k/\x in {a/0,b/4.35,c/8.7,d/13.05}{
  \node[mpanel, minimum width=\pw cm, minimum height=\ph cm, anchor=north west] (P\k) at (\x,0) {};}
\def\yt{-1.55}\def\yb{-2.25}\def\ym{-1.9}\def\yl{-2.48}\def\yi{-0.98}\def\yn{-3.08}
\mtitle{Pa}{(a) Completion of the present}{SGImagineNav, belief scene graphs}
\begin{scope}[shift={(0,0)}]
  \node[gsm=oPlace] (a1) at (0.7,\yt) {living};
  \node[gsm=oSofa] (a2) at (0.7,\yb) {sofa};
  \draw[relsm] (a2) -- node[elabf] {in} (a1);
  \node[glab] at (0.7,\yl) {$G_t$, observed};
  \node[mfm, font=\sffamily\tiny, minimum height=0.5cm] (am) at (2.1,\ym) {prior};
  \node[gfut=oPlace] (a3) at (3.5,\yt) {kitchen};
  \node[gfut=oMug] (a4) at (3.5,\yb) {mug};
  \draw[relfut] (a4) -- node[elabf] {in} (a3);
  \node[glab] at (3.5,\yl) {$G_t$, unseen};
  \draw[fl] (1.2,\ym) -- (am.west); \draw[fl] (am.east) -- (2.95,\ym);
  \node[tag=MutedText] at (2.1,\yi) {same moment, no action};
  \node[mnote] at (2.1,\yn) {guides the search for a target};
\end{scope}
\mtitle{Pb}{(b) Forecast without an action}{SceneSayer, FDSG, OOTSM}
\begin{scope}[shift={(4.35,0)}]
  \node[gsm=oPerson] (b1) at (0.7,\yt) {person};
  \node[gsm=oMug] (b2) at (0.7,\yb) {mug};
  \draw[relsm] (b1) -- node[elabf] {reaches for} (b2);
  \node[glab] at (0.7,\yl) {$G_1,\dots,G_t$};
  \node[mlearn, font=\sffamily\tiny, minimum height=0.5cm] (bm) at (2.1,\ym) {forecast};
  \node[gfut=oPerson] (b3) at (3.5,\yt) {person};
  \node[gfut=oMug] (b4) at (3.5,\yb) {mug};
  \draw[relfut] (b3) -- node[elabf] {holds} (b4);
  \node[glab] at (3.5,\yl) {$\widehat{G}_{t+1}$};
  \draw[fl] (1.35,\ym) -- (bm.west); \draw[fl] (bm.east) -- (2.95,\ym);
  \node[tag=MutedText] at (2.1,\yi) {later moment, no action};
  \node[mnote] at (2.1,\yn) {scored against the annotated future graph};
\end{scope}
\mtitle{Pc}{(c) Transition under a given action}{GLEN, RoBoSR, SonoGraph-WM, SayPlan}
\begin{scope}[shift={(8.7,0)}]
  \node[gsm=oMug] (c1) at (0.7,\yt) {mug};
  \node[gsm=oTable] (c2) at (0.7,\yb) {table};
  \draw[relsm] (c1) -- node[elabf] {on} (c2);
  \node[glab] at (0.7,\yl) {$G_t$};
  \node[mdata, font=\ttfamily\tiny, minimum height=0.4cm] (ca) at (2.1,\yi) {$a_t$: push(mug)};
  \node[mlearn, font=\sffamily\tiny, minimum height=0.5cm] (cm) at (2.1,\ym) {transition};
  \node[gfut=oMug] (c3) at (3.5,\yt) {mug};
  \node[gfut=oPlace] (c4) at (3.5,\yb) {floor};
  \draw[relfut] (c3) -- node[elabf] {on} (c4);
  \node[glab] at (3.5,\yl) {$\widehat{G}_{t+1}$};
  \draw[fl] (1.2,\ym) -- (cm.west); \draw[fl] (cm.east) -- (3.0,\ym);
  \draw[fl] (ca) -- (cm);
  \node[mnote] at (2.1,\yn) {predicted before the action is executed};
\end{scope}
\mtitle{Pd}{(d) Maintenance, for contrast}{RoboEXP, Thea}
\begin{scope}[shift={(13.05,0)}]
  \node[gsm=oMug] (d1) at (0.7,\yt) {mug};
  \node[gsm=oTable] (d2) at (0.7,\yb) {table};
  \draw[relsm] (d1) -- node[elabf] {on} (d2);
  \node[glab] at (0.7,\yl) {$G_t$};
  \node[mdata, font=\sffamily\tiny, minimum height=0.4cm] (da) at (2.1,\yi) {$a_t$ executed, $o_{t+1}$};
  \node[mproc] (dm) at (2.1,\ym) {update};
  \node[gsm=oMug] (d3) at (3.5,\yt) {mug};
  \node[gsm=oPlace] (d4) at (3.5,\yb) {floor};
  \draw[relsm] (d3) -- node[elabf] {on} (d4);
  \node[glab] at (3.5,\yl) {$G_{t+1}$};
  \draw[fl] (1.2,\ym) -- (dm.west); \draw[fl] (dm.east) -- (3.0,\ym);
  \draw[fl] (da) -- (dm);
  \node[mnote] at (2.1,\yn) {written after the outcome is observed};
\end{scope}
\end{tikzpicture}

%% file: figures/tikz/fig_supervision.tikz
\begin{tikzpicture}[font=\sffamily\scriptsize,
  mproc/.style={draw=black!45, fill=black!4, rounded corners=2pt, align=center, font=\sffamily\tiny, inner xsep=3pt, inner ysep=2.5pt, minimum height=0.45cm},
  atom/.style={draw=black!40, fill=black!4, rounded corners=1.5pt, font=\ttfamily\tiny, inner xsep=2.5pt, inner ysep=1.6pt, anchor=west, text height=1.2ex, text depth=0.45ex},
  txt/.style={mdata, font=\sffamily\tiny, align=left, inner ysep=2pt},
  ok/.style={font=\tiny, text=Qfour, inner sep=0.5pt},
  bad/.style={font=\tiny, text=oMug, inner sep=0.5pt},
  elabt/.style={font=\sffamily\tiny, text=black!80, inner sep=0.8pt},
]
\node[mpanel, minimum width=4.3cm, minimum height=5.6cm, anchor=north west, fill=GroupBlue] (P0) at (0,0) {};
\node[mptitle] at ($(P0.north west)+(0.17,-0.17)$) {Decomposition into atoms};
\node[txt] (src) at (2.15,-0.85) {``a red mug on a table,\\ \hphantom{``}left of a lamp''};
\node[mfm, font=\sffamily\tiny, minimum height=0.45cm] (par) at (2.15,-1.62) {parser or LLM};
\draw[fl] (src) -- (par);
\node[gnode=oMug, font=\sffamily\bfseries\tiny] (m) at (1.15,-2.45) {mug};
\node[gnode=oTable, font=\sffamily\bfseries\tiny] (t) at (3.2,-2.2) {table};
\node[gnode=oLamp, font=\sffamily\bfseries\tiny] (l) at (3.2,-2.85) {lamp};
\node[concept] (r) at (0.5,-2.95) {red};
\draw[ge] (r) -- (m);
\draw[ged] (m) -- node[elabt, above, sloped] {on} (t);
\draw[ged] (m) -- node[elabt, below, sloped] {left of} (l);
\draw[fl] (par.south) -- (2.15,-2.02);
\node[atom] (a1) at (0.3,-3.55) {mug};
\node[atom] (a2) at (1.0,-3.55) {table};
\node[atom] (a3) at (1.85,-3.55) {lamp};
\node[atom] (a4) at (2.65,-3.55) {red(mug)};
\node[atom] (a5) at (0.3,-4.0) {on(mug, table)};
\node[atom] (a6) at (2.0,-4.0) {left of(mug, lamp)};
\node[mnote] at (2.15,-4.95) {each atom is true or false of an output};
\def\pw{6.35}\def\ph{2.75}
\node[mpanel, minimum width=\pw cm, minimum height=\ph cm, anchor=north west] (Pa) at (4.5,0) {};
\node[mpanel, minimum width=\pw cm, minimum height=\ph cm, anchor=north west] (Pb) at (11.0,0) {};
\node[mpanel, minimum width=\pw cm, minimum height=\ph cm, anchor=north west] (Pc) at (4.5,-2.85) {};
\node[mpanel, minimum width=\pw cm, minimum height=\ph cm, anchor=north west] (Pd) at (11.0,-2.85) {};
\draw[fl, draw=Qfour] (P0.east |- Pa.west) -- (Pa.west);
\draw[fl, draw=Qfour] (P0.east |- Pc.west) -- (Pc.west);
\mtitle{Pa}{(a) Training signal}{Structure-CLIP, CS-CLIP, ERNIE-ViL}
\begin{scope}[shift={(4.5,0)}]
  \node[txt] (pos) at (1.55,-1.15) {a red mug on a table};
  \node[txt, draw=oMug!70] (neg) at (1.55,-1.85) {a red table on a mug};
  \node[elabt, anchor=west] at (2.85,-1.15) {caption};
  \node[elabt, anchor=west, text=oMug] at (2.85,-1.85) {hard negative};
  \node[mlearn, font=\sffamily\tiny, minimum height=0.45cm] (vlm) at (5.45,-1.15) {VLM};
  \node[mloss, font=\sffamily\tiny] (ls) at (5.45,-1.9) {contrastive loss};
  \draw[fl] (4.0,-1.15) -- (vlm.west);
  \draw[fl] (4.2,-1.85) -- (4.6,-1.85) -- (4.6,-1.28) -- (vlm.west |- 0,-1.28);
  \draw[fltrain] (ls) -- (vlm);
  \node[mnote, anchor=west] at (0.15,-2.52) {the graph says which swap changes the meaning};
\end{scope}
\mtitle{Pb}{(b) Check of a generated image or video}{TIFA, Davidsonian Scene Graph, PSGEval, ETVA}
\begin{scope}[shift={(11.0,0)}]
  \node[mfm, font=\sffamily\tiny, minimum height=0.45cm] (gen) at (0.85,-1.2) {generator};
  \node[thumb] (img) at (0.85,-1.95) {\includegraphics[width=0.95cm]{\figdir/scenes/genA.jpg}};
  \draw[fl] (gen) -- (img);
  \node[atom] (q1) at (1.75,-1.05) {mug?};
  \node[atom] (q2) at (2.75,-0.85) {red(mug)?};
  \node[atom] (q3) at (2.75,-1.3) {on(mug, table)?};
  \draw[ge] (q1.east) -- (q2.west); \draw[ge] (q1.east) -- (q3.west);
  \node[mfm, font=\sffamily\tiny, minimum height=0.45cm] (vqa) at (2.7,-1.95) {VQA model};
  \draw[fl] (img) -- (vqa);
  \draw[fl] (q3.south -| vqa.north) -- (vqa.north);
  \node[ok, anchor=west] at ($(q2.east)+(0.06,0)$) {\faCheck}; \node[ok, anchor=west] at ($(q3.east)+(0.06,0)$) {\faCheck};
  \node[mdata, font=\sffamily\tiny] (sc) at (5.3,-1.95) {score: share\\ of atoms that hold};
  \draw[fl] (vqa) -- (sc);
  \node[mnote, anchor=west] at (0.15,-2.52) {a question depends on the entity it is about};
\end{scope}
\mtitle{Pc}{(c) Check of a description}{SPICE, CAPTURE, CompreCap, PoSh, Reefknot, Tri-HE}
\begin{scope}[shift={(4.5,-2.85)}]
  \node[mlearn, font=\sffamily\tiny, minimum height=0.45cm] (cap) at (0.75,-1.15) {MLLM};
  \node[txt] (out) at (2.55,-1.15) {``a blue mug under a lamp''};
  \draw[fl] (cap) -- (out);
  \node[atom] (c1) at (0.3,-1.85) {mug};
  \node[atom] (c2) at (1.0,-1.85) {blue(mug)};
  \node[atom] (c3) at (2.3,-1.85) {under(mug, lamp)};
  \node[ok] at ($(c1.north east)+(0.02,0.02)$) {\faCheck};
  \node[bad] at ($(c2.north east)+(0.02,0.02)$) {\faTimes};
  \node[bad] at ($(c3.north east)+(0.02,0.02)$) {\faTimes};
  \node[mdata, font=\sffamily\tiny] (ref) at (5.35,-1.15) {reference atoms};
  \node[mdata, font=\sffamily\tiny] (sc2) at (5.35,-1.85) {score and\\ located errors};
  \draw[fl] (ref) -- (sc2);
  \draw[fl] (4.15,-1.85) -- (sc2.west);
  \node[mnote, anchor=west] at (0.15,-2.52) {an attribute error and a relation error are counted apart};
\end{scope}
\mtitle{Pd}{(d) Verification of a plan}{VeriGraph, SayPlan}
\begin{scope}[shift={(11.53,-2.85)}]
  \node[mfm, font=\sffamily\tiny, minimum height=0.45cm] (pl) at (0.8,-1.2) {planner};
  \node[txt, font=\ttfamily\tiny] (act) at (2.45,-1.2) {lift(table)};
  \draw[fl] (pl) -- (act);
  \node[mproc] (chk) at (4.35,-1.2) {check against\\ the graph};
  \draw[fl] (act) -- (chk);
  \node[atom] (d1) at (3.55,-1.95) {on(mug, table)};
  \draw[ge] (d1.north -| chk.south) -- (chk.south);
  \node[bad] at ($(chk.north east)+(0.04,0.02)$) {\faTimes};
  \draw[flfeed] (chk.north) -- ++(0,0.22) -| node[elabt, pos=0.25, above, text=Qfour] {violation, replan} (pl.north);
  \node[mnote, anchor=west] at (0.15,-2.52) {the table cannot be lifted while the mug is on it};
\end{scope}
\end{tikzpicture}

%% file: src/07_foundation_models.tex
\section{Explicit Scene Graphs and Implicit Representations}\label{sec:ch7}

\Cref{sec:ch6} stated what each use requires an SG to keep. This section asks whether that content has to be written out as an SG, because an MLLM answers questions about relations without building one and a latent world model predicts the effect of an action without one. A foundation model supplies general knowledge about the world and does not hold the state of a particular scene, so a system still has to maintain this state from its own observations. The variables of the state that have to be checked independently, queried over time, edited, or reused across tasks belong in an SG, and continuous variables that change quickly belong in latent states attached to its nodes and edges.

\subsection{Relational Knowledge of Foundation Models}\label{sec:ch7-changed}

Pretraining gives a foundation model knowledge that holds for every scene. The model knows what objects are called, where mugs are usually kept, and what an image looks like when one object is \emph{on} another. A system that operates in a scene needs its state, which holds for this scene at this moment. The state says which objects the room contains, where this mug is now, and whether it is the mug that the system saw ten minutes ago. Knowledge is stored in the weights of the model, whereas the state can come only from the observations of the system. A model that knows that mugs are usually in the kitchen helps a robot to search, but this knowledge does not replace the record that this particular mug was last seen on the shelf.

The steps of SG construction that foundation models took over all draw on knowledge (\Cref{tab:fmshifts}). Open-vocabulary generators name objects and relations in a vision-language embedding space~\cite{chen2024ovsgtr}, and 3D pipelines query 2D foundation models for open labels~\cite{koch2024open3dsg,gu2024conceptgraphs,werby2024hovsg}. LLMs turn captions into weak labels~\cite{kim2024llm4sgg}, and LLMs and MLLMs write SGs for images and videos~\cite{chen2023gpt4sgg,park2025svg,li2024laionsg,makarov2026scenegraphvlm}. An MLLM can emit the SG as a token sequence~\cite{li2024pgsg,chen2025r1sgg,feng2026sggr3}, and one parser covers images, videos, 3D scenes, and text~\cite{wu2025universal}. The steps that establish the state were not taken over. Depth, camera poses, and geometric overlap still decide whether two observations show the same object~\cite{gu2024conceptgraphs,werby2024hovsg}, and the methods that detect a moved object rely on relocalization, rendering residuals, or egocentric observation~\cite{yan2025dovsg,behrens2025lostfound,schmid2024khronos,ge2025dynamicgsg}.

\begin{table*}[!tp]
\centering
\caption{Steps of scene graph construction that foundation models took over, with the evidence or step that each still needs and the section that reviews it.}
\label{tab:fmshifts}
\footnotesize
\setlength{\tabcolsep}{4pt}
\sgzebra
\begin{tabularx}{\textwidth}{P{5.2cm} L P{2.6cm}}
\toprule
\rowcolor{HeaderBlue}
\colhead{Step taken over by foundation models} & \colhead{Evidence or step still needed} & \colhead{Reviewed in} \\
\midrule
Open-vocabulary names for objects and relations \work{chen2024ovsgtr}, \work{koch2024open3dsg}, \work{gu2024conceptgraphs} & Whether two observations show the same instance; whether two open labels mean the same relation & \Cref{sec:ch3-fm,sec:ch4-object} \\
Labels written by LLMs and MLLMs \work{kim2024llm4sgg}, \work{chen2023gpt4sgg}, \work{park2025svg} & Agreement of the written graphs with the scene; labels for object states and for the effects of actions & \Cref{sec:ch3-fm,sec:ch5-episode} \\
Graph generated as a token sequence and trained further with graph-level rewards \work{li2024pgsg}, \work{chen2025r1sgg}, \work{feng2026sggr3} & Rewards that do not depend on annotated graphs & \Cref{sec:ch3-fm} \\
One parser for images, videos, 3D scenes, and text \work{wu2025universal} & Update of the graph when the scene changes & \Cref{sec:s4-2-2,sec:ch5-persistent} \\
\bottomrule
\end{tabularx}
\end{table*}

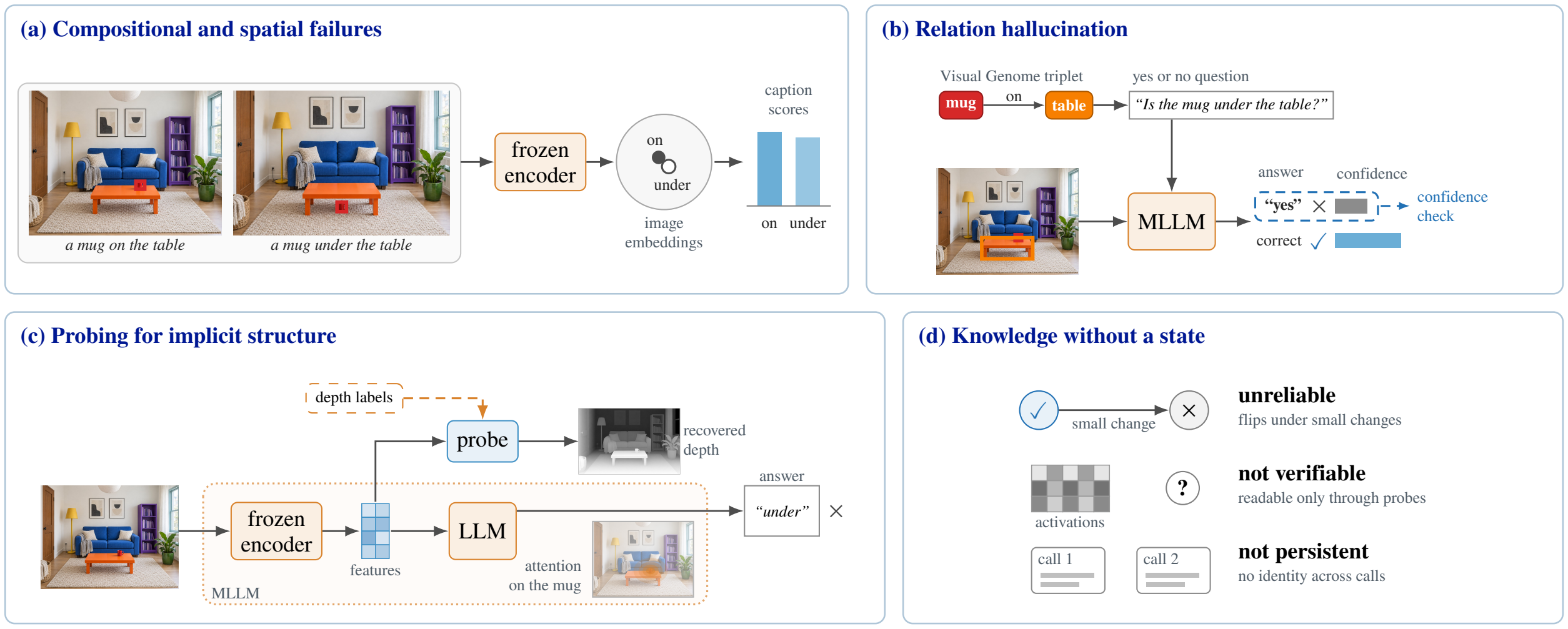
\begin{figure*}[!tp]
  \centering
  \resizebox{\textwidth}{!}{\input{figures/tikz/fig_implicit.tikz}}
  \caption{Evidence on the relational knowledge of foundation models. (a) Compositional and spatial failures; (b) relation hallucination; (c) probing for implicit structure; (d) what a model alone does not provide. Amber boxes are pretrained models, the blue probe is trained, the dashed amber arrow is a training-only signal, and crosses mark wrong answers. MLLM, multimodal large language model; LLM, large language model.}
  \label{fig:implicit}
\end{figure*}

The knowledge itself is not dependable for relations, even within one image (\Cref{fig:implicit}). On Winoground, whose caption pairs contain the same words in a different order, none of the evaluated models performs much better than chance~\cite{thrush2022winoground}. Contrastive encoders behave like bags of words when the arguments of a relation are exchanged~\cite{yuksekgonul2023aro}, and vision-language models perform poorly on basic prepositions such as \emph{left of} and \emph{under}~\cite{kamath2023whatsup}. With fluent hard negatives, the gains reported for methods that target compositionality turn out to have been overestimated~\cite{hsieh2023sugarcrepe}. MLLMs give wrong answers on image pairs that the CLIP encoder~\cite{radford2021clip} embeds almost identically~\cite{tong2024mmvp}, score far below humans on relative depth, correspondence, and multi-view reasoning~\cite{fu2024blink}, and hallucinate relations, perceptive ones such as \emph{behind} more often than cognitive ones such as \emph{eating}~\cite{reefknot2024,wu2025trihe}. Probing studies find part of the missing information inside the models. A transformer trained only on move sequences represents the board of the game~\cite{li2023othellogpt}, and LLMs represent the locations of places and the dates of events linearly~\cite{gurnee2024language}. CLIP composes the attributes of a single object, but its accuracy drops once a concept has to be bound to the right one of two objects~\cite{lewis2024clip}, and vision-language models that recognize objects reliably fail to distinguish their physical states~\cite{newman2024pretrained}. Frozen vision encoders show limits in representing a surface consistently across views~\cite{elbanani2024probing}. MLLMs attend to the right image region even when they answer wrongly~\cite{zhang2025mllms}, and sharpening or widening this attention by the confidence of the model improves spatial answers without training~\cite{chen2025adaptvis}. A relation that a model reports about an image therefore needs a check, and the model offers no place where a single relation can be read and checked.

A system can keep the state explicitly, as an SG, or implicitly, in the context window of a model, in the state vector of a latent world model, or in a memory of images or features. The context window is bounded and rebuilt at each call, and an object mentioned twice in it remains two strings until the model infers that both mentions refer to one object. A latent state persists from step to step and supports prediction~\cite{hafner2020dreamer,assran2025vjepa2,bruce2024genie}, but no single object or relation can be read from it without a probe trained for that variable. The comparison that matters for this section is therefore between two ways of keeping the state, and a model's accuracy on relational questions decides only how much of the state it can help write.

\subsection{Advantages and Costs of Explicit Scene Graphs}\label{sec:ch7-pays}

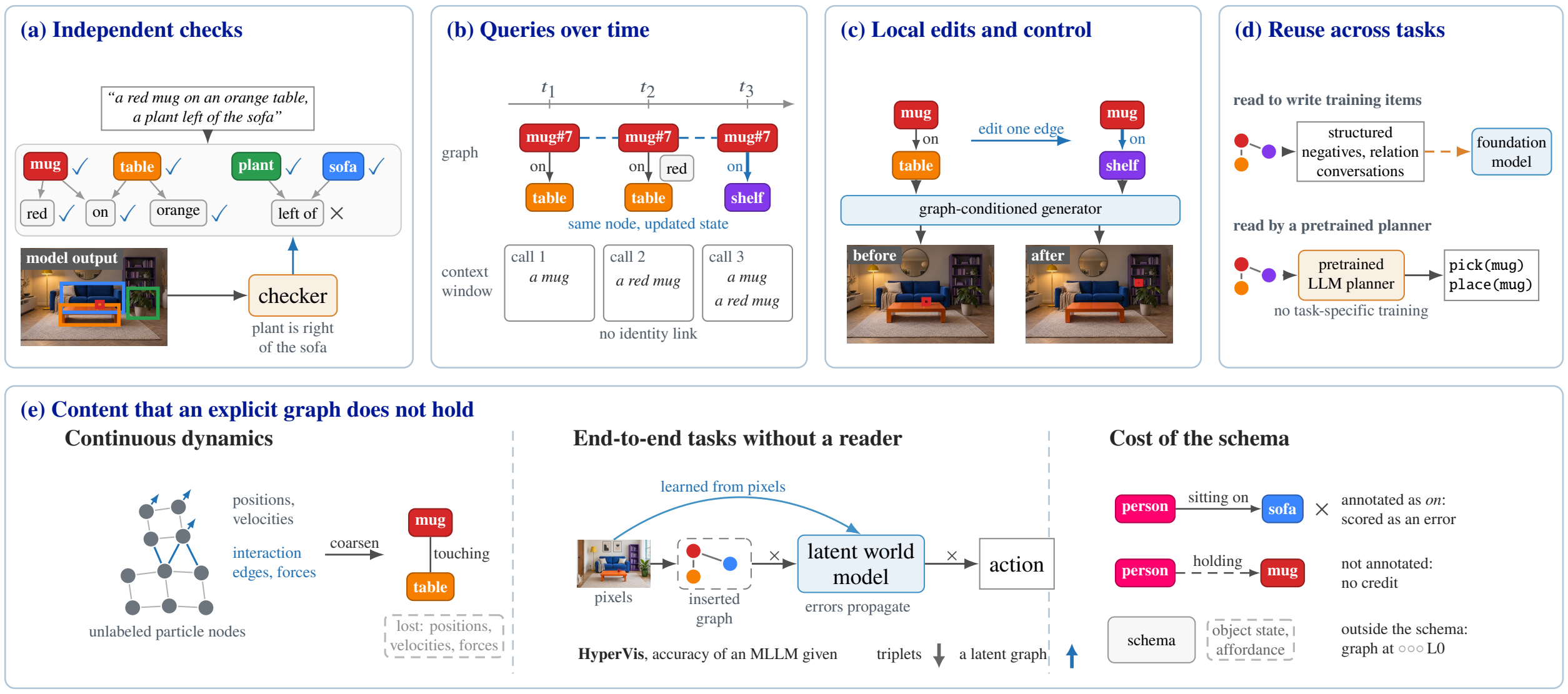
\begin{figure*}[!tp]
  \centering
  \resizebox{\textwidth}{!}{\input{figures/tikz/fig_pays.tikz}}
  \caption{Requirements that justify an explicit state, and its limits. (a) Independent checks; (b) queries over time; (c) local edits and control; (d) reuse across tasks; (e) content that an explicit graph does not hold. Blue boxes are trained modules and amber boxes pretrained models, and the dashed amber arrow is a training-only signal; blue relations mark an edit or an update, and checks and crosses mark verified and failed atoms. L0 is the lowest evidence level of \Cref{sec:sufficiency}. LLM, large language model; MLLM, multimodal large language model.}
  \label{fig:pays}
\end{figure*}

An explicit state has costs. It has to be built, it has to be updated when the scene changes, and it holds only the variables that its schema names. These costs are justified when a task requires independent checks, queries over time, local edits, or reuse across tasks, because an implicit state cannot meet these requirements (\Cref{fig:pays}). An SG also serves as an intermediate step of compositional reasoning for a single query, with the small and unstable gains reported in \Cref{sec:ch6-reasoning}, and that use does not depend on these requirements.

\paragraph{Independent checks.}
An SG splits a scene into facts, each of which a checker can test on its own against an image, a plan, or another SG. Metrics for generated images~\cite{hu2023tifa,cho2024dsg}, rewards~\cite{yu2026cast}, caption scores~\cite{lu2025comprecap}, and plan verifiers~\cite{ekpo2026verigraph} use SGs in this way. A more accurate implicit model would not take over this role, because a checker has to read the state apart from the model under test. The cost appears when a foundation model writes the SG. Such an SG can share the relational errors of the model that it is meant to check, and the check is then no longer independent.

\paragraph{Queries over time.}
The nodes of an SG keep their identity, so a system can ask where this mug is and receive the position of its last observation, and it can mark which facts were observed and which may be out of date. Persistent 3D SGs are maintained over long runs~\cite{rosinol2021kimera,hughes2022hydra}, dynamic variants update or remove nodes when the environment changes~\cite{yan2025dovsg,behrens2025lostfound,schmid2024khronos,ge2025dynamicgsg}, and agents merge observations and the outcomes of actions into an SG that they read before each call to a language model~\cite{yin2024sgnav,fan2025embodiedvideoagent,wang2026thea}. A memory of images keeps the appearance of the scene, but the model has to find the same object again in the images at every query. On OpenEQA, a VLM that reads five frames and an SG answers better than the same VLM with 25 frames~\cite{ali2025graphpad}, and an SG memory answers a query several times faster than the raw frames do, at lower accuracy~\cite{almdfaa2025vlkng}. The cost is the update step, since a node that is not updated describes a scene that no longer exists, and the storage of a long-lived SG has itself become a systems problem~\cite{chang2026porter}.

\paragraph{Local edits and control.}
A change to one relation of an SG changes one part of the output, and the change can be read from the SG before anything is generated or executed. With an implicit condition, the same edit requires a rewritten prompt. Generators of images, 3D scenes, and videos take the SG as their control interface for this reason~\cite{johnson2018sg2im,dhamo2021graphto3d,yang2022sgdiff,zhai2023commonscenes,lin2024instructscene,gao2024graphdreamer,fei2024dysenvdm,shah2026graphvid}, and a planner can receive its goal as an SG next to the SG of the current scene~\cite{ekpo2026verigraph}. An SG is not the only explicit condition that permits local edits, since SceneFactor edits a generated 3D scene through semantic boxes that carry no relations~\cite{bokhovkin2025scenefactor}. The cost is that the generator's prior decides everything that the SG does not specify.

\paragraph{Reuse across tasks.}
One SG can serve a planner, a question-answering model, and a checker, and none of them has to be trained on the scene. A pretrained LLM plans, searches, or sequences skills from an SG without embodied training~\cite{rana2023sayplan,yin2024sgnav,neau2025graspvla}, and SGs are also read to write hard negatives and question sets for training~\cite{jeong2026csclip,gao2026generateanyscene}. This benefit holds only if each reader understands the schema of the SG and the schema names the variables of its task. Its evidence is weaker than that of the other three requirements, since the comparisons of planners with and without an SG are run in simulation (\Cref{sec:s6-3-1}).

\subsection{Combining Scene Graphs with Latent States}\label{sec:ch7-convergence}

An SG should not be the only representation of the state. In the comparisons of \Cref{sec:ch6-synthesis}, a model that reads the SG alone scores lower than one that reads the raw input, and the SG helps when it is added to the raw input, so current SGs drop content that the tasks need. Some of this content does not fit a symbolic form (\Cref{fig:pays}(e)). Predictions of contact, collision, and deformation depend on continuous positions, velocities, and forces. Graph-based dynamics models keep these quantities on unlabeled nodes and on edges that encode physical interaction~\cite{battaglia2016interaction,sanchezgonzalez2020gns,wu2023slotformer}, and a predicate such as \emph{on} or \emph{touching} would discard them. Latent world models learn such dynamics from pixels~\cite{hafner2020dreamer,assran2025vjepa2,bruce2024genie}. An SG inserted into a perception pipeline can also pass its errors on, and in one study triplets from an off-the-shelf generator lowered the accuracy of an MLLM~\cite{hypervis2026}. The schema limits the SG further, since only the variables that it names can be checked, queried, or edited, and few schemas hold object states or affordances~\cite{wald2020threedssg,momagraph2026}.

\begin{figure*}[!tp]
  \centering
  \resizebox{\textwidth}{!}{\input{figures/tikz/fig_decision.tikz}}
  \caption{Division of variables between a scene graph and latent states. Top left, the place of a variable judged by what a task requires of it; top right, the judgment applied to a manipulation task. (a) Graph with continuous states; (b) graph as world-model state; (c) graph inside the reasoning; (d) the division that these systems share. Numbers mark the three outcomes of the judgment, dashed clouds latent variables, cell stacks continuous states, and tinted ellipses spatial uncertainty; amber boxes are pretrained models, and the blue transition box is a trained module. MLLM, multimodal large language model.}
  \label{fig:decision}
\end{figure*}
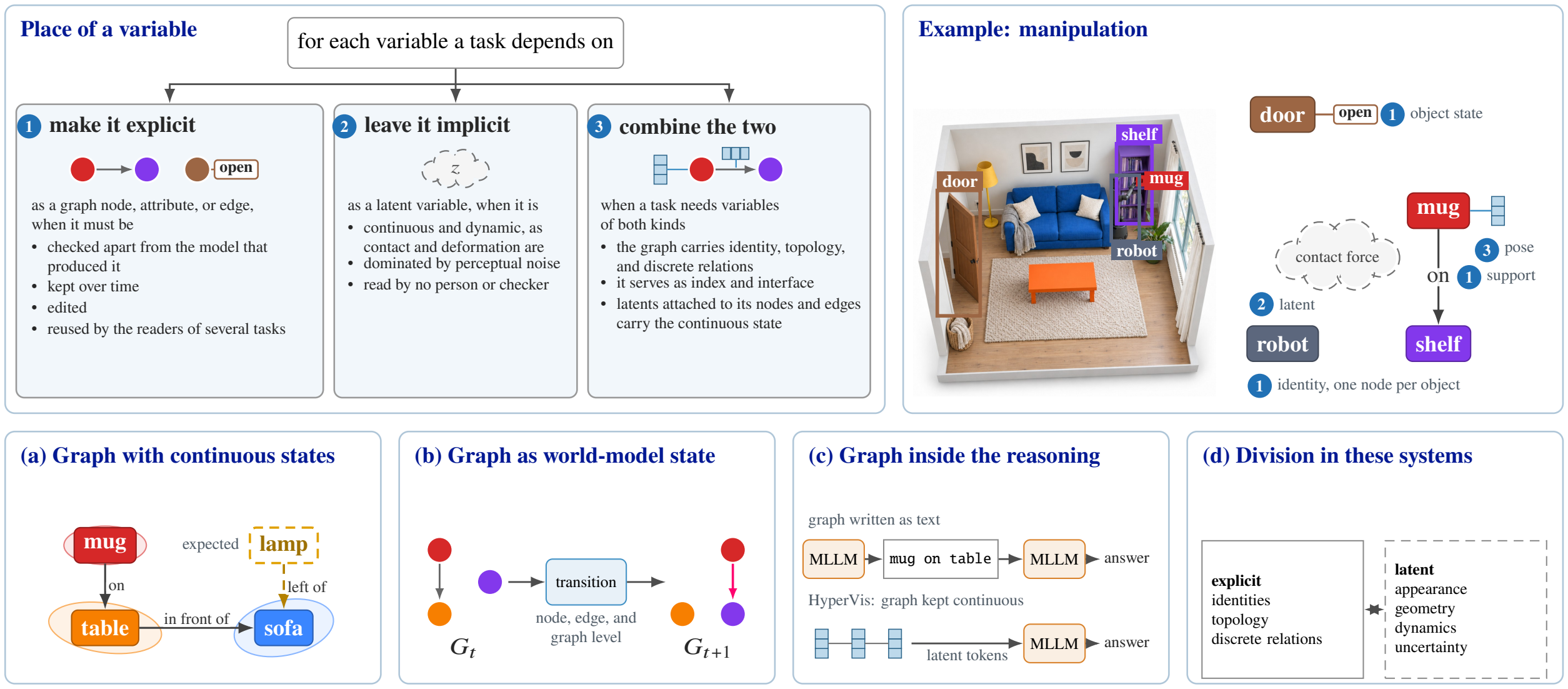

The four requirements decide, variable by variable, what an SG should hold (\Cref{fig:decision}). Consider a robot that moves the mug from the table to the shelf. The identity of the mug, the relation \emph{mug on table}, and the state of the door of the room have to be queried over time and checked before the robot plans, so they belong in the SG. The pose of the mug and its local geometry are continuous, and they can be attributes of the node or features attached to it. The contact forces change continuously during the grasp, and nobody reads them, so they stay in the latent state of the policy. If the task requires the robot to look again before it acts on an uncertain belief, the confidence that the mug is still on the table also has to be readable from the SG.

Existing systems that combine the two kinds of state connect them in three ways. Probabilistic and belief SGs attach continuous states, uncertainty, and expected but unobserved objects to a discrete SG~\cite{probsg2026,saucedo2024belief}. Graph world models learn a transition over a graph, which is induced over object slots in World-as-Graph and estimated from video in GLEN~\cite{worldasgraph2026,pistilli2026glen}. Other systems place the graph inside the reasoning of an MLLM. Compositional chain-of-thought has the MLLM write an SG before it answers, and HyperVis passes a continuous relational graph to the model as latent tokens~\cite{mitra2024ccot,hypervis2026}. In all of them, the explicit part holds identities, topology, and discrete relations, and the implicit part holds appearance, geometry, dynamics, and uncertainty. Each system fixed this division by engineering convenience, and no experiment has compared this division with another one.

\subsection{Synthesis and Open Challenges}\label{sec:ch7-synthesis}

Foundation models supply knowledge, which made most steps of SG construction cheaper, and the state of a scene still has to be maintained by the system from its own observations. The reason to keep part of this state as an SG is that the explicit form permits independent checks, queries over time, local edits, and reuse across tasks. The accuracy of its relations is no such reason, because an SG that a foundation model writes carries the errors of that model. The SG should hold the variables that need these properties, and latent states attached to its nodes and edges should hold the rest.

\paragraph{Boundary between explicit and latent state.}
No experiment has tested where the boundary between explicit and latent state should fall. Systems that combine the two are evaluated as wholes, so no result separates what the SG contributes from what the latent part contributes. A direct test would fix the observations, the task, and the planner and move one variable across the boundary. The pose of an object, for example, would be a node attribute in one run and a latent vector on the node in another, and the runs would be compared by the quality of the plans, the cost of updating, and the effort of an edit.

\paragraph{Open schemas shared across models and tasks.}
No schema is both open to new concepts and consistent across the models that write an SG and the tasks that read it. Open-vocabulary SGs label nodes and edges with free text or embeddings, so two models can describe one relation in different words~\cite{gu2024conceptgraphs}, and SGs with object states each add their own variables for parts, states, affordances, and the effects of actions~\cite{momagraph2026,zhang2026chronograph}. A reader built for one schema has to be adapted before it can read another. A direction is a shared core of typed variables, such as identity, pose, part, state, affordance, and action effect, with open labels inside each type. Two mapping systems could then be exchanged under one planner without a change to its prompts.

\paragraph{Faithfulness of graphs written by foundation models.}
No protocol measures whether an SG that a model writes agrees with the scene that it describes, although such SGs now train and check other models. MLLMs write the SGs that become training labels~\cite{chen2023gpt4sgg,park2025svg,li2024laionsg}, and a checker built from such an SG is not independent of the model that it checks. A direction is to attach to each written relation a piece of evidence that a separate test can confirm, such as the contact and the vertical order of two objects for a support relation, and to report the share of written relations whose evidence the test confirms.

%% file: figures/tikz/fig_implicit.tikz
\begin{tikzpicture}[font=\sffamily\scriptsize,
  mpcite/.append style={align=left},
  hdr/.style={font=\sffamily\tiny, text=MutedText, inner sep=1pt},
  capt/.style={font=\sffamily\tiny\itshape, text=black!85, inner sep=1pt},
  tl/.style={font=\sffamily\tiny, text=black!85, inner sep=1pt},
  tlb/.style={tl, text height=1.2ex, text depth=0.25ex},
  gframe/.style={draw=black!22, fill=black!2, rounded corners=3pt, line width=0.4pt},
  gsm/.style={gnode=#1, font=\sffamily\bfseries\tiny, minimum height=0.3cm, inner xsep=2pt, inner ysep=1pt},
  relsm/.style={-{Latex[length=1.2mm]}, draw=black!70, line width=0.5pt},
  ok/.style={font=\sffamily\bfseries\scriptsize, text=Qfour, inner sep=0pt},
  no/.style={font=\sffamily\bfseries\scriptsize, text=black!75, inner sep=0pt},
  chk/.style={draw=Qfour, densely dashed, rounded corners=2pt, line width=0.6pt},
  modelbox/.style={draw=Amber!70, densely dotted, rounded corners=4pt, line width=0.6pt, fill=Amber!3},
  vtitle/.style={anchor=north west, inner sep=0pt, align=left, font=\sffamily\scriptsize},
]
\def\aV{0.7500}\def\aU{0.6667}\def\aD{0.6458}
\def\pht{3.15}\def\phb{3.4}
\node[mpanel, minimum width=9.2cm, minimum height=\pht cm, anchor=north west] (Pa) at (0,0) {};
\node[mpanel, minimum width=7.6cm, minimum height=\pht cm, anchor=north west] (Pb) at (9.4,0) {};
\node[mpanel, minimum width=9.6cm, minimum height=\phb cm, anchor=north west] (Pc) at (0,-3.35) {};
\node[mpanel, minimum width=7.2cm, minimum height=\phb cm, anchor=north west] (Pd) at (9.8,-3.35) {};
\mtitle{Pa}{(a) Compositional and spatial failures}{ARO, Winoground, What'sUp, SugarCrepe, BLINK, SpatialRGPT-Bench, MMVP}
\begin{scope}[shift={($(Pa.north west)+(0,-0.12)$)}]
  \draw[gframe] (0.15,-0.74) rectangle (4.98,-2.7);
  \scenepanel{aI1}{viewAc.jpg}{2.1}{0.27,-2.4}
  \begin{sceneframe}{aI1}{2.1}{\aV}
    \input{\figdir/scenes/viewAc_coords}
    \objboxonly{vA}{mug}{oMug}
  \end{sceneframe}
  \scenepanel{aI2}{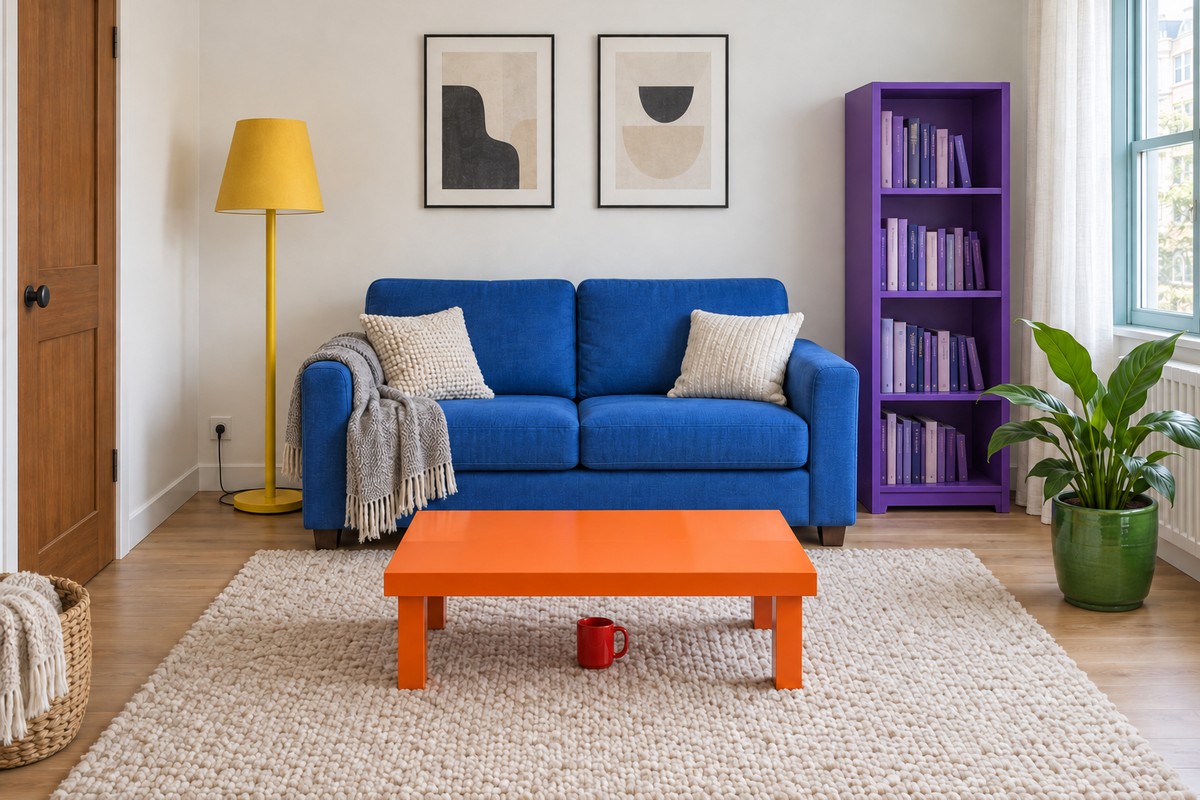}{2.36}{2.5,-2.4}
  \begin{sceneframe}{aI2}{2.36}{\aU}
    \input{\figdir/scenes/underA_coords}
    \objboxonly{uA}{mug}{oMug}
  \end{sceneframe}
  \node[capt, anchor=north] at (aI1.south) {a mug on the table};
  \node[capt, anchor=north] at (aI2.south) {a mug under the table};
  \node[mfm] (aE) at (5.85,-1.6) {frozen\\ encoder};
  \draw[fl] (4.98,-1.6) -- (aE.west);
  \draw[draw=black!35, fill=black!3, line width=0.4pt] (7.2,-1.6) circle (0.52);
  \node[circle, fill=black!70, inner sep=0pt, minimum size=4.2pt] (aP1) at (7.14,-1.55) {};
  \node[circle, draw=black!70, fill=white, line width=0.6pt, inner sep=0pt, minimum size=4.2pt] (aP2) at (7.25,-1.65) {};
  \node[tl, anchor=south] at ($(aP1.north)+(-0.04,0.01)$) {on};
  \node[tl, anchor=north] at ($(aP2.south)+(0.04,-0.01)$) {under};
  \node[hdr, anchor=north, align=center] at (7.2,-2.16) {image\\ embeddings};
  \draw[fl] (aE.east) -- (6.66,-1.6);
  \node[hdr, anchor=south, align=center] at (8.56,-1.12) {caption\\ scores};
  \fill[Qtwo] (8.22,-2.08) rectangle (8.48,-1.27);
  \fill[Qtwo!70] (8.64,-2.08) rectangle (8.9,-1.33);
  \draw[black!50, line width=0.4pt] (8.1,-2.08) -- (9.02,-2.08);
  \node[tlb, anchor=north] at (8.35,-2.09) {on};
  \node[tlb, anchor=north] at (8.77,-2.09) {under};
  \draw[fl] (7.75,-1.6) -- (8.07,-1.6);
\end{scope}
\mtitle{Pb}{(b) Relation hallucination}{Reefknot}
\begin{scope}[shift={($(Pb.north west)+(0.62,0)$)}]
  \node[hdr, anchor=west] at (0.15,-0.8) {Visual Genome triplet};
  \node[gsm=oMug] (bM) at (0.42,-1.1) {mug};
  \node[gsm=oTable] (bT) at (1.6,-1.1) {table};
  \draw[relsm] (bM) -- node[tl, above] {on} (bT);
  \node[hdr, anchor=west] at (2.25,-0.8) {yes or no question};
  \node[mdata, font=\sffamily\tiny\itshape, inner sep=1.5pt, minimum height=0.3cm, anchor=west] (bQ) at (2.25,-1.1) {``Is the mug under the table?''};
  \draw[fl] (bT.east) -- (bQ.west);
  \scenepanel{bI}{viewAc.jpg}{1.55}{0.15,-2.95}
  \begin{sceneframe}{bI}{1.55}{\aV}
    \input{\figdir/scenes/viewAc_coords}
    \objboxonly{vA}{mug}{oMug}\objboxonly{vA}{table}{oTable}
  \end{sceneframe}
  \node[mfm] (bL) at (2.72,-2.37) {MLLM};
  \draw[fl] (bI.east |- bL) -- (bL.west);
  \draw[fl] (bL.north |- bQ.south) -- (bL.north);
  \node[hdr, anchor=east] at (4.2,-1.84) {answer};
  \node[hdr, anchor=west] at (4.48,-1.84) {confidence};
  \node[tl, anchor=east, font=\sffamily\bfseries\tiny] at (4.18,-2.2) {``yes''};
  \node[no] at (4.33,-2.2) {$\times$};
  \fill[black!45] (4.5,-2.28) rectangle (4.85,-2.12);
  \node[tl, anchor=east] at (4.18,-2.58) {correct};
  \node[ok] at (4.33,-2.58) {$\checkmark$};
  \fill[Qtwo] (4.5,-2.66) rectangle (5.22,-2.5);
  \draw[fl] (bL.east) -- (3.59,-2.37);
  \draw[chk] (3.63,-2.05) rectangle (4.97,-2.36);
  \draw[-{Latex[length=1.2mm]}, draw=Qfour, densely dashed, line width=0.55pt] (5.0,-2.2) -- (5.32,-2.2);
  \node[tl, text=Qfour, anchor=west, align=left] at (5.36,-2.2) {confidence\\ check};
\end{scope}
\mtitle{Pc}{(c) Probing for implicit structure}{Othello-GPT, Gurnee and Tegmark, El Banani et al., Lewis et al., Chen et al., Zhang et al.}
\begin{scope}[shift={($(Pc.north west)+(0.22,0)$)}]
  \draw[modelbox] (1.95,-1.88) rectangle (7.45,-3.2);
  \node[hdr, anchor=south west] at (2.0,-3.18) {MLLM};
  \scenepanel{cI}{viewAc.jpg}{1.5}{0.18,-3.03}
  \node[mfm] (cE) at (2.75,-2.4) {frozen\\ encoder};
  \draw[fl] (cI.east |- cE) -- (cE.west);
  \foreach \i in {0,...,3}{\foreach \j in {0,1}{
    \pgfmathsetmacro{\sh}{int(18+mod(7*\i+11*\j,5)*9)}
    \draw[draw=Qthree, fill=Qfour!\sh, line width=0.3pt] ({3.68+0.15*\j},{-2.1-0.15*\i}) rectangle ++(0.15,-0.15);}}
  \node[hdr, anchor=north] at (3.83,-2.72) {features};
  \draw[fl] (cE.east) -- (3.66,-2.4);
  \node[mloss, font=\sffamily\tiny, minimum height=0.32cm] (cLab) at (3.6,-0.95) {depth labels};
  \node[mlearn, minimum height=0.45cm] (cP) at (5.0,-1.42) {probe};
  \draw[fltrain] (cLab.east) -| (cP.north);
  \draw[fl] (3.83,-2.08) -- (3.83,-1.42) -- (cP.west);
  \node[thumb, anchor=west] (cD) at (6.05,-1.42) {\includegraphics[width=1.1cm]{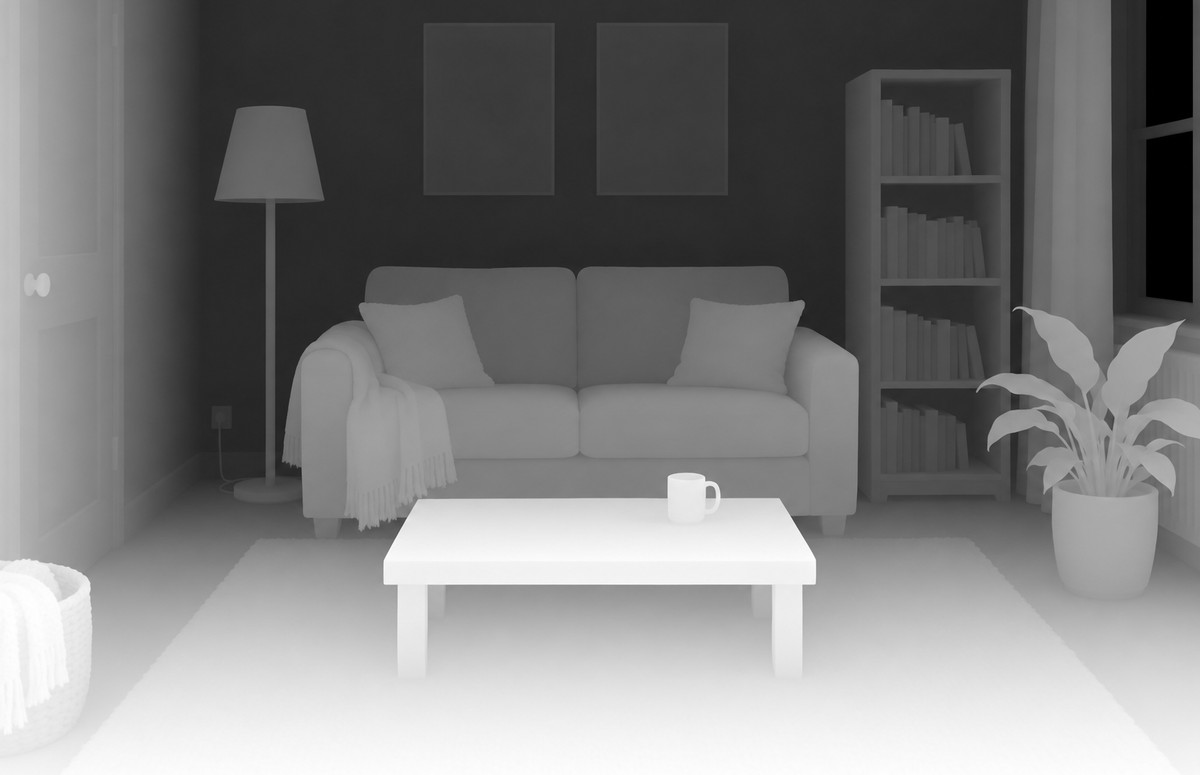}};
  \draw[fl] (cP.east) -- (cD.west);
  \node[hdr, anchor=west, align=left] at (cD.east) {recovered\\ depth};
  \node[mfm] (cL) at (5.0,-2.4) {LLM};
  \draw[fl] (4.0,-2.4) -- (cL.west);
  \scenepanel{cA}{viewAc.jpg}{1.1}{6.2,-3.12}
  \fill[white, opacity=0.5] (cA.south west) rectangle (cA.north east);
  \begin{sceneframe}{cA}{1.1}{\aV}
    \input{\figdir/scenes/viewAc_coords}
    \foreach \r/\o in {0.17/0.18,0.12/0.25,0.08/0.35,0.045/0.5}{\fill[Amber, opacity=\o] (vA-mug) circle (\r);}
  \end{sceneframe}
  \draw[draw=black!30, line width=0.4pt] (cA.south west) rectangle (cA.north east);
  \node[hdr, anchor=east, align=right] at (6.12,-2.9) {attention\\ on the mug};
  \node[mdata, font=\sffamily\tiny\itshape, anchor=west] (cAns) at (7.85,-2.18) {``under''};
  \node[no, anchor=west] at ($(cAns.east)+(0.08,0)$) {$\times$};
  \node[hdr, anchor=south] at (cAns.north) {answer};
  \draw[fl] (cL.east |- 0,-2.18) -- (cAns.west);
\end{scope}
\mtitle{Pd}{(d) Knowledge without a state}{what a model alone does not provide}
\begin{scope}[shift={($(Pd.north west)+(1.11,0)$)}]
  \node[circle, draw=Qfour, fill=HeaderBlue, inner sep=0pt, minimum size=0.42cm] (d1a) at (0.38,-1.08) {\textcolor{Qfour}{$\checkmark$}};
  \node[circle, draw=black!50, fill=black!5, inner sep=0pt, minimum size=0.42cm] (d1b) at (2.02,-1.08) {$\times$};
  \draw[fl] (d1a) -- (d1b);
  \node[hdr, anchor=north] at (1.2,-1.12) {small change};
  \node[vtitle] at (2.55,-0.82) {\textbf{unreliable}\\[-1pt] {\tiny\color{MutedText} flips under small changes}};
  \foreach \i in {0,...,2}{\foreach \j in {0,...,4}{
    \pgfmathsetmacro{\sh}{int(10+mod(5*\i+3*\j,6)*9)}
    \draw[draw=black!40, fill=black!\sh, line width=0.3pt] ({0.3+0.17*\j},{-1.68-0.17*\i}) rectangle ++(0.17,-0.17);}}
  \node[hdr, anchor=north] at (0.72,-2.2) {activations};
  \node[circle, draw=black!50, fill=white, inner sep=0pt, minimum size=0.36cm, font=\sffamily\bfseries\scriptsize] at (1.95,-1.93) {?};
  \node[vtitle] at (2.55,-1.67) {\textbf{not verifiable}\\[-1pt] {\tiny\color{MutedText} readable only through probes}};
  \foreach \x/\n in {0.3/1,1.45/2}{
    \draw[draw=black!45, fill=white, rounded corners=1.5pt] (\x,-2.58) rectangle ++(0.8,-0.5);
    \node[hdr, anchor=north west] at (\x+0.03,-2.6) {call \n};
    \foreach \k/\w in {0/0.58,1/0.42}{\fill[black!25] (\x+0.1,{-2.86-0.1*\k}) rectangle ++(\w,-0.05);}}
  \node[vtitle] at (2.55,-2.52) {\textbf{not persistent}\\[-1pt] {\tiny\color{MutedText} no identity across calls}};
\end{scope}
\end{tikzpicture}

%% file: figures/tikz/fig_pays.tikz
\begin{tikzpicture}[font=\sffamily\scriptsize,
  mpcite/.append style={align=left},
  hdr/.style={font=\sffamily\tiny, text=MutedText, inner sep=1pt},
  tl/.style={font=\sffamily\tiny, text=black!85, inner sep=1pt},
  tli/.style={font=\sffamily\tiny\itshape, text=black!85, inner sep=1pt},
  gsm/.style={gnode=#1, font=\sffamily\bfseries\tiny, minimum height=0.3cm, inner xsep=2pt, inner ysep=1pt},
  relsm/.style={-{Latex[length=1.2mm]}, draw=black!70, line width=0.5pt},
  dep/.style={-{Latex[length=1.1mm]}, draw=black!40, line width=0.45pt},
  atom/.style={concept, font=\sffamily\tiny, minimum height=0.28cm},
  elabt/.style={font=\sffamily\tiny, text=black!80, inner sep=0.8pt},
  ok/.style={font=\sffamily\bfseries\scriptsize, text=Qfour, inner sep=0pt},
  no/.style={font=\sffamily\bfseries\scriptsize, text=black!75, inner sep=0pt},
  hl/.style={draw=Qfour, line width=1.0pt},
  idlink/.style={draw=Qfour, densely dashed, line width=0.6pt},
  imgtag/.style={fill=black!65, text=white, font=\sffamily\bfseries\tiny, inner xsep=1.5pt, inner ysep=1pt, anchor=north west},
  subt/.style={font=\sffamily\scriptsize\bfseries, text=black!85, anchor=north west, inner sep=0pt},
  lostbox/.style={draw=oStale, densely dashed, line width=0.6pt, rounded corners=1.5pt, text=black!45, font=\sffamily\tiny, align=center, inner sep=1.5pt},
]
\def\aG{0.6667}\def\aF{0.6530}
\def\pht{3.95}
\node[mpanel, minimum width=4.45cm, minimum height=\pht cm, anchor=north west] (Pa) at (0,0) {};
\node[mpanel, minimum width=4.1cm, minimum height=\pht cm, anchor=north west] (Pb) at (4.65,0) {};
\node[mpanel, minimum width=4.1cm, minimum height=\pht cm, anchor=north west] (Pc) at (8.95,0) {};
\node[mpanel, minimum width=3.75cm, minimum height=\pht cm, anchor=north west] (Pd) at (13.25,0) {};
\node[mpanel, minimum width=17.0cm, minimum height=3.3cm, anchor=north west] (Pe) at (0,-4.15) {};
\mtitle{Pa}{(a) Independent checks}{TIFA, Davidsonian Scene Graph,\\ CAST, CompreCap, VeriGraph}
\begin{scope}[shift={(Pa.north west)}]
  \node[mdata, font=\sffamily\tiny\itshape, inner sep=1.5pt, minimum height=0.3cm] (aQ) at (2.22,-1.13) {``a red mug on an orange table,\\ a plant left of the sofa''};
  \draw[draw=black!20, fill=black!2, rounded corners=3pt, line width=0.4pt] (0.12,-1.52) rectangle (4.33,-2.52);
  \draw[fl] (aQ.south) -- (2.22,-1.52);
  \node[gsm=oMug] (aM) at (0.45,-1.76) {mug};
  \node[gsm=oTable] (aT) at (1.45,-1.76) {table};
  \node[gsm=oPlant] (aPl) at (2.75,-1.76) {plant};
  \node[gsm=oSofa] (aS) at (3.7,-1.76) {sofa};
  \node[atom] (aR) at (0.36,-2.27) {red};
  \node[atom] (aOn) at (1.05,-2.27) {on};
  \node[atom] (aO) at (1.9,-2.27) {orange};
  \node[atom] (aL) at (3.2,-2.27) {left of};
  \draw[dep] (aM) -- (aR); \draw[dep] (aM) -- (aOn); \draw[dep] (aT) -- (aOn); \draw[dep] (aT) -- (aO);
  \draw[dep] (aPl) -- (aL); \draw[dep] (aS) -- (aL);
  \foreach \n in {aM,aT,aPl,aS,aR,aOn,aO}{\node[ok, anchor=west] at ($(\n.east)+(0.03,0)$) {$\checkmark$};}
  \node[no, anchor=west] at ($(aL.east)+(0.04,0)$) {$\times$};
  \scenepanel{aI}{genA.jpg}{1.6}{0.18,-3.72}
  \begin{sceneframe}{aI}{1.6}{\aG}
    \input{\figdir/scenes/genA_coords}
    \objboxonly{gA}{sofa}{oSofa}\objboxonly{gA}{table}{oTable}\objboxonly{gA}{mug}{oMug}\objboxonly{gA}{plant}{oPlant}
  \end{sceneframe}
  \node[imgtag] at (aI.north west) {model output};
  \node[mfm, minimum height=0.45cm] (aC) at (3.15,-3.17) {checker};
  \draw[fl] (aI.east |- aC) -- (aC.west);
  \draw[fl, draw=Qfour] (aC.north) -- (3.15,-2.52);
  \node[hdr, anchor=north, align=center] at (3.15,-3.42) {plant is right\\ of the sofa};
\end{scope}
\mtitle{Pb}{(b) Queries over time}{Kimera, Hydra, SG-Nav,\\ Embodied VideoAgent, THEA}
\begin{scope}[shift={(Pb.north west)}]
  \draw[-{Latex[length=1.3mm]}, draw=black!45, line width=0.5pt] (0.85,-1.08) -- (3.98,-1.08);
  \foreach \x/\t in {1.3/1,2.38/2,3.46/3}{\draw[black!45] (\x,-1.03) -- (\x,-1.13); \node[hdr, anchor=south] at (\x,-1.05) {$t_\t$};}
  \node[hdr, anchor=west] at (0.08,-1.62) {graph};
  \node[hdr, anchor=west, align=left] at (0.08,-3.02) {context\\ window};
  \foreach \x/\o/\c [count=\i] in {1.3/table/oTable,2.38/table/oTable,3.46/shelf/oShelf}{
    \node[gsm=oMug] (bM\i) at (\x,-1.45) {mug\#7};
    \node[gsm=\c] (bO\i) at (\x,-2.1) {\o};}
  \draw[relsm] (bM1) -- node[elabt, left] {on} (bO1);
  \draw[relsm] (bM2) -- node[elabt, left] {on} (bO2);
  \draw[relsm, hl] (bM3) -- node[elabt, left, text=Qfour] {on} (bO3);
  \node[atom, anchor=west] at (2.5,-1.78) {red};
  \draw[idlink] (bM1) -- (bM2); \draw[idlink] (bM2) -- (bM3);
  \node[hdr, anchor=north, text=Qfour] at (2.38,-2.28) {same node, updated state};
  \foreach \x/\n in {1.3/1,2.38/2,3.46/3}{
    \draw[draw=black!45, fill=white, rounded corners=1.5pt] (\x-0.49,-2.62) rectangle (\x+0.49,-3.45);
    \node[hdr, anchor=north west] at (\x-0.46,-2.64) {call \n};}
  \node[tli, anchor=north] at (1.3,-2.9) {a mug};
  \node[tli, anchor=north] at (2.38,-2.9) {a red mug};
  \node[tli, anchor=north] at (3.46,-2.9) {a mug};
  \node[tli, anchor=north] at (3.46,-3.12) {a red mug};
  \node[hdr, anchor=north] at (2.38,-3.48) {no identity link};
\end{scope}
\mtitle{Pc}{(c) Local edits and control}{sg2im, SGDiff, Graph-to-3D, CommonScenes,\\ InstructScene, GraphDreamer, Dysen-VDM,\\ GraphVid}
\begin{scope}[shift={(Pc.north west)}]
  \node[gsm=oMug] (cM1) at (1.0,-1.2) {mug};
  \node[gsm=oTable] (cT1) at (1.0,-1.75) {table};
  \draw[relsm] (cM1) -- node[elabt, right, xshift=1pt] {on} (cT1);
  \node[gsm=oMug] (cM2) at (3.25,-1.2) {mug};
  \node[gsm=oShelf] (cS2) at (3.25,-1.75) {shelf};
  \draw[relsm, hl] (cM2) -- node[elabt, right, xshift=1pt, text=Qfour] {on} (cS2);
  \draw[fl, draw=Qfour] (1.6,-1.48) -- node[elabt, above, text=Qfour] {edit one edge} (2.7,-1.48);
  \node[mlearn, minimum height=0.32cm, inner ysep=1pt, minimum width=3.7cm, font=\sffamily\tiny] (cG) at (2.03,-2.24) {graph-conditioned generator};
  \draw[fl] (cT1.south) -- (cT1.south |- cG.north);
  \draw[fl] (cS2.south) -- (cS2.south |- cG.north);
  \scenepanel{cA}{genA.jpg}{1.6}{0.25,-3.69}
  \begin{sceneframe}{cA}{1.6}{\aG}
    \input{\figdir/scenes/genA_coords}
    \objboxonly{gA}{mug}{oMug}
  \end{sceneframe}
  \scenepanel{cB}{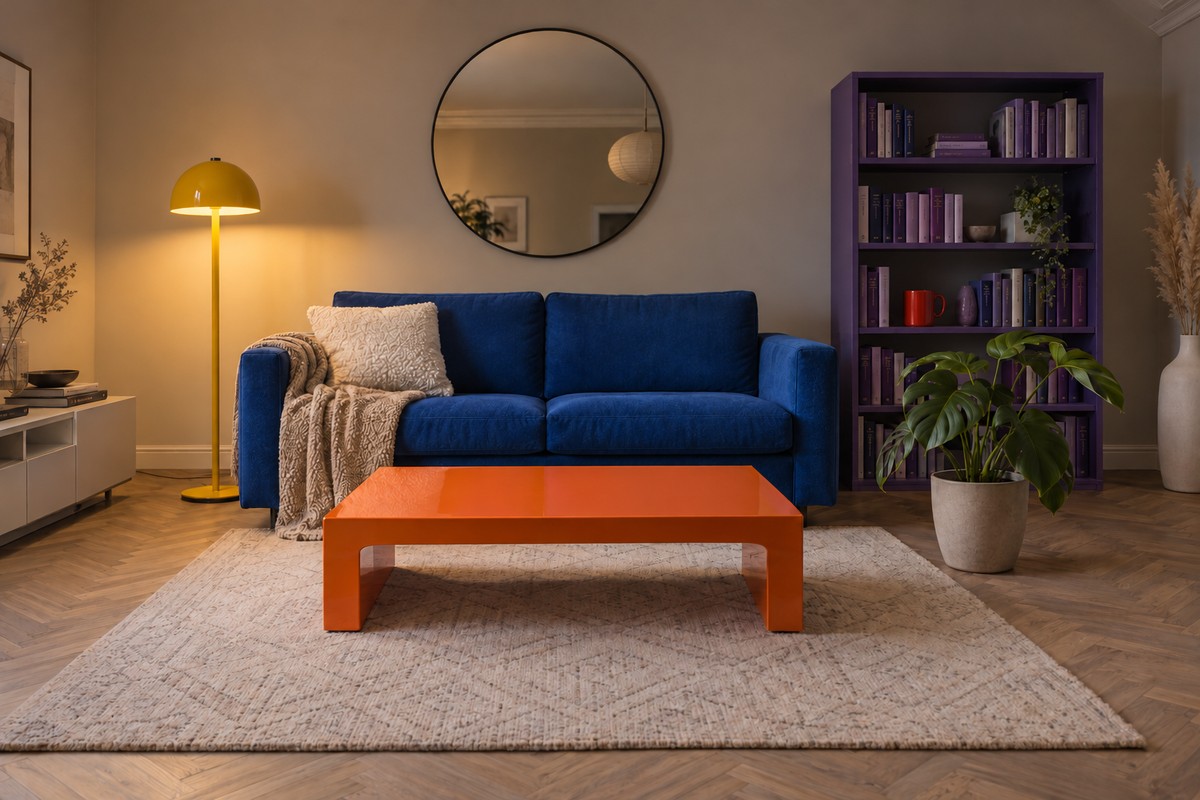}{1.6}{2.2,-3.69}
  \begin{sceneframe}{cB}{1.6}{\aG}
    \input{\figdir/scenes/genB_coords}
    \objboxonly{gB}{mug}{oMug}
  \end{sceneframe}
  \node[imgtag] at (cA.north west) {before};
  \node[imgtag] at (cB.north west) {after};
  \draw[fl] (cA.north |- cG.south) -- (cA.north);
  \draw[fl] (cB.north |- cG.south) -- (cB.north);
\end{scope}
\mtitle{Pd}{(d) Reuse across tasks}{CS-CLIP, Generate Any Scene,\\ SayPlan, SG-Nav, GraSP-VLA}
\begin{scope}[shift={(Pd.north west)}]
  \node[hdr, anchor=west, font=\sffamily\tiny\bfseries] at (0.12,-1.05) {read to write training items};
  \foreach \y [count=\u] in {-1.6,-2.95}{
    \node[gn=oMug, minimum size=5pt] (dM\u) at (0.25,\y+0.12) {};
    \node[gn=oTable, minimum size=5pt] (dT\u) at (0.25,\y-0.14) {};
    \node[gn=oShelf, minimum size=5pt] (dS\u) at (0.55,\y) {};
    \draw[ge] (dM\u) -- (dT\u) (dM\u) -- (dS\u);}
  \node[mdata, font=\sffamily\tiny, inner sep=1.5pt] (dN) at (1.55,-1.6) {structured\\ negatives, relation\\ conversations};
  \draw[fl] (0.7,-1.6) -- (dN.west);
  \node[mlearn, font=\sffamily\tiny, minimum height=0.45cm, inner xsep=1.5pt] (dV) at (3.2,-1.6) {foundation\\ model};
  \draw[fltrain] (dN.east) -- (dV.west);
  \node[hdr, anchor=west, font=\sffamily\tiny\bfseries] at (0.12,-2.42) {read by a pretrained planner};
  \node[mfm, font=\sffamily\tiny, minimum height=0.45cm] (dL) at (1.45,-2.95) {pretrained\\ LLM planner};
  \draw[fl] (0.7,-2.95) -- (dL.west);
  \node[mdata, font=\ttfamily\tiny, align=left, inner sep=1.5pt] (dP) at (2.98,-2.95) {pick(mug)\\ place(mug)};
  \draw[fl] (dL.east) -- (dP.west);
  \node[hdr, anchor=north] at (1.45,-3.23) {no task-specific training};
\end{scope}
\node[mptitle] at ($(Pe.north west)+(0.17,-0.17)$) {(e) Content that an explicit graph does not hold};
\foreach \x in {5.55,11.4}{\draw[draw=RuleBlue, densely dashed, line width=0.5pt] (\x,-4.65) -- (\x,-7.3);}
\begin{scope}[shift={($(Pe.north west)+(0.5,0)$)}]
  \node[subt] at (0.15,-0.48) {Continuous dynamics};
  \foreach \p/\x/\y in {a1/1.05/-1.38,a2/1.4/-1.33,a3/1.1/-1.68,a4/1.45/-1.65,b1/0.85/-2.08,b2/1.25/-2.03,b3/1.65/-2.05,b4/0.9/-2.43,b5/1.3/-2.41,b6/1.7/-2.43}{
    \node[circle, fill=oPlace, draw=white, line width=0.4pt, inner sep=0pt, minimum size=5pt] (e\p) at (\x,\y) {};}
  \foreach \u/\v in {a1/a2,a1/a3,a2/a4,a3/a4,b1/b2,b2/b3,b1/b4,b2/b5,b3/b6,b4/b5,b5/b6}{\draw[draw=black!30, line width=0.4pt] (e\u) -- (e\v);}
  \foreach \u/\v in {a3/b2,a4/b2,a4/b3}{\draw[draw=Qfour, line width=0.6pt] (e\u) -- (e\v);}
  \foreach \p in {a1,a2,a4}{\draw[-{Latex[length=1.1mm]}, draw=Qfour, line width=0.5pt] (e\p) -- ++(0.14,0.2);}
  \node[hdr, anchor=west, align=left] at (1.95,-1.35) {positions,\\ velocities};
  \node[hdr, anchor=west, text=Qfour, align=left] at (1.95,-1.95) {interaction\\ edges, forces};
  \node[hdr, anchor=north] at (1.28,-2.58) {unlabeled particle nodes};
  \draw[fl] (3.0,-1.85) -- node[elabt, above, yshift=1pt] {coarsen} (3.65,-1.85);
  \node[gsm=oMug] (eM) at (4.15,-1.5) {mug};
  \node[gsm=oTable] (eT) at (4.15,-2.2) {table};
  \draw[draw=black!70, line width=0.5pt] (eM) -- node[elabt, right] {touching} (eT);
  \node[lostbox, anchor=north] at (4.3,-2.5) {lost: positions,\\ velocities, forces};
  \node[subt] at (5.7,-0.48) {End-to-end tasks without a reader};
  \scenepanel{eF}{vid1.jpg}{0.8}{5.75,-2.21}
  \node[hdr, anchor=north] at (eF.south) {pixels};
  \node[draw=black!50, densely dashed, rounded corners=2pt, minimum width=0.8cm, minimum height=0.55cm] (eG) at (7.25,-1.95) {};
  \node[gn=oMug, minimum size=5pt] (eg1) at (7.02,-1.81) {};
  \node[gn=oTable, minimum size=5pt] (eg2) at (7.02,-2.09) {};
  \node[gn=oSofa, minimum size=5pt] (eg3) at (7.42,-1.95) {};
  \draw[ge] (eg1) -- (eg2) (eg1) -- (eg3);
  \node[hdr, anchor=north, align=center] at (eG.south) {inserted\\ graph};
  \node[mlearn] (eW) at (8.85,-1.95) {latent world\\ model};
  \node[mdata] (eAct) at (10.55,-1.95) {action};
  \draw[fl] (eF.east |- eG) -- (eG.west);
  \draw[fl] (eG.east) -- (eW.west);
  \draw[fl] (eW.east) -- (eAct.west);
  \draw[fl, draw=Qthree] (eF.north) to[out=35, in=150] node[elabt, above, text=Qfour, pos=0.45] {learned from pixels} (eW.north);
  \node[no, font=\sffamily\bfseries\tiny, anchor=south] at ($(eG.east)!0.5!(eW.west)+(0,0.03)$) {$\times$};
  \node[no, font=\sffamily\bfseries\tiny, anchor=south] at ($(eW.east)!0.5!(eAct.west)+(0,0.03)$) {$\times$};
  \node[hdr, anchor=north west, align=left] at (8.2,-2.33) {errors propagate};
  \node[tl, anchor=west] at (5.72,-2.95) {\textbf{HyperVis}, accuracy of an MLLM given};
  \node[tl, anchor=west] at (8.98,-2.95) {triplets};
  \draw[-{Latex[length=1.3mm, width=1.4mm]}, draw=black!60, line width=1.1pt] (9.7,-2.82) -- (9.7,-3.09);
  \node[tl, anchor=west] at (9.88,-2.95) {a latent graph};
  \draw[-{Latex[length=1.3mm, width=1.4mm]}, draw=Qfour, line width=1.1pt] (11.15,-3.09) -- (11.15,-2.82);
  \node[subt] at (11.55,-0.48) {Cost of the schema};
  \node[gsm=oPerson] (eP1) at (11.95,-1.35) {person};
  \node[gsm=oSofa] (eS1) at (13.45,-1.35) {sofa};
  \draw[relsm] (eP1) -- node[elabt, above] {sitting on} (eS1);
  \node[no] at (13.88,-1.35) {$\times$};
  \node[tl, anchor=west, align=left] at (14.05,-1.35) {annotated as \emph{on}:\\ scored as an error};
  \node[gsm=oPerson] (eP2) at (11.95,-2.05) {person};
  \node[gsm=oMug] (eM2) at (13.45,-2.05) {mug};
  \draw[relsm, densely dashed] (eP2) -- node[elabt, above] {holding} (eM2);
  \node[tl, anchor=west, align=left] at (14.05,-2.05) {not annotated:\\ no credit};
  \node[draw=black!40, fill=black!3, rounded corners=2pt, font=\sffamily\tiny, minimum width=0.95cm, minimum height=0.5cm] (eSch) at (12.02,-2.78) {schema};
  \node[lostbox, anchor=west, text=black!60] (eOut) at (12.62,-2.78) {object state,\\ affordance};
  \node[tl, anchor=west, align=left] at (14.05,-2.78) {outside the schema:\\ graph at {\color{black!35}${\circ}{\circ}{\circ}$}\,L0};
\end{scope}
\end{tikzpicture}

%% file: figures/tikz/fig_decision.tikz
\begin{tikzpicture}[font=\sffamily\scriptsize,
  dcnum/.style={circle, fill=Qfour, text=white, font=\sffamily\bfseries\tiny, inner sep=0pt, minimum size=7.5pt},
  dcout/.style={draw=black!40, fill=GroupBlue, rounded corners=2.5pt, line width=0.5pt},
  dchead/.style={font=\sffamily\scriptsize\bfseries, text=black!85, inner sep=1pt},
  dccond/.style={font=\sffamily\tiny, text=black!85, align=left, anchor=north west, inner sep=0pt},
  dcattr/.style={rounded corners=1pt, fill=white, draw=#1, line width=0.5pt, text=black!85, font=\sffamily\bfseries\tiny, inner xsep=1.6pt, inner ysep=1.2pt},
  dcann/.style={font=\sffamily\tiny, text=MutedText, inner sep=0.5pt},
]
\def\dccloud#1#2{%
  \begin{scope}[shift={(#1)}, scale=#2]
    \foreach \cx/\cy/\cr in {-0.36/-0.03/0.16, -0.15/0.1/0.19, 0.12/0.12/0.19, 0.36/-0.01/0.16, 0.15/-0.12/0.16, -0.13/-0.12/0.16}{
      \draw[draw=black!55, densely dashed, line width=0.45pt] (\cx,\cy) circle[radius=\cr];}
    \foreach \cx/\cy/\cr in {-0.36/-0.03/0.16, -0.15/0.1/0.19, 0.12/0.12/0.19, 0.36/-0.01/0.16, 0.15/-0.12/0.16, -0.13/-0.12/0.16}{
      \fill[black!4] (\cx,\cy) circle[radius=\cr-0.028];}
    \fill[black!4] (0,-0.01) ellipse (0.3 and 0.14);
  \end{scope}}
\def\dcitem#1{\makebox[5pt][l]{\textbullet}\parbox[t]{\dcw}{\raggedright #1}\\[0.6pt]}
\def\aR{0.9473}
\node[mpanel, minimum width=9.6cm, minimum height=4.45cm, anchor=north west] (R) at (0,0) {};
\mtitle{R}{Place of a variable}{judged for each variable of a task}
\node[mdata, rounded corners=2pt, font=\sffamily\scriptsize] (st) at (4.925,-0.42) {for each variable a task depends on};
\node[dcout, minimum width=3.35cm, minimum height=3.2cm, anchor=north] (o1) at (1.805,-1.08) {};
\node[dcout, minimum width=2.65cm, minimum height=3.2cm, anchor=north] (o2) at (4.925,-1.08) {};
\node[dcout, minimum width=3.08cm, minimum height=3.2cm, anchor=north] (o3) at (7.91,-1.08) {};
\draw[fl] (st.south) -- (o2.north);
\draw[fl] (4.925,-0.87) -| (o1.north);
\draw[fl] (4.925,-0.87) -| (o3.north);
\node[dchead, anchor=west] (h1) at (0.45,-1.33) {make it explicit};
\node[dcnum, anchor=east] at ($(h1.west)+(-0.04,0)$) {1};
\node[dchead, anchor=west] (h2) at (3.89,-1.33) {leave it implicit};
\node[dcnum, anchor=east] at ($(h2.west)+(-0.04,0)$) {2};
\node[dchead, anchor=west] (h3) at (6.67,-1.33) {combine the two};
\node[dcnum, anchor=east] at ($(h3.west)+(-0.04,0)$) {3};
\begin{scope}[shift={(1.805,-1.8)}]
  \node[gn=oMug, minimum size=8pt] (g1m) at (-0.95,0) {};
  \node[gn=oShelf, minimum size=8pt] (g1s) at (-0.25,0) {};
  \draw[ged] (g1m) -- (g1s);
  \node[gn=oDoor, minimum size=8pt] (g1d) at (0.3,0) {};
  \node[dcattr=oDoor, anchor=west] (g1o) at (0.48,0) {open};
  \draw[draw=oDoor, line width=0.5pt] (g1d.east) -- (g1o.west);
\end{scope}
\begin{scope}[shift={(4.925,-1.8)}]
  \dccloud{0,0}{0.7}
  \node[font=\sffamily\tiny, text=black!70] at (0,0) {$z$};
\end{scope}
\begin{scope}[shift={(7.91,-1.8)}]
  \node[gn=oMug, minimum size=8pt] (g3m) at (-0.3,0) {};
  \node[gn=oShelf, minimum size=8pt] (g3s) at (0.45,0) {};
  \draw[ged] (g3m) -- (g3s);
  \featvec{-0.75,0.0}{Qthree}
  \draw[draw=Qthree, line width=0.45pt] (-0.68,0) -- (g3m.west);
  \foreach \k in {0,1,2}{\draw[draw=Qthree!70!black, fill=Qthree!35, line width=0.3pt] ({0.075+0.1*\k-0.15},0.11) rectangle ({0.075+0.1*\k-0.06},0.24);}
  \draw[draw=Qthree, line width=0.45pt] (0.075,0.11) -- (0.075,0.02);
\end{scope}
\def\dcw{2.95cm}
\node[dccond] at (0.29,-2.12) {as a graph node, attribute, or edge,\\ when it must be\\[1pt]
  \dcitem{checked apart from the model that produced it}
  \dcitem{kept over time}
  \dcitem{edited}
  \dcitem{reused by the readers of several tasks}};
\def\dcw{2.25cm}
\node[dccond] at (3.74,-2.12) {as a latent variable, when it is\\[1pt]
  \dcitem{continuous and dynamic, as contact and deformation are}
  \dcitem{dominated by perceptual noise}
  \dcitem{read by no person or checker}};
\def\dcw{2.68cm}
\node[dccond] at (6.5,-2.12) {when a task needs variables\\ of both kinds\\[1pt]
  \dcitem{the graph carries identity, topology, and discrete relations}
  \dcitem{it serves as index and interface}
  \dcitem{latents attached to its nodes and edges carry the continuous state}};
\node[mpanel, minimum width=7.2cm, minimum height=4.45cm, anchor=north west] (X) at (9.8,0) {};
\mtitle{X}{Example: manipulation}{a robot moves the mug to the shelf; the door is open}
\scenepanel{iR}{isoR.jpg}{3.3}{9.92,-4.27}
\begin{sceneframe}{iR}{3.3}{\aR}
  \input{\figdir/scenes/isoR_coords}
  \objbox{ir}{door}{oDoor}{door}
  \objbox{ir}{shelf}{oShelf}{shelf}
  \objboxonly{ir}{mug}{oMug}
  \node[objtag=oMug, anchor=west] at ($(ir-mug-se)!0.5!(ir-mug-ne)$) {mug};
  \objboxonly{ir}{robot}{oRobot}
  \node[objtag=oRobot, anchor=north west] at (ir-robot-sw) {robot};
\end{sceneframe}
\node[gnode=oDoor] (xD) at (13.95,-1.2) {door};
\node[dcattr=oDoor, anchor=west] (xO) at (14.50,-1.2) {open};
\draw[draw=oDoor, line width=0.6pt] (xD.east) -- (xO.west);
\node[gnode=oMug] (xM) at (15.65,-2.25) {mug};
\node[gnode=oShelf] (xS) at (15.65,-3.7) {shelf};
\node[gnode=oRobot] (xR) at (13.95,-3.7) {robot};
\draw[rel] (xM) -- node[rlab] (xon) {on} (xS);
\featvec{16.30,-2.25}{Qthree}
\draw[draw=Qthree, line width=0.5pt] (xM.east) -- (16.23,-2.25);
\dccloud{14.55,-2.75}{1.3}
\node[font=\sffamily\tiny, text=black!75] at (14.55,-2.75) {contact force};
\node[dcnum] (n1a) at (15.15,-1.2) {1};
\node[dcann, anchor=west] at ($(n1a.east)+(0.03,0)$) {object state};
\node[dcnum] (n3) at (16.18,-2.68) {3};
\node[dcann, anchor=west] at ($(n3.east)+(0.03,0)$) {pose};
\node[dcnum] (n1b) at ($(xon.east)+(0.16,0)$) {1};
\node[dcann, anchor=west] at ($(n1b.east)+(0.03,0)$) {support};
\node[dcnum] (n2) at (13.72,-3.27) {2};
\node[dcann, anchor=west] at ($(n2.east)+(0.03,0)$) {latent};
\node[dcnum] (n1c) at (13.70,-4.16) {1};
\node[dcann, anchor=west] at ($(n1c.east)+(0.03,0)$) {identity, one node per object};
\def\pw{4.1}\def\ph{2.75}\def\py{-4.65}
\foreach \k/\x in {a/0,b/4.3,c/8.6,d/12.9}{
  \node[mpanel, minimum width=\pw cm, minimum height=\ph cm, anchor=north west] (P\k) at (\x,\py) {};}
\mtitle{Pa}{(a) Graph with continuous states}{probabilistic scene graphs, belief scene graphs}
\begin{scope}[shift={(0,\py)}]
  \draw[draw=oMug!60, fill=oMug!10, line width=0.4pt] (1.1,-1.25) ellipse (0.45 and 0.21);
  \draw[draw=oTable!60, fill=oTable!10, line width=0.4pt, rotate around={-8:(1.1,-2.15)}] (1.1,-2.15) ellipse (0.62 and 0.27);
  \draw[draw=oSofa!60, fill=oSofa!10, line width=0.4pt, rotate around={12:(3.05,-2.15)}] (3.05,-2.15) ellipse (0.55 and 0.3);
  \node[gnode=oMug] (aM) at (1.1,-1.25) {mug};
  \node[gnode=oTable] (aT) at (1.1,-2.15) {table};
  \node[gnode=oSofa] (aS) at (3.05,-2.15) {sofa};
  \node[gnodestale, draw=oLamp, text=oLamp!70!black] (aL) at (3.05,-1.25) {lamp};
  \draw[rel] (aM) -- node[elab, right] {on} (aT);
  \draw[rel] (aT) -- node[elab, above] {in front of} (aS);
  \draw[relstale, draw=oLamp!80!black] (aL) -- node[elab, right] {left of} (aS);
  \node[dcann, anchor=east] at ($(aL.west)+(-0.08,0)$) {expected};
\end{scope}
\mtitle{Pb}{(b) Graph as world-model state}{World-as-Graph, GLEN}
\begin{scope}[shift={(4.3,\py)}]
  \node[gn=oMug, minimum size=8pt] (b1m) at (0.45,-1.3) {};
  \node[gn=oTable, minimum size=8pt] (b1t) at (0.45,-2.0) {};
  \node[gn=oShelf, minimum size=8pt] (b1s) at (1.0,-1.65) {};
  \draw[ged] (b1m) -- (b1t);
  \node[mlab, anchor=north] at (0.72,-2.22) {$G_t$};
  \node[mlearn, font=\sffamily\tiny, minimum height=0.5cm] (btr) at (2.05,-1.65) {transition};
  \draw[fl] (1.2,-1.65) -- (btr.west);
  \node[gn=oMug, minimum size=8pt] (b2m) at (3.65,-1.3) {};
  \node[gn=oTable, minimum size=8pt] (b2t) at (3.1,-2.0) {};
  \node[gn=oShelf, minimum size=8pt] (b2s) at (3.65,-2.0) {};
  \draw[ged, draw=oPerson, line width=0.7pt] (b2m) -- (b2s);
  \draw[fl] (btr.east) -- (2.92,-1.65);
  \node[mlab, anchor=north] at (3.38,-2.22) {$G_{t+1}$};
  \node[dcann, anchor=north, align=center] at (2.05,-1.95) {node, edge, and\\ graph level};
\end{scope}
\mtitle{Pc}{(c) Graph inside the reasoning}{compositional chain-of-thought, HyperVis}
\begin{scope}[shift={(8.6,\py)}]
  \node[dcann, anchor=west] at (0.15,-0.98) {graph written as text};
  \node[mfm, font=\sffamily\tiny, minimum height=0.42cm, inner xsep=2pt] (c1a) at (0.45,-1.4) {MLLM};
  \node[mdata, font=\ttfamily\tiny, minimum height=0.42cm, inner xsep=2pt] (c1g) at (1.62,-1.4) {mug on table};
  \node[mfm, font=\sffamily\tiny, minimum height=0.42cm, inner xsep=2pt] (c1b) at (2.86,-1.4) {MLLM};
  \node[mlab, font=\sffamily\tiny] (c1o) at (3.65,-1.4) {answer};
  \draw[fl] (c1a) -- (c1g); \draw[fl] (c1g) -- (c1b); \draw[fl] (c1b) -- (c1o);
  \node[dcann, anchor=west] at (0.15,-1.86) {HyperVis: graph kept continuous};
  \featvec{0.32,-2.32}{Qthree}
  \featvec{0.72,-2.32}{Qthree}
  \featvec{1.12,-2.32}{Qthree}
  \draw[ge, line width=0.4pt] (0.39,-2.32) -- (0.65,-2.32) (0.79,-2.32) -- (1.05,-2.32);
  \node[mfm, font=\sffamily\tiny, minimum height=0.42cm, inner xsep=2pt] (c2b) at (2.86,-2.32) {MLLM};
  \draw[fl] (1.3,-2.32) -- node[dcann, below=1pt] {latent tokens} (c2b);
  \node[mlab, font=\sffamily\tiny] (c2o) at (3.65,-2.32) {answer};
  \draw[fl] (c2b) -- (c2o);
\end{scope}
\mtitle{Pd}{(d) Division in these systems}{fixed by each system, not yet compared}
\begin{scope}[shift={(12.9,\py)}]
  \node[mdata, font=\sffamily\tiny, align=left, text width=1.55cm, minimum height=1.5cm] (de) at (1.05,-1.95) {\textbf{explicit}\\ identities\\ topology\\ discrete relations};
  \node[mdata, densely dashed, font=\sffamily\tiny, align=left, text width=1.55cm, minimum height=1.5cm] (dl) at (3.05,-1.95) {\textbf{latent}\\ appearance\\ geometry\\ dynamics\\ uncertainty};
  \draw[flb] (de) -- (dl);
\end{scope}
\end{tikzpicture}

%% file: src/08_evaluation.tex
\section{Evaluation and Evidence for State Sufficiency}\label{sec:ch8}

The datasets and metrics of SG research score how well an SG agrees with the sparse annotation of an image, a clip, or a scan. This section asks how far these resources, and the experiments built on them, show that an SG is sufficient for the task that it serves. Agreement with annotation and consistency across observations do not test sufficiency. Comparisons on a downstream task come closer, and the one that concerns sufficiency directly, between a model that reads the SG alone and one that reads the raw input, is the rarest.

\subsection{Datasets and Benchmarks}\label{sec:ch8-datasets}

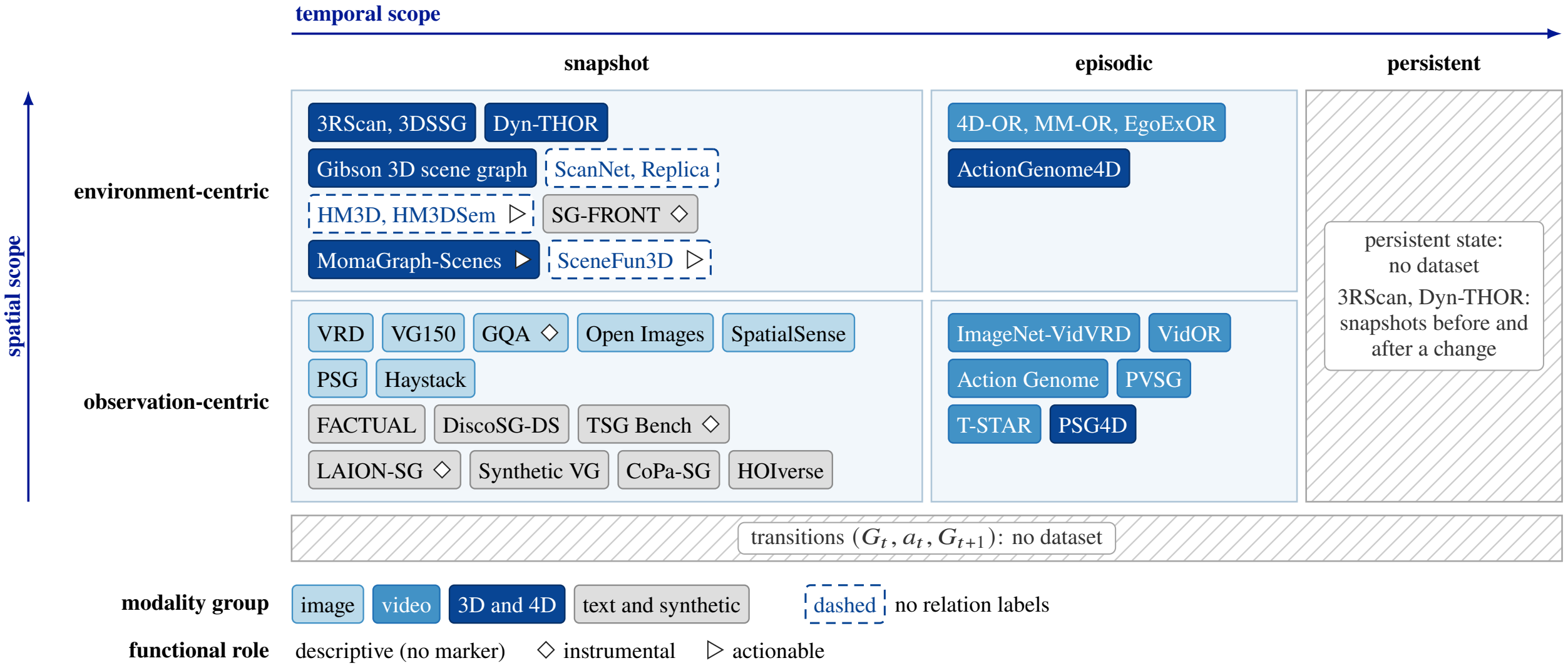
\begin{figure*}[!tp]
  \centering
  \resizebox{\textwidth}{!}{\input{figures/tikz/fig_datamap.tikz}}
  \caption{Datasets of \Cref{tab:datasets} placed by spatial and temporal scope. Fill gives the modality group, a diamond marks an instrumental and a triangle an actionable role, and a dashed outline a dataset without relation labels; hatched regions have no dataset.}
  \label{fig:datamap}
\end{figure*}

What a dataset annotates decides what can be tested with it. SG datasets annotate the relations within one observation, the correspondence of instances across observations, or the change of relations over time, and few annotate an action with the SGs before and after it. \Cref{tab:datasets} lists them, and \Cref{fig:datamap} arranges them by spatial and temporal scope.

\begin{table*}[!tp]
\centering
\caption{Scene graph datasets and their positions on the three axes; a row is one dataset or a family of datasets that share annotation. Icons repeat the input modality, and Grounding names what a node is tied to in the input (Exact, from the rendered geometry). Axis position gives the spatial scope, temporal scope, and functional role as chips (blue, spatial scope; teal, temporal scope; amber, functional role). Obs, observation-centric; Env, environment-centric; Snap, snapshot; Epis, episodic; Desc, descriptive; Instr, instrumental; Act, actionable; VG, Visual Genome; RGB-D, color and depth; LLM, large language model.}
\label{tab:datasets}
\renewcommand{\arraystretch}{1.14}
\footnotesize
\setlength{\tabcolsep}{4pt}
\sgzebra
\begin{tabularx}{\textwidth}{P{3.0cm} P{2.0cm} P{2.3cm} P{2.5cm} L}
\toprule
\rowcolor{HeaderBlue}
\colhead{Dataset} & \colhead{Modality} & \colhead{Grounding} & \colhead{Axis position} & \colhead{Annotation notes} \\
\midrule
VRD \work{lu2016vrd} & \mimage~Image & Box & \cObs\,\cSnap\,\cDesc & 100 object, 70 predicate categories \\
VG150 \work{krishna2017visualgenome,xu2017imp} & \mimage~Image & Box & \cObs\,\cSnap\,\cDesc & 150 object, 50 predicate classes; sparse annotation \\
GQA \work{hudson2019gqa} & \mimage~Image & Box & \cObs\,\cSnap\,\cInstr & questions generated from VG graphs \\
Open Images \work{kuznetsova2020openimages} & \mimage~Image & Box & \cObs\,\cSnap\,\cDesc & few predicates, large scale \\
SpatialSense \work{yang2019spatialsense} & \mimage~Image & Box & \cObs\,\cSnap\,\cDesc & spatial predicates; adversarial collection \\
PSG \work{yang2022psg} & \mimage~Image & Mask & \cObs\,\cSnap\,\cDesc & 133 object, 56 predicate classes \\
Haystack \work{lorenz2023haystack} & \mimage~Image & Mask & \cObs\,\cSnap\,\cDesc & rare predicates; explicit negatives \\
\subsep
ImageNet-VidVRD \work{shang2017vidvrd} & \mvideo~Video & Box track, interval & \cObs\,\cEpis\,\cDesc & 35 object, 132 predicate categories \\
VidOR \work{shang2019vidor} & \mvideo~Video & Box track, interval & \cObs\,\cEpis\,\cDesc & 80 object, 50 predicate categories \\
Action Genome \work{ji2020actiongenome} & \mvideo~Video & Box per frame & \cObs\,\cEpis\,\cDesc & 35 object, 25 relation classes \\
PVSG \work{yang2023pvsg} & \mvideo~Video & Mask tube & \cObs\,\cEpis\,\cDesc & third-person and egocentric video \\
4D-OR, MM-OR, EgoExOR \work{ozsoy2022fouror,ozsoy2025mmor,ozsoy2025egoexor} & \mrgbd~Multi-view RGB-D & 3D, per time point & \cEnv\,\cEpis\,\cDesc & fixed room frame; surgical actions as relations \\
T-STAR \work{wang2026tstar} & \msat~Satellite video & Mask tube & \cObs\,\cEpis\,\cDesc & panoptic video scene graphs \\
\subsep
3RScan, 3DSSG \work{wald2019rio,wald2020threedssg} & \mthreed~Reconstruction & Instance segment & \cEnv\,\cSnap\,\cDesc & 160 object, 26 predicate classes; multi-label edges; object states; rescans after changes \\
Dyn-THOR \work{liao2026dsg} & \msynth~Simulated rooms & Exact & \cEnv\,\cSnap\,\cDesc & reference scene graph after objects have changed \\
Gibson 3D scene graph \work{armeni2019threedsg} & \mthreed~Mesh, panoramas & Mesh, camera & \cEnv\,\cSnap\,\cDesc & building, room, object, and camera layers \\
ScanNet, Replica \work{dai2017scannet,straub2019replica} & \mthreed~Reconstruction & Mesh instance & \cEnv\,\cSnap\,\cDesc & no relation labels \\
HM3D, HM3DSem \work{ramakrishnan2021hm3d,yadav2023hm3dsem} & \mthreed~Simulator mesh & Mesh region & \cEnv\,\cSnap\,\cAct & no relation labels; used for navigation \\
PSG4D \work{yang2023fourdpsg} & \mvideo~RGB-D video & 4D mask tube & \cObs\,\cEpis\,\cDesc & synthetic and egocentric subsets \\
ActionGenome4D \work{worldsgg2026} & \mvideo~Monocular video & World frame, interval & \cEnv\,\cEpis\,\cDesc & Action Genome in a world frame \\
SceneFun3D \work{delitzas2024scenefun3d} & \mthreed~Reconstruction & Functional element mask & \cEnv\,\cSnap\,\cAct & affordance category and motion of each functional element; task descriptions \\
MomaGraph-Scenes \work{momagraph2026} & \mimage~Images & Object and part & \cEnv\,\cSnap\,\cAct & functional relations; object states \\
\subsep
FACTUAL \work{li2023factual} & \mtext~Caption & Text span & \cObs\,\cSnap\,\cDesc & faithful and consistent caption graphs \\
DiscoSG-DS \work{lin2025discosg} & \mtext~Text & Text span & \cObs\,\cSnap\,\cDesc & discourse-level graphs \\
TSG Bench \work{yang2025tsgbench} & \mtext~Text & Text span & \cObs\,\cSnap\,\cInstr & reading and writing of graphs by LLMs \\
\subsep
LAION-SG \work{li2024laionsg} & \mimage~Web image & Image level & \cObs\,\cSnap\,\cInstr & model-generated; used to train generators \\
Synthetic VG \work{park2025svg} & \mimage~Image & Region & \cObs\,\cSnap\,\cDesc & model-generated dense relations \\
CoPa-SG \work{lorenz2025copasg} & \msynth~Rendered image & Exact & \cObs\,\cSnap\,\cDesc & exhaustive; parametric relations and proto-relations \\
HOIverse \work{phatak2025hoiverse} & \msynth~Rendered RGB-D & Mask, depth, pose & \cObs\,\cSnap\,\cDesc & parametric human-object relations \\
SG-FRONT \work{zhai2023commonscenes} & \mthreed~3D layout & 3D box, shape & \cEnv\,\cSnap\,\cInstr & graphs as conditions for 3D generation \\
\bottomrule
\end{tabularx}
\end{table*}

\paragraph{Image and text datasets.}
Image and text datasets annotate the SG of one image or one passage, so they test whether a predicted SG agrees with the annotation of that observation. VRD made the triplet the unit of annotation~\cite{lu2016vrd}, Visual Genome scaled annotation to objects, attributes, and relations with free-form labels~\cite{krishna2017visualgenome}, and its VG150 split became the standard benchmark~\cite{xu2017imp}. Later datasets change what is annotated, with spatial predicates collected adversarially~\cite{yang2019spatialsense}, more images with fewer predicates~\cite{kuznetsova2020openimages}, panoptic masks for things and stuff~\cite{yang2022psg}, and explicit negative labels for rare predicates~\cite{lorenz2023haystack}. GQA normalizes the SGs of Visual Genome to generate compositional questions and does not use them as prediction targets~\cite{hudson2019gqa}. For text, FACTUAL re-annotates caption SGs with consistent conventions~\cite{li2023factual}, DiscoSG-DS covers descriptions of several sentences~\cite{lin2025discosg}, and TSG Bench tests whether LLMs can read SGs and write them from text~\cite{yang2025tsgbench}. Synthetic labels come from foundation models for real images~\cite{li2024laionsg,park2025svg} or from rendered geometry~\cite{lorenz2025copasg,phatak2025hoiverse,zhai2023commonscenes}. The first kind carries the priors of the generating model into the reference, and the second is exhaustive but comes from images that differ in appearance from real ones. In the annotated datasets, annotators record only the salient relations of an image.

\paragraph{3D datasets.}
3D datasets attach labels to the instances of a reconstruction, which connects the views that show one object. Armeni et~al.\ built layered SGs over buildings, rooms, objects, and cameras~\cite{armeni2019threedsg}, and 3DSSG, the main 3D benchmark with relation labels, added SGs to the reconstructions of 3RScan, with object states such as open and closed among the attributes~\cite{wald2020threedssg,wald2019rio}. ScanNet, ScanNet++, Replica, and HM3D with its semantic annotation offer instance labels without a reference SG~\cite{dai2017scannet,yeshwanth2023scannet++,straub2019replica,ramakrishnan2021hm3d,yadav2023hm3dsem}, so the open-vocabulary 3D SGs and the navigation systems that use these scans are evaluated by segmentation quality or task success. SceneFun3D annotates the functional elements of scanned rooms with affordance categories and the motions that operate them~\cite{delitzas2024scenefun3d}, and MomaGraph-Scenes annotates functional relations, part-level nodes, and object states~\cite{momagraph2026}. These datasets test whether a node stands for one object of the environment, and their relation labels describe a scene in which nothing moves.

\paragraph{Video and 4D datasets.}
Video and 4D datasets annotate when a relation holds. ImageNet-VidVRD and VidOR annotate relation instances whose subject and object carry box trajectories over an interval~\cite{shang2017vidvrd,shang2019vidor}, whereas Action Genome annotates sampled frames with person-centric SGs~\cite{ji2020actiongenome}. PVSG replaces boxes with tracked panoptic masks~\cite{yang2023pvsg}, T-STAR extends panoptic video SGs to satellite video~\cite{wang2026tstar}, and operating-room datasets annotate SGs over multi-view recordings of surgeries in the fixed frame of the room~\cite{ozsoy2022fouror,ozsoy2025mmor,ozsoy2025egoexor}. PSG4D annotates mask tubes and relations in RGB-D and point-cloud sequences~\cite{yang2023fourdpsg}, and ActionGenome4D lifts the videos of Action Genome into a world frame and annotates objects while they are out of view~\cite{worldsgg2026}. For scenes that change between visits, the rescans of 3RScan and the simulated benchmark Dyn-THOR provide a reference SG after the change~\cite{wald2019rio,liao2026dsg}.

\paragraph{Datasets of actions and state changes.}
No dataset annotates triples of an SG, an action, and the SG that follows for SGs that a system estimates from its own observations, and scores the predicted transition against them. The rescans of 3RScan record which objects moved between two visits, 3DSSG annotates the object states in each rescan, and Dyn-THOR and ActionGenome4D hold scenes that change, all without the cause of each change. MomaGraph-Scenes annotates object states without transitions, and the operating-room datasets record an action as a relation within an episode, without the states before and after it. The existing resources are partial. The benchmark of ChronoGraph annotates state transitions with their actions and scores only the answers to goal-conditioned questions~\cite{zhang2026chronograph}, the transition data of RoBoSR come from annotation and simulation~\cite{hu2026robosr}, and RoboEXP records the outcomes of its own actions in tabletop scenes~\cite{jiang2024roboexp}. The simulators used for navigation over SGs provide no reference SG at all, so the SGs on which robots act are scored only through task success.

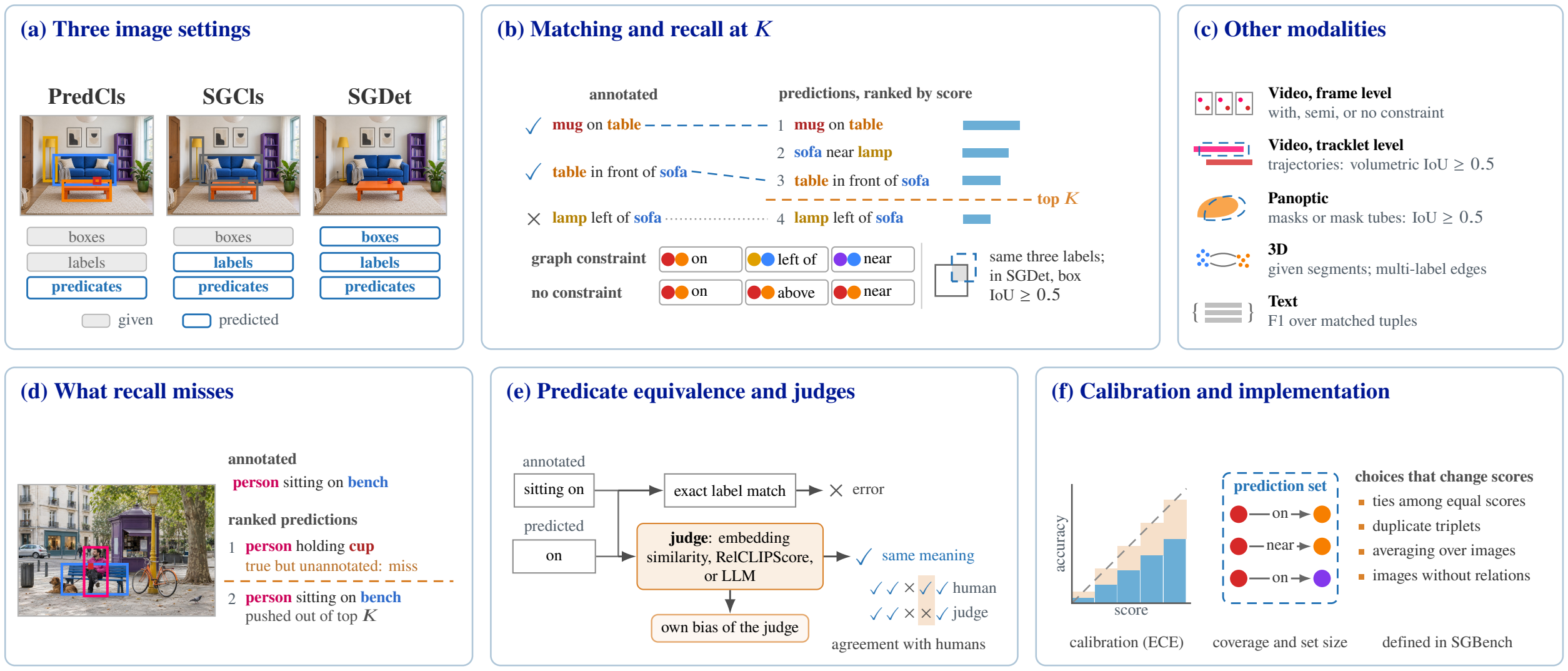
\begin{figure*}[!tp]
  \centering
  \resizebox{\textwidth}{!}{\input{figures/tikz/fig_protocols.tikz}}
  \caption{Scoring protocols for scene graph outputs. (a) Image settings; (b) matching and recall at $K$; (c) other modalities; (d) incomplete annotation; (e) predicate equivalence and judges; (f) calibration and implementation. Amber shading marks where judge and human labels disagree in (e) and the calibration gap in (f). PredCls, SGCls, SGDet, predicate classification, scene graph classification, scene graph detection; IoU, intersection over union; ECE, expected calibration error; LLM, large language model.}
  \label{fig:protocols}
\end{figure*}

\subsection{Evaluation Metrics and Protocols}\label{sec:ch8-metrics}

SG metrics measure the agreement of a predicted SG with an annotated one. \Cref{fig:protocols} shows the protocols. The image protocols define three settings by what the model receives~\cite{lu2016vrd,xu2017imp}. In \emph{predicate classification} (PredCls) the model receives the ground-truth boxes and object labels and predicts the predicates, in \emph{scene graph classification} (SGCls) it receives only the boxes, and in \emph{scene graph detection} (SGDet) it receives only the image, so numbers from one setting cannot be compared with numbers from another. Recall at $K$ (R@K) is the fraction of annotated triplets that appear among the $K$ highest-scoring predictions, with or without the constraint that each pair of objects contributes one predicate~\cite{newell2017pixels,zellers2018motifs}. Mean recall (mR@K) averages recall over predicate classes~\cite{chen2019kern,tang2019vctree}, and zero-shot recall counts only triplets absent from training~\cite{lu2016vrd,tang2020tde}.

\begin{table*}[!tp]
\centering
\caption{Metrics for scene graph evaluation, in groups for images, video, 3D and panoptic graphs, text and open vocabularies, and uncertainty and state updates. R@K, recall at $K$; ng, no graph constraint; semi, all predicates above a score threshold; mR@K, mean recall over predicate classes; F@K, harmonic mean of R@K and mR@K; zR@K, zero-shot recall; IMR, wIMR, independent and weighted independent mean recall; mAP, mean average precision; P@K, precision at $K$; IoU, intersection over union; PredCls, SGCls, SGDet, predicate classification, scene graph classification, scene graph detection; LLM, large language model.}
\label{tab:metrics}
\footnotesize
\setlength{\tabcolsep}{4pt}
\sgzebra
\begin{tabularx}{\textwidth}{P{2.9cm} P{2.8cm} L L}
\toprule
\rowcolor{HeaderBlue}
\colhead{Metric} & \colhead{Protocol} & \colhead{What it measures} & \colhead{Known defect} \\
\midrule
R@K, graph constraint & PredCls, SGCls, SGDet & share of annotated triplets among the top $K$, with one predicate per pair & counts correct but unannotated triplets as misses; favors frequent predicates \\
ng-R@K (no graph constraint) & PredCls, SGCls, SGDet & as R@K, with several predicates per pair & rewards hedging; output no longer assigns one label per edge \\
mR@K & PredCls, SGCls, SGDet & recall per predicate class, averaged over classes & trades off against R@K; scores synonyms as errors \\
F@K \work{zhang2022ietrans} & PredCls, SGCls, SGDet & harmonic mean of R@K and mR@K & inherits the defects of both \\
zR@K & PredCls, SGCls, SGDet & recall on triplets unseen in training & few test triplets per class \\
IMR, wIMR \work{li2022imr} & as mR@K & per-predicate recall with independent ranking & rarely reported; still tied to the annotation \\
R-Precision \work{cong2026span} & Graph-to-image retrieval & whether the generated graph retrieves its source image among $K$ candidates under a learned graph-image similarity & scores are specific to the trained similarity model and to $K$ \\
\subsep
R@K with, semi, or no constraint & Frame level (Action Genome) & per-frame triplet recall & ignores identity across frames (\Cref{sec:ch8-consistency}) \\
Relation detection mAP, R@K & Tracklet level (VidVRD, VidOR) & triplets whose trajectories reach a volumetric IoU threshold & couples relation quality to trajectory quality \\
Relation tagging P@K & Tracklet level & triplet labels predicted per video & ignores grounding \\
\subsep
Object, predicate, triplet top-$k$ & 3DSSG, given segments & classification on given instances; multi-label edges & the given segmentation hides perception error \\
R@K, mR@K on masks & PSG, PVSG, PSG4D & triplets matched by mask or mask-tube IoU & duplicate masks per object can be exploited \work{lorenz2024dsformer} \\
\subsep
SPICE-style F1 & Text parsing & overlap of object, attribute, and relation tuples & treats the graph as a bag of tuples; misses paraphrase \\
Reference-free alignment \work{neau2025imagerelation} & Open vocabulary & image-relation agreement without references & inherits the biases of the encoder \\
LLM judge & Open vocabulary & semantic match of predicted and reference triplets & position, length, and self-preference biases \work{zheng2023judge} \\
\subsep
Coverage, set size \work{nag2025conformal} & Conformal prediction over graphs & whether prediction sets contain the true graph at a specified rate & marginal guarantee; assumes exchangeable data \\
Graph edit distance, state recovery \work{jiang2024roboexp} & Action-conditioned graphs & distance between the constructed and the reference graph & requires node correspondence; tested in one task setting \\
\bottomrule
\end{tabularx}
\end{table*}

\paragraph{Protocols for video, 3D, and text.}
Video evaluation either scores each annotated frame of Action Genome as an image~\cite{ji2020actiongenome,cong2021sttran} or matches a relation instance when its labels agree and its trajectories overlap the annotated ones in space and time~\cite{shang2017vidvrd,shang2019vidor}. The protocol of 3DSSG supplies a class-agnostic instance segmentation of each reconstruction and scores recall on these given segments~\cite{wald2020threedssg}, and later 3D methods report analogues of SGCls and PredCls~\cite{wang2023vlsat}, so the errors of segmenting a scan do not enter the score. Panoptic protocols match subjects and objects by the intersection over union of their masks, extended to mask tubes for video and 4D~\cite{yang2022psg,yang2023pvsg,yang2023fourdpsg}. Textual SGs are scored as sets of tuples by an F1 score that matches synonyms, which SPICE introduced~\cite{anderson2016spice} and text parsers adopt~\cite{li2023factual}.

\paragraph{Incomplete annotation.}
Recall treats sparse annotation as complete, and \Cref{tab:metrics} lists this and the other known defects of each metric. A correct triplet that annotators did not record counts as a miss and pushes an annotated triplet out of the top $K$, so the metric rewards the relations that annotators tend to write, and a baseline that predicts predicates by frequency is already competitive on VG150~\cite{zellers2018motifs}. Precision cannot be computed, because a prediction absent from the annotation may be wrong or merely unlabeled. Mean recall exposes the rare predicates that R@K hides, but debiasing methods often raise it by moving predictions from a general predicate to a specific one that is also true of the pair~\cite{tang2020tde}. F@K combines the two recalls and inherits the defects of both~\cite{zhang2022ietrans}, and independent mean recall ranks each predicate separately, so that correlated predicates do not suppress one another~\cite{li2022imr}. Other repairs annotate negatives explicitly~\cite{lorenz2023haystack}, render scenes in which every relation is known~\cite{lorenz2025copasg}, model the hierarchy of overlapping predicates~\cite{jiang2023hierarchical}, or score a generated SG as a whole by whether it retrieves its image~\cite{cong2026span}.

\paragraph{Judges for open vocabularies.}
An open vocabulary rules out exact label matching, so evaluation needs a judge that decides whether two relations mean the same or whether a relation holds in the image. The judges in use are embedding similarity, reference-free alignment scores such as RelCLIPScore~\cite{neau2025imagerelation}, and LLMs. LLM judges show position, verbosity, and self-enhancement biases~\cite{zheng2023judge}, and alignment scores inherit the weakness of vision-language encoders on word order and spatial relations~\cite{yuksekgonul2023aro,kamath2023whatsup}. A judged score is therefore only as valid as the agreement of the judge with human relation labels, which papers seldom report. MLLMs add a further problem, because recall rewards the redundant and uninformative relations among the unranked triplets that they emit~\cite{cui2026closer}.

\paragraph{Calibration.}
The scores of SG generators serve only for ranking, and no metric checks whether a score matches how often the relation is right. Nag et~al.\ wrap existing generators with conformal prediction, which returns sets of SGs with a coverage guarantee~\cite{nag2025conformal}, although such a guarantee assumes that calibration and test data come from the same distribution, which a robot that enters a new building violates.

\paragraph{Implementation details.}
Reported scores depend on choices that papers seldom state, such as the handling of ties and duplicate triplets and the averaging over images or over triplets. Lorenz et~al.\ supplied precise definitions with a standalone implementation~\cite{lorenz2024review}. When they corrected a flaw of the panoptic protocol, in which several masks for one object yielded several relation distributions, the scores of two-stage methods rose and those of one-stage methods dropped~\cite{lorenz2024dsformer}. A metric repaired in all these respects would still measure agreement with annotation and would not say whether the SG is enough for a task.

\subsection{Consistency across Views and Time}\label{sec:ch8-consistency}

An SG that represents an environment or a state must also agree with itself across views, keep the identity of its nodes, and change correctly when the environment changes. No standard protocol scores any of these properties, and the literature uses substitutes for them.

\begin{figure*}[!tp]
  \centering
  \resizebox{\textwidth}{!}{\input{figures/tikz/fig_consistency.tikz}}
  \caption{Consistency protocols proposed in \Cref{sec:ch8-consistency}. (a) Graphs from two disjoint subsets of views; (b) identity tracks and a relation interval; (c) annotated and predicted edits for one action. Colors identify objects, and in (c) a check marks a correct edit and a cross a spurious one. ID, identity; IoU, intersection over union.}
  \label{fig:consistency}
\end{figure*}
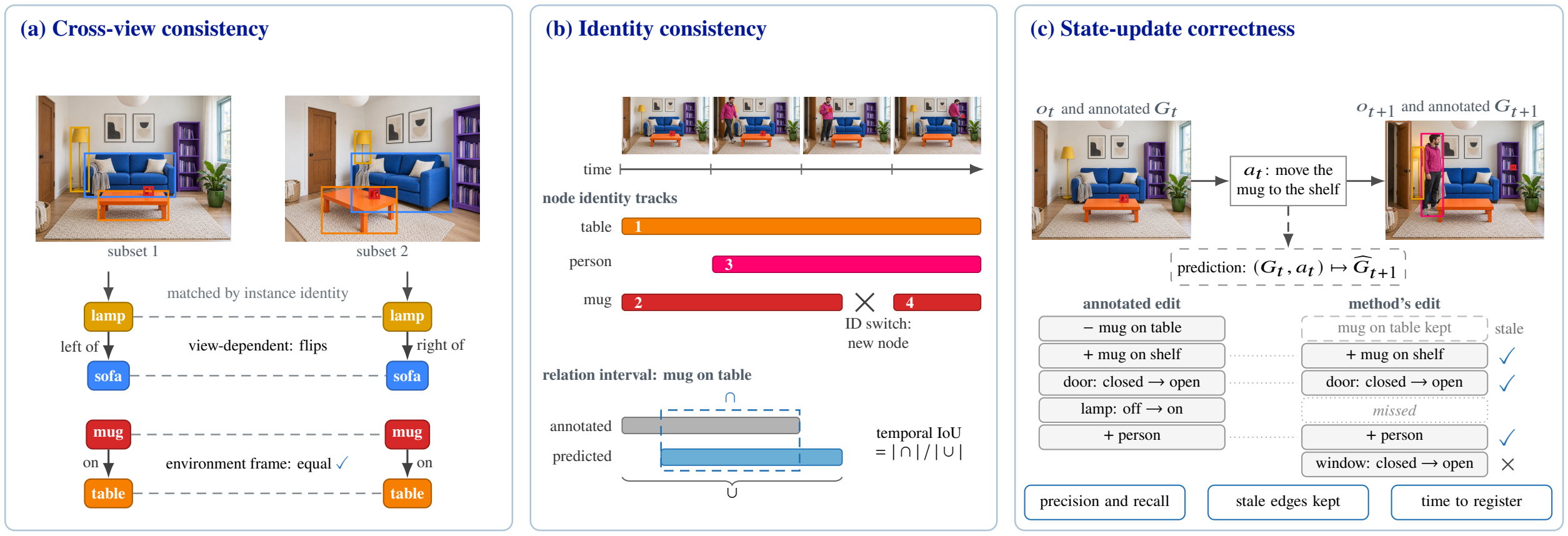

\paragraph{Agreement across views.}
Three tasks substitute for a measure of agreement between SGs built from different observations of one environment. They are the alignment of SGs from different scans of a scene~\cite{sarkar2023sgaligner}, the localization of an image in a 3D SG map~\cite{miao2024scenegraphloc}, and the retrieval of rescans of a changed room by graph similarity~\cite{wald2020threedssg}. Success on them shows that two SGs are similar enough to be matched and does not show that either is correct, so an error that both share is not detected. The errors in question are an object split into two nodes, two objects merged into one node, and a predicate that depends on the viewpoint and reverses when the viewpoint changes, which recent methods model explicitly~\cite{madhavaram2026vizor,sun2026oar,yeo2025statistical}.

\paragraph{Identity of nodes.}
An episodic SG has to keep the identity of a node across frames, and a persistent SG has to keep it when an object leaves view and returns. Frame-level protocols on Action Genome score no identity, so a method that detects every frame independently loses nothing~\cite{ji2020actiongenome}, and tracklet-level protocols constrain the interval of a relation only through the overlap of trajectories~\cite{shang2017vidvrd}. In the methods we reviewed, persistent 3D systems report the quality of reconstruction and segmentation, and none scores whether a node keeps its identity across revisits.

\paragraph{Updates after a change.}
Benchmarks of changing scenes score the SG that an update produces and leave most of the update unscored. Dyn-THOR and ActionGenome4D compare the SG after a change with a new annotation~\cite{liao2026dsg,worldsgg2026}, so the systems that detect changes are scored on the SG with which they end~\cite{liao2026dsg,ge2025dynamicgsg}. Dyn-THOR also reports the share of missing objects that remain in the map, which scores the removal of stale nodes, whereas changes to edges and the time taken to register a change are not scored. RoboEXP scores the SGs that it builds through interaction by exact match, graph edit distance, and the recovery of objects and states, within its own tabletop scenarios~\cite{jiang2024roboexp}.

\paragraph{Proposed protocols.}
A direct test can be defined for each property (\Cref{fig:consistency}). For agreement across views, SGs are built from disjoint subsets of the observations of one environment with annotated instances. Each node is assigned to the annotated instance that it overlaps most, which counts the instances that are split into several nodes and the nodes that merge several instances. The agreement of predicates is then computed over the pairs of objects that both subsets show, separately for predicates in the frame of the environment, which should be identical, and for predicates that depend on the viewpoint, which can be compared only where the SG records their reference frame. Two SGs built by one method share its systematic errors, so this test measures self-consistency and complements accuracy against an annotated SG of the environment. For identity, the measures of multi-object tracking apply once each visit to the environment is treated as a frame and each node as a detection matched to an annotated instance. IDF1 scores the share of detections assigned to the correct identity~\cite{ristani2016idf1}, and HOTA combines detection, association, and localization~\cite{luiten2021hota}, so both fall when a maintained SG duplicates a returning object or merges two objects. The rescans of 3RScan supply the instance correspondences that this test needs~\cite{wald2019rio}. For updates, a dataset of annotated triples $(G_t, a_t, G_{t+1})$ with the observations in between would let the set of nodes and edges that a method adds, removes, or changes be scored against the annotated set by precision and recall, with nodes matched through instance identities, together with the share of stale edges left after a fixed delay. Without the observation that follows the action, the same triples test prediction as in \Cref{eq:predict}. An SG that passes all three tests is consistent, and it can still lack a variable that the task needs.

\subsection{Evidence from Downstream Tasks}\label{sec:ch8-standing}

Three comparisons on a downstream task say different things about an SG. A reader that runs with and without the SG, with the other inputs unchanged, shows what the SG contributes. The same reader on the estimated SG and on a ground-truth SG of the same schema shows how much of the error comes from estimating the SG. A reader on the SG alone and on the raw input from which the SG was built shows whether the content that the SG drops matters for the task, and only this comparison concerns the information loss of \Cref{eq:sufficiency}. \Cref{tab:evidence} records which of the three are reported by the systems for which \Cref{sec:ch6} gives a downstream result of this kind.

\begin{table}[!tp]
\centering
\caption{Comparisons that representative systems of \Cref{sec:ch6} report on a downstream task. \cmark, reported; \pmark, partial (the comparison removes only part of the scene graph, the two conditions differ in more than the scene graph, the reference is a ground-truth layout or ground-truth perception, or the raw input is not the one from which the scene graph was built); \xmark, not reported; \empt, not applicable, because the scene graph is the given specification.}
\label{tab:evidence}
\footnotesize
\setlength{\tabcolsep}{4pt}
\sgzebra
\begin{tabularx}{\linewidth}{P{3.6cm} P{2.9cm} Y Y Y}
\toprule
\rowcolor{HeaderBlue}
\colhead{System} & \colhead{Use} & \colhead{With and without the scene graph} & \colhead{Estimated and ground-truth scene graph} & \colhead{Scene graph alone and raw input} \\
\midrule
NSM \work{hudson2019nsm} & Question answering & \pmark & \xmark & \xmark \\
CCoT \work{mitra2024ccot} & Question answering & \cmark & \xmark & \cmark \\
GraphThinker \work{cheng2026graphthinker} & Video question answering & \cmark & \xmark & \xmark \\
EGAgent \work{rege2026egagent} & Video question answering & \cmark & \xmark & \pmark \\
\subsep
sg2im \work{johnson2018sg2im} & Image generation & \pmark & \pmark & \empt \\
SIMSG \work{dhamo2020simsg} & Image manipulation & \xmark & \cmark & \empt \\
Dysen-VDM \work{fei2024dysenvdm} & Video generation & \cmark & \xmark & \empt \\
\subsep
SayPlan \work{rana2023sayplan} & Task planning & \xmark & \xmark & \xmark \\
SG-Nav \work{yin2024sgnav} & Navigation & \cmark & \xmark & \xmark \\
MSGNav \work{huang2026msgnav} & Navigation & \cmark & \xmark & \xmark \\
Open Scene Graphs \work{loo2024osg} & Navigation & \cmark & \pmark & \xmark \\
SGImagineNav \work{hu2026sgimaginenav} & Navigation & \cmark & \cmark & \xmark \\
SayNav \work{rajvanshi2023saynav} & Navigation & \xmark & \cmark & \xmark \\
HOV-SG \work{werby2024hovsg} & Navigation & \pmark & \xmark & \xmark \\
GraphEQA \work{saxena2025grapheqa} & Embodied question answering & \cmark & \xmark & \cmark \\
ESCA \work{esca2025} & Embodied tasks & \cmark & \xmark & \xmark \\
\subsep
MomaGraph \work{momagraph2026} & Manipulation planning & \cmark & \xmark & \xmark \\
GF-VLA \work{li2025gfvla} & Manipulation & \cmark & \xmark & \xmark \\
VeriGraph \work{ekpo2026verigraph} & Manipulation planning & \cmark & \pmark & \xmark \\
MessyMem \work{banwasi2026messymem} & Manipulation & \pmark & \xmark & \xmark \\
\subsep
GraphPad \work{ali2025graphpad} & Memory of an agent & \pmark & \xmark & \xmark \\
VL-KnG \work{almdfaa2025vlkng} & Memory of an agent & \xmark & \xmark & \cmark \\
KeySG \work{werby2026keysg} & 3D grounding & \xmark & \xmark & \cmark \\
\subsep
SceneSayer \work{peddi2024scenesayer} & Prediction & \xmark & \pmark & \xmark \\
\bottomrule
\end{tabularx}
\end{table}

\paragraph{Frequency of the comparisons.}
Among the systems of \Cref{tab:evidence}, the comparison with and without the SG is common in question answering~\cite{hudson2019nsm,mitra2024ccot,cheng2026graphthinker}, generation~\cite{johnson2018sg2im,fei2024dysenvdm}, and manipulation~\cite{momagraph2026,li2025gfvla}. In navigation it is run in simulation, where SG-Nav removes the edges under one planner, MSGNav compares with a memory of images, Open Scene Graphs compare with the frontiers of a metric map~\cite{yin2024sgnav,huang2026msgnav,loo2024osg}, HOV-SG compares its SG with a flat one~\cite{werby2024hovsg}, and ESCA compares each MLLM with and without the SG~\cite{esca2025}. SayPlan gives every condition the same SG~\cite{rana2023sayplan}. The comparison with a ground-truth SG is rarer. SIMSG, SGImagineNav, and SayNav report it~\cite{dhamo2020simsg,hu2026sgimaginenav,rajvanshi2023saynav}, and it appears in partial form as a ground-truth layout in sg2im, as ground-truth perception in Open Scene Graphs, as ground-truth inputs for anticipation in SceneSayer~\cite{peddi2024scenesayer}, and as a remark without numbers in VeriGraph~\cite{ekpo2026verigraph}. For most systems, the error therefore cannot be divided between the SG and its reader. The comparison of the SG alone with the raw input is the rarest, and CCoT, GraphEQA, VL-KnG, and KeySG report it~\cite{mitra2024ccot,saxena2025grapheqa,almdfaa2025vlkng,werby2026keysg}, whereas EGAgent compares its graph with the speech transcripts~\cite{rege2026egagent}. In all five, the reader of the SG alone scores lower (\Cref{sec:ch6-synthesis}), and GraphPad shows the complement, in which five frames with an SG outperform 25 frames alone~\cite{ali2025graphpad}.

\paragraph{Scope of the evidence.}
The levels that \Cref{sec:ch3,sec:ch4,sec:ch5,sec:ch6} assign rest on these comparisons. A level describes a method on a task under the inputs of its experiment, and it does not extend to the family of tasks. A gain that disappears when the SG is removed supports that the SG contributes and leaves open whether the SG keeps everything that the task needs. A result with one reader holds for that reader, since a stronger reader may recover from the raw input what a weaker one needs the SG for. We therefore assign no use the verdict that its SGs are sufficient, and we do not assign a level to SGG as a descriptive task.

\subsection{Synthesis and Open Challenges}\label{sec:ch8-open}

Datasets annotate snapshots and episodes and rarely a change with its cause, metrics measure agreement with sparse annotation, and consistency across views and over time has substitutes and no standard protocol. Among the downstream comparisons, the one that concerns sufficiency is the rarest. The published evidence thus supports that SGs contribute to retrieval, question answering, generation, and simulated navigation, and it does not yet show for any use that an SG is sufficient. The comparisons whose absence matters most are the runs with and without the SG under one planner on real robots, for navigation and manipulation, and for prediction a dataset of changes with their causes.

\begin{figure*}[!tp]
  \centering
  \resizebox{\textwidth}{!}{\input{figures/tikz/fig_openprob.tikz}}
  \caption{Open challenges from the ends of Sections 5 to 8, each with a direction that would address it. (a) Granularity chosen by the task, \Cref{sec:ch6-synthesis}; (b) Object states over repeated visits and (c) Retirement of stale content, \Cref{sec:ch5-synthesis}; (d) Learned graph transitions, \Cref{sec:ch6-synthesis}; (e) Boundary between explicit and latent state, \Cref{sec:ch7-synthesis}; (f) Measurement of sufficiency, \Cref{sec:ch8-open}. Dashed clouds mark a continuous latent $z$, and the dashed gray edge in (c) marks a stale relation. Trained modules are drawn as blue boxes and pretrained models as amber boxes.}
  \label{fig:openprob}
\end{figure*}
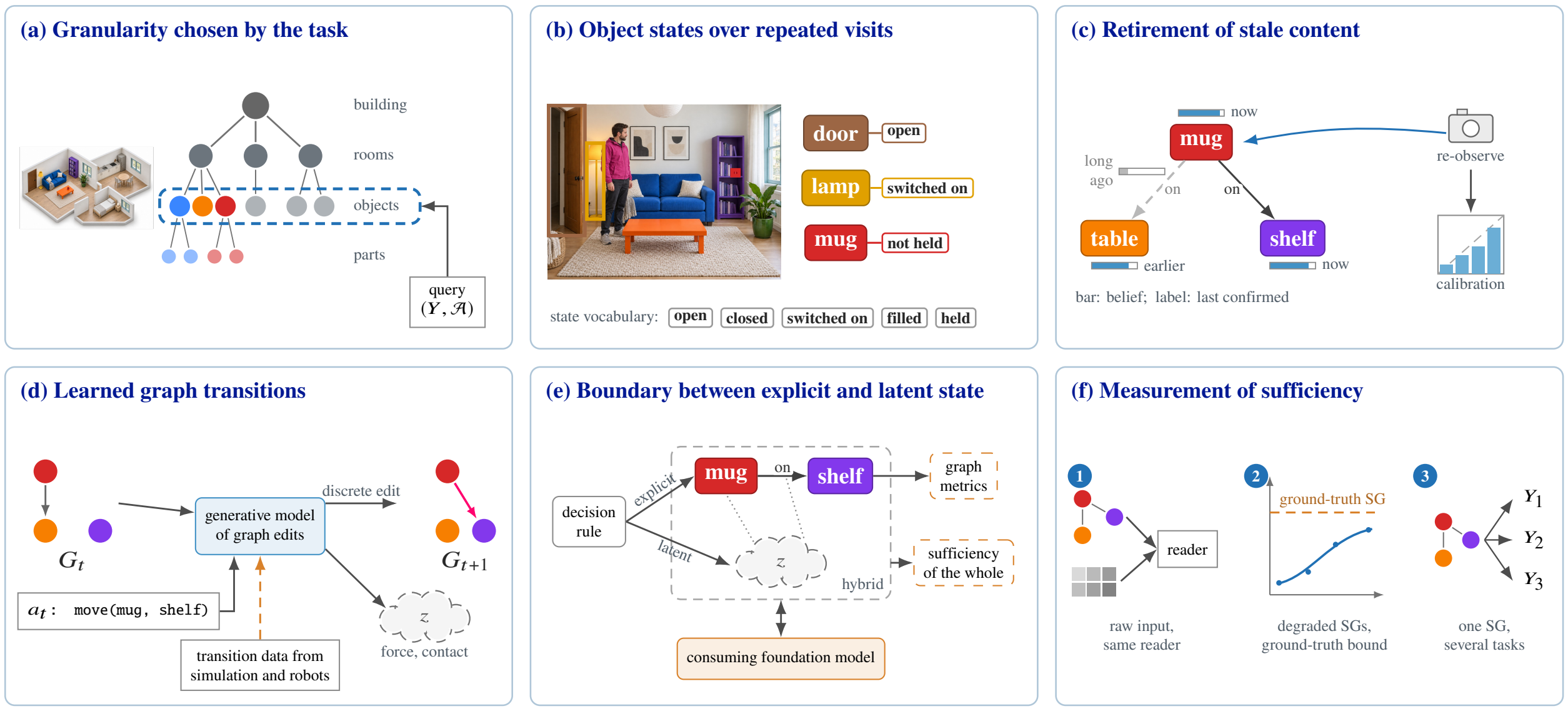

\paragraph{Measurement of sufficiency.}
Results on whether an SG suffices for a task cannot be compared across papers, because each paper chooses its own reader, task, and baseline. A formal criterion, sufficiency for task planning~\cite{sakcak2026sufficiency}, covers a single task with deterministic transitions, so it cannot serve as a shared protocol. The comparisons that one paper can run under a fixed reader are described in \Cref{sec:ch6-synthesis}. What is missing across papers is one shared benchmark per use that fixes the reader, the queries, and the reference SGs. For compositional reasoning, such a benchmark could fix one graph reasoner, such as the Neural State Machine~\cite{hudson2019nsm}, with the questions and annotated SGs of GQA~\cite{hudson2019gqa}, and two papers could then compare their predicted SGs directly. For embodied tasks, the benchmark should run over long horizons, such as a search across several rooms after objects have been moved, since a persistent SG makes most of its errors after the scene has changed.

\paragraph{Judges validated against human labels.}
No shared benchmark measures how often the judges used for open-vocabulary SGs agree with human relation labels. LLM judges were validated on chat answers~\cite{zheng2023judge}, and relations stress a judge in other ways, through synonyms, predicate hierarchies~\cite{jiang2023hierarchical}, and predicates whose truth depends on the viewpoint~\cite{madhavaram2026vizor,sun2026oar}. A shared set of predicted and reference relations with human equivalence labels would let each judge report its agreement per type of predicate. It would record, for example, whether a judge accepts \emph{next to} for \emph{beside}, how it scores \emph{on} against a reference \emph{standing on}, and whether it rejects \emph{left of} once the viewpoint changes.

\paragraph{Calibration against outcomes.}
No protocol checks whether the confidence that an SG states matches how often it is right, for the relation scores of a generator or for the beliefs that a persistent SG keeps about objects out of view~\cite{saucedo2024belief,probsg2026,yang2026puf}. R@K depends only on the order of the scores, and a calibration check needs the true outcome of every scored relation, which sparse annotation does not supply and which, for an object out of view, only a later observation reveals. The expected calibration error per predicate~\cite{guo2017calibration} could be reported next to R@K, and a persistent SG could be scored on revisits. Among the edges that a robot holds at a belief of 0.8 when it returns to a kitchen, about four in five should still hold.

%% file: figures/tikz/fig_datamap.tikz
\begin{tikzpicture}[font=\sffamily\scriptsize,
  dchip/.style={rounded corners=1.5pt, font=\sffamily\scriptsize, inner xsep=2.6pt, inner ysep=1.5pt, text height=1.55ex, text depth=0.4ex, minimum height=0.40cm, anchor=west, line width=0.45pt},
  fImg/.style={dchip, fill=Qone!70, draw=Qthree, text=black},
  fVid/.style={dchip, fill=Qthree, draw=Qfour, text=white},
  fThr/.style={dchip, fill=Qfive, draw=Qfive!70!black, text=white},
  fTxt/.style={dchip, fill=black!13, draw=black!45, text=black},
  fThrHollow/.style={dchip, fill=white, draw=Qfive, densely dashed, text=Qfive, line width=0.6pt},
  mkI/.style={diamond, fill=white, draw=black!85, line width=0.4pt, inner sep=0pt, minimum size=5.2pt},
  mkA/.style={regular polygon, regular polygon sides=3, shape border rotate=-90, fill=white, draw=black!85, line width=0.4pt, inner sep=0pt, minimum size=6.2pt},
  cell/.style={draw=RuleBlue, fill=GroupBlue, line width=0.5pt},
  gap/.style={font=\sffamily\scriptsize, text=black!80, fill=white, draw=black!35, rounded corners=2pt, align=center, inner xsep=4pt, inner ysep=3pt},
]
\def\xL{3.10}\def\xS{10.00}\def\xE{10.10}\def\xF{14.10}\def\xP{14.20}\def\xR{17.00}
\def\yA{-0.80}\def\yB{-3.00}\def\yC{-3.10}\def\yD{-5.30}
\def\ytA{-5.45}\def\ytB{-5.95}
\def\dmhatch#1#2#3#4{%
  \begin{scope}
    \clip (#1,#2) rectangle (#3,#4);
    \pgfmathsetmacro{\hh}{(#4)-(#2)}
    \pgfmathsetmacro{\hs}{(#1)-\hh}
    \pgfmathsetmacro{\hn}{\hs+0.19}
    \foreach \s in {\hs,\hn,...,#3}{\draw[draw=black!20, line width=0.45pt] (\s,#2) -- ++(\hh,\hh);}
  \end{scope}
  \draw[draw=black!35, line width=0.5pt] (#1,#2) rectangle (#3,#4);}
\draw[fl, line width=0.7pt, draw=epiccolor] (\xL,-0.18) -- (\xR,-0.18);
\node[anchor=south west, font=\sffamily\scriptsize\bfseries, text=epiccolor, inner sep=1pt] at (\xL,-0.13) {temporal scope};
\node[font=\sffamily\scriptsize\bfseries, anchor=south] at ({(\xL+\xS)/2},\yA+0.05) {snapshot};
\node[font=\sffamily\scriptsize\bfseries, anchor=south] at ({(\xE+\xF)/2},\yA+0.05) {episodic};
\node[font=\sffamily\scriptsize\bfseries, anchor=south] at ({(\xP+\xR)/2},\yA+0.05) {persistent};
\draw[fl, line width=0.7pt, draw=epiccolor] (0.22,\yD) -- (0.22,\yA);
\node[rotate=90, anchor=south, font=\sffamily\scriptsize\bfseries, text=epiccolor, inner sep=1pt] at (0.22,{(\yA+\yD)/2}) {spatial scope};
\node[font=\sffamily\scriptsize\bfseries, anchor=east] at (\xL-0.12,{(\yA+\yB)/2}) {environment-centric};
\node[font=\sffamily\scriptsize\bfseries, anchor=east] at (\xL-0.12,{(\yC+\yD)/2}) {observation-centric};
\draw[cell] (\xL,\yA) rectangle (\xS,\yB);
\draw[cell] (\xE,\yA) rectangle (\xF,\yB);
\draw[cell] (\xL,\yC) rectangle (\xS,\yD);
\draw[cell] (\xE,\yC) rectangle (\xF,\yD);
\dmhatch{\xP}{\yD}{\xR}{\yA}
\node[gap] at ({(\xP+\xR)/2},{(\yA+\yD)/2}) {persistent state:\\ no dataset\\[2pt] 3RScan, Dyn-THOR:\\ snapshots before and\\ after a change};
\dmhatch{\xL}{\ytB}{\xR}{\ytA}
\node[gap, inner ysep=1.6pt] at ({(\xL+\xR)/2},{(\ytA+\ytB)/2}) {transitions $(G_t, a_t, G_{t+1})$: no dataset};
\def\lx{3.28}
\node[fThr] (e1) at (\lx,-1.15) {3RScan, 3DSSG};
\node[fThr, right=0.09cm of e1] (e1b) {Dyn-THOR};
\node[fThr] (e2) at (\lx,-1.65) {Gibson 3D scene graph};
\node[fThrHollow, right=0.09cm of e2] (e3) {ScanNet, Replica};
\node[fThrHollow] (e4) at (\lx,-2.15) {HM3D, HM3DSem\kern9pt};
\node[mkA] at ($(e4.east)+(-0.21,0)$) {};
\node[fTxt, right=0.09cm of e4] (e5) {SG-FRONT\kern9pt};
\node[mkI] at ($(e5.east)+(-0.21,0)$) {};
\node[fThr] (e6) at (\lx,-2.65) {MomaGraph-Scenes\kern9pt};
\node[mkA, draw=black!85] at ($(e6.east)+(-0.21,0)$) {};
\node[fThrHollow, right=0.09cm of e6] (e7) {SceneFun3D\kern9pt};
\node[mkA] at ($(e7.east)+(-0.21,0)$) {};
\def\lx{10.28}
\node[fVid] (f1) at (\lx,-1.15) {4D-OR, MM-OR, EgoExOR};
\node[fThr] (f2) at (\lx,-1.65) {ActionGenome4D};
\def\lx{3.28}
\node[fImg] (o1) at (\lx,-3.45) {VRD};
\node[fImg, right=0.09cm of o1] (o2) {VG150};
\node[fImg, right=0.09cm of o2] (o3) {GQA\kern9pt};
\node[mkI] at ($(o3.east)+(-0.21,0)$) {};
\node[fImg, right=0.09cm of o3] (o4) {Open Images};
\node[fImg, right=0.09cm of o4] (o5) {SpatialSense};
\node[fImg] (o6) at (\lx,-3.95) {PSG};
\node[fImg, right=0.09cm of o6] (o7) {Haystack};
\node[fTxt] (o8) at (\lx,-4.45) {FACTUAL};
\node[fTxt, right=0.09cm of o8] (o9) {DiscoSG-DS};
\node[fTxt, right=0.09cm of o9] (o10) {TSG Bench\kern9pt};
\node[mkI] at ($(o10.east)+(-0.21,0)$) {};
\node[fTxt] (o11) at (\lx,-4.95) {LAION-SG\kern9pt};
\node[mkI] at ($(o11.east)+(-0.21,0)$) {};
\node[fTxt, right=0.09cm of o11] (o12) {Synthetic VG};
\node[fTxt, right=0.09cm of o12] (o13) {CoPa-SG};
\node[fTxt, right=0.09cm of o13] (o14) {HOIverse};
\def\lx{10.28}
\node[fVid] (v1) at (\lx,-3.45) {ImageNet-VidVRD};
\node[fVid, right=0.09cm of v1] (v2) {VidOR};
\node[fVid] (v3) at (\lx,-3.95) {Action Genome};
\node[fVid, right=0.09cm of v3] (v4) {PVSG};
\node[fVid] (v5) at (\lx,-4.45) {T-STAR};
\node[fThr, right=0.09cm of v5] (v6) {PSG4D};
\node[font=\sffamily\scriptsize\bfseries, anchor=east] at (\xL-0.12,-6.42) {modality group};
\node[fImg] (lg1) at (\xL,-6.42) {image};
\node[fVid, right=0.09cm of lg1] (lg2) {video};
\node[fThr, right=0.09cm of lg2] (lg3) {3D and 4D};
\node[fTxt, right=0.09cm of lg3] (lg4) {text and synthetic};
\node[fThrHollow, right=0.6cm of lg4] (lh) {dashed};
\node[anchor=west, right=0.06cm of lh, inner sep=1pt] {no relation labels};
\node[font=\sffamily\scriptsize\bfseries, anchor=east] at (\xL-0.12,-6.92) {functional role};
\node[anchor=west, inner sep=1pt, text height=1.55ex, text depth=0.4ex] (lr1) at (\xL,-6.92) {descriptive (no marker)};
\node[mkI, right=0.3cm of lr1] (lr2) {};
\node[anchor=west, right=0.05cm of lr2, inner sep=1pt, text height=1.55ex, text depth=0.4ex] (lr3) {instrumental};
\node[mkA, right=0.3cm of lr3] (lr4) {};
\node[anchor=west, right=0.05cm of lr4, inner sep=1pt, text height=1.55ex, text depth=0.4ex] (lr5) {actionable};
\end{tikzpicture}

%% file: figures/tikz/fig_protocols.tikz
\begin{tikzpicture}[font=\sffamily\scriptsize,
  chipg/.style={rounded corners=1pt, fill=black!8, draw=black!30, line width=0.35pt, font=\sffamily\tiny, text=black!60, inner xsep=2pt, inner ysep=1.1pt, minimum width=1.3cm},
  chipp/.style={rounded corners=1pt, fill=white, draw=Qfour, line width=0.55pt, font=\sffamily\tiny\bfseries, text=Qfour, inner xsep=2pt, inner ysep=1.1pt, minimum width=1.3cm},
  hdr/.style={font=\sffamily\tiny\bfseries, text=black!70, inner sep=1pt},
  tl/.style={font=\sffamily\tiny, text=black!85, inner sep=1pt, anchor=west},
  rk/.style={font=\sffamily\tiny, text=MutedText, inner sep=1pt, anchor=east},
  ok/.style={font=\sffamily\bfseries\scriptsize, text=Qfour, inner sep=0pt},
  no/.style={font=\sffamily\bfseries\scriptsize, text=black!70, inner sep=0pt},
  cutl/.style={draw=Amber, densely dashed, line width=0.6pt},
  cutlab/.style={font=\sffamily\tiny\bfseries, text=Amber, fill=white, inner sep=1pt},
  link/.style={draw=Qfour, line width=0.5pt, densely dashed},
  linkmiss/.style={draw=black!40, line width=0.5pt, densely dotted},
  score/.style={fill=Qtwo, draw=none},
  slot/.style={draw=black!35, fill=white, line width=0.4pt, rounded corners=1pt, minimum width=0.9cm, minimum height=0.27cm, inner sep=0pt},
  dot/.style={circle, fill=#1, inner sep=0pt, minimum size=4.2pt},
  rowt/.style={font=\sffamily\tiny, align=left, anchor=west, inner sep=1pt},
  st/.style={font=\sffamily\tiny, text=#1, anchor=west, inner sep=1pt},
]
\def\aV{0.7500}\def\aS{0.6667}
\def\ob#1#2{{\color{#1!80!black}\bfseries #2}}
\def\phA{3.75}\def\phB{3.25}\def\yB{-3.95}
\foreach \k/\x/\y/\w/\h in {a/0/0/5.0/\phA, b/5.2/0/7.4/\phA, c/12.8/0/4.2/\phA, d/0/\yB/5.1/\phB, e/5.3/\yB/5.75/\phB, f/11.25/\yB/5.75/\phB}{
  \node[mpanel, minimum width=\w cm, minimum height=\h cm, anchor=north west] (P\k) at (\x,\y) {};}

\mtitle{Pa}{(a) Three image settings}{from VRD (Lu et al.) and Xu et al.}
\foreach \n/\cx in {PredCls/0.9, SGCls/2.5, SGDet/4.1}{
  \node[font=\sffamily\scriptsize\bfseries, text=black!80, inner sep=1pt] at (\cx,-1.0) {\n};}
\scenepanel{Ia}{viewAc.jpg}{1.45}{0.175,-2.3}
\scenepanel{Ib}{viewAc.jpg}{1.45}{1.775,-2.3}
\scenepanel{Ic}{viewAc.jpg}{1.45}{3.375,-2.3}
\foreach \I in {Ia,Ib,Ic}{\draw[draw=black!30, line width=0.4pt] (\I.south west) rectangle (\I.north east);}
\begin{sceneframe}{Ia}{1.45}{\aV}
  \input{\figdir/scenes/viewAc_coords}
  \foreach \o/\c in {lamp/oLamp, sofa/oSofa, table/oTable, mug/oMug}{\draw[draw=\c, line width=0.8pt] (vA-\o-sw) rectangle (vA-\o-ne);}
\end{sceneframe}
\begin{sceneframe}{Ib}{1.45}{\aV}
  \input{\figdir/scenes/viewAc_coords}
  \foreach \o in {lamp, sofa, table, mug}{\draw[draw=black!60, line width=0.7pt] (vA-\o-sw) rectangle (vA-\o-ne);}
\end{sceneframe}
\node[chipg] at (0.9,-2.53) {boxes};
\node[chipg] at (0.9,-2.81) {labels};
\node[chipp] at (0.9,-3.09) {predicates};
\node[chipg] at (2.5,-2.53) {boxes};
\node[chipp] at (2.5,-2.81) {labels};
\node[chipp] at (2.5,-3.09) {predicates};
\node[chipp] at (4.1,-2.53) {boxes};
\node[chipp] at (4.1,-2.81) {labels};
\node[chipp] at (4.1,-3.09) {predicates};
\draw[fill=black!8, draw=black!30, line width=0.35pt, rounded corners=1pt] (0.85,-3.52) rectangle (1.15,-3.38);
\node[mnote, anchor=west] at (1.2,-3.45) {given};
\draw[fill=white, draw=Qfour, line width=0.55pt, rounded corners=1pt] (1.95,-3.52) rectangle (2.25,-3.38);
\node[mnote, anchor=west] at (2.3,-3.45) {predicted};

\mtitle{Pb}{(b) Matching and recall at $K$}{no constraint: Newell and Deng, MotifNet; mR@K: KERN, VCTree; zR@K: Lu et al., TDE}
\begin{scope}[shift={(5.56,0)}]
  \node[hdr] at (1.2,-0.98) {annotated};
  \node[hdr, anchor=west] at (2.85,-0.98) {predictions, ranked by score};
  \node[tl] (A1) at (0.38,-1.32) {\ob{oMug}{mug} on \ob{oTable}{table}};
  \node[tl] (A2) at (0.38,-1.82) {\ob{oTable}{table} in front of \ob{oSofa}{sofa}};
  \node[tl] (A3) at (0.38,-2.34) {\ob{oLamp}{lamp} left of \ob{oSofa}{sofa}};
  \node[ok] at (0.22,-1.32) {$\checkmark$};
  \node[ok] at (0.22,-1.82) {$\checkmark$};
  \node[no] at (0.22,-2.34) {$\times$};
  \node[rk] at (3.0,-1.32) {1}; \node[tl] (R1) at (3.02,-1.32) {\ob{oMug}{mug} on \ob{oTable}{table}};
  \node[rk] at (3.0,-1.62) {2}; \node[tl] (R2) at (3.02,-1.62) {\ob{oSofa}{sofa} near \ob{oLamp}{lamp}};
  \node[rk] at (3.0,-1.92) {3}; \node[tl] (R3) at (3.02,-1.92) {\ob{oTable}{table} in front of \ob{oSofa}{sofa}};
  \node[rk] at (3.0,-2.34) {4}; \node[tl] (R4) at (3.02,-2.34) {\ob{oLamp}{lamp} left of \ob{oSofa}{sofa}};
  \foreach \y/\w in {-1.32/0.62, -1.62/0.5, -1.92/0.41, -2.34/0.3}{\fill[score] (4.9,\y-0.05) rectangle ++(\w,0.1);}
  \draw[cutl] (2.75,-2.13) -- (5.65,-2.13);
  \node[cutlab, anchor=west] at (5.67,-2.13) {top $K$};
  \draw[link] (A1.east) -- ($(R1.west)+(-0.25,0)$);
  \draw[link] (A2.east) -- ($(R3.west)+(-0.25,0)$);
  \draw[linkmiss] (A3.east) -- ($(R4.west)+(-0.25,0)$);
  \node[hdr, anchor=west] at (0.15,-2.78) {graph constraint};
  \node[hdr, anchor=west] at (0.15,-3.14) {no constraint};
  \foreach \i/\s/\o/\p in {1/oMug/oTable/on, 2/oLamp/oSofa/left of, 3/oShelf/oSofa/near}{
    \node[slot] (gs\i) at ({1.1+0.94*\i},-2.78) {};
    \node[dot=\s] at ($(gs\i.west)+(0.1,0)$) {};
    \node[dot=\o] at ($(gs\i.west)+(0.25,0)$) {};
    \node[font=\sffamily\tiny, inner sep=0pt, anchor=west] at ($(gs\i.west)+(0.35,0)$) {\p};}
  \foreach \i/\p in {1/on, 2/above, 3/near}{
    \node[slot] (ns\i) at ({1.1+0.94*\i},-3.14) {};
    \node[dot=oMug] at ($(ns\i.west)+(0.1,0)$) {};
    \node[dot=oTable] at ($(ns\i.west)+(0.25,0)$) {};
    \node[font=\sffamily\tiny, inner sep=0pt, anchor=west] at ($(ns\i.west)+(0.35,0)$) {\p};}
  \draw[draw=black!20, line width=0.4pt] (4.45,-2.6) -- (4.45,-3.32);
  \begin{scope}[shift={(4.8,-2.96)}]
    \fill[black!12] (-0.02,-0.06) rectangle (0.15,0.12);
    \draw[draw=black!60, line width=0.5pt] (-0.2,-0.22) rectangle (0.15,0.12);
    \draw[draw=Qfour, line width=0.6pt, densely dashed] (-0.02,-0.06) rectangle (0.24,0.24);
  \end{scope}
  \node[rowt, text=black!80] at (5.15,-2.96) {same three labels;\\ in SGDet, box\\ IoU $\geq 0.5$};
\end{scope}

\mtitle{Pc}{(c) Other modalities}{Action Genome, VidVRD, PSG, 3DSSG, SPICE}
\begin{scope}[shift={(12.8,0)}]
  \begin{scope}[shift={(0.5,-1.08)}]
    \foreach \x in {-0.3,-0.08,0.14}{
      \draw[draw=black!45, fill=white, line width=0.4pt] (\x,-0.12) rectangle ++(0.18,0.24);
      \fill[oPerson] ($(\x,0)+(0.05,0.04)$) circle (0.025);
      \fill[oMug] ($(\x,0)+(0.13,-0.05)$) circle (0.025);}
  \end{scope}
  \node[rowt] at (0.95,-1.08) {\textbf{Video, frame level}\\ \textcolor{MutedText}{with, semi, or no constraint}};
  \begin{scope}[shift={(0.5,-1.65)}]
    \fill[oPerson!80] (-0.32,0.04) rectangle (0.22,0.1);
    \fill[oMug!80] (-0.18,-0.1) rectangle (0.32,-0.04);
    \draw[draw=Qfour, densely dashed, line width=0.5pt] (-0.26,0.0) rectangle (0.28,0.14);
  \end{scope}
  \node[rowt] at (0.95,-1.65) {\textbf{Video, tracklet level}\\ \textcolor{MutedText}{trajectories: volumetric IoU $\geq 0.5$}};
  \begin{scope}[shift={(0.5,-2.22)}]
    \fill[oTable!70] (-0.28,-0.1) .. controls (-0.3,0.12) and (0.0,0.16) .. (0.12,0.1) .. controls (0.22,0.04) and (0.18,-0.14) .. cycle;
    \draw[draw=Qfour, densely dashed, line width=0.5pt] (-0.2,-0.13) .. controls (-0.24,0.1) and (0.08,0.18) .. (0.2,0.1) .. controls (0.3,0.02) and (0.26,-0.16) .. cycle;
  \end{scope}
  \node[rowt] at (0.95,-2.22) {\textbf{Panoptic}\\ \textcolor{MutedText}{masks or mask tubes: IoU $\geq 0.5$}};
  \begin{scope}[shift={(0.5,-2.79)}]
    \foreach \dx/\dy in {0/0, 0.05/0.06, -0.05/0.05, 0.04/-0.05, -0.04/-0.04, 0.0/0.1}{\fill[oSofa] (-0.22+\dx,\dy) circle (0.022);}
    \foreach \dx/\dy in {0/0, 0.05/0.05, -0.05/0.04, 0.04/-0.06, -0.03/-0.05}{\fill[oTable] (0.22+\dx,\dy) circle (0.022);}
    \draw[draw=black!55, line width=0.45pt] (-0.14,0.04) to[bend left=25] (0.14,0.04);
    \draw[draw=black!55, line width=0.45pt] (-0.14,-0.03) to[bend right=25] (0.14,-0.03);
  \end{scope}
  \node[rowt] at (0.95,-2.79) {\textbf{3D}\\ \textcolor{MutedText}{given segments; multi-label edges}};
  \begin{scope}[shift={(0.5,-3.36)}]
    \foreach \y in {0.08,0,-0.08}{\fill[black!25] (-0.2,\y-0.025) rectangle (0.2,\y+0.025);}
    \node[font=\sffamily\scriptsize, text=black!60, inner sep=0pt] at (-0.3,0) {\{};
    \node[font=\sffamily\scriptsize, text=black!60, inner sep=0pt] at (0.3,0) {\}};
  \end{scope}
  \node[rowt] at (0.95,-3.36) {\textbf{Text}\\ \textcolor{MutedText}{F1 over matched tuples}};
\end{scope}

\mtitle{Pd}{(d) What recall misses}{Visual Genome; Haystack, CoPa-SG}
\begin{scope}[shift={(0,\yB)}]
  \scenepanel{Id}{streetA.jpg}{2.15}{0.15,-2.72}
  \draw[draw=black!30, line width=0.4pt] (Id.south west) rectangle (Id.north east);
  \begin{sceneframe}{Id}{2.15}{\aS}
    \input{\figdir/scenes/streetA_coords}
    \foreach \o/\c in {bench/oBench, man/oPerson, cup/oCup}{\draw[draw=\c, line width=0.8pt] (st-\o-sw) rectangle (st-\o-ne);}
  \end{sceneframe}
  \node[hdr, anchor=west] at (2.4,-1.0) {annotated};
  \node[tl] at (2.45,-1.27) {\ob{oPerson}{person} sitting on \ob{oBench}{bench}};
  \node[hdr, anchor=west] at (2.4,-1.68) {ranked predictions};
  \node[rk] at (2.57,-1.97) {1}; \node[tl] at (2.59,-1.97) {\ob{oPerson}{person} holding \ob{oCup}{cup}};
  \node[st=Amber!85!black] at (2.59,-2.17) {true but unannotated: miss};
  \draw[cutl] (2.4,-2.34) -- (4.9,-2.34);
  \node[rk] at (2.57,-2.53) {2}; \node[tl] at (2.59,-2.53) {\ob{oPerson}{person} sitting on \ob{oBench}{bench}};
  \node[st=black!70] at (2.59,-2.73) {pushed out of top $K$};
\end{scope}

\mtitle{Pe}{(e) Predicate equivalence and judges}{TDE; RelCLIPScore; LLM judges (Zheng et al.)}
\begin{scope}[shift={(5.3,\yB)}]
  \node[font=\sffamily\tiny, text=MutedText, inner sep=1pt] at (0.7,-1.03) {annotated};
  \node[mdata, font=\sffamily\tiny, minimum height=0.36cm] (eA) at (0.7,-1.35) {sitting on};
  \node[font=\sffamily\tiny, text=MutedText, inner sep=1pt] at (0.7,-1.75) {predicted};
  \node[mdata, font=\sffamily\tiny, minimum height=0.36cm, minimum width=0.9cm] (eP) at (0.7,-2.07) {on};
  \draw[draw=black!55, line width=0.5pt] (eA.east) -- (1.4,-1.35) -- (1.4,-2.07) -- (eP.east);
  \node[mdata, font=\sffamily\tiny, minimum height=0.36cm] (eX) at (2.62,-1.35) {exact label match};
  \node[mfm, font=\sffamily\tiny, minimum height=0.5cm] (eJ) at (2.62,-2.07) {\textbf{judge}: embedding\\ similarity, RelCLIPScore,\\ or LLM};
  \draw[fl] (1.4,-1.35) -- (eX.west);
  \draw[fl] (1.4,-2.07) -- (eJ.west);
  \draw[fl] (eX.east) -- ++(0.3,0) node[no, anchor=west, inner sep=1pt] (eXr) {$\times$};
  \node[st=black!75] at (eXr.east) {error};
  \draw[fl] (eJ.east) -- ++(0.3,0) node[ok, anchor=west, inner sep=1pt] (eJr) {$\checkmark$};
  \node[st=Qfour] at (eJr.east) {same meaning};
  \node[draw=Amber!70, fill=Amber!6, rounded corners=2pt, line width=0.45pt, font=\sffamily\tiny, align=left, inner xsep=3pt, inner ysep=2pt, anchor=north] (eB) at ($(eJ.south)+(0,-0.26)$) {own bias of the judge};
  \draw[fl] (eJ.south) -- (eB.north);
  \begin{scope}[shift={(3.95,-2.55)}]
    \node[font=\sffamily\tiny, text=MutedText, anchor=west, inner sep=1pt] at (1.06,0.14) {human};
    \node[font=\sffamily\tiny, text=MutedText, anchor=west, inner sep=1pt] at (1.06,-0.14) {judge};
    \fill[Amber!22] (0.72,-0.27) rectangle (0.9,0.27);
    \foreach \h/\j [count=\i] in {1/1, 1/1, 0/0, 1/0, 1/1}{
      \pgfmathsetmacro{\xx}{0.09+0.18*\i}
      \ifnum\h=1 \node[ok, font=\sffamily\bfseries\tiny] at (\xx,0.14) {$\checkmark$}; \else \node[no, font=\sffamily\bfseries\tiny] at (\xx,0.14) {$\times$}; \fi
      \ifnum\j=1 \node[ok, font=\sffamily\bfseries\tiny] at (\xx,-0.14) {$\checkmark$}; \else \node[no, font=\sffamily\bfseries\tiny] at (\xx,-0.14) {$\times$}; \fi}
    \node[font=\sffamily\tiny, text=black!75, align=center, anchor=north] at (0.62,-0.29) {agreement with humans};
  \end{scope}
\end{scope}

\mtitle{Pf}{(f) Calibration and implementation}{ECE; Nag et al.; SGBench (Lorenz et al.)}
\begin{scope}[shift={(11.25,\yB-0.16)}]
  \begin{scope}[shift={(0.4,-2.42)}]
    \foreach \i/\h in {0/0.06, 1/0.2, 2/0.36, 3/0.52, 4/0.7}{
      \pgfmathsetmacro{\xa}{0.25*\i}\pgfmathsetmacro{\xb}{0.25*\i+0.25}\pgfmathsetmacro{\dg}{0.25*\i+0.125}
      \fill[Amber!25] (\xa,\h) rectangle (\xb,\dg);
      \fill[Qtwo] (\xa,0) rectangle (\xb,\h);
      \draw[white, line width=0.4pt] (\xb,0) -- (\xb,\h);}
    \draw[draw=black!45, densely dashed, line width=0.5pt] (0,0) -- (1.25,1.25);
    \draw[draw=black!65, line width=0.5pt] (0,1.3) -- (0,0) -- (1.3,0);
    \node[font=\sffamily\tiny, text=MutedText, anchor=north, inner sep=1pt] at (0.65,0) {score};
    \node[font=\sffamily\tiny, text=MutedText, anchor=south, rotate=90, inner sep=1pt] at (0,0.65) {accuracy};
  \end{scope}
  \node[font=\sffamily\tiny, text=black!75, align=center, anchor=north] at (1.0,-2.66) {calibration (ECE)};
  \draw[draw=Qfour, densely dashed, line width=0.55pt, rounded corners=2pt] (2.05,-1.0) rectangle (3.3,-2.42);
  \node[font=\sffamily\tiny\bfseries, text=Qfour, inner sep=1pt] at (2.675,-1.15) {prediction set};
  \foreach \y/\o/\p in {-1.45/oTable/on, -1.8/oTable/near, -2.15/oShelf/on}{
    \node[gn=oMug, minimum size=6pt] (cm) at (2.22,\y) {};
    \node[gn=\o, minimum size=6pt] (co) at (3.13,\y) {};
    \draw[ged] (cm) -- node[elab] {\p} (co);}
  \node[font=\sffamily\tiny, text=black!75, align=center, anchor=north] at (2.675,-2.66) {coverage and set size};
  \node[hdr, anchor=west] at (3.45,-1.05) {choices that change scores};
  \foreach \t [count=\i] in {ties among equal scores, duplicate triplets, averaging over images, images without relations}{
    \fill[Amber] (3.53,{-1.05-0.27*\i-0.03}) rectangle ++(0.06,0.06);
    \node[font=\sffamily\tiny, text=black!80, anchor=west, inner sep=1pt] at (3.64,{-1.05-0.27*\i}) {\t};}
  \node[font=\sffamily\tiny, text=black!75, align=center, anchor=north] at (4.5,-2.66) {defined in SGBench};
\end{scope}
\end{tikzpicture}

%% file: figures/tikz/fig_consistency.tikz
\begin{tikzpicture}[font=\sffamily\scriptsize,
  thinbox/.style={draw=#1, line width=0.6pt},
  mtch/.style={draw=oPlace!80, densely dashed, line width=0.5pt},
  gsm/.style={gnode=#1, font=\sffamily\bfseries\tiny, inner xsep=2.2pt, inner ysep=1.4pt, minimum height=9pt},
  trk/.style={fill=#1, draw=#1!70!black, line width=0.35pt, rounded corners=1pt},
  trkid/.style={font=\sffamily\bfseries\tiny, text=white, inner sep=0pt},
  rowl/.style={font=\sffamily\tiny, text=black!80, anchor=east, inner sep=1pt},
  hdr/.style={font=\sffamily\tiny\bfseries, text=MutedText, anchor=west, inner sep=1pt},
  edit/.style={concept, minimum width=2.05cm, minimum height=0.27cm, inner ysep=0.6pt},
  editmiss/.style={edit, fill=white, draw=black!30, densely dotted, text=black!45, font=\sffamily\tiny\itshape},
  editstale/.style={edit, fill=white, draw=oStale, densely dashed, text=black!50},
  okm/.style={font=\sffamily\bfseries\scriptsize, text=Qfour, inner sep=0pt},
  nom/.style={font=\sffamily\bfseries\scriptsize, text=black!75, inner sep=0pt},
]
\def\aV{0.7500}\def\aF{0.6530}\def\aT{0.7500}
\def\ph{5.8}
\node[mpanel, minimum width=5.6cm, minimum height=\ph cm, anchor=north west] (Pa) at (0,0) {};
\node[mpanel, minimum width=5.15cm, minimum height=\ph cm, anchor=north west] (Pb) at (5.8,0) {};
\node[mpanel, minimum width=6.05cm, minimum height=\ph cm, anchor=north west] (Pc) at (11.15,0) {};
\mtitle{Pa}{(a) Cross-view consistency}{\begin{tabular}{@{}l@{}}proxy tasks: SGAligner, SceneGraphLoc, 3DSSG\\ viewpoint: VIZOR, observer-aware graphs, multi-view rescoring\end{tabular}}
\scenepanel{A1}{viewAc.jpg}{2.15}{0.35,-2.62}
\begin{sceneframe}{A1}{2.15}{\aV}
  \input{\figdir/scenes/viewAc_coords}
  \foreach \o/\c in {lamp/oLamp,sofa/oSofa,table/oTable,mug/oMug}{\draw[thinbox=\c] (vA-\o-sw) rectangle (vA-\o-ne);}
\end{sceneframe}
\scenepanel{A2}{viewBc.jpg}{2.15}{3.1,-2.62}
\begin{sceneframe}{A2}{2.15}{\aV}
  \input{\figdir/scenes/viewBc_coords}
  \foreach \o/\c in {lamp/oLamp,sofa/oSofa,table/oTable,mug/oMug}{\draw[thinbox=\c] (vB-\o-sw) rectangle (vB-\o-ne);}
\end{sceneframe}
\node[mnote, anchor=north] at (A1.south) {subset 1};
\node[mnote, anchor=north] at (A2.south) {subset 2};
\begin{scope}
  \foreach \o/\c/\y in {lamp/oLamp/-3.45,sofa/oSofa/-4.1,mug/oMug/-4.75,table/oTable/-5.4}{
    \node[gsm=\c] (g1\o) at (1.15,\y) {\o};
    \node[gsm=\c] (g2\o) at (4.45,\y) {\o};
    \draw[mtch] (g1\o.east) -- (g2\o.west);}
  \draw[rel] (g1lamp) -- node[rlab, left=1.5pt, font=\sffamily\tiny] {left of} (g1sofa);
  \draw[rel] (g2lamp) -- node[rlab, right=1.5pt, font=\sffamily\tiny] {right of} (g2sofa);
  \draw[rel] (g1mug) -- node[rlab, left=1.5pt, font=\sffamily\tiny] {on} (g1table);
  \draw[rel] (g2mug) -- node[rlab, right=1.5pt, font=\sffamily\tiny] {on} (g2table);
  \draw[fl] (1.15,-2.95) -- (g1lamp.north);
  \draw[fl] (4.45,-2.95) -- (g2lamp.north);
  \node[mnote, text=oPlace] at (2.8,-3.2) {matched by instance identity};
  \node[font=\sffamily\tiny, align=center, inner sep=1pt] at (2.8,-3.78) {view-dependent: flips};
  \node[font=\sffamily\tiny, fill=white, inner sep=1pt] at (2.8,-5.08) {environment frame: equal \textcolor{Qfour}{$\checkmark$}};
\end{scope}
\mtitle{Pb}{(b) Identity consistency}{IDF1, HOTA; ImageNet-VidVRD; Action Genome}
\begin{scope}[shift={(5.8,0)}]
  \def\xo{1.0}\def\cw{1.0}
  \foreach \k in {1,2,3,4}{
    \scenepanel{F\k}{vid\k.jpg}{0.96}{{\xo+(\k-1)*\cw+0.02},-1.65}}
  \begin{sceneframe}{F1}{0.96}{\aF}\input{\figdir/scenes/vid1_coords}\draw[thinbox=oMug, line width=0.5pt] (f1-mug-sw) rectangle (f1-mug-ne);\end{sceneframe}
  \begin{sceneframe}{F2}{0.96}{\aF}\input{\figdir/scenes/vid2_coords}\draw[thinbox=oMug, line width=0.5pt] (f2-mug-sw) rectangle (f2-mug-ne);\end{sceneframe}
  \begin{sceneframe}{F3}{0.96}{\aF}\input{\figdir/scenes/vid3_coords}\draw[thinbox=oMug, line width=0.5pt] (f3-mug-sw) rectangle (f3-mug-ne);\end{sceneframe}
  \begin{sceneframe}{F4}{0.96}{\aF}\input{\figdir/scenes/vid4_coords}\draw[thinbox=oMug, line width=0.5pt] (f4-mug-sw) rectangle (f4-mug-ne);\end{sceneframe}
  \draw[fl] (\xo,-1.82) -- (5.02,-1.82);
  \foreach \k in {0,1,2,3}{\draw[black!60, line width=0.4pt] ({\xo+\k*\cw},-1.76) -- ({\xo+\k*\cw},-1.88);}
  \node[rowl] at (0.95,-1.82) {time};
  \begin{scope}[yshift=-0.15cm]
  \node[hdr] at (0.1,-2.0) {node identity tracks};
  \node[rowl] at (0.95,-2.3) {table};
  \draw[trk=oTable] (1.02,-2.39) rectangle (4.98,-2.21); \node[trkid] at (1.2,-2.3) {1};
  \node[rowl] at (0.95,-2.72) {person};
  \draw[trk=oPerson] (2.02,-2.81) rectangle (4.98,-2.63); \node[trkid] at (2.2,-2.72) {3};
  \node[rowl] at (0.95,-3.14) {mug};
  \draw[trk=oMug] (1.02,-3.23) rectangle (3.45,-3.05); \node[trkid] at (1.2,-3.14) {2};
  \draw[trk=oMug] (4.02,-3.23) rectangle (4.98,-3.05); \node[trkid] at (4.2,-3.14) {4};
  \draw[black!75, line width=0.6pt] (3.6,-3.04) -- (3.8,-3.24) (3.6,-3.24) -- (3.8,-3.04);
  \node[font=\sffamily\tiny, text=black!80, anchor=north, align=center, inner sep=1pt] at (3.85,-3.27) {ID switch:\\ new node};
  \end{scope}
  \begin{scope}[yshift=-0.45cm]
  \node[hdr] at (0.1,-3.65) {relation interval: mug on table};
  \node[rowl] at (0.95,-4.20) {annotated};
  \draw[fill=black!30, draw=black!55, line width=0.35pt, rounded corners=1pt] (1.02,-4.29) rectangle (2.98,-4.11);
  \node[rowl] at (0.95,-4.55) {predicted};
  \draw[fill=Qtwo, draw=Qfour, line width=0.35pt, rounded corners=1pt] (1.45,-4.64) rectangle (3.45,-4.46);
  \draw[draw=Qfour, densely dashed, line width=0.5pt] (1.45,-4.03) rectangle (2.98,-4.70);
  \node[font=\sffamily\tiny, text=Qfour, anchor=south, inner sep=1pt, yshift=1.2pt] at (2.215,-4.03) {$\cap$};
  \draw[decorate, decoration={brace, mirror, amplitude=2.5pt}, black!60, line width=0.4pt] (1.02,-4.77) -- (3.45,-4.77);
  \node[font=\sffamily\tiny, anchor=north, inner sep=1pt] at (2.235,-4.85) {$\cup$};
  \node[font=\sffamily\tiny, align=center, inner sep=1pt] at (4.3,-4.40) {temporal IoU\\ $=|\cap|\,/\,|\cup|$};
  \end{scope}
\end{scope}
\mtitle{Pc}{(c) State-update correctness}{\begin{tabular}{@{}l@{}}partial resources: 3RScan, RoboEXP\\ systems that detect changes: DSG, DynamicGSG\end{tabular}}
\begin{scope}[shift={(11.15,0)}]
  \scenepanel{T1}{timeT1c.jpg}{1.75}{0.2,-2.6}
  \begin{sceneframe}{T1}{1.75}{\aT}
    \input{\figdir/scenes/timeT1c_coords}
    \draw[thinbox=oMug] (t1-mug-sw) rectangle (t1-mug-ne);
  \end{sceneframe}
  \scenepanel{T2}{timeT2c.jpg}{1.75}{4.1,-2.6}
  \begin{sceneframe}{T2}{1.75}{0.748}
    \input{\figdir/scenes/timeT2c_coords}
    \draw[thinbox=oMug] (t2-mug-sw) rectangle (t2-mug-ne);
    \draw[thinbox=oDoor, line width=0.5pt] (t2-door-sw) rectangle (t2-door-ne);
    \draw[thinbox=oPerson, line width=0.5pt] (t2-person-sw) rectangle (t2-person-ne);
    \draw[thinbox=oLamp, line width=0.5pt] (t2-lamp-sw) rectangle (t2-lamp-ne);
  \end{sceneframe}
  \node[mnote, anchor=south west] at (T1.north west) {$o_t$ and annotated $G_t$};
  \node[mnote, anchor=south east] at (T2.north east) {$o_{t+1}$ and annotated $G_{t+1}$};
  \node[mdata, font=\sffamily\tiny, minimum height=0.5cm, inner xsep=2pt] (act) at (3.025,-1.95) {$a_t$: move the\\ mug to the shelf};
  \draw[fl] (T1.east |- act) -- (act.west);
  \draw[fl] (act.east) -- (T2.west |- act);
  \node[mloss, draw=black!45, font=\sffamily\tiny, minimum height=0.4cm, inner xsep=2pt] (pred) at (3.025,-2.9) {prediction: $(G_t, a_t)\mapsto\widehat{G}_{t+1}$};
  \draw[fl, densely dashed] (act.south) -- (pred.north);
  \node[hdr, anchor=center] at (1.3,-3.3) {annotated edit};
  \node[hdr, anchor=center] at (4.2,-3.3) {method's edit};
  \foreach \t/\y in {{$-$ mug on table}/-3.58,{$+$ mug on shelf}/-3.88,{door: closed $\to$ open}/-4.18,{lamp: off $\to$ on}/-4.48,{$+$ person}/-4.78}{
    \node[edit] at (1.3,\y) {\t};}
  \node[editstale] (st) at (4.2,-3.58) {mug on table kept};
  \node[font=\sffamily\tiny, text=black!55, anchor=west, inner sep=0pt] at (5.3,-3.58) {stale};
  \foreach \t/\y in {{$+$ mug on shelf}/-3.88,{door: closed $\to$ open}/-4.18,{$+$ person}/-4.78}{
    \node[edit] at (4.2,\y) {\t};
    \node[okm] at (5.45,\y) {$\checkmark$};
    \draw[draw=black!30, densely dotted, line width=0.4pt] (2.38,\y) -- (3.12,\y);}
  \node[editmiss] at (4.2,-4.48) {missed};
  \node[edit] at (4.2,-5.08) {window: closed $\to$ open};
  \node[nom] at (5.45,-5.08) {$\times$};
  \foreach \t/\x in {{precision and recall}/1.0,{stale edges kept}/3.025,{time to register}/5.05}{
    \node[mlearn, fill=white, draw=Qfour, font=\sffamily\tiny, minimum height=0.38cm, text width=1.7cm, inner xsep=1pt] at (\x,-5.5) {\t};}
\end{scope}
\end{tikzpicture}

%% file: figures/tikz/fig_openprob.tikz
\begin{tikzpicture}[font=\sffamily\scriptsize,
  opnum/.style={circle, fill=Qfour, text=white, font=\sffamily\bfseries\tiny, inner sep=0pt, minimum size=7.5pt},
  opattr/.style={rounded corners=1pt, fill=white, draw=#1, line width=0.5pt, text=black!85, font=\sffamily\bfseries\tiny, inner xsep=1.6pt, inner ysep=1.2pt},
  opann/.style={font=\sffamily\tiny, text=MutedText, inner sep=0.5pt},
  oplev/.style={font=\sffamily\tiny, text=MutedText, anchor=west, inner sep=0.5pt},
  opbar/.style={draw=black!45, line width=0.35pt, fill=white},
]
\def\opcloud#1#2{%
  \begin{scope}[shift={(#1)}, scale=#2]
    \foreach \cx/\cy/\cr in {-0.36/-0.03/0.16, -0.15/0.1/0.19, 0.12/0.12/0.19, 0.36/-0.01/0.16, 0.15/-0.12/0.16, -0.13/-0.12/0.16}{
      \draw[draw=black!55, densely dashed, line width=0.45pt] (\cx,\cy) circle[radius=\cr];}
    \foreach \cx/\cy/\cr in {-0.36/-0.03/0.16, -0.15/0.1/0.19, 0.12/0.12/0.19, 0.36/-0.01/0.16, 0.15/-0.12/0.16, -0.13/-0.12/0.16}{
      \fill[black!4] (\cx,\cy) circle[radius=\cr-0.028];}
    \fill[black!4] (0,-0.01) ellipse (0.3 and 0.14);
  \end{scope}}
\def\opbelief#1#2#3{%
  \begin{scope}[shift={(#1)}]
    \fill[#3] (-0.25,-0.035) rectangle ({-0.25+0.5*#2},0.035);
    \draw[opbar, fill=none] (-0.25,-0.035) rectangle (0.25,0.035);
  \end{scope}}
\def\pw{5.55}\def\phA{3.75}\def\phB{3.7}\def\yB{-3.95}
\foreach \k/\x/\y/\h in {a/0/0/\phA,b/5.75/0/\phA,c/11.5/0/\phA,d/0/\yB/\phB,e/5.75/\yB/\phB,f/11.5/\yB/\phB}{
  \node[mpanel, minimum width=\pw cm, minimum height=\h cm, anchor=north west] (P\k) at (\x,\y) {};}
\mtitle{Pa}{(a) Granularity chosen by the task}{no method measures what a coarser graph loses}
\begin{scope}[shift={(0,0)}]
  \mthumb{apA}{aptA.jpg}{1.45}{0.9,-2.0}
  \node[gn=black!60, minimum size=9pt] (hb) at (2.75,-1.1) {};
  \foreach \i/\x in {1/2.15,2/2.75,3/3.35}{\node[gn=oPlace, minimum size=8pt] (hr\i) at (\x,-1.65) {};
    \draw[ge] (hb) -- (hr\i);}
  \node[gn=oSofa] (ho1) at (1.92,-2.2) {};
  \node[gn=oTable] (ho2) at (2.17,-2.2) {};
  \node[gn=oMug] (ho3) at (2.42,-2.2) {};
  \node[gn=oPlace!55] (ho4) at (2.75,-2.2) {};
  \node[gn=oPlace!55] (ho5) at (3.2,-2.2) {};
  \node[gn=oPlace!55] (ho6) at (3.5,-2.2) {};
  \foreach \o in {1,2,3}{\draw[ge, line width=0.4pt] (hr1) -- (ho\o);}
  \draw[ge, line width=0.4pt] (hr2) -- (ho4);
  \foreach \o in {5,6}{\draw[ge, line width=0.4pt] (hr3) -- (ho\o);}
  \node[gn=oMug!55, minimum size=5pt] (hp1) at (2.3,-2.75) {};
  \node[gn=oMug!55, minimum size=5pt] (hp2) at (2.54,-2.75) {};
  \node[gn=oSofa!55, minimum size=5pt] (hp3) at (1.8,-2.75) {};
  \node[gn=oSofa!55, minimum size=5pt] (hp4) at (2.04,-2.75) {};
  \draw[ge, line width=0.35pt] (ho3) -- (hp1) (ho3) -- (hp2) (ho1) -- (hp3) (ho1) -- (hp4);
  \node[oplev] at (3.8,-1.1) {building};
  \node[oplev] at (3.8,-1.65) {rooms};
  \node[oplev] at (3.8,-2.2) {objects};
  \node[oplev] at (3.8,-2.75) {parts};
  \draw[mfocus] (1.7,-2.01) rectangle (4.55,-2.39);
  \node[mdata, font=\sffamily\tiny, align=center] (aq) at (4.85,-3.25) {query\\ $(Y,\mathcal{A})$};
  \draw[fl] (aq.north) |- (4.55,-2.2);
\end{scope}
\mtitle{Pb}{(b) Object states over repeated visits}{schemas center on predicates; few datasets annotate object states}
\begin{scope}[shift={(5.75,0)}]
  \scenepanel{tb}{timeT2c.jpg}{2.55}{0.2,-3.0}
  \begin{sceneframe}{tb}{2.55}{0.7480}
    \input{\figdir/scenes/timeT2c_coords}
    \objboxonly{t2}{door}{oDoor}
    \objboxonly{t2}{lamp}{oLamp}
    \objboxonly{t2}{mug}{oMug}
  \end{sceneframe}
  \node[gnode=oDoor] (bd) at (3.35,-1.4) {door};
  \node[opattr=oDoor, anchor=west] (bdo) at (3.85,-1.4) {open};
  \node[gnode=oLamp] (bl) at (3.35,-2.0) {lamp};
  \node[opattr=oLamp, anchor=west] (blo) at (3.85,-2.0) {switched on};
  \node[gnode=oMug] (bm) at (3.35,-2.6) {mug};
  \node[opattr=oMug, anchor=west] (bmo) at (3.85,-2.6) {not held};
  \draw[draw=oDoor, line width=0.6pt] (bd.east) -- (bdo.west);
  \draw[draw=oLamp, line width=0.6pt] (bl.east) -- (blo.west);
  \draw[draw=oMug, line width=0.6pt] (bm.east) -- (bmo.west);
  \node[opann, anchor=west] (bv) at (0.2,-3.42) {state vocabulary:};
  \node[opattr=black!40, anchor=west] (v1) at ($(bv.east)+(0.08,0)$) {open};
  \node[opattr=black!40, anchor=west] (v2) at ($(v1.east)+(0.08,0)$) {closed};
  \node[opattr=black!40, anchor=west] (v3) at ($(v2.east)+(0.08,0)$) {switched on};
  \node[opattr=black!40, anchor=west] (v4) at ($(v3.east)+(0.08,0)$) {filled};
  \node[opattr=black!40, anchor=west] (v5) at ($(v4.east)+(0.08,0)$) {held};
\end{scope}
\mtitle{Pc}{(c) Retirement of stale content}{geometry is kept consistent; staleness is rarely represented}
\begin{scope}[shift={(11.5,0)}]
  \node[gnode=oMug] (cm) at (1.6,-1.5) {mug};
  \node[gnode=oTable] (ct) at (0.65,-2.55) {table};
  \node[gnode=oShelf] (cs) at (2.6,-2.55) {shelf};
  \draw[rel] (cm) -- node[elab, left=1pt, pos=0.5] {on} (cs);
  \draw[relstale] (cm) -- node[elab, right=1pt, pos=0.5, text=oStale!70!black] {on} (ct);
  \opbelief{1.6,-1.18}{0.9}{Qthree}
  \node[opann, anchor=west] at (1.9,-1.18) {now};
  \opbelief{2.6,-2.85}{0.85}{Qthree}
  \node[opann, anchor=west] at (2.9,-2.85) {now};
  \opbelief{0.65,-2.85}{0.8}{Qthree}
  \node[opann, anchor=west] at (0.95,-2.85) {earlier};
  \opbelief{0.95,-1.82}{0.2}{oStale}
  \node[opann, anchor=east, align=right, text=oStale!70!black] at (0.66,-1.82) {long\\ ago};
  \node[opann, anchor=west] at (0.2,-3.2) {bar: belief;\enspace label: last confirmed};
  \begin{scope}[shift={(4.55,-1.35)}]
    \draw[draw=black!60, fill=black!8, rounded corners=1pt, line width=0.45pt] (-0.24,-0.15) rectangle (0.24,0.15);
    \draw[draw=black!60, fill=white, line width=0.45pt] (0,0) circle (0.09);
    \draw[draw=black!60, fill=black!8, line width=0.4pt] (-0.15,0.15) rectangle (-0.04,0.21);
  \end{scope}
  \node[opann, anchor=north] at (4.55,-1.56) {re-observe};
  \draw[flfeed] (4.28,-1.4) to[bend right=8] (2.05,-1.5);
  \begin{scope}[shift={(4.55,-2.62)}]
    \draw[draw=black!45, line width=0.4pt] (-0.36,-0.32) rectangle (0.36,0.32);
    \draw[draw=black!35, densely dashed, line width=0.4pt] (-0.36,-0.32) -- (0.36,0.32);
    \foreach \i/\h in {0/0.1,1/0.2,2/0.3,3/0.5}{\fill[Qtwo] ({-0.34+0.175*\i},-0.32) rectangle ({-0.34+0.175*\i+0.14},{-0.32+\h});}
  \end{scope}
  \draw[fl] (4.55,-1.8) -- (4.55,-2.28);
  \node[opann, anchor=north] at (4.55,-2.96) {calibration};
\end{scope}
\mtitle{Pd}{(d) Learned graph transitions}{few datasets pair a change with its action; edits are combinatorial}
\begin{scope}[shift={(0,\yB)}]
  \node[gn=oMug, minimum size=8pt] (d1m) at (0.45,-1.15) {};
  \node[gn=oTable, minimum size=8pt] (d1t) at (0.45,-1.8) {};
  \node[gn=oShelf, minimum size=8pt] (d1s) at (1.05,-1.8) {};
  \draw[ged] (d1m) -- (d1t);
  \node[mlab, anchor=north] at (0.75,-1.98) {$G_t$};
  \node[mdata, font=\ttfamily\tiny, minimum height=0.4cm] (da) at (1.25,-2.68) {$a_t$: move(mug, shelf)};
  \node[mlearn, font=\sffamily\tiny] (dm) at (2.8,-1.75) {generative model\\ of graph edits};
  \draw[fl] (1.25,-1.5) -- ($(dm.west)+(0,0.15)$);
  \draw[fl] (da.east) -| ($(dm.south west)!0.3!(dm.south east)$);
  \node[gn=oMug, minimum size=8pt] (d2m) at (4.85,-1.15) {};
  \node[gn=oTable, minimum size=8pt] (d2t) at (4.85,-1.8) {};
  \node[gn=oShelf, minimum size=8pt] (d2s) at (5.25,-1.8) {};
  \draw[ged, draw=oPerson, line width=0.7pt] (d2m) -- (d2s);
  \node[mlab, anchor=north] at (5.05,-1.98) {$G_{t+1}$};
  \draw[fl] ($(dm.east)+(0,0.25)$) -- node[opann, above=1.5pt] {discrete edit} (4.3,-1.5);
  \opcloud{4.6,-2.75}{0.95}
  \node[font=\sffamily\tiny, text=black!70] at (4.6,-2.75) {$z$};
  \draw[fl] ($(dm.east)+(0,-0.25)$) -- (4.18,-2.65);
  \node[opann, anchor=north] at (4.6,-3.03) {force, contact};
  \node[mdata, font=\sffamily\tiny, align=center] (dd) at (2.8,-3.27) {transition data from\\ simulation and robots};
  \draw[fltrain] (dd.north) -- (dm.south);
\end{scope}
\mtitle{Pe}{(e) Boundary between explicit and latent state}{each design allocates variables by engineering convenience}
\begin{scope}[shift={(5.75,\yB)}]
  \node[mdata, font=\sffamily\tiny, rounded corners=2pt] (er) at (0.65,-1.7) {decision\\ rule};
  \draw[mfocus, draw=black!35, line width=0.5pt] (1.55,-0.88) rectangle (3.95,-2.55);
  \node[opann, anchor=south east] at (3.9,-2.5) {hybrid};
  \node[gnode=oMug] (em) at (2.15,-1.2) {mug};
  \node[gnode=oShelf] (es) at (3.4,-1.2) {shelf};
  \draw[rel] (em) -- node[elab, above] {on} (es);
  \opcloud{2.75,-2.15}{0.95}
  \node[font=\sffamily\tiny, text=black!70] at (2.75,-2.15) {$z$};
  \draw[draw=black!45, densely dotted, line width=0.45pt] (2.45,-1.92) -- (em.south);
  \draw[draw=black!45, densely dotted, line width=0.45pt] (3.0,-1.88) -- (2.8,-1.2);
  \draw[fl] (er.east) -- node[opann, above, sloped] {explicit} (em.west);
  \draw[fl] (er.east) -- node[opann, below, sloped] {latent} (2.2,-2.18);
  \node[mloss, font=\sffamily\tiny] (e1) at (4.75,-1.2) {graph\\ metrics};
  \node[mloss, font=\sffamily\tiny] (e2) at (4.75,-2.15) {sufficiency\\ of the whole};
  \draw[fl] (es.east) -- (e1.west);
  \draw[fl] (3.95,-2.15) -- (e2.west);
  \node[mfm, font=\sffamily\tiny, minimum height=0.45cm] (ef) at (2.75,-3.2) {consuming foundation model};
  \draw[flb] (ef.north) -- (2.75,-2.55);
\end{scope}
\mtitle{Pf}{(f) Measurement of sufficiency}{each paper chooses its own reader, task, and baseline}
\begin{scope}[shift={(11.5,\yB-0.4)}]
  \node[gn=oMug, minimum size=6pt] (f1a) at (0.3,-1.05) {};
  \node[gn=oTable, minimum size=6pt] (f1b) at (0.3,-1.45) {};
  \node[gn=oShelf, minimum size=6pt] (f1c) at (0.65,-1.25) {};
  \draw[ge, line width=0.4pt] (f1a) -- (f1b) (f1a) -- (f1c);
  \foreach \i in {0,1,2}{\foreach \j in {0,1}{\pgfmathtruncatemacro\opsh{15+12*\i+10*\j}\fill[black!\opsh] ({0.18+0.17*\i},{-1.95-0.17*\j}) rectangle ++(0.15,0.15);}}
  \node[mdata, font=\sffamily\tiny, minimum height=0.4cm] (fc) at (1.45,-1.6) {reader};
  \draw[fl] (0.78,-1.25) -- (fc.west);
  \draw[fl] (0.72,-1.95) -- (fc.west);
  \node[opnum] at (0.27,-0.8) {1};
  \node[opann, align=center, anchor=north] at (0.95,-2.35) {raw input,\\ same reader};
  \begin{scope}[shift={(2.35,-2.1)}]
    \draw[-{Latex[length=1.1mm]}, draw=black!55, line width=0.4pt] (0,0) -- (1.25,0);
    \draw[-{Latex[length=1.1mm]}, draw=black!55, line width=0.4pt] (0,0) -- (0,1.3);
    \draw[draw=Amber, densely dashed, line width=0.6pt] (0,0.9) -- (1.15,0.9);
    \node[opann, anchor=south west, inner xsep=0pt, text=Amber!80!black] at (0.1,0.93) {ground-truth SG};
    \draw[draw=Qfour, line width=0.7pt] (0.08,0.12) .. controls (0.45,0.2) and (0.65,0.62) .. (1.12,0.72);
    \foreach \x/\y in {0.1/0.13,0.42/0.25,0.72/0.55,1.08/0.71}{\fill[Qfour] (\x,\y) circle (0.03);}
  \end{scope}
  \node[opnum] at (2.2,-0.8) {2};
  \node[opann, align=center, anchor=north] at (2.95,-2.35) {degraded SGs,\\ ground-truth bound};
  \node[gn=oMug, minimum size=6pt] (f3a) at (4.25,-1.3) {};
  \node[gn=oTable, minimum size=6pt] (f3b) at (4.25,-1.7) {};
  \node[gn=oShelf, minimum size=6pt] (f3c) at (4.55,-1.5) {};
  \draw[ge, line width=0.4pt] (f3a) -- (f3b) (f3a) -- (f3c);
  \foreach \k/\y in {1/-1.05,2/-1.5,3/-1.95}{
    \node[font=\sffamily\tiny] (fy\k) at (5.25,\y) {$Y_{\k}$};
    \draw[fl, line width=0.45pt] (4.7,-1.5) -- (fy\k.west);}
  \node[opnum] at (4.05,-0.8) {3};
  \node[opann, align=center, anchor=north] at (4.7,-2.35) {one SG,\\ several tasks};
\end{scope}
\end{tikzpicture}

%% file: src/09_conclusion.tex
\section{Conclusion}\label{sec:conclusion}

An SG began as a structured description of one image. Over ten years, researchers extended it to a room seen from many viewpoints, to that room as people move through it, and to the state over which a robot plans. This survey followed that development along the spatial extent that an SG represents, the time that it represents, and its use, and it assessed each kind of SG by whether it keeps what its task needs.

Foundation models have changed how SGs are built more than what an SG must keep. They supply an open vocabulary of objects and relations and much of the commonsense knowledge that earlier methods learned from annotation, and the state of a particular scene still has to be maintained by the system from its own observations. Methods that associate objects across views exist, although few evaluate the association on its own, and most persistent SGs handle one kind of change, each with an evaluation protocol of its own. In most systems presented as SG world models, the planner reads the estimated SG and no component predicts how the SG changes under an action.

The published evidence supports that SGs contribute to a task and does not yet show that they suffice for one. Controlled comparisons attribute gains to the SG in retrieval, question answering, and generation, where the SG describes or specifies one scene, and in object-goal navigation in simulation. On real robots, systems are compared as whole pipelines. The object states that manipulation needs come mostly from annotation or simulators, and no system yet learns to predict how an SG that it estimates itself changes under its own actions. In the few studies that let a model read the SG alone, the model scores lower than on the raw input, so current SGs complement the observations and cannot yet replace them.

An explicit SG remains worth maintaining for content that has to be checked independently of a foundation model, queried over time, edited, or reused across tasks. We expect explicit SGs to hold the variables that need these properties, and learned latent states to hold continuous dynamics and perceptual detail.

The challenges that remain open cut across the sections of this survey (\Cref{fig:openprob}). For the content of a maintained SG, they are the granularity that a task needs, the states of objects, and the removal of content that is no longer true. For the use and the assessment of an SG, they are transitions learned over SGs, the boundary between explicit and latent state, and the measurement of sufficiency. The most direct steps toward them are datasets that pair each change in an SG with its cause, and experiments that compare the SG alone with the raw input and the estimated SG with a ground-truth one.